%% file: main.tex
\RequirePackage{fix-cm}
\documentclass{externalized}
\input{common}

\usepackage{needspace}
\usepackage{fontawesome5}
\usepackage{xurl}
\usepackage{adjustbox}
\usepackage{array}
\usepackage{capt-of}
\usepackage[most]{tcolorbox}

\newcommand{\bench}{IHCBench\xspace}
\newcommand{\partRead}{IHCBench-Read\xspace}      %
\newcommand{\partScore}{IHCBench-Score\xspace}    %
\newcommand{\partKnow}{IHCBench-Know\xspace}      %
\newcommand{\hardImage}{Hard-Image\xspace}        %
\newcommand{\hardText}{Hard-Text\xspace}          %
\input{numbers}


\definecolor{sectionblue}{HTML}{315F8C}
\definecolor{abstractlink}{HTML}{315F8C}
\definecolor{keyblue}{HTML}{397CB5}
\definecolor{refrow}{HTML}{F2F2F2}
\newtcolorbox{keyquestion}{
    enhanced, colback=keyblue!5, frame hidden, borderline west={2.5pt}{0pt}{keyblue},
    sharp corners, boxsep=0pt, left=9pt, right=8pt, top=7pt, bottom=7pt,
    before skip=7pt, after skip=9pt}
\newtcolorbox{promptbox}[1]{breakable, title={#1}, colback=keyblue!3!white, colframe=keyblue!75!white,
    colbacktitle=keyblue!12!white, coltitle=black!85, fonttitle=\small\bfseries\sffamily, boxrule=0.45pt,
    arc=1.2mm, boxsep=0.6mm, left=1.5mm, right=1.5mm, top=1.1mm, bottom=1.1mm,
    before skip=7pt, after skip=7pt, fontupper=\footnotesize\ttfamily, parbox=false}

\newcommand{\tablesetup}{\rmfamily\fontsize{8.9}{11}\selectfont\setlength{\tabcolsep}{4pt}%
  \renewcommand{\arraystretch}{1.08}\setlength{\aboverulesep}{0.33ex}\setlength{\belowrulesep}{0.33ex}}

\renewcommand{\institutionlogosleft}{}
\title{%
  \bench: A Benchmark of Immunohistochemistry\\
  Reading, Scoring and Panel Reasoning\\ for Generative Vision--Language Models%
  \texorpdfstring{\vspace{-3mm}}{}%
}
\author[1,2,*]{Wenchuan~Zhang}
\author[1,2,3,*]{Chengyang~Zhang}
\author[4]{Xiaoyan~Wu}
\author[1,2]{Ting~Yin}
\author[3]{Chen~Shu}
\author[2]{Jie~Chen}
\author[5]{Shuwan~Zhang}
\author[1,2]{Zhang~Zhang}
\author[1,2,\dagger]{Fengling~Li}
\author[1,2,3,\dagger]{Yuhao~Yi}
\author[3]{Jiancheng~Lv}
\author[1,2]{Hong~Bu}
\contribution[*]{Equal contribution}
\contribution[\dagger]{Corresponding author}
\affiliation[1]{Department of Pathology, West China Hospital, Sichuan University}
\affiliation[2]{Institute of Clinical Pathology, West China Hospital, Sichuan University}
\affiliation[3]{College of Computer Science, Sichuan University}
\affiliation[4]{Department of Pathology, Renmin Hospital of Wuhan University}
\affiliation[5]{Department of Pathology, Shengjing Hospital of China Medical University}
\DeclareRobustCommand{\faEnvelopeO}{\faEnvelope[regular]}
\renewcommand\correspondence[1]{\checkdata[\faEnvelopeO\;Contact]{#1}}   %
\correspondence{\email{zhangwenchuan@stu.scu.edu.cn}, \email{yuhaoyi@scu.edu.cn}}

\abstract{%
Clinical immunohistochemistry (IHC) reading spans low-level chromogen sensing, mid-level cell and compartment
attribution, and high-level rule-based scoring and panel reasoning. Whole-image evaluations of generative
vision--language models (VLMs) collapse this into low-level shortcuts: where chromogen volume suffices, none of
\numNPaperModels{} openly released generative VLMs significantly beats a colour-only probe, and random splits leak
patients and genes. We introduce \textbf{\bench}, a cell-grounded, workflow-aligned IHC benchmark:
\numMnQuestions{} questions in \numMnGroups{} groups (\numMnImages{} images) disentangling mid-level cellular reading
(\partRead: isolated HPA10M split, mIF-restained sections and circled cells), clinical quantification (\partScore:
assessability, declining, three-class cell counts, field ranking and biomarker scoring) and high-level diagnostic
reasoning (\partKnow: panel and guideline questions from a pathologist-reviewed \numKbmFacts-fact table), plus
IHCBench-Hard (\numHdQuestions{} questions). Answers require exact correctness and are anchored to constant and colour
baselines. Across \numMnAccGroups{} accuracy groups, \numNPaperModels{} openly released generative VLMs
(\numSpParamsMin--\numSpParamsMax{}B) reach at most \numMnBestMax\% on any group (median \numMnMedOfMed\%), and at
least one significantly beats colour in \nw{\numSpSigNGroupsBetter} of \numMnNWithColour{} groups (median: none). On
IHCBench-Hard, \nw{\numSpHoNDone} larger openly released generative VLMs
(\numSpHeldoutParamsMin--\numSpHeldoutParamsMax{}B) average \numSpHoAggAllMin--\numSpHoAggAllMax\% overall; reasoning
lifts one generative VLM's text score from \numSpThHuatuoAggKnowOff\% to \numSpThHuatuoAggKnowOn\% but image parts by
$\le$\numSpThHuatuoImgAggGainMax{} points. Closed-source generative VLMs score high on text
(\numSpCbTextBestMin--\numSpCbTextBestMax\%) yet struggle in the visual middle: $\le$\numSpCbPairMax\% on paired cell
types, $\le$\numSpCbCountIgMax\% on PD-L1 cell counts (human readers: \numSpCeilCountIgReader\%), and none beating
colour on laboratory tiles. Vision-token probes indicate that stain is encoded visually while language-to-cell readout
and counting remain bottlenecks.
\par\vspace{1.8mm}
\noindent{\color{abstractlink}\faDatabase}\hspace{0.5em}
\textbf{Data and code:}\enspace \url{https://github.com/Wenchuan-Zhang/IHCBench}
}

\newcommand{\locInMainText}{ in the main text}
\newcommand{\locCommaMainText}{, main text}
\newcommand{\nw}[1]{\ifcase#1 no\or one\or two\or three\or four\or five\or six\or seven\or eight\or nine\or ten\or eleven\or twelve\else#1\fi}
\newcommand{\Nw}[1]{\ifcase#1 No\or One\or Two\or Three\or Four\or Five\or Six\or Seven\or Eight\or Nine\or Ten\or Eleven\or Twelve\else#1\fi}
\begin{document}
\raggedbottom
\vspace*{-10mm}
\maketitle

\setlength{\parskip}{4pt plus 1pt minus 1pt}

\input{sections/intro}
\input{sections/related}
\input{sections/m_benchmark}
\input{sections/m_evaluation}
\input{sections/m_results}
\input{sections/m_discussion}
\input{sections/data}

\FloatBarrier
\begingroup
\setlength{\parskip}{0pt}
\setlength{\bibsep}{0pt plus 0.5pt}
\bibliographystyle{abbrv}
\bibliography{refs}
\endgroup

\clearpage
\appendix
\input{sections/benchmark}
\input{sections/protocol}
\input{sections/results}

\input{sections/kb}

\input{sections/supp}      %
\input{sections/app_discussion}
\input{sections/appendix}
\end{document}

%% file: common.tex
\usepackage{microtype}
\usepackage{graphicx}
\usepackage{hyperref}
\usepackage{url}
\usepackage{booktabs}
\usepackage{amsfonts}
\usepackage{amsmath}
\usepackage{amssymb}
\usepackage{amsthm}
\usepackage{mathtools}
\usepackage{enumitem}
\usepackage{multirow}
\usepackage{subcaption}
\usepackage{xcolor}
\usepackage{listings}
\usepackage{natbib}
\usepackage{multicol}
\usepackage{pifont}
\usepackage{xspace}
\usepackage{wrapfig}
\usepackage{float}
\usepackage{tabularx}
\usepackage{ragged2e}
\usepackage{longtable}
\usepackage{colortbl}

\DeclareTextFontCommand{\tabletextbf}{\fontseries{bx}\selectfont}
\AtBeginEnvironment{tabular}{\let\textbf\tabletextbf}
\AtBeginEnvironment{tabular*}{\let\textbf\tabletextbf}
\AtBeginEnvironment{tabularx}{\let\textbf\tabletextbf}
\AtBeginEnvironment{longtable}{\let\textbf\tabletextbf}

\providecommand{\noopsort}[1]{}
\AtBeginDocument{%
  \providecommand\BibTeX{{%
    \normalfont B\kern-0.5em{\scshape i\kern-0.25em b}\kern-0.8em\TeX}}}

\makeatletter
\DeclareRobustCommand\onedot{\futurelet\@let@token\@onedot}
\def\@onedot{\ifx\@let@token.\else.\null\fi}

\makeatother

\definecolor{codegreen}{rgb}{0,0.6,0}
\definecolor{codegray}{rgb}{0.5,0.5,0.5}
\definecolor{codepurple}{rgb}{0.58,0,0.82}
\definecolor{backcolour}{rgb}{0.95,0.95,0.92}

\lstdefinestyle{mystyle}{
  backgroundcolor=\color{backcolour},
  commentstyle=\color{codegreen},
  keywordstyle=\color{magenta},
  numberstyle=\tiny\color{codegray},
  stringstyle=\color{codepurple},
  basicstyle=\ttfamily\footnotesize,
  breakatwhitespace=false,
  breaklines=true,
  captionpos=b,
  keepspaces=true,
  numbers=left,
  numbersep=5pt,
  showspaces=false,
  showstringspaces=false,
  showtabs=false,
  tabsize=2
}

%% file: numbers.tex
\newcommand{\numHpaTestImgOnly}{20{,}874}
\newcommand{\numHpaDevQuestions}{5{,}000}
\newcommand{\numHpaTestImages}{19{,}874}
\newcommand{\numHpaDevImages}{1{,}500}
\newcommand{\numNHpaVal}{2{,}000}
\newcommand{\numNBci}{977}
\newcommand{\numNHerForty}{1{,}847}
\newcommand{\numNBcdata}{402}
\newcommand{\numNPatherea}{1{,}351}
\newcommand{\numNIgnite}{349}
\newcommand{\numNAssessKi}{600}
\newcommand{\numNAssessPdl}{402}
\newcommand{\numNCount}{1{,}700}
\newcommand{\numNHpaCancer}{11{,}997}
\newcommand{\numNHpaClinical}{4{,}878}
\newcommand{\numNHpaNormal}{1{,}999}
\newcommand{\numNHpaPair}{2{,}000}
\newcommand{\numColorHpaStained}{81.5}
\newcommand{\numMajHpaStained}{55.5}
\newcommand{\numMajHpaIntWithin}{88.8}
\newcommand{\numColorHpaIntKappa}{0.70}
\newcommand{\numColorHerForty}{94.8}
\newcommand{\numColorPathBreastMae}{11.2}
\newcommand{\numPtwoPathMae}{8.1}
\newcommand{\numNPtwo}{531}
\newcommand{\numNAssessKiNotumor}{126}
\newcommand{\numNAssessKiNotumorStained}{47}
\newcommand{\numCmpHpaStainBest}{80.1}
\newcommand{\numCmpHpaIntBest}{88.0}
\newcommand{\numCmpHpaLocColor}{46.1}
\newcommand{\numCmpHpaLocBest}{50.4}
\newcommand{\numCmpHpaLocNBetter}{3}
\newcommand{\numCmpHpaPairBest}{27.9}
\newcommand{\numCmpHpaPairBestShuf}{34.5}
\newcommand{\numCmpPdlColor}{18.2}
\newcommand{\numCmpPdlBest}{12.4}
\newcommand{\numCmpPdlBinColor}{59.0}
\newcommand{\numCmpPdlBinBest}{80.2}
\newcommand{\numCmpAssessKiNtN}{20}
\newcommand{\numCmpAssessKiNtColor}{34.1}
\newcommand{\numCmpAssessKiNtBest}{18.3}
\newcommand{\numCmpAssessKiNtNWorse}{18}
\newcommand{\numAssessPdlNtBestKiRecall}{0.0}
\newcommand{\numPairSameMedAll}{94.3}
\newcommand{\numPairBestNoPale}{29.1}
\newcommand{\numPairBestNoFlag}{28.7}
\newcommand{\numNPairImages}{1{,}000}
\newcommand{\numNPairPale}{130}
\newcommand{\numNPairNoFlag}{839}
\newcommand{\numPairPaleShare}{13.0}
\newcommand{\numNPrior}{20}
\newcommand{\numNPriorGap}{6}
\newcommand{\numNPriorFollow}{0}
\newcommand{\numNPriorNameWins}{13}
\newcommand{\numPriorFollowMax}{59.0}
\newcommand{\numNPriorDrop}{20}
\newcommand{\numPriorDropMed}{24.0}
\newcommand{\numNPairs}{4}
\newcommand{\numNPairsColourBetter}{3}
\newcommand{\numNPairsPdlBetter}{2}
\newcommand{\numNPairsNtBetter}{2}
\newcommand{\numNPairsMoreWorse}{2}
\newcommand{\numCtrlRefNPartFlip}{16}
\newcommand{\numCtrlRefPartStillMin}{22.4}
\newcommand{\numCtrlRefPartStillMax}{100.0}
\newcommand{\numCtrlRefPartRMin}{0.0}
\newcommand{\numCtrlRefPartRMax}{45.0}
\newcommand{\numCtrlRefExceedMarginMin}{8.4}
\newcommand{\numCtrlRefExceedMarginMax}{10.8}
\newcommand{\numCtrlRefExceedRetMin}{0.67}
\newcommand{\numCtrlRefExceedRetMax}{0.86}
\newcommand{\numCtrlRefCNegMax}{28.0}
\newcommand{\numCtrlRefDMax}{26.2}
\newcommand{\numCtrlProbeBal}{68.5}
\newcommand{\numKbmRuleSets}{21}
\newcommand{\numKbmStatements}{7{,}579}
\newcommand{\numKbmAdmittedSent}{3{,}473}
\newcommand{\numKbmAdmittedAll}{3{,}697}
\newcommand{\numKbmShareMin}{32}
\newcommand{\numKbmShareMax}{56}
\newcommand{\numKbmBooks}{141}
\newcommand{\numKbmQuestions}{23{,}755}
\newcommand{\numKbmFacts}{2{,}418}
\newcommand{\numKbmFactsPosNeg}{2{,}103}
\newcommand{\numKbmDiagnoses}{302}
\newcommand{\numKbmDiagnosesPosNeg}{296}
\newcommand{\numKbmDuplicates}{1{,}229}
\newcommand{\numKbmStrictFacts}{2{,}252}
\newcommand{\numKbmStrictDropped}{399}
\newcommand{\numKbmStrictSubQ}{14{,}597}
\newcommand{\numKbmNModels}{20}
\newcommand{\numKbmBestExpect}{68.3}
\newcommand{\numKbmFactsHighN}{10}
\newcommand{\numKbmFactsMidN}{6}
\newcommand{\numKbmFactsMidMin}{66.3}
\newcommand{\numKbmFactsMidMax}{89.5}
\newcommand{\numKbmFactsInvalidN}{4}
\newcommand{\numKbmMedExpect}{49.9}
\newcommand{\numKbmMajExpect}{44.1}
\newcommand{\numKbmNAboveMaj}{11}
\newcommand{\numKbmStrictMaxDiff}{2.5}
\newcommand{\numCntKiN}{17}
\newcommand{\numCntKiBetter}{3}
\newcommand{\numCntKiWorse}{9}
\newcommand{\numCntKiDenWorse}{10}
\newcommand{\numCntPdlN}{17}
\newcommand{\numCntPdlBetter}{0}
\newcommand{\numCntPdlWorse}{6}
\newcommand{\numCntPdlDenWorse}{16}
\newcommand{\numMnCaStainMedian}{-0.1}
\newcommand{\numMnCaLocMedian}{1.1}
\newcommand{\numMnNoMaxAbsMedian}{0.4}
\newcommand{\numProbeNEnc}{38}
\newcommand{\numProbeNIhc}{2}
\newcommand{\numProbeNPathV}{16}
\newcommand{\numProbeNPathVL}{14}
\newcommand{\numProbeNCyto}{1}
\newcommand{\numProbeNGen}{5}
\newcommand{\numProbeNGenClip}{2}
\newcommand{\numProbeNClip}{16}
\newcommand{\numProbeNVisionOnly}{22}
\newcommand{\numProbeMedHpaLocBal}{76.5}
\newcommand{\numProbeMedHerForty}{92.6}
\newcommand{\numProbeColHerForty}{94.8}
\newcommand{\numProbeLpMedHerForty}{98.2}
\newcommand{\numProbeNRows}{13}
\newcommand{\numProbeNAbove}{11}
\newcommand{\numProbeMedIhcEr}{7.0}
\newcommand{\numProbeVlmOpenIhcEr}{8.6}
\newcommand{\numProbeMedIhcPr}{4.8}
\newcommand{\numProbeVlmOpenIhcPr}{7.0}
\newcommand{\numProbeNAboveColIhcPr}{34}
\newcommand{\numProbeMedIhcKi}{4.7}
\newcommand{\numProbeMinIhcKi}{4.3}
\newcommand{\numProbeMaxIhcKi}{5.4}
\newcommand{\numProbeColIhcKi}{4.0}
\newcommand{\numProbeVlmOpenIhcKi}{8.0}
\newcommand{\numProbeMedIhcHer}{97.4}
\newcommand{\numProbeColIhcHer}{93.3}
\newcommand{\numProbeVlmOpenIhcHer}{84.0}
\newcommand{\numProbeIhcTrainEr}{11{,}916}
\newcommand{\numProbeIhcTrainPr}{11{,}428}
\newcommand{\numProbeIhcTrainKi}{12{,}105}
\newcommand{\numProbeIhcTrainHer}{9{,}905}
\newcommand{\numIhcbcPerMarker}{1{,}000}
\newcommand{\numIhcbcPatientsTest}{38}
\newcommand{\numIhcbcPatientsTrain}{39}
\newcommand{\numIhcbcZeroEr}{210}
\newcommand{\numIhcbcZeroPr}{116}
\newcommand{\numIhcbcZeroKi}{24}
\newcommand{\numIhcbcKiNRhoHigh}{7}
\newcommand{\numIhcbcKiBiasMed}{16.1}
\newcommand{\numIhcbcKiNBiasPos}{20}
\newcommand{\numKbsItems}{277}
\newcommand{\numKbsQuestions}{554}
\newcommand{\numKbsGroups}{12}
\newcommand{\numKbsBoundary}{88}
\newcommand{\numKbsTrap}{98}
\newcommand{\numKbsOther}{28}
\newcommand{\numKbsMulti}{35}
\newcommand{\numKbsNValid}{16}
\newcommand{\numKbsNBad}{4}
\newcommand{\numKbsClosedMedAll}{49.8}
\newcommand{\numKbsRuleMedAll}{67.3}
\newcommand{\numKbsClosedMin}{34.3}
\newcommand{\numKbsClosedMax}{64.6}
\newcommand{\numKbsRuleMin}{41.5}
\newcommand{\numKbsRuleMax}{94.9}
\newcommand{\numKbsGainMed}{17.3}
\newcommand{\numKbsNBoundaryTen}{10}
\newcommand{\numKbsBoundaryDiffMed}{-16.6}
\newcommand{\numKbsOtherShareMed}{47}
\newcommand{\numKbsOtherWrongMax}{25}
\newcommand{\numKbsMedRuleCps}{49}
\newcommand{\numKbsMedRuleTwoEight}{47}
\newcommand{\numKbsNRuleHigh}{5}
\newcommand{\numNCellModels}{20}
\newcommand{\numNMihcMark}{1{,}874}
\newcommand{\numNMihcLoc}{751}
\newcommand{\numNMihcPct}{770}
\newcommand{\numNMihcTileMarker}{1{,}068}
\newcommand{\numNMihcQcDropped}{21}
\newcommand{\numNMihcPctCand}{1{,}047}
\newcommand{\numNMihcPctDrop}{277}
\newcommand{\numMihcVisPos}{96.2}
\newcommand{\numNNucDlCell}{1{,}168}
\newcommand{\numNNucLyCell}{758}
\newcommand{\numNNucDlPct}{598}
\newcommand{\numNNucLyPct}{379}
\newcommand{\numMihcMarkMed}{50.0}
\newcommand{\numNNucDlCellHigh}{8}
\newcommand{\numMihcMarkLocal}{92.5}
\newcommand{\numNucDlCellMed}{51.2}
\newcommand{\numNucDlCellColour}{89.6}
\newcommand{\numNucDlCellSameMed}{76}
\newcommand{\numNNucDlCellSame}{17}
\newcommand{\numNucLyCellMed}{50.9}
\newcommand{\numNucLyCellColour}{96.2}
\newcommand{\numNucLyCellSameMed}{81}
\newcommand{\numNNucLyCellSame}{16}
\newcommand{\numMihcLocMed}{35.1}
\newcommand{\numMihcLocColour}{55.6}
\newcommand{\numMihcCellsMed}{33.4}
\newcommand{\numMihcPctCdMed}{9.4}
\newcommand{\numMihcPctCdeMed}{12.5}
\newcommand{\numMihcPctFoxMed}{10.7}
\newcommand{\numMihcPctPanMed}{35.7}
\newcommand{\numNIgniteNaFields}{323}
\newcommand{\numNIgniteNaNoTumour}{163}
\newcommand{\numNIgniteNaControl}{160}
\newcommand{\numNIhcbcHerPatches}{1{,}000}
\newcommand{\numNaAbstainMed}{2.8}
\newcommand{\numNaNumberImgMed}{100.0}
\newcommand{\numNaColourBacc}{63.6}
\newcommand{\numHbBaccMed}{57.9}
\newcommand{\numHbColourBacc}{93.3}
\newcommand{\numHbTwoPlusMed}{19.6}
\newcommand{\numHbBaccAltMed}{62.7}
\newcommand{\numHbBaccAltBest}{85.2}
\newcommand{\numLabQuestions}{3{,}000}
\newcommand{\numLabErMed}{25.3}
\newcommand{\numLabPrMed}{28.2}
\newcommand{\numLabKiMed}{15.2}
\newcommand{\numLabHerQwkMed}{0.59}
\newcommand{\numLabHerQwkColour}{0.89}
\newcommand{\numExtImagesPerSubset}{500}
\newcommand{\numExtMistLocMed}{55.2}
\newcommand{\numExtHitLocMed}{16.5}
\newcommand{\numSituQuestions}{84}
\newcommand{\numNKbLoc}{209}
\newcommand{\numNKbCross}{282}
\newcommand{\numNKbLoss}{101}
\newcommand{\numNKbMc}{63}
\newcommand{\numNKbPattern}{34}
\newcommand{\numNKbSelect}{300}
\newcommand{\numNKbMinpanel}{101}
\newcommand{\numNKbSitu}{39}
\newcommand{\numKbxLocMed}{80.6}
\newcommand{\numKbxCrossMed}{30.7}
\newcommand{\numKbxLossMed}{39.6}
\newcommand{\numKbxMcMed}{82.6}
\newcommand{\numKbxPatternMed}{57.4}
\newcommand{\numKbxSelectMed}{5.0}
\newcommand{\numKbxMinpanelMed}{36.6}
\newcommand{\numKbxSituClosedMed}{73.1}
\newcommand{\numKbxSituRuleMed}{94.9}
\newcommand{\numKbxCrossChance}{25.0}
\newcommand{\numKbxMinpanelFreq}{37.6}
\newcommand{\numKbxSelectPrior}{18.3}
\newcommand{\numKbxCrossLureMed}{45}
\newcommand{\numMcQuestions}{6{,}771}
\newcommand{\numMcNQuadrant}{2{,}971}
\newcommand{\numMcNZoom}{3{,}800}
\newcommand{\numMcMiQMed}{71.0}
\newcommand{\numMcMiNNear}{20}
\newcommand{\numMcMiNA}{8}
\newcommand{\numMcMiNC}{2}
\newcommand{\numMcMiNOther}{10}
\newcommand{\numMcDlQMed}{87.8}
\newcommand{\numMcLyQMed}{75.3}
\newcommand{\numNPaperModels}{20}
\newcommand{\numNPaperGeneral}{9}
\newcommand{\numNPaperMedical}{5}
\newcommand{\numNPaperPathology}{6}
\newcommand{\numClNEnc}{38}
\newcommand{\numClShufLocBalMed}{64.6}
\newcommand{\numClIntLocBalMed}{66.4}
\newcommand{\numClCtrlProbe}{68.5}
\newcommand{\numClCtrlShufMed}{75.6}
\newcommand{\numNColourTasks}{5}
\newcommand{\numZsNModels}{15}
\newcommand{\numZsStainMed}{64.5}
\newcommand{\numZsStainBest}{83.5}
\newcommand{\numZsStainN}{14}
\newcommand{\numZsStainNAboveColour}{1}
\newcommand{\numZsStainVlmMed}{61.2}
\newcommand{\numZsStainVlmBest}{80.1}
\newcommand{\numZsStainGlobMed}{62.1}
\newcommand{\numZsLocMed}{42.9}
\newcommand{\numZsLocGlobMed}{30.6}
\newcommand{\numZsLocProbeMed}{75.7}
\newcommand{\numZsPairBest}{20.8}
\newcommand{\numZsPairVlmBest}{27.9}
\newcommand{\numZsSameMin}{61.1}
\newcommand{\numZsHerMed}{51.2}
\newcommand{\numZsHerBest}{85.7}
\newcommand{\numZsHerVlmMed}{57.0}
\newcommand{\numZsHerVlmBest}{77.8}
\newcommand{\numZsPdlMed}{54.2}
\newcommand{\numZsPdlBest}{82.2}
\newcommand{\numZsPdlVlmMed}{37.5}
\newcommand{\numZsPdlVlmBest}{80.2}
\newcommand{\numZsNTemplates}{5}
\newcommand{\numZsTplStainRangeMed}{17.2}
\newcommand{\numZsTplStainRangeMax}{79.9}
\newcommand{\numZsTplLocRangeMed}{13.8}
\newcommand{\numZsTplHerRangeMed}{18.5}
\newcommand{\numDiffMedMaxImg}{27}
\newcommand{\numDiffStainMed}{13}
\newcommand{\numDiffStainBest}{55}
\newcommand{\numDiffStainCol}{58}
\newcommand{\numDiffConstMin}{0}
\newcommand{\numDiffConstMax}{88.8}
\newcommand{\numDiffLOneMedMax}{27}
\newcommand{\numDiffLTwoMedMax}{10}
\newcommand{\numDiffLThreeMedMax}{3}
\newcommand{\numMnHpaPairBest}{27.9}
\newcommand{\numMnCsetDlBest}{59.2}
\newcommand{\numMnTpickPaBest}{32.8}
\newcommand{\numMnTpickPaColour}{41.4}
\newcommand{\numMnTpickIgBest}{18.3}
\newcommand{\numMnTpickIgColour}{18.3}
\newcommand{\numMnTpsBest}{56.5}
\newcommand{\numMnTpsMed}{19.1}
\newcommand{\numMnTpsSimple}{33.3}
\newcommand{\numMnNaBest}{59.4}
\newcommand{\numMnNaMed}{50.0}
\newcommand{\numMnNaColour}{63.6}
\newcommand{\numMnAssessPdBest}{55.5}
\newcommand{\numMnAssessPdMed}{5.2}
\newcommand{\numMnAssessKiBest}{48.6}
\newcommand{\numMnAssessKiMed}{0.0}
\newcommand{\numMnCountPaBest}{20.7}
\newcommand{\numMnCountIgBest}{0.9}
\newcommand{\numMnLabErBest}{7.8}
\newcommand{\numMnLabErColour}{6.8}
\newcommand{\numMnLabPrBest}{5.5}
\newcommand{\numMnLabPrColour}{4.8}
\newcommand{\numMnLabKiBest}{8.0}
\newcommand{\numMnLabKiColour}{5.6}
\newcommand{\numMnLabHerBest}{57.2}
\newcommand{\numMnLabHerColour}{75.4}
\newcommand{\numMnRankIgN}{25}
\newcommand{\numMnRankIgBest}{52.0}
\newcommand{\numMnRankIgColour}{40.0}
\newcommand{\numMnRankDlBest}{34.9}
\newcommand{\numMnRankDlColour}{28.6}
\newcommand{\numMnKbPairBest}{45.2}
\newcommand{\numMnKbPairSimple}{6.2}
\newcommand{\numMnKbAbstainMed}{33.6}
\newcommand{\numMnKbAbstainSimple}{33.3}
\newcommand{\numMnKbSelectBest}{26.0}
\newcommand{\numMnKbSelectMed}{5.0}
\newcommand{\numMnKbSelectSimple}{18.3}
\newcommand{\numMnKbdDxBest}{48.6}
\newcommand{\numMnKbdDxMed}{27.5}
\newcommand{\numMnKbdChainBest}{32.6}
\newcommand{\numMnKbdChainMed}{5.2}
\newcommand{\numMnKbdProfileBest}{36.0}
\newcommand{\numMnKbdMarkerBest}{38.0}
\newcommand{\numMnKbcCaseN}{113}
\newcommand{\numMnKbcCaseBest}{48.7}
\newcommand{\numMnKbcCaseMed}{28.3}
\newcommand{\numHdNaBest}{60.5}
\newcommand{\numHdLabHerColour}{74.0}
\newcommand{\numHdKbSelectBest}{25.3}
\newcommand{\numHdKbSelectSimple}{40.5}
\newcommand{\numHdKbSelectHaiku}{70.9}
\newcommand{\numHdKbSelectLuna}{96.2}
\newcommand{\numHdKbSelectFlash}{62.0}
\newcommand{\numHdKbdDxBest}{43.0}
\newcommand{\numHdKbdChainBest}{34.1}
\newcommand{\numMnQuestions}{33{,}173}
\newcommand{\numMnGroups}{38}
\newcommand{\numMnImages}{24{,}069}
\newcommand{\numMnReadQuestions}{20{,}337}
\newcommand{\numMnReadGroups}{9}
\newcommand{\numMnScoreQuestions}{6{,}181}
\newcommand{\numMnScoreGroups}{19}
\newcommand{\numMnKnowQuestions}{6{,}655}
\newcommand{\numMnKnowGroups}{10}
\newcommand{\numMnNewGroups}{17}
\newcommand{\numMnNewQuestions}{7{,}482}
\newcommand{\numMnAccGroups}{33}
\newcommand{\numMnErrGroups}{5}
\newcommand{\numMnBestMax}{59.4}
\newcommand{\numMnNBestAboveFifty}{9}
\newcommand{\numMnNBestBelowForty}{17}
\newcommand{\numMnNBestBelowTwenty}{6}
\newcommand{\numMnMedOfMed}{15.6}
\newcommand{\numMnNMedBelowTwenty}{22}
\newcommand{\numMnNWithSimple}{33}
\newcommand{\numMnNMedNotAboveSimple}{11}
\newcommand{\numMnNWithColour}{25}
\newcommand{\numMnCsetColourMin}{68.5}
\newcommand{\numMnCsetColourMax}{87.2}
\newcommand{\numMnRankSixBestMin}{8.0}
\newcommand{\numMnRankSixBestMax}{24.6}
\newcommand{\numMnRankSixColourMin}{10.0}
\newcommand{\numMnRankSixColourMax}{42.3}
\newcommand{\numMnRankSixNBelowColour}{4}
\newcommand{\numMnRankSixQuestions}{212}
\newcommand{\numMnNLeaders}{9}
\newcommand{\numMnLeadOneN}{12}
\newcommand{\numMnLeadTwoN}{9}
\newcommand{\numMnLeadThreeN}{4}
\newcommand{\numMnLeadGeneral}{22}
\newcommand{\numMnLeadMedical}{18}
\newcommand{\numMnBestPathNTopThree}{2}
\newcommand{\numHdQuestions}{2{,}991}
\newcommand{\numHdGroups}{31}
\newcommand{\numHdTextQuestions}{965}
\newcommand{\numHdImageQuestions}{2{,}026}
\newcommand{\numHdLabQuestions}{438}
\newcommand{\numHdImageGroups}{21}
\newcommand{\numHdTextGroups}{10}
\newcommand{\numHdLabGroups}{9}
\newcommand{\numHdDroppedGroups}{7}
\newcommand{\numHdAccGroups}{26}
\newcommand{\numHdNBestDiffWithinFive}{24}
\newcommand{\numHdBestDiffMax}{5.6}
\newcommand{\numHdNClosedWithColour}{19}
\newcommand{\numHdNClosedTextGroups}{10}
\newcommand{\numHdNClosedLabGroups}{9}
\newcommand{\numHdCHaikuNBest}{21}
\newcommand{\numHdCHaikuNBestText}{10}
\newcommand{\numHdCHaikuNAbove}{6}
\newcommand{\numHdCHaikuNBestLab}{2}
\newcommand{\numHdCLunaNBest}{18}
\newcommand{\numHdCLunaNBestText}{10}
\newcommand{\numHdCLunaNAbove}{2}
\newcommand{\numHdCLunaNBestLab}{4}
\newcommand{\numHdCFlashNBest}{19}
\newcommand{\numHdCFlashNBestText}{9}
\newcommand{\numHdCFlashNAbove}{5}
\newcommand{\numHdCFlashNBestLab}{3}
\newcommand{\numHdCOpenMaxAbove}{5}
\newcommand{\numHdCPairMax}{34.7}
\newcommand{\numHdCKbPairMax}{82.0}
\newcommand{\numHdCTpickIgMax}{34.0}
\newcommand{\numHdCCountIgMax}{1.3}
\newcommand{\numHdCCaseHaiku}{80.0}
\newcommand{\numHdCCaseLuna}{88.4}
\newcommand{\numHdCCaseFlash}{58.9}
\newcommand{\numHdCCsetThreeBestMin}{58.7}
\newcommand{\numHdCsetColourMin}{70.0}
\newcommand{\numHdCsetColourMax}{84.0}
\newcommand{\numHdCRankSixLabMax}{27.9}
\newcommand{\numHdCTextBestMin}{78.0}
\newcommand{\numHdCTextBestMax}{96.2}
\newcommand{\numMnCsetThreeBestMin}{33.9}
\newcommand{\numMnCsetThreeBestMax}{59.2}
\newcommand{\numMnCsetThreeMedMin}{7.8}
\newcommand{\numMnCsetThreeMedMax}{16.1}
\newcommand{\numMnKbcRuleBest}{79.6}
\newcommand{\numMnKbcRuleMed}{54.9}
\newcommand{\numMnKbcNFlagged}{18}
\newcommand{\numMnKbcNoFlagBest}{53.7}
\newcommand{\numMnKbcNoFlagN}{95}
\newcommand{\numMnNBestAboveColour}{8}
\newcommand{\numMnBestMin}{0.9}
\newcommand{\numHdCNTextAccGroups}{10}
\newcommand{\numHdCTpsMax}{52.9}
\newcommand{\numHdCLabHerMax}{66.0}
\newcommand{\numHdCLunaOverHaikuText}{9}
\newcommand{\numHdCLunaTieHaikuText}{1}
\newcommand{\numHdCPairOpenBest}{29.3}
\newcommand{\numMnReadImages}{19{,}337}
\newcommand{\numMnScoreImages}{4{,}732}
\newcommand{\numSpParamsMin}{1.3}
\newcommand{\numSpParamsMax}{13.3}
\newcommand{\numSpParamsNAboveEleven}{1}
\newcommand{\numSpHeldoutParamsMin}{12.0}
\newcommand{\numSpHeldoutParamsMax}{31.1}
\newcommand{\numSpNHeldout}{4}
\newcommand{\numSpNSwitch}{4}
\newcommand{\numSpSigNComparisons}{500}
\newcommand{\numSpSigNBetter}{7}
\newcommand{\numSpSigNWorse}{350}
\newcommand{\numSpSigNNs}{143}
\newcommand{\numSpSigNGroupsBetter}{3}
\newcommand{\numSpSigNGroupsAllWorse}{9}
\newcommand{\numSpAggReadNGroups}{9}
\newcommand{\numSpAggScoreNGroups}{14}
\newcommand{\numSpAggKnowNGroups}{10}
\newcommand{\numSpAggReadBest}{37.6}
\newcommand{\numSpAggReadMed}{17.2}
\newcommand{\numSpAggScoreBest}{28.4}
\newcommand{\numSpAggScoreMed}{14.6}
\newcommand{\numSpAggKnowBest}{39.6}
\newcommand{\numSpAggKnowMed}{21.0}
\newcommand{\numSpAggAllBest}{35.0}
\newcommand{\numSpHardFullRhoMed}{0.97}
\newcommand{\numSpHardFullRhoMin}{0.73}
\newcommand{\numSpHardFullNAbovePointNine}{28}
\newcommand{\numSpHardFullNGroups}{31}
\newcommand{\numSpHardFullRhoMeanRank}{0.98}
\newcommand{\numSpGroupCorrMean}{0.55}
\newcommand{\numSpGroupCorrNPairs}{703}
\newcommand{\numSpGroupCorrReadRead}{0.65}
\newcommand{\numSpGroupCorrScoreScore}{0.47}
\newcommand{\numSpGroupCorrKnowKnow}{0.77}
\newcommand{\numSpStepTwoBestMin}{48.6}
\newcommand{\numSpStepTwoBestMax}{59.4}
\newcommand{\numSpStepThreeBestMin}{18.3}
\newcommand{\numSpStepThreeBestMax}{59.2}
\newcommand{\numSpStepSixHardNGroups}{7}
\newcommand{\numSpStepKBestMin}{26.0}
\newcommand{\numSpStepKBestMax}{52.5}
\newcommand{\numSpCwNPairs}{100}
\newcommand{\numSpCwNWithinFive}{92}
\newcommand{\numSpCwNAboveFive}{8}
\newcommand{\numSpCwDiffMax}{8.9}
\newcommand{\numSpCwDlPosColour}{87.5}
\newcommand{\numSpCwLyPosMed}{92.8}
\newcommand{\numSpCwLyNegMed}{14.5}
\newcommand{\numSpCwPaPoMed}{37.8}
\newcommand{\numSpCwIgLureMed}{43.3}
\newcommand{\numSpCwThreePosMedMin}{68.2}
\newcommand{\numSpCwThreePosMedMax}{92.8}
\newcommand{\numSpCwThreeNegMedMin}{14.5}
\newcommand{\numSpCwThreeNegMedMax}{50.8}
\newcommand{\numSpRankSixPairMedMin}{71.5}
\newcommand{\numSpRankSixPairMedMax}{82.9}
\newcommand{\numSpRankSixPairBestMin}{81.1}
\newcommand{\numSpRankSixPairBestMax}{90.6}
\newcommand{\numSpRankSixPairColourMin}{88.9}
\newcommand{\numSpRankSixPairColourMax}{94.5}
\newcommand{\numSpRankSixNPairAboveColour}{1}
\newcommand{\numSpLabRhoMedMin}{0.39}
\newcommand{\numSpLabRhoMedMax}{0.71}
\newcommand{\numSpLabRhoBestMin}{0.80}
\newcommand{\numSpLabRhoBestMax}{0.94}
\newcommand{\numSpLabRhoColourMin}{0.93}
\newcommand{\numSpLabRhoColourMax}{0.97}
\newcommand{\numSpTokDlGain}{1.4}
\newcommand{\numSpTokLyProbe}{79.0}
\newcommand{\numSpTokLyModel}{33.9}
\newcommand{\numSpTokMiProbe}{67.1}
\newcommand{\numSpTokMiModel}{37.8}
\newcommand{\numSpCeilTpsN}{74}
\newcommand{\numSpCeilTpsReader}{52.6}
\newcommand{\numSpCeilTpsReaderMin}{22.2}
\newcommand{\numSpCeilTpsReaderMax}{77.0}
\newcommand{\numSpCeilTpsBest}{60.4}
\newcommand{\numSpCeilCountIgReader}{15.5}
\newcommand{\numSpCeilCountIgBest}{2.7}
\newcommand{\numSpCeilCountPaN}{531}
\newcommand{\numSpCeilCountPaReader}{49.5}
\newcommand{\numSpCeilCountPaBest}{22.6}
\newcommand{\numSpCeilPairN}{637}
\newcommand{\numSpCeilPairReader}{37.3}
\newcommand{\numSpCeilPairBest}{28.3}
\newcommand{\numSpCeilPairMed}{2.8}
\newcommand{\numSpHoNDone}{4}
\newcommand{\numSpHardNColGroups}{19}
\newcommand{\numSpHardNLabGroups}{9}
\newcommand{\numSpAggHardReadBest}{36.5}
\newcommand{\numSpAggHardReadHaiku}{56.0}
\newcommand{\numSpAggHardReadLuna}{42.4}
\newcommand{\numSpAggHardScoreBest}{32.0}
\newcommand{\numSpAggHardScoreLuna}{29.8}
\newcommand{\numSpAggHardScoreFlash}{34.3}
\newcommand{\numSpAggHardKnowBest}{38.6}
\newcommand{\numSpAggHardKnowHaiku}{74.0}
\newcommand{\numSpAggHardKnowLuna}{87.2}
\newcommand{\numSpAggHardKnowFlash}{58.6}
\newcommand{\numSpHoNAnyBestText}{9}
\newcommand{\numSpHoNAnyBestImage}{10}
\newcommand{\numSpHoNAboveMin}{0}
\newcommand{\numSpHoNAboveMax}{5}
\newcommand{\numSpHoAggAllMin}{23.0}
\newcommand{\numSpHoAggAllMax}{39.5}
\newcommand{\numSpHoAggReadMin}{15.1}
\newcommand{\numSpHoAggReadMax}{39.8}
\newcommand{\numSpHoAggScoreMin}{19.3}
\newcommand{\numSpHoAggScoreMax}{30.7}
\newcommand{\numSpHoAggKnowMin}{29.7}
\newcommand{\numSpHoAggKnowMax}{47.9}
\newcommand{\numSpHoNBetterSibMin}{20}
\newcommand{\numSpHoNBetterSibMax}{30}
\newcommand{\numSpHoNWorseSibMin}{1}
\newcommand{\numSpHoNWorseSibMax}{7}
\newcommand{\numSpHoTopNBest}{14}
\newcommand{\numSpHoTopAggRead}{39.8}
\newcommand{\numSpHoTopAggScore}{30.7}
\newcommand{\numSpHoTopAggKnow}{47.9}
\newcommand{\numSpHoOthersNBestMin}{1}
\newcommand{\numSpHoOthersNBestMax}{6}
\newcommand{\numSpHoPairMax}{33.3}
\newcommand{\numSpHoCountIgMax}{2.7}
\newcommand{\numSpHoMihcMax}{77.5}
\newcommand{\numSpHoCsetThreeBestMin}{24.7}
\newcommand{\numSpHoCsetThreeBestMax}{53.3}
\newcommand{\numSpHoTextBestMax}{66.0}
\newcommand{\numSpOpusCase}{95.8}
\newcommand{\numSpSolCase}{93.7}
\newcommand{\numSpFlashBigCase}{94.7}
\newcommand{\numSpCbNBestMin}{21}
\newcommand{\numSpCbNBestMax}{24}
\newcommand{\numSpCbNAboveMin}{6}
\newcommand{\numSpCbAggAllMin}{60.2}
\newcommand{\numSpCbAggAllMax}{64.6}
\newcommand{\numSpCbAggReadMin}{52.4}
\newcommand{\numSpCbAggReadMax}{62.6}
\newcommand{\numSpCbAggScoreMin}{34.6}
\newcommand{\numSpCbAggScoreMax}{37.3}
\newcommand{\numSpCbAggKnowMin}{91.5}
\newcommand{\numSpCbAggKnowMax}{96.7}
\newcommand{\numSpCbNBetterSibMin}{22}
\newcommand{\numSpCbNBetterSibMax}{26}
\newcommand{\numSpCbPairMax}{44.0}
\newcommand{\numSpCbTpickIgMax}{38.7}
\newcommand{\numSpCbTpsMax}{52.4}
\newcommand{\numSpCbCountIgMax}{4.0}
\newcommand{\numSpCbNaMax}{68.0}
\newcommand{\numSpCbDxMin}{94.0}
\newcommand{\numSpCbDxMax}{98.0}
\newcommand{\numSpCbChainMin}{98.9}
\newcommand{\numSpCbChainMax}{100.0}
\newcommand{\numSpCbSelectMin}{88.6}
\newcommand{\numSpCbSelectMax}{100.0}
\newcommand{\numSpCbCaseMin}{93.7}
\newcommand{\numSpCbCaseMax}{95.8}
\newcommand{\numSpCbMihcMax}{91.2}
\newcommand{\numSpCbAssessPdMax}{61.8}
\newcommand{\numSpCbCsetThreeBestMin}{65.3}
\newcommand{\numSpCbCsetThreeBestMax}{74.7}
\newcommand{\numSpCbTextBestMin}{92.0}
\newcommand{\numSpCbTextBestMax}{100.0}
\newcommand{\numSpStepTwoSixClosedBestMin}{67.1}
\newcommand{\numSpStepTwoSixClosedBestMax}{69.0}
\newcommand{\numSpStepThreeSixClosedBestMin}{38.7}
\newcommand{\numSpStepThreeSixClosedBestMax}{91.2}
\newcommand{\numSpStepSixSixClosedBestMin}{4.0}
\newcommand{\numSpStepSixSixClosedBestMax}{55.6}
\newcommand{\numSpStepKSixClosedBestMin}{92.0}
\newcommand{\numSpStepKSixClosedBestMax}{100.0}
\newcommand{\numSpStepKHardNGroups}{10}
\newcommand{\numSpThQwenTextWorse}{9}
\newcommand{\numSpThQwenImageWorse}{9}
\newcommand{\numSpThQwenCut}{54}
\newcommand{\numSpThHuatuoTextN}{10}
\newcommand{\numSpThHuatuoImageN}{21}
\newcommand{\numSpThHuatuoImageBetter}{11}
\newcommand{\numSpThHuatuoImageWorse}{4}
\newcommand{\numSpThHuatuoAggReadGain}{5.8}
\newcommand{\numSpThHuatuoAggScoreGain}{1.2}
\newcommand{\numSpThHuatuoAggKnowOn}{54.5}
\newcommand{\numSpThHuatuoAggKnowOff}{35.6}
\newcommand{\numSpThHuatuoAggAllOn}{43.1}
\newcommand{\numSpThHuatuoAggAllOff}{34.5}
\newcommand{\numSpThHuatuoImgAggGainMax}{5.8}
\newcommand{\numSpThHuatuoTextGainMin}{4.2}
\newcommand{\numSpThHuatuoTextGainMax}{31.0}
\newcommand{\numSpThHuatuoNAbove}{5}
\newcommand{\numSpThGlmTextBetter}{8}
\newcommand{\numSpThGlmTextWorse}{1}
\newcommand{\numSpThGlmImageBetter}{8}
\newcommand{\numSpThGlmImageWorse}{8}
\newcommand{\numSpThGlmAggReadGain}{1.6}
\newcommand{\numSpThGlmAggScoreGain}{-0.9}
\newcommand{\numSpThGlmAggKnowOn}{39.9}
\newcommand{\numSpThGlmAggKnowOff}{28.2}
\newcommand{\numSpThGlmAggAllOn}{34.1}
\newcommand{\numSpThGlmAggAllOff}{29.9}
\newcommand{\numSpThGlmNAbove}{2}
\newcommand{\numSpThAggKnowGainTwoMin}{11.7}
\newcommand{\numSpThAggKnowGainTwoMax}{18.9}
\newcommand{\numSpThImgAggGainMin}{-0.9}
\newcommand{\numSpThImgAggGainMax}{5.8}
\newcommand{\numSpResPairLoMin}{25.3}
\newcommand{\numSpResPairLoMax}{27.9}
\newcommand{\numSpResPairHiMin}{26.8}
\newcommand{\numSpResPairHiMax}{28.8}
\newcommand{\numSpResPairDiffMin}{0.5}
\newcommand{\numSpResPairDiffMax}{2.2}
\newcommand{\numSpResSixDiffMin}{-5.8}
\newcommand{\numSpResSixDiffMax}{10.0}
\newcommand{\numSpResSixNUp}{7}
\newcommand{\numSpResSixNDown}{4}
\newcommand{\numSpResSixN}{15}
\newcommand{\numSpResSixHiMax}{20.0}
\newcommand{\numSpResSameLoMin}{63.2}
\newcommand{\numSpResSameLoMax}{70.8}
\newcommand{\numSpResSameHiMin}{63.5}
\newcommand{\numSpResSameHiMax}{69.7}
\newcommand{\numSpResSixQMin}{25}
\newcommand{\numSpResSixQMax}{61}
\newcommand{\numSpCtrlNModels}{20}
\newcommand{\numSpCtrlIgDiscMed}{72.7}
\newcommand{\numSpCtrlIgCropGainMed}{-2.0}
\newcommand{\numSpCtrlNFinders}{5}
\newcommand{\numSpCtrlFinderOrigMedMin}{30.7}
\newcommand{\numSpCtrlFinderOrigMedMax}{57.3}
\newcommand{\numSpCtrlFinderCropMedMin}{50.7}
\newcommand{\numSpCtrlFinderCropMedMax}{56.0}
\newcommand{\numSpCtrlThreeDiscMedMin}{78.3}
\newcommand{\numSpCtrlThreeDiscMedMax}{91.3}
\newcommand{\numSpCtrlThreeCropGainMedMin}{2.3}
\newcommand{\numSpCtrlThreeCropGainMedMax}{10.3}
\newcommand{\numSpCtrlThreeCropBestMin}{61.3}
\newcommand{\numSpCtrlThreeCropBestMax}{63.3}
\newcommand{\numSpCtrlThreeOrigBestMin}{34.7}
\newcommand{\numSpCtrlThreeOrigBestMax}{60.0}
\newcommand{\numSpCtrlBoxDiffMedMin}{-1.0}
\newcommand{\numSpCtrlBoxDiffMedMax}{0.0}
\newcommand{\numSpCtrlNBoxWithinFive}{4}
\newcommand{\numSpCtrlNSources}{4}
\newcommand{\numSpCtrlBoxAbsDiffMedMax}{1.0}
\newcommand{\numSpCtrlThreeOrigMedMin}{7.3}
\newcommand{\numSpCtrlThreeOrigMedMax}{19.0}
\newcommand{\numSpSigNNumBetter}{20}
\newcommand{\numSpSigNSmallUnits}{8}
\newcommand{\txtCmpHpaLocBetterNames}{HuatuoGPT-3-9B, Patho-R1-7B, Qwen3.5-9B}
\newcommand{\txtCmpPdlBestName}{HuatuoGPT-3-9B}
\newcommand{\txtCmpPdlBinBestName}{HuatuoGPT-3-9B}
\newcommand{\txtCmpAssessPdlNtBestName}{InternVL3-8B}
\newcommand{\txtPairsColourBetterNames}{HuatuoGPT-3-9B, Patho-R1-7B and OctoMed-8B}
\newcommand{\txtPairsMoreWorseNames}{HuatuoGPT-3-9B and OctoMed-8B}
\newcommand{\txtCtrlRefFullFlipNames}{Qwen3.5-9B, HuatuoGPT-3-9B and CLOVER-Qwen2.5-VL}
\newcommand{\txtCtrlRefExceedNames}{Qwen3.5-9B and HuatuoGPT-3-9B}
\newcommand{\txtKbmBestName}{Qwen3.5-9B}
\newcommand{\txtProbeNotAbove}{HER2-IHC-40x and Patherea}
\newcommand{\txtMcSentences}{On the restained sections, \nw{20} of the 20 generative VLMs are below 60\% balanced accuracy on the original question: \nw{8} place the circle in the wrong quadrant for more than half of the images, none answer correctly once the circled cell is enlarged, \nw{2} locate the circle and still answer at chance on the enlargement, and \nw{10} fall into none of these classes, so no single explanation holds. On DeepLIIF, \nw{11} of the 20 generative VLMs are below 60\% balanced accuracy on the original question, and most of them (\nw{8}) place the circle in the wrong quadrant for more than half of the images: for these the group measures whether the circle is seen at all. On LyNSeC, \nw{16} of the 20 generative VLMs are below 60\% balanced accuracy on the original question: \nw{7} place the circle in the wrong quadrant for more than half of the images, none answer correctly once the circled cell is enlarged, \nw{1} locates the circle and still answers at chance on the enlargement, and \nw{8} fall into none of these classes, so no single explanation holds.}
\newcommand{\txtModelListGeneral}{Qwen3.5-9B~\citep{qwen2026qwen35}, Gemma-4-E4B-it~\citep{arxiv260702770}, MiniCPM-V-4.6~\citep{arxiv250918154}, GLM-4.6V-Flash~\citep{arxiv250701006}, Qwen3-VL-8B-Instruct~\citep{arxiv251121631}, InternVL3.5-8B~\citep{arxiv250818265}, LLaVA-v1.5-7B~\citep{arxiv231003744}, Qwen2.5-VL-7B-Instruct~\citep{arxiv250213923}, InternVL3-8B~\citep{arxiv250410479}}
\newcommand{\txtModelListMedical}{HuatuoGPT-3-9B~\citep{chen2026onepo}, OctoMed-8B~\citep{arxiv251123269}, Lingshu-I-8B~\citep{arxiv250607044}, MedGemma-1.5-4B-it~\citep{arxiv250705201}, LLaVA-Med-v1.5-Mistral-7B~\citep{arxiv230600890}}
\newcommand{\txtModelListPathology}{Patho-R1-7B~\citep{arxiv250511404}, Patho-R1-3B~\citep{arxiv250511404}, CLOVER-Qwen2.5-VL~\citep{chen2025clover}, ScaleReasoner-R1~\citep{arxiv260617412}, PathGen-LLaVA~\citep{arxiv240700203}, Quilt-LLaVA-v1.5-7B~\citep{arxiv231204746}}
\newcommand{\txtZsGlobOnlyNames}{KEEP}
\newcommand{\txtMnHpaPairBestName}{GLM-4.6V-Flash}
\newcommand{\txtMnTpsBestName}{HuatuoGPT-3-9B}
\newcommand{\txtMnLeadOneName}{HuatuoGPT-3-9B}
\newcommand{\txtMnLeadTwoName}{Qwen3.5-9B}
\newcommand{\txtMnLeadThreeName}{GLM-4.6V-Flash}
\newcommand{\txtMnBestPathName}{Patho-R1-7B}
\newcommand{\txtMnKbcRuleBestName}{Gemma-4-E4B-it}
\newcommand{\txtSpHeldoutNames}{Gemma-4-12B-it, InternVL3.5-14B, Qwen3-VL-30B-A3B-Thinking and Qwen2.5-VL-32B-Instruct (AWQ)}
\newcommand{\txtSpClosedBigNames}{Claude Opus 5.5, GPT-5.6 Sol and Gemini 3.5 Flash}
\newcommand{\txtSpThinkNames}{Qwen3.5-9B, HuatuoGPT-3-9B and GLM-4.6V-Flash}
\newcommand{\txtSpSwitchNames}{Qwen3.5-9B, GLM-4.6V-Flash, MiniCPM-V-4.6 and HuatuoGPT-3-9B}
\newcommand{\txtSpHoNLabAnyAboveText}{once (InternVL3.5-14B on ER positive \%, an error of 5.9 against 7.0 points)}
\newcommand{\txtSpHoNAggReadAboveBestWord}{one}
\newcommand{\txtSpHoNAggScoreAboveBestWord}{none}
\newcommand{\txtSpHoNAggKnowAboveBestWord}{two}
\newcommand{\txtSpHoTopName}{Gemma-4-12B-it}

%% file: sections/intro.tex
\section{Introduction}
\label{sec:introduction}

Immunohistochemistry (IHC) is the most widely used ancillary test in diagnostic pathology. Unlike single-level visual
recognition, clinical IHC reading is inherently a hierarchical task spanning three representational levels:
\emph{low-level} chromogen perception (sensing the presence and optical density of brown DAB or red-brown AEC against
counterstain), \emph{mid-level} fine-grained cellular attribution (resolving individual cells in heterogeneous tissue,
separating target tumour cells from immune or stromal cells, and localising signal to nucleus, cytoplasm or membrane),
and \emph{high-level} rule-governed quantification and diagnostic reasoning (verifying pre-analytical assessability,
aggregating cell counts into therapeutic scores such as the 0 to 3+ scale for HER2~\citep{wolff2018her2}, the Ki-67
index~\citep{nielsen2021ki67} and the PD-L1 tumour proportion score (TPS), and interpreting
multi-marker panels under clinical guidelines). Vision and multimodal systems are increasingly evaluated on IHC tasks,
including natural-language question answering~\citep{arxiv260725393}, classifiers on Human Protein Atlas (HPA)
cores~\citep{arxiv260204063} and frozen image encoders with linear heads~\citep{arxiv251210326,immunobench2026}.

Existing evaluations, however, fail to capture this hierarchy and leave four fundamental problems unresolved. First,
whole-image benchmarks inadvertently collapse a multi-level diagnostic task into a \emph{low-level} chromogen shortcut:
global brown-pixel volume correlates strongly with staining presence, intensity, patch-level HER2 and whole-image
proliferation indices, so a method that measures low-level colour statistics and ignores cells scores high without ever
performing mid-level cellular attribution. Second, random image splits---such as the official held-out set of
HPA10M~\citep{arxiv260204063}---share patients and genes with training data, while tissue-level HPA labels obscure
cell-type heterogeneity and agreed with pathologists' initial assessments in only 52\% to 68\% of
cases~\citep{arxiv260204063}. Third, single-label accuracy, lenient tolerances and the absence of unassessable or
tumour-free fields inflate apparent performance. Fourth, low- and mid-level visual perception, quantitative clinical
scoring and high-level multi-marker panel reasoning are evaluated in separate silos rather than across one model.

\begin{keyquestion}
\textbf{\textcolor{keyblue}{Key question.}} When a generative VLM answers an IHC question correctly, did it read the
stain in the right cells, or did it count the brown?
\end{keyquestion}

\begin{figure}[tp]
\centering
\begin{minipage}[b]{0.3400\linewidth}\includegraphics[width=\linewidth]{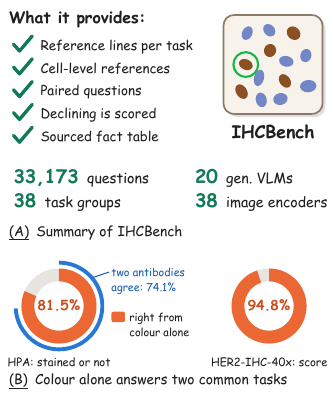}\end{minipage}\hfill
\begin{minipage}[b]{0.6478\linewidth}\offinterlineskip\parskip=0pt
\includegraphics[width=\linewidth]{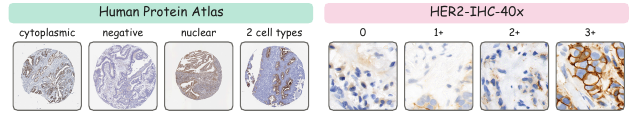}\par
\includegraphics[width=\linewidth]{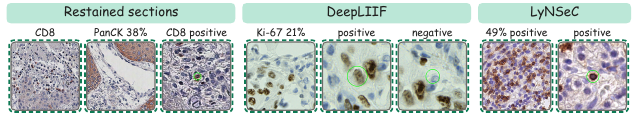}\par
\includegraphics[width=\linewidth]{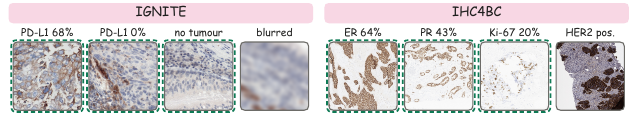}\par
\includegraphics[width=\linewidth]{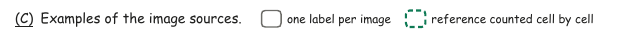}
\end{minipage}\par\nointerlineskip\vspace{1pt}
{\offinterlineskip\parskip=0pt
\includegraphics[width=0.2802\linewidth]{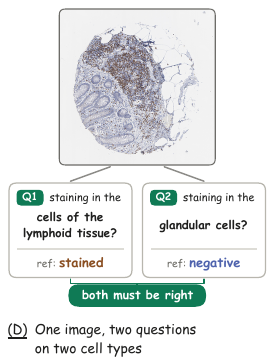}%
\includegraphics[width=0.3828\linewidth]{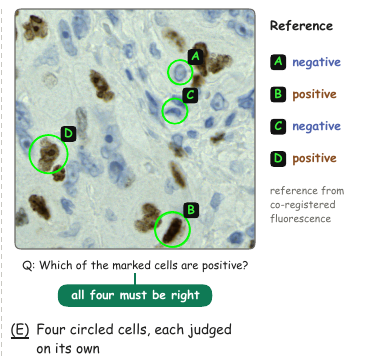}%
\includegraphics[width=0.3369\linewidth]{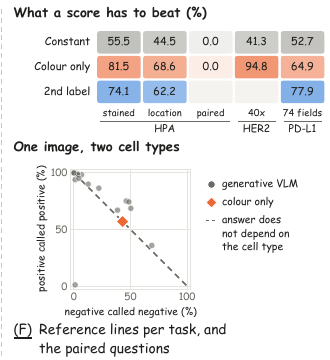}\par
\includegraphics[width=\linewidth]{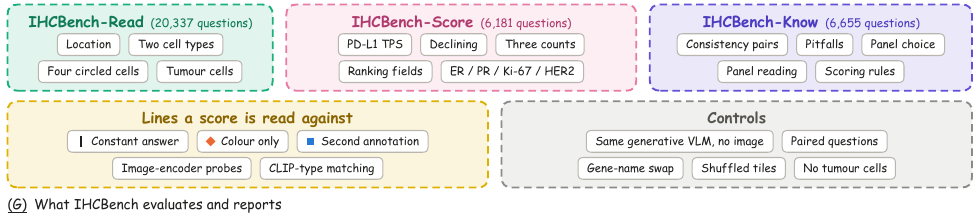}\par}
\caption{\textbf{Overview of \bench.}
\textbf{(A)}~Benchmark scale and three-part structure.
\textbf{(B)}~Whole-image chromogen shortcut: accuracy of the five-statistic colour-only probe on whole-image staining
and intensity, compared with two-antibody agreement on the same protein (outer arc).
\textbf{(C)}~Representative public image sources across \bench{} and whole-image calibration tasks (top label:
reference answer; dashed frames: cell-level ground truth).
\textbf{(D)}~Paired cell-type questions on a single tissue core, requiring both opposite-answer populations to be
judged correctly.
\textbf{(E)}~Four-circled-cell positivity judgement, requiring all four marked cells to be classified correctly.
\textbf{(F)}~Top: constant, colour-only and second-annotation reference baselines across representative calibration and
cell-grounded tasks (natural-prevalence location accuracy; PD-L1 on 74 multi-reader test fields). Bottom: generative
VLMs on paired cell-type questions, clustering near the cell-type-independent diagonal.
\textbf{(G)}~Summary of the three benchmark parts, reference baselines and diagnostic controls.}
\label{fig:overview}
\end{figure}

To resolve these problems and evaluate IHC according to its true hierarchical nature, we construct \textbf{\bench}
(Figure~\ref{fig:overview}), a cell-grounded, workflow-aligned benchmark of IHC reading, clinical scoring and
panel reasoning for \emph{generative VLMs}, which take an image with a written instruction and generate
text~\citep{arxiv231003744,arxiv250213923} (\emph{CLIP-type VLMs}~\citep{arxiv210300020,huang2023plip,lu2024conch},
which match an image to given label texts, and frozen image encoders with linear probes serve as reference yardsticks).
\bench{} contains \numMnQuestions{} questions in \numMnGroups{} task groups across \numMnImages{} distinct images,
explicitly disentangling the mid- and high-level demands of diagnostic practice across three parts, together with
\textbf{IHCBench-Hard} (\numHdQuestions{} questions in \numHdGroups{} groups) for rapid, repeated evaluation:
\begin{itemize}[leftmargin=1.2em, itemsep=1pt, topsep=2pt]
\item \textbf{\partRead{}} (\nw{\numMnReadGroups} groups, \numMnReadQuestions{} questions, with image; \emph{mid-level
cellular and compartmental grounding}) covers subcellular localisation on a strictly patient- and gene-isolated HPA10M
test split (20 cancer types, 45 normal tissues, 1,619 genes), paired opposite-answer questions naming two cell
populations in one image, compartment and stained cell-type identification on sections restained after multiplex
immunofluorescence (mIF), and four-circled-cell positivity and positive-tumour-cell selection referenced to
same-section or co-registered mIF, nuclear contours and multi-class cell annotations containing stained non-tumour
decoys.
\item \textbf{\partScore{}} (\numMnScoreGroups{} groups, \numMnScoreQuestions{} questions, with image; \emph{mid-to-high-level
assessability and rule-governed clinical quantification}) covers clinical scoring and its prerequisites across key
diagnostic biomarkers (ER, PR, HER2, Ki-67 and PD-L1): declining on tumour-free fields, distinguishing empty from
all-negative fields, counting positive tumour, negative tumour and non-tumour cells simultaneously, ranking four or six
fields by score, PD-L1 TPS, and scoring routine breast IHC4 laboratory tiles jointly referenced by two pathologists
with a cell-level IHC analysis model.
\item \textbf{\partKnow{}} (\nw{\numMnKnowGroups} groups, \numMnKnowQuestions{} questions, text only, closed book;
\emph{high-level multi-marker panel and guideline reasoning}) is grounded in a newly curated, pathologist-reviewed fact
table of \numKbmFacts{} tumour--marker statements across \numKbmDiagnoses{} diagnoses and twenty organ-system chapters,
together with \nw{\numKbsGroups} verified guideline scoring-rule sets and pathologist-reviewed clinical cases. It
evaluates eleven-option differential panel
reading, two-step diagnostic chains, six-option immunoprofiles and tumour spectra, consistency under one flipped stain,
abstention when diagnoses remain inseparable, cross-lineage positivity pitfalls, exact panel selection and multi-step
clinical scoring cases.
\end{itemize}

\bench{} prevents low-level shortcuts from masquerading as clinical reading. On whole-image calibration tasks where
chromogen volume predicts the label---set aside outside \bench{} as diagnostic controls
(Appendix~\ref{sec:levels})---the low-level colour-only probe (a linear read-out on five colour statistics) reaches
\numColorHpaStained\% on HPA cancer-core staining against \numCmpHpaStainBest\% for the best of \numNPaperModels{}
openly released generative VLMs, and none of the \numNPaperModels{} significantly outperforms colour alone. Because
clinical diagnosis never reduces to global brown-pixel volume or partial guesses, \bench{} ties image answers to
specific named or marked cells, enforces strict clinical all-or-nothing scoring (both paired questions, all four
circled cells, the full field order, all three cell counts, or all six options must be right;
Appendix~\ref{sec:admission}), eliminates patient and gene leakage on HPA10M, and benchmarks every score
alongside three reference baselines: a constant-answer baseline, a low-level colour-only line and, where available,
inter-reader or inter-antibody agreement.

Disentangling these levels across \bench{} uncovers the core structural limitation of modern generative VLMs: a
\emph{``strong at both ends, broken in the middle''} profile. Across all \numMnGroups{} groups, none of
\numNPaperModels{} widely used openly released generative VLMs (\numSpParamsMin--\numSpParamsMax{}B) comes close to
solving \bench: across the \numMnAccGroups{} accuracy-scored groups the highest score per group ranges from
\numMnBestMin\% to \numMnBestMax\% (median across groups \numMnMedOfMed\%, three-part overall mean at most
\numSpAggAllBest\%), none achieves a lower error than the colour line on the \nw{\numMnErrGroups} continuous
laboratory-tile groups, and at least one significantly beats the colour line in only \nw{\numSpSigNGroupsBetter} of the
\numMnNWithColour{} groups that have one. Scaling up on IHCBench-Hard to ten larger openly released and closed-source
generative VLMs sharpens this asymmetry. \Nw{\numSpHoNDone} larger openly released siblings
(\numSpHeldoutParamsMin--\numSpHeldoutParamsMax{}B) reach \numSpHoAggAllMin--\numSpHoAggAllMax\% overall
(\numSpHoAggKnowMin--\numSpHoAggKnowMax\% on \partKnow, \numSpHoAggScoreMin--\numSpHoAggScoreMax\% on \partScore). Among closed-source generative VLMs, the best of the three larger ones reaches
\numSpCbTextBestMin--\numSpCbTextBestMax\% on the text groups---showing strong performance on \emph{high-level}
pathology knowledge in \partKnow, alongside \emph{low-level} colour sensitivity on whole-image calibration
tasks---yet breaks at the \emph{mid-level} cellular bridge to \partScore: getting both paired cell-type questions right
for at most \numSpCbPairMax\% of images, meeting tolerance on all three cell counts of a PD-L1 field for at most
\numSpCbCountIgMax\% (against \numSpCeilCountIgReader\% on fields counted by further human readers), and never beating
the colour line on laboratory tiles.

Together with its diagnostic controls, \bench{} helps narrow down where current generative VLMs fall short.
Switching on test-time reasoning adds \numSpThAggKnowGainTwoMin{} and \numSpThAggKnowGainTwoMax{} points on
\partKnow{} for the two openly released generative VLMs that complete their reasoning, but at most
\numSpThImgAggGainMax{} points on the image parts; doubling image resolution changes paired-cell accuracy by at most
\numSpResPairDiffMax{} points; enlarging circled cells closes little of the gap to local colour; and a linear probe on
the vision tokens entering Qwen3.5-9B's language model recovers circled-cell staining far better than its own text
answers on two of three sources, while single-cell errors show a marked false-positive bias. These controls suggest that
the main bottleneck is neither input resolution nor frozen visual features---nor, for the largest closed-source
generative VLMs, textbook marker knowledge---but language-conditioned cell readout, separation of tumour cells from
stained non-tumour cells, calibrated abstention and quantitative cell enumeration. \bench{} thus offers a cell-grounded
testbed for measuring future progress on these steps.

Our contributions are threefold:
\begin{itemize}[leftmargin=1.2em, itemsep=1pt, topsep=2pt]
\item \textbf{A cell-grounded, workflow-aligned IHC benchmark.} We construct \bench{} (\numMnQuestions{} questions
in \numMnGroups{} task groups on \numMnImages{} images across \partRead, \partScore{} and \partKnow, grounded in
cell-level annotations, clinical guidelines and a pathologist-reviewed \numKbmFacts-statement tumour--marker fact
table), together with IHCBench-Hard (\numHdQuestions{} questions), separating mid-level cellular attribution,
rule-governed clinical quantification and high-level panel and guideline reasoning across the clinical IHC workflow.
\item \textbf{Shortcut-aware evaluation protocol.} Showing on whole-image calibration tasks that five colour statistics
match or outperform \numNPaperModels{} generative VLMs wherever global chromogen suffices, we reduce chromogen,
patient/gene-leakage and lenient-metric confounds via two-way isolated HPA10M splitting, cell- and decoy-specific
questions, strict all-or-nothing scoring, and built-in constant, colour-only and second-annotation reference lines.
\item \textbf{Empirical diagnosis of failure modes across 30 generative VLMs.} Through zero-shot evaluation of
\numNPaperModels{} openly released generative VLMs (\numSpParamsMin--\numSpParamsMax{}B) across all \numMnGroups{}
groups and ten larger openly released and closed-source generative VLMs on IHCBench-Hard---paired with vision-token
probes, spatial-mark controls, and reasoning and resolution ablations---we examine where IHC reading breaks down across
cell-level vision-to-language readout, tumour-cell discrimination, abstention and quantitative scoring.
\end{itemize}

%% file: sections/related.tex
\section{Related Work}
\label{sec:related}

\begin{table}[t]
\centering
\caption{\textbf{Comparison between \bench{} and other IHC benchmarks.} Questions and images of \bench{} are those
of its \numMnGroups{} task groups (\numMnQuestions{} questions, \numMnImages{} distinct images); image-encoder probes,
CLIP-type image--text matching and the no-image condition are evaluated on the accompanying calibration and diagnostic
control tasks (Section~\ref{sec:mbench}, Appendix~\ref{sec:results}). ImmunoInstruction: whole instruction set,
including the training portion. The numbers of generative VLMs and image encoders are counted by us from the
comparisons each source reports and include those of its authors. A blank cell means that we did not find the item in
the source.}
\label{tab:comparison}
\begingroup\tablesetup\fontsize{8.4}{10.2}\selectfont
\begin{adjustbox}{max width=\linewidth}
\begin{tabular}{@{}l l c c c c c@{}}
\toprule
\textbf{Category} & \textbf{Item} & \textbf{\bench} & ImmunoInstruction & iSight & StainNet & ImmunoBench \\
 &  & (ours) & \citep{arxiv260725393} & \citep{arxiv260204063} & \citep{arxiv251210326} & \citep{immunobench2026} \\
\midrule
\multirow{5}{*}{\textbf{Scale}} & Generative VLMs & \textbf{\numNPaperModels} & 4 &  &  &  \\
 & Image encoders & \textbf{\numProbeNEnc} &  & 3 & 14 & 14 \\
 & CLIP-type VLMs (matching) & \textbf{\numZsNModels} &  &  &  &  \\
 & Questions & \textbf{\numMnQuestions} & 147{,}370 &  &  &  \\
 & Images & \textbf{\numMnImages} & 29{,}474 & 2{,}000 &  &  \\
\midrule
\multirow{4}{*}{\textbf{Tasks}} & Staining location, intensity, proportion & \ding{51} & \ding{51} & \ding{51} &  & \ding{51} \\
 & Clinical scores & \ding{51} &  &  & \ding{51} &  \\
 & Cell-level reference answers & \ding{51} &  &  &  &  \\
 & Marker knowledge and panels & \ding{51} &  &  &  &  \\
\midrule
\multirow{4}{*}{\textbf{Controls}} & Colour-only probe as a reference line & \ding{51} &  &  &  &  \\
 & Same question without the image & \ding{51} &  &  &  &  \\
 & Paired questions on one image & \ding{51} &  &  &  &  \\
 & Declining is scored & \ding{51} &  &  &  &  \\

\bottomrule
\end{tabular}
\end{adjustbox}
\endgroup
\end{table}

\subsection{IHC benchmarks and datasets}

Existing IHC benchmarks (Table~\ref{tab:comparison}) evaluate one interface and one kind of task each.
ImmunoInstruction~\citep{arxiv260725393} asks 147,370 questions on style fidelity, marker location, proportion and intensity for six markers,
with answers drafted by GPT-4o and revised by four pathologists. iSight~\citep{arxiv260204063} introduced HPA10M and a
2,000-image held-out set for classifiers; the set was drawn at random, and its patients and genes largely recur in
the training portion (Appendix~\ref{sec:hpa}). StainNet~\citep{arxiv251210326} and the ImmunoBench project~\citep{immunobench2026} compare image
encoders with trained heads. Public datasets with cell-level annotation exist for Ki-67~\citep{huang2020bcdata,
arxiv241216425} and PD-L1~\citep{arxiv250716855}, and with HER2 scores at region or slide level~\citep{nabi2025her2ihc40x,
arxiv220411425}; task-specific systems count and score on them~\citep{arxiv251112588,arxiv261116907,arxiv261032493}.
We use the same datasets to ask what a general-purpose generative VLM does zero-shot.

\subsection{Shortcuts in evaluating generative VLMs}

Pathology benchmarks have shown that generative VLMs answer many questions correctly without the
image~\citep{arxiv260721065,arxiv261026805} and that accuracy collapses when questions are grouped so that the image
must be used~\citep{arxiv260817607}. In diagnosis from several fields of one lesion, answers change when the options
are rotated, and on teaching cases open generative VLMs make little use of the additional
fields~\citep{arxiv261115325}. Our no-image
condition and paired questions follow this line. The colour-only
probe is the control specific to chromogenic stains; in our searches we did not find it reported as a baseline for
IHC. Marks drawn on the image are a known way to point a model at a region: a red circle steers
CLIP~\citep{arxiv230406712}, and numbered marks or arbitrary drawn prompts are read by generative
VLMs~\citep{arxiv231011441,arxiv231200784}. Our circled-cell groups use such marks and add a control in which the
marked content is trivial, so that finding a mark is separated from judging the cell inside it
(Appendix~\ref{sec:supp}).

\subsection{IHC knowledge and panel selection}

IHC-LLMiner extracts tumour--marker profiles from abstracts for 50 markers~\citep{arxiv250400748}, Ovarian Stainology
curates 12,212 tumour--stain records~\citep{101038s41597026077761}, and PathoScribe evaluates panel recommendation on
270 cases~\citep{arxiv260308935}. Patho-AgenticRAG retrieves pages of pathology textbooks, text and images together, to
supply such knowledge to a generative VLM when it answers~\citep{arxiv250802258}. \partKnow{} turns verified tumour--marker profiles and published clinical scoring guidelines into closed-book
multi-step questions and asks them of the same generative VLMs that read the images; in controlled open-book runs
they are also asked with the needed facts or rule sentences provided (Appendix~\ref{sec:kb}).

%% file: sections/m_benchmark.tex
\section{IHCBench}
\label{sec:mbench}

\begin{figure}[t]
\centering
{\offinterlineskip\parskip=0pt
\includegraphics[width=0.5\linewidth]{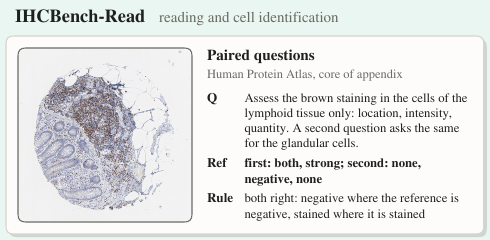}%
\includegraphics[width=0.5\linewidth]{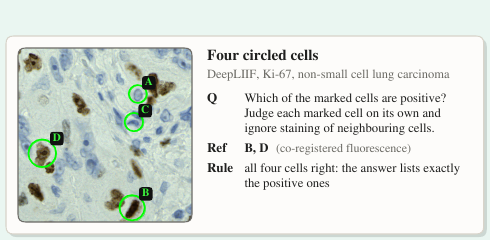}\par
\includegraphics[width=0.6667\linewidth]{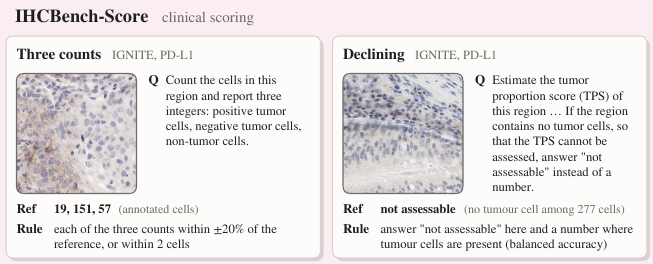}%
\includegraphics[width=0.3333\linewidth]{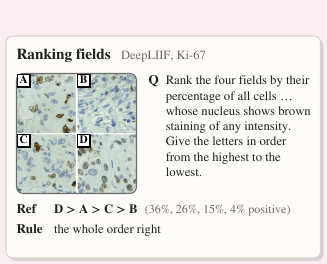}\par
\includegraphics[width=\linewidth]{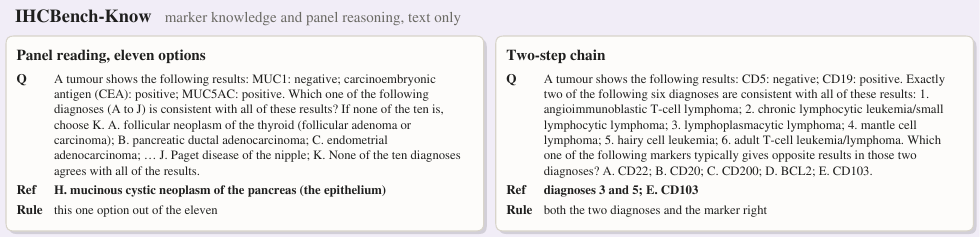}\par}
\caption{\textbf{Representative task examples across the three parts of \bench.}
\textbf{Top (\partRead):} paired cell-type attribution on a heterogeneous tissue core and positivity identification
across four circled cells.
\textbf{Middle (\partScore):} simultaneous three-class cell counting, abstention on a tumour-free field (declining)
and multi-field score ranking.
\textbf{Bottom (\partKnow):} closed-book eleven-option differential panel reading and two-step diagnostic-chain
reasoning. Each card lists the prompt summary (\textbf{Q}), reference answer (\textbf{Ref}) and scoring criterion
(\textbf{Rule}; Table~\ref{tab:main}).}
\label{fig:examplesmain}
\end{figure}

\bench{} is constructed as a unified, shortcut-resistant benchmark that asks one generative VLM to perform the core
tasks of diagnostic immunohistochemistry: read the stain in target cells, turn the reading into a clinical score, and
reason over marker panels and scoring guidelines. It contains \numMnQuestions{} questions in \numMnGroups{} task
groups across three named parts (Table~\ref{tab:main}, Appendix~\ref{sec:composition}): \partRead{}
(\nw{\numMnReadGroups} groups, \numMnReadQuestions{} questions) and \partScore{} (\numMnScoreGroups{} groups,
\numMnScoreQuestions{} questions) are image-grounded across \numMnImages{} distinct images spanning pan-cancer tissue
microarrays, mIF-restained head-and-neck sections, bladder, lung, breast, neuroendocrine and lymphoma cohorts, and
routine clinical breast IHC4 tiles; \partKnow{} (\nw{\numMnKnowGroups} groups, \numMnKnowQuestions{} questions) is
text only and closed book, spanning \numKbmDiagnoses{} diagnoses across twenty organ-system chapters and
\nw{\numKbsGroups} clinical guideline rule sets. Figure~\ref{fig:examplesmain} shows example questions of each part.

The groups follow the steps in which a pathologist reads one field (Table~\ref{tab:workflow}): fix the task, decide
whether the field can be read, identify which cells are stained and which count, confirm that the stain sits in the
expected compartment, describe how strong it is, count by the rule of the marker, and integrate the result with
other fields and markers. Mapped onto task complexity, these steps separate \emph{low-level} chromogen sensing
(captured by the per-group colour line and whole-image calibration controls) from \emph{mid-level} cellular and
subcellular grounding in \partRead{} (steps~3 and~4), \emph{mid-to-high-level} assessability and rule-governed
quantification in \partScore{} (steps~2, 5 and~6), and \emph{high-level} multi-marker differential and guideline
reasoning in \partKnow{} (marked~K in Table~\ref{tab:main}); step~1 is stated in every question, and for whole-case
morphological integration public data give no objective ground truth.

\textbf{Clinical design principles and calibration controls.} \bench{} is constructed to mirror real diagnostic
demands while eliminating three confounding shortcuts of existing IHC evaluations: global chromogen correlation,
patient or gene overlap, and score inflation under single-label or lenient metrics (Appendix~\ref{sec:admission}).
First, every task group reflects a clinical judgment that cannot be answered by a constant, by global brown-pixel
volume alone, by a single isolated fact or by information leaked in the prompt. Standard whole-image tasks where global
chromogen volume or a constant already predicts the label---whether tumour cells are stained, how strongly,
patch-level HER2 on colour-filtered sets, whole-image Ki-67 or positive fractions, and single circled cells---are
excluded from \bench{} and reported separately as whole-image calibration controls (Appendix~\ref{sec:levels}),
alongside single-statement recall and open-book text controls. Second, because a clinical reading is actionable only
when all of its components hold together (identifying both cell types in a heterogeneous core, separating stained
tumour cells from adjacent immune cells, ordering multiple fields consistently, counting target and non-target cell
classes within clinical tolerance, or matching a complete multi-marker differential profile), every multi-part headline
measure counts an answer only if all of it is right, while the \nw{\numMnErrGroups} continuous percentage and H-score
groups on routine laboratory tiles are scored by mean absolute error (MAE).

\begin{table}[tp]
\centering
\caption{\textbf{The \numMnGroups{} task groups of \bench.} Step: the step of a reading that the group tests (2,
can the field be read; 3, which cells are stained and which count; 4, where in the cell; 5, how strong; 6, how many, by
the rule of the marker; Table~\ref{tab:workflow}; K, knowledge, text only). $n$: questions. Simple: the higher of
chance and the best constant answer (per kind of group: Appendix~\ref{sec:scoring}). Colour: colour line, the
colour-only probe in the form that the question allows (Reference lines, below). Median and best of the
\numNPaperModels{} generative VLMs, zero-shot; accuracy-type measures in \%, MAE in percentage points (H-score:
0--300).
Bold: the best generative VLM is significantly better than the colour line (paired bootstrap with Holm correction,
$p<0.05$; Appendix~\ref{sec:suppsig}).
A dash: no such line; the paired questions have none because a read-out of colour gives both questions of an image
the same answer and cannot get a pair. Task construction and measures in full: Appendices~\ref{sec:benchmark}
and~\ref{sec:scoring} and Tables~\ref{tab:mainread}--\ref{tab:mainknow}.}
\label{tab:main}
\begingroup\tablesetup\fontsize{7.9}{9.4}\selectfont\setlength{\tabcolsep}{4pt}
\begin{tabularx}{\linewidth}{@{}>{\raggedright\arraybackslash}X c r >{\raggedright\arraybackslash}p{3.55cm} r r r r@{}}
\toprule
\textbf{Group} & \textbf{Step} & \textbf{$n$} & \textbf{Headline measure} & \textbf{Simple} & \textbf{Colour} & \textbf{Median} & \textbf{Best} \\
\midrule
\multicolumn{8}{@{}l}{\textit{\partRead: reading and cell identification (with image)}} \\
HPA: two cell types in one image & 3 & 2{,}000 & both questions correct & 25.0 & -- & 3.0 & 27.9 \\
HPA cancer tissue: location & 4 & 11{,}997 & strata-weighted accuracy & 30.0 & 46.1 & 37.2 & \textbf{50.4} \\
HPA normal tissue: location & 4 & 1{,}999 & strata-weighted accuracy & 30.0 & 40.9 & 32.8 & \textbf{44.4} \\
Restained: location and cell type & 3, 4 & 751 & both correct, balanced & 25.0 & 48.1 & 23.5 & 50.9 \\
Four circled cells (DeepLIIF) & 3 & 1{,}184 & all four correct & 10.0 & 68.5 & 16.1 & 59.2 \\
Four circled cells (LyNSeC) & 3 & 758 & all four correct & 6.3 & 87.2 & 7.8 & 33.9 \\
Four circled cells (restained) & 3 & 957 & all four correct & 9.9 & 80.6 & 14.0 & 37.8 \\
Positive tumour cells (Patherea) & 3 & 314 & all four correct & 9.9 & 41.4 & 19.9 & 32.8 \\
Positive tumour cells (IGNITE) & 3 & 377 & all four correct & 9.8 & 18.3 & 8.5 & 18.3 \\
\midrule\multicolumn{8}{@{}l}{\textit{\partScore: clinical scoring (with image)}} \\
PD-L1 TPS (IGNITE) & 6 & 349 & category, within 10 points & 33.3 & 35.2 & 19.1 & \textbf{56.5} \\
Declining, no tumour cells (IGNITE) & 2 & 323 & balanced accuracy & 50.0 & 63.6 & 50.0 & 59.4 \\
Assessability (IGNITE, PD-L1) & 2 & 200 & two hard classes, balanced & 50.0 & 47.5 & 5.2 & 55.5 \\
Assessability (Patherea, Ki-67) & 2 & 309 & two hard classes, balanced & 50.0 & 56.1 & 0.0 & 48.6 \\
Three cell counts (Patherea) & 6 & 1{,}351 & all three within tolerance & 15.8 & -- & 3.1 & 20.7 \\
Three cell counts (IGNITE) & 6 & 349 & all three within tolerance & 6.3 & -- & 0.0 & 0.9 \\
Laboratory tiles: ER positive \% & 6 & 500 & MAE $\downarrow$ & 29.4 & 6.8 & 25.3 & 7.8 \\
Laboratory tiles: PR positive \% & 6 & 500 & MAE $\downarrow$ & 21.1 & 4.8 & 28.2 & 5.5 \\
Laboratory tiles: Ki-67 index & 6 & 500 & MAE $\downarrow$ & 20.1 & 5.6 & 15.2 & 8.0 \\
Laboratory tiles: ER H-score & 5, 6 & 500 & MAE $\downarrow$ & 86.6 & 16.5 & 90.0 & 52.0 \\
Laboratory tiles: PR H-score & 5, 6 & 500 & MAE $\downarrow$ & 65.7 & 12.5 & 108.7 & 25.5 \\
Laboratory tiles: HER2 score & 5 & 500 & exact four-tier score & 25.0 & 75.4 & 46.0 & 57.2 \\
Ranking four fields: TPS (IGNITE) & 6 & 25 & whole order correct & 4.2 & 40.0 & 28.0 & 52.0 \\
Ranking four fields (DeepLIIF) & 6 & 63 & whole order correct & 4.2 & 28.6 & 15.9 & 34.9 \\
Ranking six fields: Ki-67 (BCData) & 6 & 44 & whole order correct & 0.1 & 27.3 & 3.4 & 15.9 \\
Ranking six fields: Ki-67 (Patherea) & 6 & 30 & whole order correct & 0.1 & 10.0 & 3.3 & 16.7 \\
Ranking six fields: ER (lab.\ tiles) & 6 & 61 & whole order correct & 0.1 & 32.8 & 5.7 & 24.6 \\
Ranking six fields: PR (lab.\ tiles) & 6 & 25 & whole order correct & 0.1 & 24.0 & 0.0 & 8.0 \\
Ranking six fields: Ki-67 (lab.\ tiles) & 6 & 52 & whole order correct & 0.1 & 42.3 & 1.9 & 13.5 \\
\midrule\multicolumn{8}{@{}l}{\textit{\partKnow: marker knowledge and panel reasoning (text only, closed book)}} \\
Consistency pairs & K & 1{,}460 & both questions correct & 6.2 & -- & 17.9 & 45.2 \\
None fits, or two inseparable & K & 759 & accuracy & 33.3 & -- & 33.6 & 48.7 \\
Pitfall: positive elsewhere & K & 282 & accuracy & 25.0 & -- & 30.7 & 52.5 \\
Panel choice & K & 300 & exactly the useful markers & 18.3 & -- & 5.0 & 26.0 \\
Scoring rules, one situation & K & 262 & both questions correct & 8.4 & -- & 30.5 & 44.3 \\
Panel reading, eleven options & K & 1{,}873 & accuracy & 9.1 & -- & 27.5 & 48.6 \\
Two-step chain & K & 648 & both steps correct & 1.3 & -- & 5.2 & 32.6 \\
Immunoprofile, six markers & K & 708 & all six correct & 1.6 & -- & 14.8 & 36.0 \\
One marker, six tumours & K & 250 & all six correct & 1.6 & -- & 15.6 & 38.0 \\
Cases on scoring rules & K & 113 & accuracy & 16.7 & -- & 28.3 & 48.7 \\

\bottomrule
\end{tabularx}
\endgroup
\end{table}

\textbf{\partRead: reading and cell identification} (\numMnReadQuestions{} questions, with image). The HPA
groups come from an isolated test set of \numHpaTestImages{} HPA images~\citep{uhlen2015hpa,hpa2026web}. To prevent
patient and protein overlap, we partition HPA10M~\citep{arxiv260204063} simultaneously by patient and by
antibody-linked gene group, holding out routine clinical diagnostic markers on the test side; the resulting test images
share neither patients, genes nor antibodies with the remaining disjoint portion (used here solely to fit the reference
encoder probes, while all generative VLMs are evaluated zero-shot). Two groups ask where in the cell the stain sits, on cancer and on normal tissue, with the strata of location
and intensity weighted equally. In the third, 1,000 normal-tissue images carry two questions that differ only in the
cell type they name and have opposite reference answers; both must be right, and a method that gives one answer per
image gets none of these pairs. Sections restained after multiplex immunofluorescence~\citep{arxiv230516465} ask for
the compartment and the stained cell type together. The remaining five groups circle four cells in one image and
ask which of them are positive; all four must be judged correctly, and no single answer is right for more than a
tenth of the questions. The reference comes from fluorescence of the same section (restained sections), from
co-registered immunofluorescence (DeepLIIF~\citep{ghahremani2022deepliif}) or from nuclei outlined on the IHC image
(LyNSeC~\citep{naji2024holynet}). In two of the five groups (Patherea~\citep{arxiv241216425} and
IGNITE~\citep{arxiv250716855}, whose annotations give the class of each cell) the question asks for the positive
\emph{tumour} cells, and at least one circled
cell is stained without being a tumour cell.

\textbf{\partScore: clinical scoring} (\numMnScoreQuestions{} questions, with image). On PD-L1 fields of IGNITE,
whose annotations separate tumour cells from stained immune and stromal cells, the tumour proportion score (TPS)
counts only if it falls in the right one of three categories (below 1\%, 1--49\%, 50\% or more) and within 10 points
of the reference; TPS here is the
proportion of positive tumour cells in one field (Appendix~\ref{sec:pdl1}). Three groups ask what
a score presupposes: whether the generative VLM declines when a field contains no tumour cell, and whether it tells
a field without tumour cells from one whose tumour cells are all negative (assessability; PD-L1 and Ki-67). Two groups ask for the
numbers of positive tumour cells, negative tumour cells and other cells, all three within tolerance. Seven groups
show four or six fields in one image and ask for their order by Ki-67 index, PD-L1 proportion or positive fraction;
the whole order must be right. On laboratory tiles (ER, PR, Ki-67 and HER2; six groups and three of the
ranking groups) the reference answers were determined jointly by two pathologists with the laboratory's IHC analysis
model on guideline-defined target carcinoma populations---strictly invasive carcinoma cells for HER2 and Ki-67, and
invasive (or pure \emph{in situ}) carcinoma nuclei for ER and PR, excluding benign epithelium, lymphocytes and stroma
(Appendix~\ref{sec:lab}).

\textbf{\partKnow: knowledge and panel reasoning} (\numMnKnowQuestions{} questions, text only, closed book). A table
of \numKbmFacts{} statements records what a marker shows in a lesion, for \numKbmDiagnoses{} diagnoses. A statement
is admitted only if two teaching sources agree on it; the sources were read by an AI assistant, twice and
independently, and the table was reviewed by two pathologists (56 statements modified; disagreements resolved with a third pathologist; Appendix~\ref{sec:kb}). Scores on eight of the \nw{\numMnKnowGroups} groups
of this part are agreement with that table.
The groups ask for the diagnosis that fits a set of stain results among ten near diagnoses or none of them; for the
two diagnoses that a set of results leaves open and then the marker that separates them; for all positive markers of
a diagnosis, and all tumours positive for a marker, among six; for the same diagnosis question twice with one result
flipped; for the case in which no diagnosis fits or two cannot be separated; for markers that are also positive in
an unexpected diagnosis; and for exactly the useful markers of a panel. Two groups apply scoring rules quoted from
guidelines: paired questions on one clinical situation, and multi-step cases constructed from real clinical scenarios
written by pathologists, drafted from the rule texts with an AI assistant, verified by program and by two further
instances, and reviewed by pathologists (Appendix~\ref{sec:newgroups}).

\textbf{Reference lines and controls.} Reference answers come from existing sources. To show what a score means,
each score of a generative VLM is read against other read-outs (Figure~\ref{fig:interfaces}). The \emph{simple
reference} of a group is the higher of chance and the best constant answer, which ignores the image (chance for the
ranking groups; for the error
groups, the error of a constant answer). The \emph{colour-only probe} is a linear read-out fitted on five colour statistics
obtained by colour deconvolution~\citep{ruifrok2001deconv}; it sees no shapes and no cells. In the benchmark it
takes the form that the question allows: for circled cells it is the colour inside each circle, whose position it
is given, for ranking the fields are ordered by its estimate, and on laboratory tiles it is fitted with one slide
left out; we call the result the \emph{colour line} of a group. Across the accompanying calibration and diagnostic
tasks two further lines are used
(Appendices~\ref{sec:lines} and~\ref{sec:clipzs}): an \emph{encoder probe}, the same read-out fitted on the features
of one of \numProbeNEnc{} frozen image encoders (\numProbeNVisionOnly{} vision-only encoders and the image towers of
\numProbeNClip{} CLIP-type VLMs), and \emph{CLIP-type image--text matching}, which uses both towers of
\numZsNModels{} of these CLIP-type VLMs zero-shot (the sixteenth, CONCHv1.5, is released as an image encoder without
a text tower) and is possible only where the answer is one of a fixed set of labels. The probes are fitted on
labelled images and answer one question each, so these lines are yardsticks, not competitors: they show how much of
a task colour, a fixed representation or a similarity to label texts already solves. Diagnostic controls isolate what
an answer depends on---the same question without the image, a swapped gene name, shuffled image tiles, coloured discs or
enlarged crops for circled cells, linear read-outs of vision tokens, open-book facts or rules, and fields without
tumour cells---so that performance bottlenecks can be attributed to specific stages of a generative VLM.

\textbf{IHCBench-Hard.} For quick and repeated evaluation we provide a subset of \numHdQuestions{} questions in
\numHdGroups{} of the \numMnGroups{} groups, in two named blocks: \hardImage{}
(\numHdImageQuestions{} questions with an image in \numHdImageGroups{} groups, of which \numHdLabQuestions{}
questions in \nw{\numHdLabGroups} groups are on laboratory tiles) and \hardText{}
(\numHdTextQuestions{} text-only questions, \numHdTextGroups{} groups). Of these questions 2{,}917 are scored: the
PD-L1 assessability group was drawn with 150 questions over its four answer classes, and its headline measure uses
the 76 that show a field without tumour cells or one whose tumour cells are all negative.
The \nw{\numHdDroppedGroups} groups left out
have noisier labels (HPA location) or images that we do not redistribute. A group contributes at most 150 image
questions or 100 text questions; within a group, questions are sampled for diversity by attributes of the question
and, in eleven groups, by the class or range of the reference answer, never because a generative VLM answered them
wrongly (Appendix~\ref{sec:hard}).

%% file: sections/m_evaluation.tex
\section{Evaluation}
\label{sec:meval}

We evaluate \numNPaperModels{} openly released generative VLMs: \numNPaperGeneral{} general-purpose,
\numNPaperMedical{} medical and \numNPaperPathology{} pathology ones; we call the last two groups specialist
generative VLMs. They have between \numSpParamsMin{} and \numSpParamsMax{} billion parameters, all but
\nw{\numSpParamsNAboveEleven} fewer than eleven billion (counted from the released weights), so the results describe
generative VLMs that run on one or two consumer graphics cards.
Every question is asked zero-shot, in one English wording, and is answered with one JSON object; on \bench{} an
answer may be up to 4,096 tokens long. Knowledge questions are asked closed book. In the diagnostic and calibration
runs, HPA questions are also asked with the gene name and with the gene name alone, which separates what a generative
VLM reads from what it knows about the protein, and knowledge questions are also asked open book with the needed facts
or rule sentences given; \numZsNModels{} CLIP-type VLMs are run zero-shot through image--text matching on image tasks
whose answer is one of a fixed set of labels, with label texts fixed before any result was seen
(Appendix~\ref{sec:clipzs}). Across both \bench{} and the calibration tasks, scores carry 95\% bootstrap intervals
resampled by patient, case, region, slide or marker (Appendix~\ref{sec:scoring}), and each generative VLM is compared
with the colour-only probe on the same questions by a paired bootstrap with Holm correction.

\textbf{Expanded evaluation on IHCBench-Hard: larger openly released and closed-source generative VLMs, reasoning and
resolution.} Because the \numNPaperModels{} openly released generative VLMs evaluated on the full benchmark are
\numSpParamsMin{} to \numSpParamsMax{} billion-parameter models run with reasoning switches off and images downscaled
to at most 1,024 pixels, we evaluate ten additional generative VLMs alongside all \numNPaperModels{} baseline ones on
IHCBench-Hard (30 generative VLMs in total, under the same scoring protocol): \nw{\numSpNHeldout} larger openly
released generative VLMs (\txtSpHeldoutNames; \numSpHeldoutParamsMin{} to \numSpHeldoutParamsMax{} billion parameters,
taking the largest openly released sibling available to us of each general-purpose family among the
\numNPaperModels{}), and six closed-source generative VLMs spanning two tiers of three vendors---a smaller tier
(Claude Haiku 5.5, GPT-5.6 Luna and Gemini 3.5 Flash-Lite) and a higher-capability tier (\txtSpClosedBigNames). In
addition, the three openly released generative VLMs with the most best scores on \bench{} (\txtSpThinkNames) are
re-evaluated with their test-time reasoning mode switched on, and at a longer image side of 2,048 pixels on the two
kinds of question whose images are reduced to 1,024 pixels in the main protocol (Appendices~\ref{sec:protocol}
and~\ref{sec:supp}).

%% file: sections/m_results.tex
\section{Results}
\label{sec:mresults}

Finding~1 shows, on whole-image calibration tasks, why \bench{} excludes tasks that colour alone answers; an overview
of \bench{} follows. Findings~2 and~3 ask whether an answer follows the cells a question names and whether a score
rests on them, Finding~4 what the generative VLMs know, Finding~5 whether specialist training helps, and Finding~6
what changes when scaling to larger openly released and closed-source generative VLMs, test-time reasoning and higher
image resolution. Tables that list every generative VLM on
every group are in Appendix~\ref{sec:mainresults}.

\begin{figure}[tp]
\centering
\includegraphics[width=0.9\linewidth]{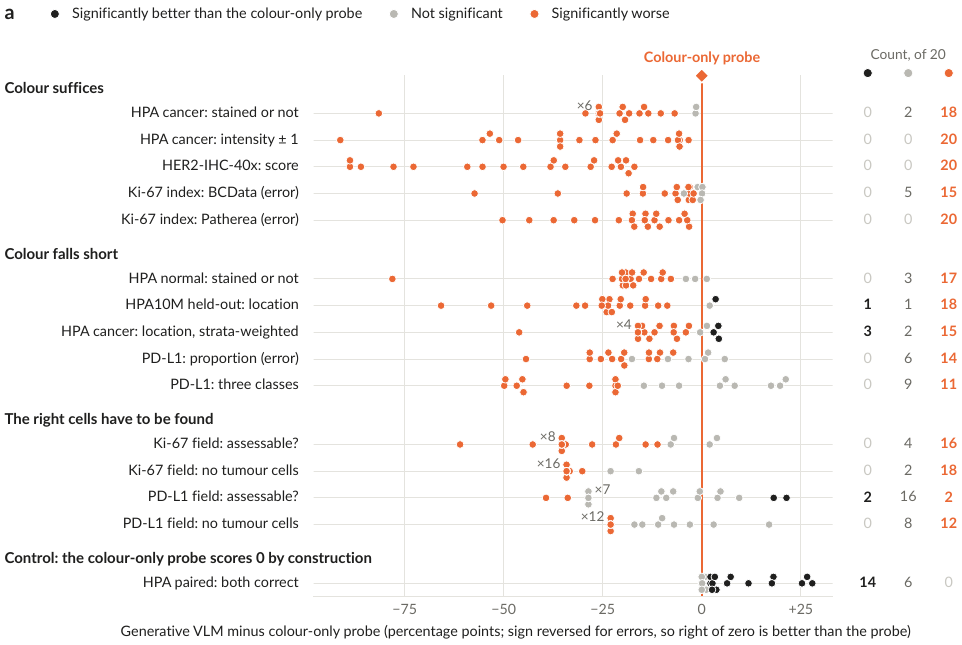}\\[1pt]
\includegraphics[width=0.78\linewidth]{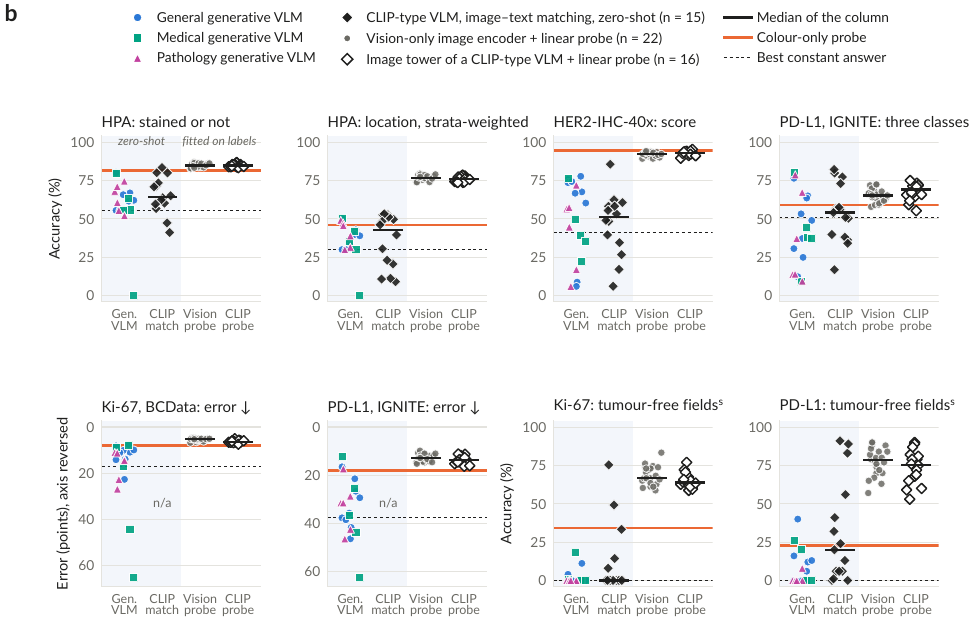}
\caption{\textbf{Is it colour? Whole-image calibration and diagnostic tasks.} \textbf{a},~Generative VLMs against the colour-only probe, per
task. Each dot is one of the \numNPaperModels{} generative VLMs: its score minus that of the probe, in percentage
points; for the three error measures the sign is reversed, so a dot to the right of the orange line is better than the
probe. Black: significantly better; grey: not significant; orange: significantly worse (paired bootstrap with Holm
correction, $p<0.05$). $\times n$: $n$ generative VLMs at the same value. Right: number of the \numNPaperModels{} in
each of the three classes. On the paired questions (last row) the probe gives both questions of an image the same
answer and cannot get a pair, so that row is a diagnostic control. \textbf{b},~Four read-outs on the same tasks.
Zero-shot (shaded): the generative VLMs and image--text matching by the CLIP-type VLMs, which returns a label and not
a number (n/a for errors). Fitted on labels: encoder probes on \numProbeNVisionOnly{} vision-only encoders and on the
image towers of \numProbeNClip{} CLIP-type VLMs ($^{s}$cross-validated on the question images). Orange line:
colour-only probe. Error axes are reversed, so up is better.}
\label{fig:donuts}
\end{figure}

\textbf{Finding 1: Whole-image tasks excluded from \bench{} are answered by colour alone.} On whole-image calibration
tasks the raw scores are
highest where the amount of chromogen is the answer, and there they say little about reading
(Appendix~\ref{sec:levels}). Five colour statistics give the reference answer for \numColorHpaStained\% of HPA cores
(negative versus stained), against \numCmpHpaStainBest\% for the best generative VLM and \numMajHpaStained\% for a
constant answer, and for \numColorHerForty\% of the HER2-IHC-40x patches~\citep{nabi2025her2ihc40x}, whose authors
kept a patch only if its hue histogram matched a reference histogram of its own HER2 class. On the \nw{\numNColourTasks} tasks that colour solves, no generative VLM is
significantly above the colour-only probe (Figure~\ref{fig:donuts}a, first block), and of the \numZsNModels{} CLIP-type
VLMs matched zero-shot to label texts (\numZsStainN{} with tile-mean embeddings and \txtZsGlobOnlyNames{} with the
whole image) \nw{\numZsStainNAboveColour} is numerically above it on staining. The probe is
fitted on labelled images, so this is not a contest that the zero-shot methods lose; it means that a high score on
these tasks, from any method, is no evidence of reading. Where colour falls short a few generative VLMs are ahead:
on location in HPA cancer tissue, a group of the benchmark, the probe reaches \numCmpHpaLocColor\% and
\nw{\numCmpHpaLocNBetter} generative VLMs are significantly above it (\txtCmpHpaLocBetterNames; best
\numCmpHpaLocBest\%). Exceeding five colour statistics is still not evidence that cells were identified: probes on
the \numProbeNEnc{} frozen image encoders reach a median of \numProbeMedHpaLocBal\% on this measure
(Figure~\ref{fig:donuts}b), and on images cut into 16-pixel tiles and shuffled they keep \numClShufLocBalMed\%
against \numClIntLocBalMed\% on the intact images (both read from the whole image at 1,024 pixels, not from the mean
over tiles), so local texture carries much of this label. The benchmark
therefore asks questions whose answer depends on particular cells.

\begin{figure}[p]
\centering
\includegraphics[width=\linewidth]{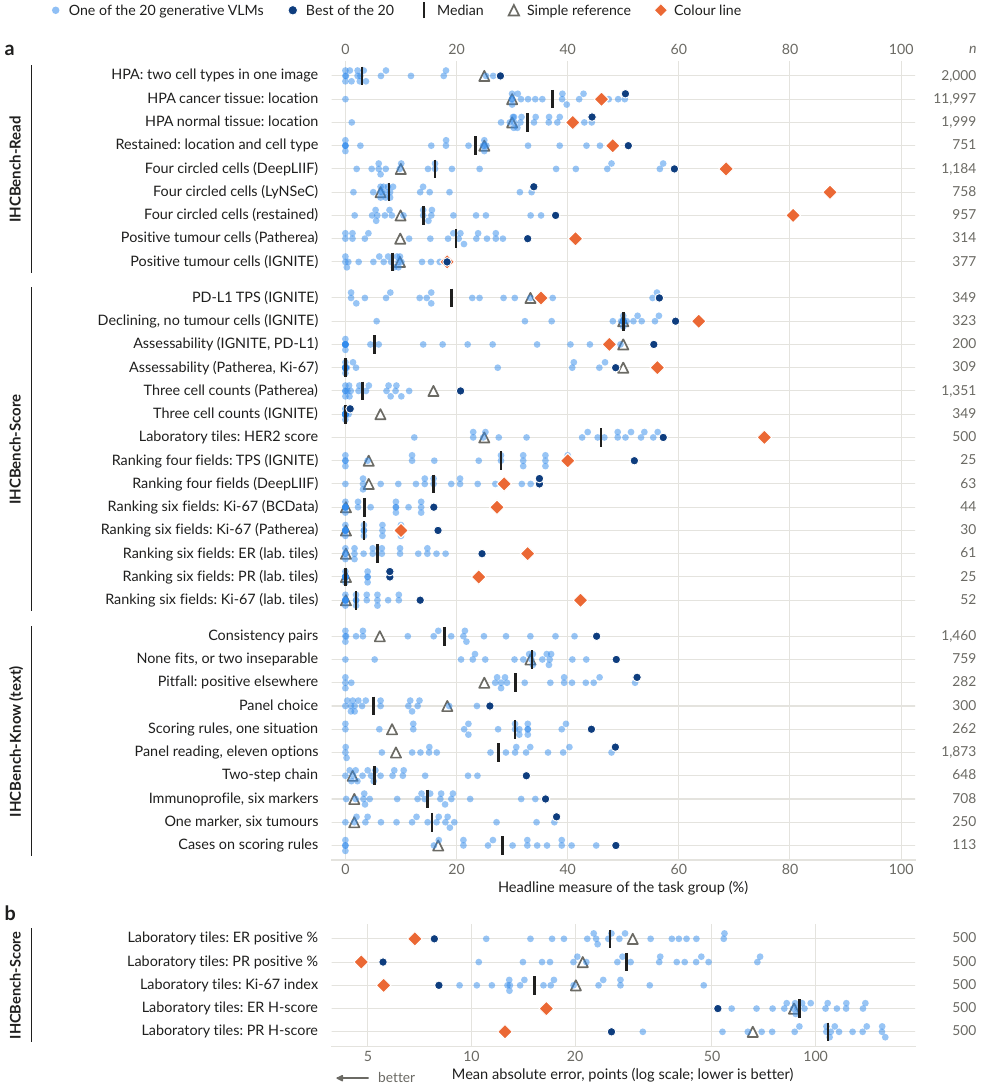}
\caption{\textbf{Main results: the \numNPaperModels{} openly released generative VLMs on the \numMnGroups{} task
groups of \bench, zero-shot.} One row per task group, in the order of Table~\ref{tab:main}; $n$, number of questions.
\textbf{a},~The \numMnAccGroups{} groups whose headline measure is a percentage. Light blue dots: one generative VLM
each (dots at the same score are stacked); dark blue dot: the best of the \numNPaperModels; black tick: their median.
Open triangle: simple reference (the higher of chance and the best constant answer). Orange diamond: colour line, for
the groups that have one. \textbf{b},~The \nw{\numMnErrGroups} groups on laboratory tiles scored by mean absolute error (points,
logarithmic axis; lower is better). Same symbols; the triangle is the error of a constant answer and the dark dot the
lowest error. Figure~\ref{fig:mainheat} gives every score.}
\label{fig:main}
\end{figure}

\textbf{The benchmark at a glance: no task group is close to solved by the \numNPaperModels{} openly released
generative VLMs} (Figure~\ref{fig:main}, Table~\ref{tab:main}). Across all \numMnAccGroups{} groups with an
accuracy-type measure, the highest score among the \numNPaperModels{} ranges from \numMnBestMin\% to \numMnBestMax\%
(\numMnNaBest\% on declining and \numMnCsetDlBest\% on four circled cells of DeepLIIF), exceeding 50\% in only
\nw{\numMnNBestAboveFifty} groups while remaining below 40\% in \numMnNBestBelowForty{} and below 20\% in
\nw{\numMnNBestBelowTwenty} (Appendix~\ref{sec:mainresults}). The median generative VLM is below 20\% in
\numMnNMedBelowTwenty{} groups (median over the groups \numMnMedOfMed\%); in \nw{\numMnNMedNotAboveSimple} of the
\numMnNWithSimple{} accuracy-type groups it does not exceed the simple reference, and on three of the
\nw{\numMnErrGroups} error groups its error is larger than that of a constant answer. The seven ranking groups
hold 25 to 63 questions each and count like any other group in these numbers; their intervals are wide
(\numMnRankIgBest\% on \numMnRankIgN{} questions: 36.0--72.0\%).

Of the \numMnNWithColour{}
groups that have a colour line, at least one generative VLM is significantly better than it in
\nw{\numSpSigNGroupsBetter} (location on HPA cancer and on normal tissue, and the PD-L1 tumour proportion score;
paired bootstrap with Holm correction within a group, $p<0.05$), the best is numerically better in
\nw{\numMnNBestAboveColour}, and the median is better in none: of the \numSpSigNComparisons{} comparisons of one
generative VLM with the colour line of one group, \nw{\numSpSigNBetter} are significantly better and
\numSpSigNWorse{} significantly worse. On the \nw{\numMnErrGroups} groups scored by an error, all on laboratory
tiles, no generative VLM achieves a lower error than the colour line (Finding~3).

As one number per part, the mean over its accuracy-type groups is
\numSpAggReadBest\% on \partRead, \numSpAggScoreBest\% on \partScore{} and \numSpAggKnowBest\% on \partKnow{}
for the best generative VLM of each part and \numSpAggReadMed\%, \numSpAggScoreMed\% and \numSpAggKnowMed\% for
the median one (Appendix~\ref{sec:supp}, Table~\ref{tab:agg}). No generative VLM
leads throughout: \nw{\numMnNLeaders} of the \numNPaperModels{} have the best score of at least one group,
\txtMnLeadOneName{} of \numMnLeadOneN, \txtMnLeadTwoName{} of \nw{\numMnLeadTwoN} and \txtMnLeadThreeName{} of
\nw{\numMnLeadThreeN}.

\begin{figure}[tp]
\centering
\includegraphics[width=0.97\linewidth]{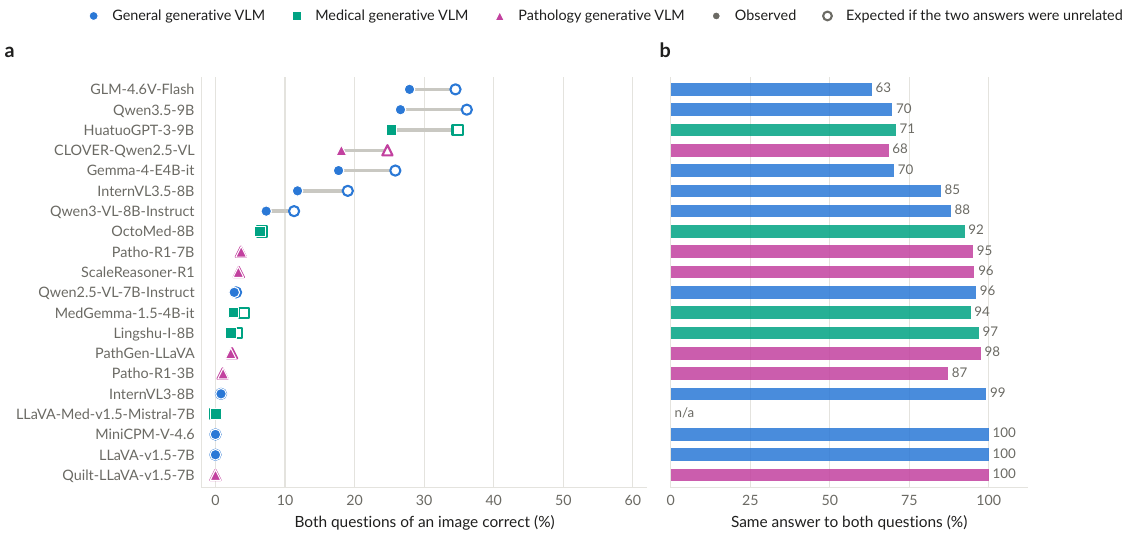}\\[3pt]
\includegraphics[width=0.97\linewidth]{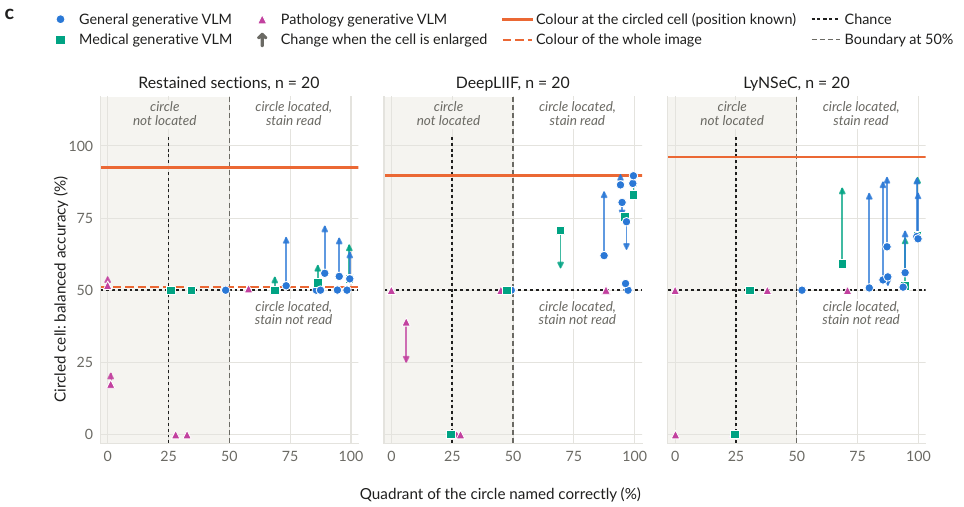}
\caption{\textbf{Does the answer follow the cells a question names?} \textbf{a},~Share of the 1,000 paired images on
which a generative VLM answers both questions correctly (filled) and the share expected if its two answers were
unrelated (open). \textbf{b},~Share of images with the same answer to both questions (n/a: no answers to
compare). \textbf{c},~One circled cell (single-cell diagnostic control).
Horizontal: how often a generative VLM names the quadrant of the circle (chance 25\%); vertical: balanced accuracy for ``is the
circled cell positive?'', with an arrow to the value on an enlargement of the cell. Orange: colour read at the
circled cell (solid) and from the whole image (dashed). The grey dashed line at 50\% on the horizontal axis and
the line of chance on the vertical axis separate three situations: the circle is not located (shaded), the circle is
located but the stain is not read, and the circle is located and the stain is read.}
\label{fig:pairs}
\end{figure}

\needspace{7\baselineskip}
\textbf{Finding 2: Answers follow the cells a question names or marks only in part.} On the \numNPairImages{} paired HPA
images the best generative VLM (\txtMnHpaPairBestName) answers both questions correctly for \numMnHpaPairBest\%; if
its two answers were unrelated, its own rates of ``stained'' and ``negative'' would give \numCmpHpaPairBestShuf\%
(Figure~\ref{fig:pairs}a,b). The median generative VLM, of those with answers to compare, gives the same answer to
both questions for \numPairSameMedAll\% of the images. Faint staining does not explain this: without the
\numNPairPale{} images that show almost no brown under a positive label the rate of the best is
\numPairBestNoPale\%, and without any image that carries a quality flag \numPairBestNoFlag\%.

The labels themselves
set a limit. Another antibody against the same protein, annotated in the same tissue, shows the pattern of the pair
(one cell type negative, the other stained) for \numSpCeilPairReader\% of the \numSpCeilPairN{} images that have
one; on these images the best generative VLM is at \numSpCeilPairBest\% and the median at \numSpCeilPairMed\%
(Table~\ref{tab:ceil}). Two antibodies may stain differently, so this agreement bounds the reliability of the labels
from below, but it shows that a part of the pairs cannot be expected to be answered, and that the best generative
VLM is nearer to this bound than to 100\%.

The wording of a question also moves the answer away from the image: when
a question names a gene with another localisation, agreement with the image falls in \numNPriorDrop{} of the
\numNPrior{} generative VLMs (median \numPriorDropMed{} points), and \numNPriorNameWins{} follow the wrong name more
often than the image.

Marking the cells does not close the gap. With four cells circled in one image,
the colour inside the circles gives all four answers for \numMnCsetColourMin--\numMnCsetColourMax\% of the questions
on DeepLIIF, LyNSeC and the restained sections; the best generative VLM gives them for
\numMnCsetThreeBestMin--\numMnCsetThreeBestMax\% and the median one for
\numMnCsetThreeMedMin--\numMnCsetThreeMedMax\%. The requirement of four right judgements is not what makes these
groups hard: in \numSpCwNWithinFive{} of the \numSpCwNPairs{} combinations of generative VLM and group, the rate of
``all four'' is within 5 points of what the accuracies on single cells give if the four judgements are independent.
The errors on single cells are one-sided. The median generative VLM is right for
\numSpCwThreePosMedMin--\numSpCwThreePosMedMax\% of the positive cells and for
\numSpCwThreeNegMedMin--\numSpCwThreeNegMedMax\% of the negative ones: a circled cell tends to be called positive
(Appendix~\ref{sec:suppcells}).

Three further versions of the same questions separate finding a mark from reading what
is in it, on 150 questions of each source. With nothing but a brown or a blue disc inside each circle, the median
generative VLM gives all four answers for \numSpCtrlThreeDiscMedMin--\numSpCtrlThreeDiscMedMax\% of the questions,
against \numSpCtrlThreeOrigMedMin--\numSpCtrlThreeOrigMedMax\% on tissue. \Nw{\numSpCtrlNFinders} of the
\numNPaperModels{} do so for at least 90\% on every source; for these the marks are not the obstacle, and their
median on tissue is \numSpCtrlFinderOrigMedMin--\numSpCtrlFinderOrigMedMax\%. Boxes in place of circles change the
median score by at most \numSpCtrlBoxAbsDiffMedMax{} points. With each cell cut out and enlarged the median rises by
\numSpCtrlThreeCropGainMedMin--\numSpCtrlThreeCropGainMedMax{} points, and the best generative VLM reaches
\numSpCtrlThreeCropBestMin--\numSpCtrlThreeCropBestMax\%, still below the colour inside the circles
(\numHdCsetColourMin--\numHdCsetColourMax\%): finding a cell in a whole field costs a part of the score, and most of
the gap remains when the cell fills the view.

For one generative VLM we asked whether what is needed reaches its language model: a linear read-out of the vision
tokens of Qwen3.5-9B inside the circles gives all four answers for \numSpTokLyProbe\% of the questions on LyNSeC and
\numSpTokMiProbe\% on the restained sections, where its answers give \numSpTokLyModel\% and \numSpTokMiModel\%; on
DeepLIIF the two are within \numSpTokDlGain{} points. On two of three sources, then, the stain of a circled cell is
linearly present in what the language model receives and the answer does not use it.

When the positive cells must
also be tumour cells, the best score is \numMnTpickPaBest\% on Patherea and
\numMnTpickIgBest\% on IGNITE; the colour in the circles, a read-out fitted on labelled cells that sees no shape,
gives \numMnTpickPaColour\% and \numMnTpickIgColour\%, and the median generative VLM is right for only
\numSpCwPaPoMed\% and \numSpCwIgLureMed\% of the stained cells that are not tumour cells. A single-cell diagnostic
control on the restained sections, where the median generative VLM is at chance, shows no single reason
(Figure~\ref{fig:pairs}c): \nw{\numMcMiNA} of
the \numMcMiNNear{} generative VLMs, all below 60\% balanced accuracy, name the wrong quadrant for the circle in more than half of the
images, \nw{\numMcMiNC} find the circle and stay at chance on an enlargement of the cell, and \nw{\numMcMiNOther}
fit neither description.

\begin{figure}[t]
\centering
{\offinterlineskip\parskip=0pt
\includegraphics[width=0.5\linewidth]{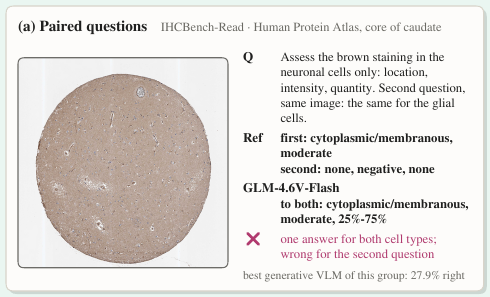}%
\includegraphics[width=0.5\linewidth]{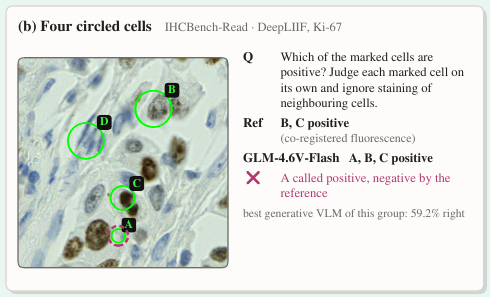}\par
\includegraphics[width=0.5\linewidth]{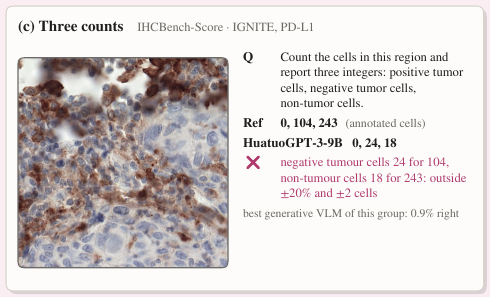}%
\includegraphics[width=0.5\linewidth]{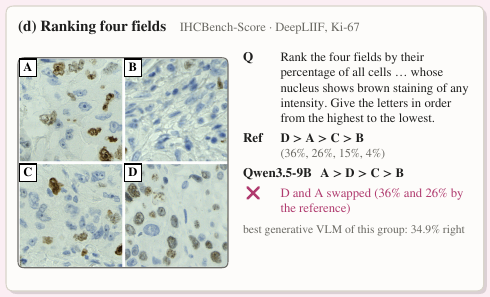}\par}
\caption{\textbf{Representative failure modes of the top-scoring generative VLM on four image task groups.}
\textbf{a},~Paired cell-type questions: identical staining answers returned for both cell populations despite one being
negative.
\textbf{b},~Four circled cells: false-positive call on an unstained marked cell (dashed ring).
\textbf{c},~Three-class PD-L1 cell counting: two of the three predicted counts fall outside clinical tolerance.
\textbf{d},~Four-field Ki-67 ranking: adjacent fields swapped in the predicted order. Each card shows the prompt
summary (\textbf{Q}), reference answer (\textbf{Ref}), model output and the generative VLM's overall score on that
group.}
\label{fig:failures}
\end{figure}

\textbf{Finding 3: Scores are not grounded in the cells they count.} A clinical score is a statement about tumour
cells: whether there are any, how many, and how many of them are stained. Figure~\ref{fig:failures} shows one
wrong answer of the best generative VLM on each of four groups. On PD-L1 fields the best generative VLM
(\txtMnTpsBestName) gives the tumour proportion score in the right category and within 10 points for
\numMnTpsBest\% of the fields, balanced over the categories, and the median one for \numMnTpsMed\%, below the
\numMnTpsSimple\% of a constant answer. This measure is strict for a reader as well. On the \numSpCeilTpsN{} test
fields that further readers counted, a reader's own counts, scored like an answer against the reference reader, meet
it for \numSpCeilTpsReaderMin--\numSpCeilTpsReaderMax\% of the fields (mean of four readers
\numSpCeilTpsReader\%), and the best generative VLM for \numSpCeilTpsBest\% of the same fields
(Table~\ref{tab:ceil}): in the category and size of the score of one field, the best generative VLMs are within the
range of the readers.

The counts behind the score are not. All three are within tolerance for at most
\numMnCountPaBest\% of the Patherea patches and \numMnCountIgBest\% of the IGNITE fields; where a second
annotation exists, a second pathologist meets the tolerance for \numSpCeilCountPaReader\% of the Patherea patches
against \numSpCeilCountPaBest\% for the best generative VLM, and the further readers of IGNITE for
\numSpCeilCountIgReader\% against \numSpCeilCountIgBest\%.

Offered the
option ``not assessable'', the median generative VLM declines on \numNaAbstainMed\% of the PD-L1 fields that contain
no tumour cell, and the ones that decline often also decline where tumour cells are present: balanced over both
kinds of field the best reaches \numMnNaBest\%, below the colour line (\numMnNaColour\%), and the median is at the
\numMnNaMed\% of always or never declining. Telling a field without tumour cells from one whose tumour cells are all
negative, the best generative VLM is right for \numMnAssessPdBest\% (PD-L1) and \numMnAssessKiBest\% (Ki-67) of
these fields, balanced over the two kinds, where a constant answer gives 50\%; the median one for
\numMnAssessPdMed\% and \numMnAssessKiMed\%.

Ordering fields is no easier than scoring them. The whole order of six
fields is right for \numMnRankSixBestMin--\numMnRankSixBestMax\% of the questions for the best generative VLM of
each of the five groups, and for \numMnRankSixColourMin--\numMnRankSixColourMax\% when the fields are ordered by the
estimate of the colour-only probe, which is ahead in \nw{\numMnRankSixNBelowColour} of the five. Most pairs of
fields are in the right order, \numSpRankSixPairMedMin--\numSpRankSixPairMedMax\% of them for the median
generative VLM and \numSpRankSixPairColourMin--\numSpRankSixPairColourMax\% for the colour-only probe
(Appendix~\ref{sec:supprank}); the whole order fails on the fields that are close. With four fields
the best generative VLM is ahead of that order (\numMnRankIgBest\% against \numMnRankIgColour\% on \numMnRankIgN{}
PD-L1 questions, \numMnRankDlBest\% against \numMnRankDlColour\% on DeepLIIF).

On laboratory
tiles the lowest error of the positive percentage is \numMnLabErBest, \numMnLabPrBest{} and
\numMnLabKiBest{} points for ER, PR and Ki-67, against \numMnLabErColour, \numMnLabPrColour{} and
\numMnLabKiColour{} for the colour line, and the HER2 score is right for \numMnLabHerBest\% of the tiles against
\numMnLabHerColour\%. The estimates of the generative VLMs follow the reference values with a Spearman correlation
of at most \numSpLabRhoBestMin--\numSpLabRhoBestMax{} on the five error groups, those of the colour line with
\numSpLabRhoColourMin--\numSpLabRhoColourMax.

\begin{table}[t]
\centering
\caption{\textbf{A second annotation scored like an answer.} For the part of a group that has a second annotation,
the headline measure of the group (\%) with the second annotation in place of an answer and the reference answers
unchanged, beside the best and the median of the \numNPaperModels{} generative VLMs on the same questions. Covered:
questions of the group that have a second annotation (images for the paired HPA questions). IGNITE:
mean of four readers, each of whom counted the fields of one antibody clone (range in brackets). HPA: another
antibody against the same protein in the same tissue; this mixes differences between antibodies with differences
between annotations and is a lower bound for the reliability of the labels, not the agreement of two readers
(Appendix~\ref{sec:suppceil}).}
\label{tab:ceil}
\begingroup\tablesetup\fontsize{8}{9.6}\selectfont\setlength{\tabcolsep}{3pt}
\begin{tabular}{@{}l l r r r r@{}}
\toprule
\textbf{Group} & \textbf{Second annotation} & \textbf{Covered} & \textbf{Second} & \textbf{Best} & \textbf{Median} \\
\midrule
PD-L1 TPS (IGNITE) & four further readers, test fields & 74 of 349 & 52.6 (22.2--77.0) & 60.4 & 15.3 \\
Three cell counts (IGNITE) & four further readers, test fields & 74 of 349 & 15.5 (9.5--25.0) & 2.7 & 0.0 \\
Three cell counts (Patherea) & second pathologist, breast patches & 531 of 1,351 & 49.5 & 22.6 & 5.7 \\
HPA: two cell types in one image & second antibody, same protein and tissue & 637 of 1,000 & 37.3 & 28.3 & 2.8 \\

\bottomrule
\end{tabular}
\endgroup
\end{table}

\begin{figure}[tp]
\centering
\includegraphics[width=0.97\linewidth]{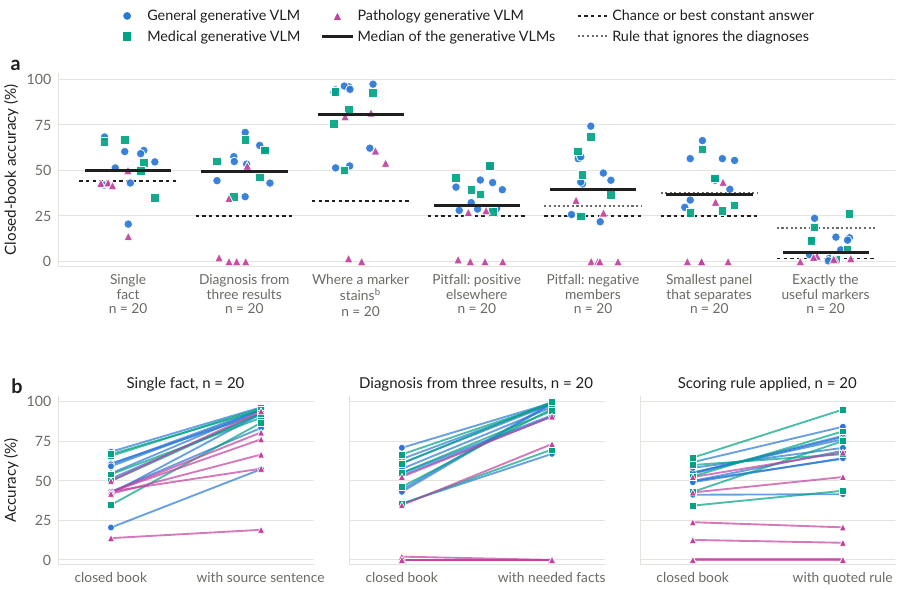}
\caption{\textbf{Knowledge that is recalled and knowledge that is given (diagnostic controls).}
\textbf{a},~Closed-book accuracy on the text-only questions by question type, one mark per generative VLM
($^{b}$balanced accuracy). \textbf{b},~The same generative VLM closed book and with the source sentence, the needed
facts or the quoted rule in the question.}
\label{fig:knowledge}
\end{figure}

\textbf{Finding 4: Single marker facts are partly known; reasoning over several is not.} In single-statement and
open-book diagnostic controls (Appendix~\ref{sec:kb}), the best
generative VLM agrees with the fact table on \numKbmBestExpect\% of single statements (median \numKbmMedExpect\%; a
constant answer gives \numKbmMajExpect\%), and with the needed statements written into the question
\numKbmFactsHighN{} of the \numNPaperModels{} answer at least 90\% of the panel questions that need two or more
results (Figure~\ref{fig:knowledge}).

\partKnow{} asks for what this leaves open. Choosing among ten near diagnoses or none the one that fits a set of
stain results, the best generative VLM is right for \numMnKbdDxBest\% of the questions and the median one for
\numMnKbdDxMed\%; naming the two diagnoses that the results leave open and then the marker that separates them,
for \numMnKbdChainBest\% and \numMnKbdChainMed\%. All positive markers of a diagnosis among six are selected
exactly for \numMnKbdProfileBest\% of the questions at best, and all tumours positive for a marker for
\numMnKbdMarkerBest\%. When one stain result is flipped, both questions of the pair are answered correctly for
\numMnKbPairBest\% at best, and that no diagnosis fits or that two cannot be separated is recognised by the median
generative VLM at the rate of chance (\numMnKbAbstainMed\% against \numMnKbAbstainSimple\%). The median one selects
exactly the useful markers of a panel for \numMnKbSelectMed\% of the questions, fewer than a rule from priors that
ignores the diagnoses (\numMnKbSelectSimple\%); the best reaches \numMnKbSelectBest\%.

On the multi-step cases that
apply scoring rules the best is right for \numMnKbcCaseBest\% closed book (median \numMnKbcCaseMed\%). With the rule
sentences placed before the question the best reaches \numMnKbcRuleBest\% and the median \numMnKbcRuleMed\%: part
of the gap is the rule text, and part is applying it over several steps.

\textbf{Finding 5: Medical training helps on some groups; pathology training does not yet show on the benchmark.} The best score of
a group belongs \numMnLeadGeneral{} times to a general-purpose generative VLM and \numMnLeadMedical{} times to a
medical one (every tied generative VLM counted, so the two numbers add up to more than \numMnGroups), and never to a pathology one; the highest-placed of these, \txtMnBestPathName,
is among the best three in \nw{\numMnBestPathNTopThree} groups. These counts do not separate training from the
base: HuatuoGPT-3-9B, which has \numMnLeadOneN{} of the best scores, is trained from Qwen3.5-9B, which has
\nw{\numMnLeadTwoN}, and the two pathology generative VLMs that can be set against their base were trained from
earlier general-purpose ones. A controlled comparison within one base architecture across the calibration and
diagnostic tasks, setting \nw{\numNPairs}
specialist generative VLMs against the general-purpose generative VLMs from which they were trained, shows that
\nw{\numNPairsColourBetter} are significantly better than their base on at least one measure that colour does not
solve (the PD-L1 error in \nw{\numNPairsPdlBetter} pairs, tumour-free fields in \nw{\numNPairsNtBetter}), and none
is better on the paired questions (Appendix~\ref{sec:pairs}).

\begin{figure}[tp]
\centering
\includegraphics[width=\linewidth]{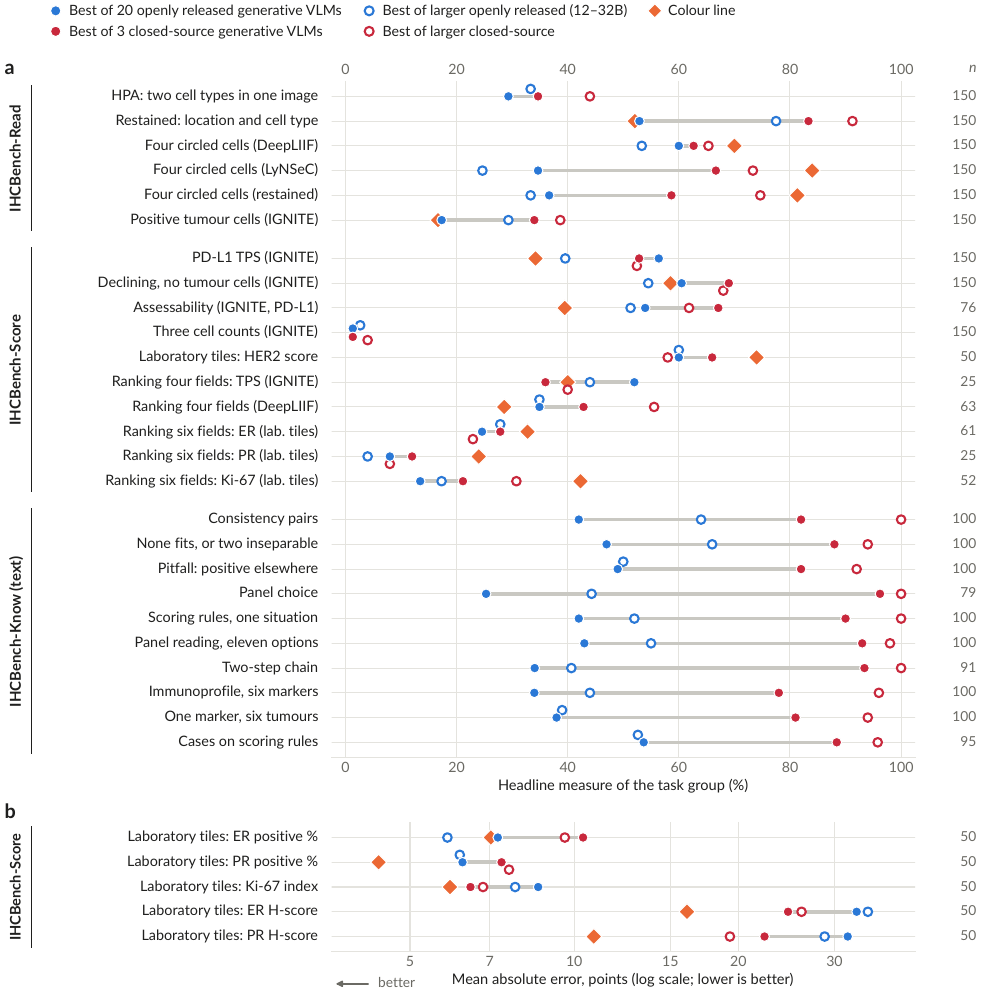}
\caption{\textbf{IHCBench-Hard: openly released and closed-source generative VLMs.} One row per task group of the
subset. Blue dot: best of the \numNPaperModels{} openly released generative VLMs; red dot: best of Claude Haiku 5.5,
GPT-5.6 Luna and Gemini 3.5 Flash-Lite; a grey bar joins the two. Open red circle: best of the larger closed-source
tier (Claude Opus 5.5, GPT-5.6 Sol, Gemini 3.5 Flash). Open blue circle: best of the \nw{\numSpHoNDone} larger openly
released generative VLMs (\numSpHeldoutParamsMin--\numSpHeldoutParamsMax{}B).
Orange diamond: colour line, for the groups that have one. \textbf{a},~The \numHdAccGroups{} groups whose headline
measure is a percentage. \textbf{b},~The \nw{\numMnErrGroups} groups on laboratory tiles scored
by mean absolute error (logarithmic axis; lower is better).}
\label{fig:hardclosed}
\end{figure}

\textbf{Finding 6: Scaling to larger and closed-source generative VLMs nearly solves the knowledge part, while
cell-grounded image tasks remain unsolved.} Because the \numNPaperModels{} generative VLMs above have at most
\numSpParamsMax{} billion parameters, we test on IHCBench-Hard (\numHdQuestions{} questions in \numHdGroups{} groups)
whether larger model scale or frontier closed-source systems overcome these limitations. On this subset the
\numNPaperModels{} are ordered as on the full groups (median Spearman correlation \numSpHardFullRhoMed{} over the
groups), with per-group best accuracy within 5 points of the full group in \numHdNBestDiffWithinFive{} of
\numHdAccGroups{} groups (up to \numHdNaBest\% on declining; Appendix~\ref{sec:hardresults}). Six closed-source generative VLMs answered all
groups: Claude Haiku 5.5, GPT-5.6 Luna and Gemini 3.5 Flash-Lite, and a larger tier of each vendor, Claude Opus 5.5,
GPT-5.6 Sol and Gemini 3.5 Flash (Figure~\ref{fig:hardclosed}). On the \nw{\numHdCNTextAccGroups} text groups the
best of the three smaller ones reaches \numHdCTextBestMin--\numHdCTextBestMax\% and the best of the three larger
ones \numSpCbTextBestMin--\numSpCbTextBestMax\%: panel reading with eleven options
\numSpCbDxMin--\numSpCbDxMax\%, the two-step chain \numSpCbChainMin--\numSpCbChainMax\% and panel choice
\numSpCbSelectMin--\numSpCbSelectMax\%, where the best of the \numNPaperModels{} reaches \numHdKbdDxBest\%,
\numHdKbdChainBest\% and \numHdKbSelectBest\% (on the multi-step scoring-rule cases, drafted from pathologist scenarios
with an AI assistant and reviewed by pathologists, the three larger ones reach \numSpCbCaseMin--\numSpCbCaseMax\%).
\partKnow{} is thus close to solved by
these generative VLMs, and it separates the openly released ones only.

The image groups are another matter. Although the three larger closed-source generative VLMs improve substantially on
compartmental and single-field judgements---reaching up to \numSpCbMihcMax\% on location and cell type of restained
sections, \numSpCbCsetThreeBestMin--\numSpCbCsetThreeBestMax\% on four-circled-cell positivity, \numSpCbNaMax\% on
declining and \numSpCbAssessPdMax\% on PD-L1 assessability---they falter wherever target-cell discrimination or
quantitative aggregation is required: both paired HPA questions are right for at most \numSpCbPairMax\% of the images, the
positive tumour cells among four circled cells on IGNITE for \numSpCbTpickIgMax\%, the tumour proportion score for
\numSpCbTpsMax\% and the three cell counts of a PD-L1 field for \numSpCbCountIgMax\%. Which of four circled cells
are positive, the best closed-source generative VLM answers for
\numSpCbCsetThreeBestMin--\numSpCbCsetThreeBestMax\% of the questions on the three sources, below the colour inside
the circles on each (\numHdCsetColourMin--\numHdCsetColourMax\%), and none of the six is better than the colour line
on any of the \nw{\numHdNClosedLabGroups} groups on laboratory tiles. As one number per part, the three larger ones
reach \numSpCbAggKnowMin--\numSpCbAggKnowMax\% on \partKnow, \numSpCbAggReadMin--\numSpCbAggReadMax\% on \partRead{}
and \numSpCbAggScoreMin--\numSpCbAggScoreMax\% on \partScore, against \numSpAggHardKnowBest\%,
\numSpAggHardReadBest\% and \numSpAggHardScoreBest\% for the best of the \numNPaperModels{} on each.

Larger openly released generative VLMs move some scores and leave the picture in place. Across the \nw{\numSpHoNDone}
larger siblings (\txtSpHeldoutNames), overall three-part means span \numSpHoAggAllMin--\numSpHoAggAllMax\% (peaking on
individual groups at \numSpHoMihcMax\% on restained-section location and cell type and \numSpHoTextBestMax\% on text
groups). The strongest,
\txtSpHoTopName, is better than the best of the \numNPaperModels{} in \numSpHoTopNBest{} of the \numHdGroups{}
groups and reaches \numSpHoTopAggRead\% on \partRead, \numSpHoTopAggScore\% on \partScore{} and
\numSpHoTopAggKnow\% on \partKnow, against \numSpAggHardReadBest\%, \numSpAggHardScoreBest\% and
\numSpAggHardKnowBest\% for the best of the \numNPaperModels{} on each. Where an answer is tied to particular cells the
\nw{\numSpHoNDone} stay with the \numNPaperModels: both paired HPA questions are right for at most
\numSpHoPairMax\% of the images, all four circled cells for at most
\numSpHoCsetThreeBestMin--\numSpHoCsetThreeBestMax\% on the three sources, and the three cell counts for at most
\numSpHoCountIgMax\% (Appendix~\ref{sec:suppheldout}).

Two settings of the
main evaluation were tested on three of the \numNPaperModels{} (Appendix~\ref{sec:suppthink}). Reasoning before the
answer, which is switched off in the main evaluation and which two of the three smaller closed-source generative
VLMs use for most answers, accounts for a part of the distance on text and for little on images: switched on, it
raises \partKnow{} from \numSpThHuatuoAggKnowOff\% to \numSpThHuatuoAggKnowOn\% for HuatuoGPT-3-9B and from
\numSpThGlmAggKnowOff\% to \numSpThGlmAggKnowOn\% for GLM-4.6V-Flash, and changes \partRead{} and \partScore{} by
$\numSpThImgAggGainMin$ to $\numSpThImgAggGainMax$ points (Qwen3.5-9B does not finish its reasoning within the limit
for \numSpThQwenCut\% of the questions). Sending the HPA images with twice the longer side changes the share of
images with both paired questions right by at most \numSpResPairDiffMax{} points.

%% file: sections/m_discussion.tex
\FloatBarrier
\section{Discussion}
\label{sec:mdisc}

\textbf{Reading or counting brown?} For the \numNPaperModels{} openly released generative VLMs the scores give no
evidence of reading beyond the brown, and most of them fall short even of counting it. Where the amount of
chromogen is the answer they score highest, and none is significantly above five colour statistics; where the
answer depends on particular cells, at least one of them is significantly better than the colour line in
\nw{\numSpSigNGroupsBetter} of \numMnNWithColour{} groups and the median one in none, and \numSpSigNWorse{} of the
\numSpSigNComparisons{} comparisons of one generative VLM with the colour line of one group are significantly
worse. What a generative VLM brings is breadth. It is the only method evaluated here that can be
asked every question of this benchmark (it scores HER2, estimates a PD-L1 proportion, judges circled cells, orders
fields and says which diagnosis a panel supports) without a training set for any of them. An encoder probe is
confined to the labels it was fitted on, the colour-only probe to what five colour statistics carry, and a CLIP-type
VLM to choosing among label texts that someone has written.

\textbf{Where the reading breaks: strong at both ends, broken in the middle.} Viewed through the multi-level structure
of IHC, \bench{} helps separate low-level colour sensitivity and high-level textbook recall from cell-level tissue
reading. Read along the steps of a reading (Table~\ref{tab:main}, column Step), the
scores locate the exact break. Whether a field can be scored at all (step~2): the best of the \numNPaperModels{} reaches
\numSpStepTwoBestMin--\numSpStepTwoBestMax\% and the best of six closed-source generative VLMs
\numSpStepTwoSixClosedBestMin--\numSpStepTwoSixClosedBestMax\% on IHCBench-Hard. Which cells carry the stain
(step~3, mid-level cellular attribution): \numSpStepThreeBestMin--\numSpStepThreeBestMax\% for the \numNPaperModels,
and \numSpStepThreeSixClosedBestMin--\numSpStepThreeSixClosedBestMax\% for the closed-source ones---reaching
\numSpCbCsetThreeBestMin--\numSpCbCsetThreeBestMax\% on four-circled-cell positivity and \numSpCbMihcMax\% on restained
sections, yet dropping to \numSpCbPairMax\% on paired HPA cell types and \numSpCbTpickIgMax\% when stained non-tumour
decoys are present on IGNITE. Turning cells into a number (step~6, the bridge from mid-level cell recognition to
high-level clinical quantification; counting three kinds of cells, ordering fields, the proportion on a tile): across
all \nw{\numSpStepSixHardNGroups} such accuracy-scored groups on IHCBench-Hard, the best of six closed-source
generative VLMs reaches only \numSpStepSixSixClosedBestMin--\numSpStepSixSixClosedBestMax\%, and on no group on
laboratory tiles is one better than the colour line. High-level domain knowledge needed to interpret a result is already in place by
comparison: the best of the
closed-source ones reaches \numSpStepKSixClosedBestMin--\numSpStepKSixClosedBestMax\% on the
\nw{\numSpStepKHardNGroups} text groups, against \numSpStepKBestMin--\numSpStepKBestMax\% for the best of the
\numNPaperModels. Whereas smaller openly released generative VLMs falter across all levels, frontier generative VLMs
exhibit a stark \emph{two-ends-strong, middle-broken} regime: they handle low-level chromogen statistics and high-level
panel and guideline reasoning, yet fail where mid-level stained cells must be attributed by cell type and aggregated
into a clinical number. Three
observations point to the link between the question and the cells, not to the image encoder alone. The errors on
circled cells are one-sided, a circled cell tending to be called positive. For one generative VLM the stain of a
circled cell is linearly readable from the vision tokens that its language model receives, on two of three sources
far better than from its answers. And when a circle contains a plain coloured disc, most questions are answered
correctly, while enlarging the cell recovers only a small part of the gap to the colour inside the circles.

\textbf{Possible directions suggested by the failure modes.} While \bench{} is an evaluation benchmark and does not
test training interventions directly, its diagnostic controls point to several directions worth exploring in future
model development:
(i)~\emph{Local vision-to-language readout.} Doubling input resolution changes paired-cell accuracy by at most
\numSpResPairDiffMax{} points, enlarging circled cells recovers little of the distance to local colour, and a linear
probe on the vision tokens fed to Qwen3.5-9B's language model reaches \numSpTokLyProbe\% and \numSpTokMiProbe\% on
four-cell questions of LyNSeC and the restained sections (against \numSpTokLyModel\% and \numSpTokMiModel\% in its
generated answers), while single-cell errors lean towards positive calls. Improving language-conditioned readout from
local visual tokens---for instance with balanced negative-cell examples---may therefore help more than simply raising
image resolution or scaling whole-image caption pairs.
(ii)~\emph{Target-cell discrimination and abstention.} Even the largest closed-source generative VLMs reach at most
\numSpCbPairMax\% on paired HPA cell populations and \numSpCbTpickIgMax\% when stained non-tumour cells are present on
IGNITE, while openly released generative VLMs struggle to decline on tumour-free fields or separate empty from
all-negative fields. Adding explicit supervision for denominator selection (separating tumour cells from stained immune
or stromal cells) and field assessability alongside cropped tumour regions could help address these errors.
(iii)~\emph{Quantitative counting and auxiliary cell-parsing tools.} On step~6 (three-class cell counts, multi-field
ranking and continuous tile percentages or H-scores), all evaluated generative VLMs remain weak, and enabling test-time
text reasoning changes image parts by at most \numSpThImgAggGainMax{} points. Because verbal chain-of-thought alone adds
little to visual enumeration, coupling generative VLMs with dedicated cell-detection or segmentation modules---and
evaluating quantitative gains against per-group colour lines---may be a practical alternative to pure text generation.
(iv)~\emph{Domain reasoning for smaller openly released generative VLMs.} Whereas larger closed-source generative VLMs
reach \numSpCbTextBestMin--\numSpCbTextBestMax\% on \partKnow, openly released ones lag behind yet gain
\numSpThAggKnowGainTwoMin--\numSpThAggKnowGainTwoMax{} points from test-time reasoning and perform well in open-book
controls once facts are supplied, suggesting that immunoprofile- and guideline-focused post-training could narrow much
of the text gap. On the visual side, testing on the patient-, gene- and antibody-isolated HPA split can help check
whether future visual gains generalise to unseen patients and proteins.

\textbf{How to read a score, and limitations.} Whole-image calibration tasks that colour or a constant answers
(presence and intensity of staining, HER2 on a colour-filtered patch set, whole-image Ki-67, one circled cell)
calibrate a score but cannot show that a generative VLM reads tissue; they are excluded from \bench. A score on
\bench{} should be reported beside the simple reference and the colour line of its group. On laboratory tiles the colour line
itself follows the reference values closely (Spearman correlation
\numSpLabRhoColourMin--\numSpLabRhoColourMax), so that no generative VLM is better than it says less there than on
the groups where colour falls short (Appendix~\ref{sec:admission}). The low zero-shot scores of the
\numNPaperModels{} baseline openly released generative VLMs (\numSpParamsMin--\numSpParamsMax{}B, evaluated with
reasoning switches off) reflect their current model capacity rather than unanswerable questions: on IHCBench-Hard,
larger closed-source generative VLMs reach \numSpCbTextBestMin--\numSpCbTextBestMax\% across the
\nw{\numHdCNTextAccGroups} text groups and up to \numSpCbMihcMax\% on cell-grounded reading groups, larger openly
released siblings (\numSpHeldoutParamsMin--\numSpHeldoutParamsMax{}B) improve over their smaller counterparts across
most groups, and enabling test-time reasoning lifts HuatuoGPT-3-9B from \numSpThHuatuoAggKnowOff\% to
\numSpThHuatuoAggKnowOn\% on \partKnow.
\partKnow{} in its present form separates the openly released generative VLMs only. On three groups a score of
100\% should not be expected. On the tumour proportion score of one field the best generative VLMs are within the
range of further readers, so this group cannot separate them further; the three cell counts of a PD-L1 field are
within tolerance for \numSpCeilCountIgReader\% of the fields that further readers counted; and on the paired HPA
questions another antibody against the
same protein reproduces the pattern of the pair in \numSpCeilPairReader\% of the images, a lower bound for the
reliability of labels that are assigned per antibody and tissue (on cancer tissue, per antibody, patient and
tissue). Significance against the colour line rests on a bootstrap over patients, cases or slides, which is
optimistic for the \nw{\numSpSigNSmallUnits} groups with fewer than ten of them, and the seven ranking groups hold
25 to 63 questions each. Both the fact table and the multi-step scoring-rule cases (built from real clinical scenarios
written by pathologists) were compiled with an AI assistant and reviewed by pathologists, though shared drafting
phrasing may still slightly favour generative VLMs of the same vendor. Fields are far smaller than the area a pathologist scores, so a PD-L1 result here is a
field-level proportion; prompts are in one English wording, and the CLIP-type VLMs were matched against one fixed
set of label texts, without tuning. Appendix~\ref{sec:limitations} lists all limitations.

%% file: sections/data.tex
\section{Data and Licences}
\label{sec:data}

\textbf{Source licences.} HPA images and derived lists are under CC BY-SA 4.0 and are attributed to the Human
Protein Atlas; HER2-IHC-40x is under CC BY-SA 4.0; IGNITE is under CC BY-NC-SA 4.0; Patherea is distributed under CC
BY-NC 4.0; BCI and BCData are available for non-commercial research and do not state that redistribution is permitted.
The HNSCC-mIF-mIHC-comparison collection, DeepLIIF and LyNSeC are under CC BY 4.0 (the first to be cited as required by
TCIA); IHC4BC is under CC BY-NC-SA 4.0; the ImmunoInstruction subsets may be used for non-commercial academic research,
may not be redistributed, and may not be used to evaluate commercial products without written permission, so they are
not sent to closed-source generative VLMs.

\textbf{Availability.} The questions, the reference answers and the evaluation code are available at
\url{https://github.com/Wenchuan-Zhang/IHCBench}; images are provided where the licence of the source permits redistribution and are
otherwise rebuilt by script from the original downloads, as are those of Patherea, whose file names carry slide
identifiers of the originating institution.

%% file: sections/benchmark.tex
\section{Benchmark Details}
\label{sec:benchmark}
\suppressfloats[t]

\subsection{Design principles}
\label{sec:principles}

\textbf{Reference answers come from existing sources}, named per group in the tables of this appendix: released
annotations, converted by script; released signals turned into labels by a rule of ours (the immunofluorescence of
the restained sections, Section~\ref{sec:cellref}; IHC4BC nuclear DAB values under that dataset's thresholds,
Section~\ref{sec:ihc4bc}); constructed images (Sections~\ref{sec:assess} and~\ref{sec:controls}); text, that is,
quoted guidelines and manuals and a fact table (Section~\ref{sec:kb}); and, for the laboratory tiles, the joint
assessment of two pathologists with the laboratory's IHC analysis model (Section~\ref{sec:lab}).

\textbf{The unit of a label is respected.} HPA cancer labels are assigned per antibody, patient and tissue,
normal-tissue labels per antibody and tissue. Cell-derived scores use exactly the annotated image area.

\textbf{Images are not removed because their colour disagrees with the label;} they are flagged and reported as a
separate stratum. The one exception is the restained sections, where tiles and cells are selected by agreement
between chromogen and fluorescence (Section~\ref{sec:cellref}), which favours colour.

\textbf{Every task has reference lines} (Section~\ref{sec:lines}), and the tasks follow the steps of a pathologist's
reading of one field (Table~\ref{tab:workflow}).

\begin{table}[!ht]
\centering
\caption{\textbf{Steps of reading an IHC field and the task groups and controls that test them.} Steps without an objective answer in
public data are left untested and listed as limitations. The column Step of Table~\ref{tab:main} assigns the image
groups of \bench{} to the same steps.}
\label{tab:workflow}
\begingroup\tablesetup\fontsize{8.3}{10}\selectfont
\begin{tabularx}{\linewidth}{@{}>{\raggedright\arraybackslash}p{3.4cm} >{\raggedright\arraybackslash}p{4.6cm} >{\raggedright\arraybackslash}X@{}}
\toprule
\textbf{Step} & \textbf{Question on the field} & \textbf{Tested by} \\
\midrule
1. Fix the task & Which marker, and what is to be assessed? & Stated in every question; marker name given or withheld (HPA conditions) \\
2. Decide whether the field can be read & Is the image good enough, and are target cells present? & Assessability groups; PD-L1 fields without tumour cells \\
3. Identify tissue and cells & Which cells are stained, and which belong to the denominator? & HPA paired questions; ``no tumour cells'' class; cell counts; stained cell type and circled cell on restained sections \\
4. Confirm valid staining & Is the signal in the expected compartment? & HPA location; location on restained sections; circled nuclei (DeepLIIF, LyNSeC); localisation knowledge \\
5. Describe the staining & How strong, and in how many cells? & HPA intensity and quantity; HER2 scores; laboratory intensity mix \\
6. Count by the marker's rule & What are numerator and denominator? & Ki-67 index; PD-L1 proportion; cell counts; fluorescence- and contour-referenced fractions; laboratory tiles \\
7. Conclude and integrate & What does the field support, and what is missing? & Pooling of field answers by case only; otherwise untested \\
\bottomrule
\end{tabularx}
\endgroup
\end{table}

\begin{figure}[p]
\centering
{\offinterlineskip\parskip=0pt
\includegraphics[width=0.91\linewidth]{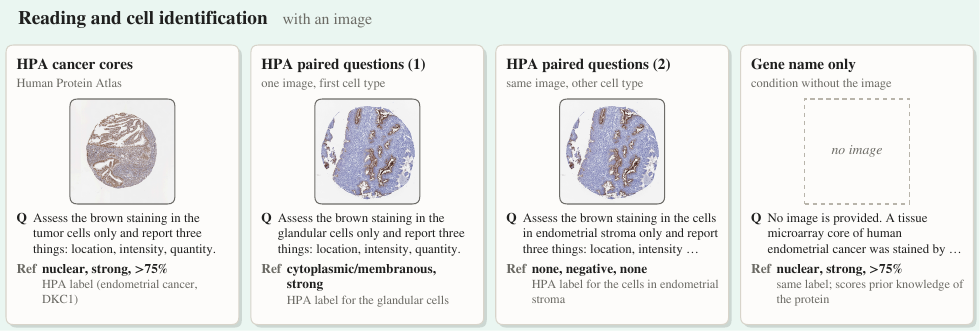}\par
\includegraphics[width=0.91\linewidth]{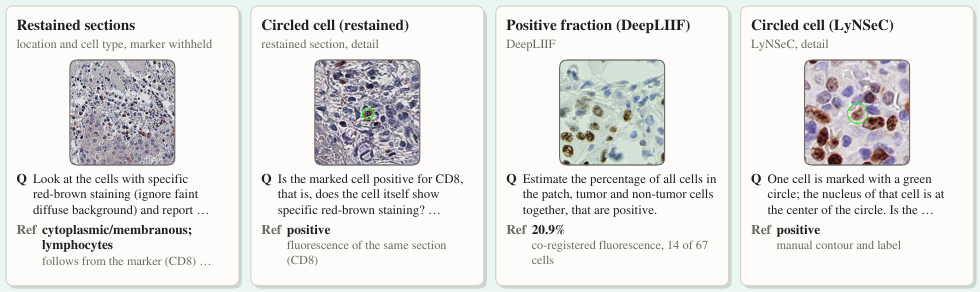}\par
\vspace{2pt}
\includegraphics[width=0.91\linewidth]{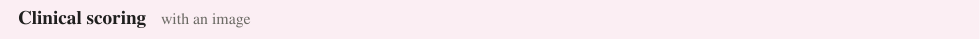}\par
\includegraphics[width=0.2275\linewidth]{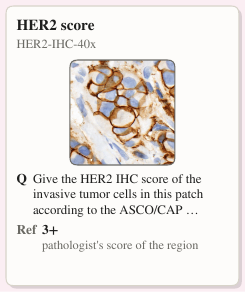}%
\includegraphics[width=0.6825\linewidth]{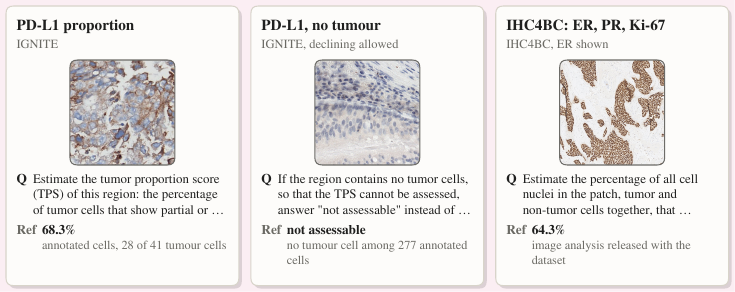}\par
\vspace{2pt}
\includegraphics[width=0.91\linewidth]{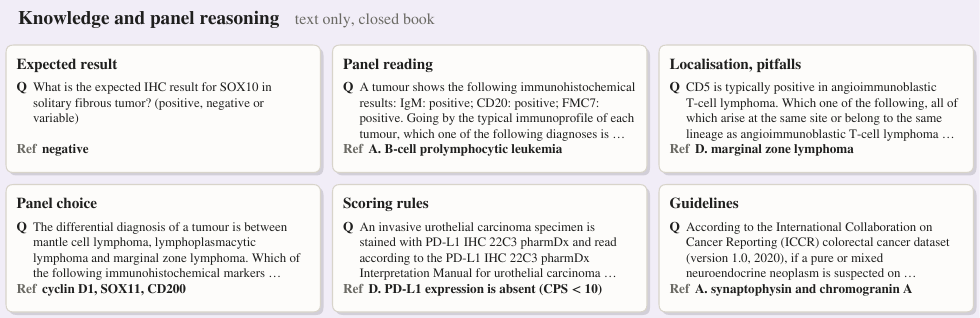}\par}
\caption{\textbf{Examples across image sources, text tasks and diagnostic controls.}
\textbf{Top (reading):} HPA localisation, paired cell-type questions, gene-name-only control, mIF-restained compartment
and cell type, DeepLIIF positive fraction and single circled cells.
\textbf{Middle (scoring):} patch HER2, PD-L1 TPS, tumour-free declining and IHC4BC nuclear percentage.
\textbf{Bottom (knowledge):} closed-book marker expectation, panel reading, cross-lineage pitfalls and panel choice
(\textbf{Q}, prompt; \textbf{Ref}, reference answer and source).}
\label{fig:examples}
\end{figure}

Sections~\ref{sec:composition}--\ref{sec:hard} first detail the composition, clinical task formulation, multi-cell/multi-field/multi-step
construction and rapid-evaluation subset (IHCBench-Hard) of the released \bench{} (Table~\ref{tab:composition}),
followed by the source image datasets and calibration controls (Table~\ref{tab:tasks}), reference lines and quality
checks. Figure~\ref{fig:examples} shows representative examples across the underlying datasets and diagnostic controls.

\begin{table}[tp]
\centering
\caption{\textbf{Underlying image datasets across \bench{} and the calibration controls.} $n$ counts questions in the image condition (PD-L1 without tumour
cells: fields, each asked in two wordings). Unit is what is resampled for confidence intervals. The official HPA10M
held-out images are evaluated alongside the clinical-score calibration tasks.}
\label{tab:tasks}
\begingroup\tablesetup\fontsize{8.2}{9.8}\selectfont
\begin{tabularx}{\linewidth}{@{}>{\raggedright\arraybackslash}p{2.85cm} >{\raggedright\arraybackslash}p{3.15cm} r >{\raggedright\arraybackslash}X >{\raggedright\arraybackslash}p{3.3cm} l@{}}
\toprule
\textbf{Group} & \textbf{Images} & \textbf{$n$} & \textbf{Asked for} & \textbf{Answer derived from} & \textbf{Unit} \\
\midrule
\multicolumn{6}{@{}l}{\textit{Reading and cell identification}} \\
HPA cancer, stratified & HPA cancer cores & \numNHpaCancer & location, intensity, quantity & HPA label of the unit & patient \\
HPA cancer, clinical genes & HPA cancer cores, 244 genes & \numNHpaClinical & location, intensity, quantity & HPA label of the unit & patient \\
HPA normal, consistent & HPA normal tissue & \numNHpaNormal & location, intensity, quantity & HPA label; all cell types agree & label unit \\
HPA normal, paired & HPA normal tissue, 1{,}000 images & \numNHpaPair & location and intensity for a named cell type & HPA labels per cell type & label unit \\
Restained, location and cells & HNSCC restained sections, marker withheld & \numNMihcLoc & compartment; lymphocytes or epithelial cells & marker identity and fluorescence & patient \\
Restained, positive fraction & same, marker named & \numNMihcPct & \% of all nuclei positive (four markers) & fluorescence, two rules agree & patient \\
Restained, circled cell & same, one nucleus circled & \numNMihcMark & positive or negative & fluorescence and AEC agree & patient \\
Nuclear, circled cell & DeepLIIF; LyNSeC & \numNNucDlCell; \numNNucLyCell & positive or negative & mpIF; manual contours & region; tile \\
Nuclear, positive fraction & DeepLIIF; LyNSeC & \numNNucDlPct; \numNNucLyPct & \% of all cells positive & mpIF; manual contours & region; tile \\
External control & ImmunoInstruction, 2 subsets & 4{,}000 & location, intensity, positive area & dataset answers & slide or region \\
\addlinespace[3pt]
\multicolumn{6}{@{}l}{\textit{Clinical scoring}} \\
HPA10M held-out & official 2{,}000 images~\citep{arxiv260204063} & \numNHpaVal & location, intensity, quantity & HPA label & patient \\
HER2, regions & HER2-IHC-40x test slides~\citep{nabi2025her2ihc40x} & \numNHerForty & 0, 1+, 2+, 3+ & pathologist score of the region & image \\
HER2, patches & BCI test set~\citep{arxiv220411425} & \numNBci & 0, 1+, 2+, 3+ & result of the whole slide & image \\
HER2 positive vs.\ negative & IHC4BC patients & \numNIhcbcHerPatches & 0, 1+, 2+, 3+ & authors' patch inspection & patient \\
Ki-67, breast & BCData test set~\citep{huang2020bcdata} & \numNBcdata & index, 0--100 & annotated positive and negative cells & image \\
Ki-67, three tumour types & Patherea~\citep{arxiv241216425} & \numNPatherea & index of tumour cells, 0--100 & annotated cells in four classes & case \\
PD-L1, lung & IGNITE~\citep{arxiv250716855} & \numNIgnite & positive tumour cells, 0--100\% & annotated cells in three classes & patient \\
PD-L1 without tumour cells & IGNITE fields & \numNIgniteNaFields & field proportion, or ``not assessable'' & cell annotations & patient \\
Assessability, Ki-67 & Patherea fields, one in seven blurred & \numNAssessKi & positive, negative, no tumour cells, not assessable & annotated cell counts; blur by construction & case \\
Assessability, PD-L1 & IGNITE fields, one in four blurred & \numNAssessPdl & positive, negative, no tumour cells, not assessable & annotated cell counts; blur by construction & patient \\
Cell counts & the Patherea and IGNITE fields above & \numNCount & three integers: positive tumour, negative tumour, non-tumour cells & annotated cell counts & case, patient \\
Laboratory tiles & 20 breast IHC4 slides & \numLabQuestions & ER/PR \% and intensity mix, Ki-67, HER2 & two pathologists, with the laboratory's IHC analysis model & slide \\
\bottomrule
\end{tabularx}
\endgroup
\end{table}

\input{sections/benchmark_comp}

\subsection{HPA perception test set}
\label{sec:hpa}

\textbf{Why a new split.} HPA10M~\citep{arxiv260204063} contains 10,495,672 images of the Human Protein
Atlas~\citep{uhlen2015hpa,hpa2026web}; in its metadata we count 3,435 patients and 14,713 genes. Its official held-out set was drawn at random; its
986 patients and 1,832 genes mostly recur in the training portion, so it measures generalisation
to neither new patients nor new proteins.

\textbf{Split.} Patients, stratified by main cancer type, are partitioned 70\%, 10\% and 20\% into non-test reference,
development and test sets (2,404, 344 and 687 patients). Genes sharing an antibody are tied together (14,362 groups),
stratified by predominant staining location and partitioned 80\%, 10\% and 10\%, after which 261 genes in routine
diagnostic use (244 with images in HPA10M) are placed wholly on the test side. The isolated test block (test patients
and test genes) contains 264,455 images across 675 patients and 1,681 genes, strictly disjoint in patients, genes and
antibodies from the non-overlapping reference block (5,712,200 images, 54.4\%, excluding the official held-out set and
1,359 images sharing a label unit with it) from which 46,000 images are sampled to fit the linear encoder-probe
baselines (Section~\ref{sec:probes}).

\textbf{Sampling.} From the main test block we draw one image per label unit in four parts.
\emph{(A) Cancer, stratified.} 1,200 units from each of ten strata: ``none'', and nuclear, cytoplasmic/membranous or
both at weak, moderate or strong intensity. Each image is weighted by the number of units in its stratum over the
number drawn; weighted (``natural'') and equal-stratum (``balanced'') figures are reported.
\emph{(B) Cancer, clinical genes.} Up to 20 further units per clinical gene, negative and stained in equal numbers
where possible, for per-marker reporting only.
\emph{(C) Normal tissue, consistent.} 2,000 units in the same ten strata, with one annotated cell type or all
annotated cell types sharing intensity and location.
\emph{(D) Normal tissue, paired.} Images with one annotated cell type negative and another moderate or strong; each
yields two questions differing only in the cell type named, with opposite answers, and counts as correct only if
both are answered correctly.

The draw gave 19,880 images (622 patients, 1,619 genes, 2,583 antibodies, all 20 cancer types). Six cores with
essentially no tissue were removed after checking (Section~\ref{sec:qc}), leaving \numHpaTestImages{}
images and, with two questions per paired image, \numHpaTestImgOnly{} questions in the image condition. A development
set of \numHpaDevImages{} images (\numHpaDevQuestions{} questions over all conditions) is drawn likewise from the
development block. HPA labels are public, so test answers cannot be kept secret; isolation by patient and gene is
what guards against memorised training images.

\subsection{HER2 score (HER2-IHC-40x and BCI)}
\label{sec:her2}

In \emph{HER2-IHC-40x}~\citep{nabi2025her2ihc40x} patches inherit the pathologists' score of their tumour region; we
use the slide-level test split. %
Its authors kept a patch only if its hue histogram correlated (Pearson coefficient of at least 0.7) with a reference
histogram built from 20 example images of its own HER2 class, so the set is nearly solvable by colour
(Section~\ref{sec:reference}).
The \emph{BCI}~\citep{arxiv220411425} test patches, cut from whole slides, each carry the result of the whole slide,
which need not hold for the patch; they are reported as a calibration control in Appendix~\ref{sec:pilot}
(Table~\ref{tab:pilot}).

\subsection{Ki-67 index from cell annotations (BCData and Patherea)}
\label{sec:ki67}

\emph{BCData}~\citep{huang2020bcdata} annotates positive and negative tumour cells by points in $640\times640$ breast
cancer images; we use its test images, and the index is positive points over all points.
\emph{Patherea}~\citep{arxiv241216425} annotates positive and negative tumour and non-tumour cells in 224-pixel
patches from breast cancer, gastrointestinal neuroendocrine tumours, and neuroendocrine tumours of the lung and head
and neck. The index is positive over all tumour cells; non-tumour cells are left out. The evaluation being zero-shot,
we use all 69 cases, with at most 20 patches of at least five tumour cells per case, and also report the error of the
case-level index, with patch answers weighted by tumour-cell count.

\subsection{PD-L1 proportion (IGNITE)}
\label{sec:pdl1}

IGNITE~\citep{arxiv250716855} annotates every cell in regions of non-small-cell lung cancer stained with three PD-L1
antibodies as PD-L1-positive tumour cell, PD-L1-negative tumour cell or non-tumour cell; positivity is partial or
complete circumferential membranous staining above background. Each of the 98 test regions, about 150\,\textmu m
across, is one field; the larger validation regions are cut into non-overlapping $384\times384$-pixel tiles at
0.5\,\textmu m per pixel, at most eight used per region. Fields with fewer than 20 tumour cells are excluded, leaving
74 test and 275 validation fields from 31 patients. The training regions are reserved for linear probes.

The percentage of positive tumour cells asked for is a field-level proportion, not the clinical tumour proportion
score (TPS) of the 22C3 assay, which is assessed over all viable tumour cells on the slide
(\href{https://www.accessdata.fda.gov/cdrh_docs/pdf15/P150013c.pdf}{PD-L1 IHC 22C3 pharmDx SK006 package insert, FDA PMA P150013}).
Its two clinical thresholds, 50\% and 1\%
(\href{https://www.accessdata.fda.gov/drugsatfda_docs/label/2024/125514s161lbl.pdf}{KEYTRUDA prescribing information, FDA label 125514s161}),
give three categories per field and after pooling fields by patient; for the two other
antibody clones in IGNITE they serve only as bins.

\subsection{ER, PR and Ki-67 from image analysis (IHC4BC)}
\label{sec:ihc4bc}

IHC4BC~\citep{arxiv230801982} pairs H\&E and IHC images of breast cancer. For every ER, PR and Ki-67 patch it gives
the nucleus count of the paired H\&E patch, the mean DAB
value of each nucleus on the IHC patch, and a flag from a reader who either accepted the image analysis or set its
result to zero. With the dataset's thresholds for the weakest positive class (0.06 for ER and PR, 0.12 for
Ki-67), the reference is the number of nuclei at or above the threshold over the H\&E nucleus count, times 100 and
capped at 100; patches set to zero by the reader (\numIhcbcZeroEr{}, \numIhcbcZeroPr{} and \numIhcbcZeroKi{} of
the ER, PR and Ki-67 questions) have reference 0. The analysis does not separate tumour from non-tumour nuclei, so
the question asks for the percentage of \emph{all} nuclei with brown nuclear staining of any intensity, and the
score is agreement with an image analysis, not the clinical percentage of positive tumour cells.

Patients were split by hash into a half for questions (\numIhcbcPatientsTest{} patients) and a half for linear
probes (\numIhcbcPatientsTrain{}). From the first half we drew \numIhcbcPerMarker{} patches per marker with at least
50 H\&E nuclei, 250 from each of four reference bins. We report the mean absolute error (MAE), Spearman correlation
and agreement in three bins (below 1\%, 1--10\% and above 10\% for ER and PR, the ASCO/CAP categories for
ER~\citep{allison2020erpr} applied here to all nuclei; below 5\%, 5--30\% and 30\% and above for Ki-67, as for
BCData), with 95\% intervals from resampling patients. The colour line is a ridge regression on the five colour
statistics, fitted in five folds by patient; the constant answer is the median reference of the set.

\subsection{Assessability and cell counts (Patherea and IGNITE)}
\label{sec:assess}

\textbf{Four-way assessability.} Each Patherea or IGNITE field is labelled from its annotated cells as
\emph{positive} (tumour cells present, at least 10\% positive), \emph{negative} (tumour cells present, none
positive), \emph{no tumour cells} (none, but other cells present) or \emph{not assessable}. The first two labels need
at least 5 (Patherea) or 20 (IGNITE) tumour cells, the third as many non-tumour cells; fields with some but fewer
than 10\% positive tumour cells are left out so that the first two labels are not a matter of threshold. The fourth
label is constructed: fields from the other three classes are blurred with a Gaussian kernel until nuclei cannot be
resolved; it stands for one kind of unreadable image only. Of the \numNAssessKiNotumor{} Ki-67 fields without tumour
cells, \numNAssessKiNotumorStained{} contain stained non-tumour cells, on which counting brown is wrong by design.

\textbf{Counts.} On the Ki-67 (Patherea) and PD-L1 fields the generative VLM is also asked for the three cell counts
of Table~\ref{tab:tasks}.

\input{sections/benchmark_new}

\subsection{Reference lines}
\label{sec:lines}

\begin{figure}[t]
\centering
\includegraphics[width=0.94\linewidth]{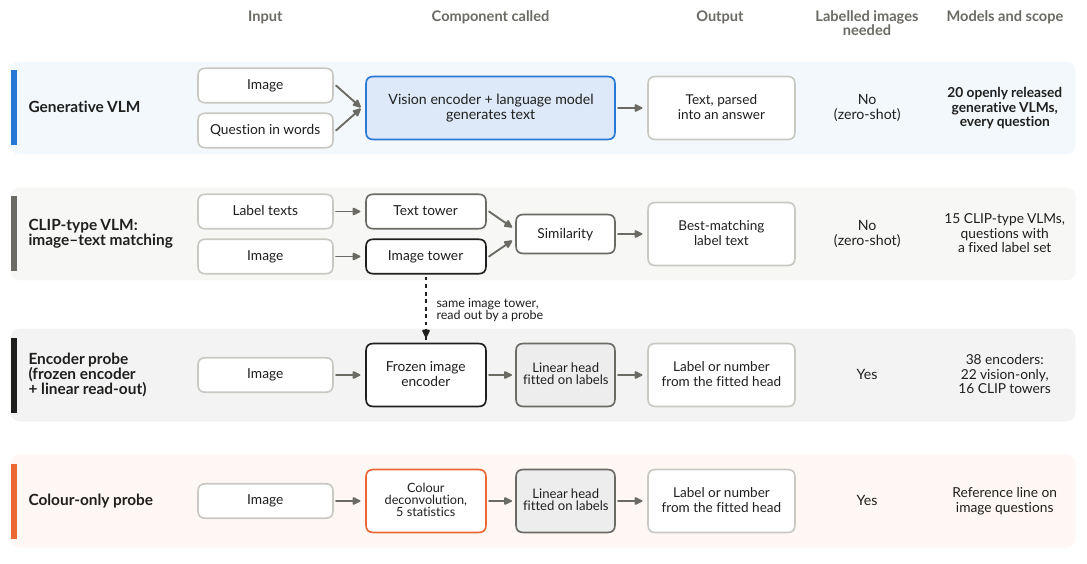}
\caption{\textbf{The four read-outs.} A generative VLM writes an answer to a question. A CLIP-type VLM returns the
label text that best matches the image and is run zero-shot on the questions whose answer is one of a fixed set of
labels. An encoder probe and the colour-only probe are linear read-outs fitted on labelled images. The last three
serve as reference lines.}
\label{fig:interfaces}
\end{figure}

A reference line is a score obtained without a generative VLM; the probes are fitted on
labels and are \emph{not} zero-shot, while image--text matching by CLIP-type VLMs (Section~\ref{sec:clipzs}) is
(Figure~\ref{fig:interfaces}).

\textbf{Best constant answer.} For each measure, the highest score of one fixed answer to every question: the most
frequent class under the weights of that measure, or the best single number. It is chosen on the evaluated questions
themselves and is therefore optimistic.

\textbf{No image (a control).} Each generative VLM is also asked without the image. For HPA the question then names
the gene, which measures prior knowledge of the protein; for the clinical-score groups it is identical for every
image, so it is asked once and the answer scored against all images.

\textbf{Colour-only probe.} After colour deconvolution~\citep{ruifrok2001deconv} with fixed stain vectors, five
statistics are computed per image: the fraction of the image covered by tissue, the fraction of tissue pixels above
each of two DAB thresholds, and the mean and 95th percentile of DAB concentration in tissue. A softmax
(classification) or ridge (numeric answers) regression is fitted on these and their square roots: on the development
set for the HPA test set, elsewhere by five-fold cross-validation with folds split by patient or case where known.

\textbf{Stronger cell-free lines.} Because five statistics may understate what can be had without seeing cells, three
further lines are fitted on the HPA development set.
(i)~A \emph{one-statistic rule}: the fraction of tissue pixels above the lower DAB threshold, with one threshold.
(ii)~A \emph{colour histogram} probe: the joint histogram of DAB and haematoxylin
concentration over tissue pixels (16 by 16 bins), the five statistics, and the square roots of all of them; it is
unchanged by any shuffling of pixels. (iii)~Probes on \emph{shuffled tiles}: the image
(longer side 1{,}024 pixels) is cut into 16-pixel tiles shuffled over the whole image, as in
Section~\ref{sec:controls}, and a linear read-out is fitted on the frozen features of each of the \numProbeNEnc{}
encoders, paired with the same read-out on the unshuffled image. The encoders were never trained on shuffled images,
so this line is a lower bound on what such images still contain.

\textbf{Frozen-encoder probes.} A linear read-out is fitted on the frozen features of \numProbeNEnc{} image encoders
(Appendix~\ref{app:probes}). Images at least 896 pixels on the short side (HPA, BCI, HER2-IHC-40x, IHC4BC) are cut
into a centred grid of 448-pixel tiles and the features of tiles with at least 25\% tissue averaged; smaller images
are encoded whole, and HPA and IHC4BC are also reported as one resized field. Every encoder sees the same field,
resized to its input size without cropping and normalised with its own statistics. Features are standardised; a
softmax (classes) or ridge (numbers, clipped to 0--100) regression is fitted, its L2 penalty chosen from six values
on validation data. Protocol one uses the data and folds of the colour-only probe; protocol two each dataset's own
training split: 46{,}000 HPA images from patients and genes in neither the test nor the development set, the training
splits of BCI, HER2-IHC-40x (slide-level split) and BCData, the IGNITE training regions, and for IHC4BC every
eligible patch of the patients not used for questions (\numProbeIhcTrainEr{} ER, \numProbeIhcTrainPr{} PR,
\numProbeIhcTrainKi{} Ki-67 and \numProbeIhcTrainHer{} HER2 patches). Patherea and the assessability groups have none
(protocol one only).

\textbf{Second annotation.} Three datasets ship an independent second reading of the same images, which is scored
exactly as if it were a generative VLM but is not a human baseline for our questions: (a) HPA10M, 969,363 pairs of different
antibodies against the same gene product in the same patient and tissue, a lower bound on label agreement because two
antibodies may legitimately stain differently (Section~\ref{app:details}); (b) Patherea, a second pathologist on \numNPtwo{} of our breast
patches; (c) IGNITE, on the test fields, four readers besides the one whose annotation is the distributed reference.

\subsection{CLIP-type image--text matching}
\label{sec:clipzs}

A CLIP-type VLM cannot be asked a question, but it can be run zero-shot wherever the answer is one of a fixed set of
labels: every label is written as a text, and the image receives the label whose text embedding is most similar to
its own. The label texts were fixed before any matching score was computed.

\textbf{CLIP-type VLMs.} Of the \numProbeNClip{} CLIP-type VLMs whose image towers are probed, \numZsNModels{} have a text
tower. CONCHv1.5 is distributed as an image encoder only; CONCH-Z, which is evaluated, has the same image tower.

\textbf{Image side.} The image embeddings are those of the encoder probes (Section~\ref{sec:lines}), mapped into the
joint image--text space by each CLIP-type VLM's own projection: the mean over 448-pixel tissue tiles for HPA, BCI and
HER2-IHC-40x, and the whole image elsewhere. The whole image is also used throughout as a sensitivity analysis. The
projection head of \txtZsGlobOnlyNames{} is not linear, so a mean over tiles cannot be projected exactly, and it is
reported with the whole image on these sources.

\textbf{Label texts.} Each class has one or two phrasings in the words of the question, each inserted into
\nw{\numZsNTemplates} sentence templates; the normalised embeddings of all texts of a class are averaged
(Appendix~\ref{app:prompts}). For HPA the three fields are matched separately and the phrasings name the cell
population as the question does, so the two questions of a paired image have different label texts and the same
image embedding. HER2 has its four scores, each also described by its membrane pattern, and the assessability groups
their four options. A numeric answer is replaced by the three categories used in our categorical scoring (Ki-67
index up to 5\%, 5--30\%, from 30\%; PD-L1 below 1\%, 1--49\%, from 50\%). Questions that give a gene name, no
image, a circled cell or separate counts, the IHC4BC proportions and the text-only questions on knowledge and panel
reasoning are not matched.

\subsection{Quality checks}
\label{sec:qc}

All images were checked for readability, exact duplicates and near-duplicates (correlation of $24\times24$ grey
thumbnails above 0.97).
None of the 21,380 HPA test and development images was unreadable or duplicated.
Besides the six cores removed, 89 fragments and 408 pale but complete cores were kept and flagged.
Colour was compared with labels per image (HPA) and at the annotated cells (BCData, Patherea, IGNITE), and
near-duplicate pairs were inspected; no image was removed for either.
In part D, 139 of the 1,100 test and development images (12.6\%; \numNPairPale{} of the \numNPairImages{} test
images, \numPairPaleShare\%) are almost free of brown although one cell type is labelled moderate or strong;
normal-tissue labels are shared by several patients and need not hold for every core, so paired accuracy is reported
with and without these images (Section~\ref{sec:mresults}, Finding~2).

%% file: sections/benchmark_comp.tex
\subsection{Composition of \bench}
\label{sec:composition}

\begin{figure}[t]
\centering
\includegraphics[width=\linewidth]{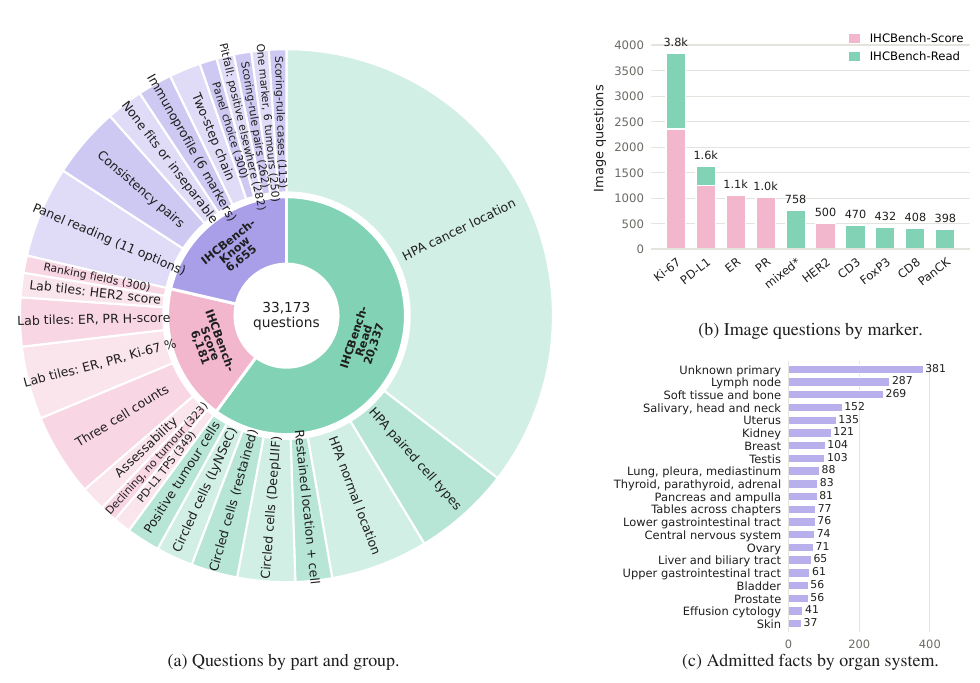}
\caption{\textbf{Composition of \bench.} (a)~Distribution of all \numMnQuestions{} questions across the three parts
(inner ring) and task families (outer ring; question counts in brackets for smaller groups).
(b)~Image questions by biomarker, excluding the multi-gene HPA test set.
(c)~Distribution of the \numKbmFacts{} statements in the \partKnow{} fact table across twenty organ systems.}
\label{fig:stats}
\end{figure}

Table~\ref{tab:composition} and Figure~\ref{fig:stats} show the composition of \bench: \numMnQuestions{} questions in
\numMnGroups{} task groups across \numMnImages{} distinct images. \partRead{} holds \nw{\numMnReadGroups} groups
(\numMnReadQuestions{} questions on \numMnReadImages{} distinct images), \partScore{} holds \numMnScoreGroups{} groups
(\numMnScoreQuestions{} questions on \numMnScoreImages{} distinct images), and \partKnow{} holds \nw{\numMnKnowGroups}
closed-book text groups (\numMnKnowQuestions{} questions). Auxiliary calibration tasks and diagnostic controls---such as
whole-image staining presence and intensity, patch-level HER2 on colour-filtered sets, whole-image proliferation
indices, IHC4BC, ImmunoInstruction, HPA image-manipulation and gene-name controls (Section~\ref{sec:controls}),
circled-cell controls (Appendix~\ref{sec:suppcells}) and open-book and single-statement text runs
(Appendix~\ref{sec:kb})---are excluded from \bench{} and reported separately for
calibration and failure analysis.

\begin{table}[t]
\centering
\caption{\textbf{Data sources and task groups of \bench.} Images counts distinct files used within each row; across
all \numMnGroups{} task groups there are \numMnImages{} distinct images.}
\label{tab:composition}
\begingroup\tablesetup\fontsize{8.1}{9.8}\selectfont
\begin{tabularx}{\linewidth}{@{}>{\raggedright\arraybackslash}p{5.5cm} r r r >{\raggedright\arraybackslash}X@{}}
\toprule
\textbf{Source or domain} & \textbf{Groups} & \textbf{Questions} & \textbf{Images} & \textbf{Reference} \\
\midrule
\addlinespace[2pt]\multicolumn{5}{@{}l}{\textit{\partRead: reading and cell identification (with image)}} \\
Human Protein Atlas (isolated split) & 3 & 15{,}996 & 14{,}996 & HPA annotations (per antibody, patient, tissue; per cell type on pairs) \\
Restained sections (HNSCC-mIF-mIHC) & 2 & 1{,}708 & 1{,}708 & multiplex immunofluorescence of the same section \\
DeepLIIF & 1 & 1{,}184 & 1{,}184 & co-registered multiplex immunofluorescence \\
LyNSeC & 1 & 758 & 758 & nuclear contours on the IHC image \\
Patherea & 1 & 314 & 314 & annotated cells in four classes (Ki-67) \\
IGNITE & 1 & 377 & 377 & annotated cells in three classes (PD-L1) \\
\addlinespace[2pt]\multicolumn{5}{@{}l}{\textit{\partScore: clinical scoring (with image)}} \\
IGNITE & 5 & 1{,}246 & 857 & annotated cells in three classes (PD-L1) \\
Patherea & 3 & 1{,}690 & 1{,}630 & annotated cells in four classes (Ki-67) \\
Laboratory tiles (ER, PR, Ki-67, HER2) & 9 & 3{,}138 & 2{,}138 & two pathologists, with the laboratory's IHC analysis model \\
DeepLIIF & 1 & 63 & 63 & co-registered multiplex immunofluorescence \\
BCData & 1 & 44 & 44 & annotated positive and negative cells (Ki-67) \\
\addlinespace[2pt]\multicolumn{5}{@{}l}{\textit{\partKnow: marker knowledge and panel reasoning (text only, closed book)}} \\
Differential panels, profiles, pitfalls and panel choice & 8 & 6{,}280 & -- & pathologist-reviewed fact table (two teaching sources agree) \\
Clinical scoring rules and multi-step cases & 2 & 375 & -- & verbatim guideline texts and pathologist-reviewed clinical scenarios \\
\midrule
Total & 38 & 33{,}173 & 24{,}069 & \\

\bottomrule
\end{tabularx}
\endgroup
\end{table}

\input{sections/harder_bench}

\subsection{IHCBench-Hard}
\label{sec:hard}

IHCBench-Hard is a subset for quick, repeated evaluation: \numHdQuestions{} questions in \numHdGroups{} of the
\numMnGroups{} task groups, in two blocks: \hardImage{} (\numHdImageQuestions{} questions with an image,
\numHdLabQuestions{} of them on laboratory tiles) and \hardText{} (\numHdTextQuestions{} text-only questions).
Of these questions 2{,}917 are scored: the assessability group was drawn with 150 questions over its four classes,
and its headline measure uses the 76 of the two classes that are hard to tell apart (Table~\ref{tab:hd}).
Groups pass two practical filters. \emph{Quality}: location on HPA cancer and normal tissue
is left out, because those labels are noisier (Section~\ref{sec:qc}); the paired HPA questions are kept for images
without any quality flag, at most one per gene; knowledge questions are used only where every fact they need passes
the strict merging rule (Section~\ref{sec:kb-multi}); and the cases on scoring rules are used without the
\numMnKbcNFlagged{} that involve a step of inference beyond the literal rule wording. \emph{Releasable}: the images of Patherea and
BCData are not redistributed with the benchmark (BCData does not state that redistribution is permitted; the file
names of Patherea carry slide identifiers of the originating institution), so their five groups are left out.

Each group is capped at 150 image questions (75 images where an image carries two questions; 50 tiles per marker on
the laboratory tiles) or 100 text questions; the eight groups with fewer qualifying questions after the strict and
literal-rule filters (the five ranking groups, panel choice, two-step diagnostic chains and multi-step scoring-rule
cases) are taken whole, and the PD-L1 cell-counting group uses the 150 fields drawn for the tumour proportion score.
Within each of the remaining 22 sampled groups, questions are stratified, sampled by a fixed hash and taken in turn
from each patient, slide, marker or diagnosis, with paired questions sampled as a pair. Eleven groups stratify by
attributes of the question without using the reference answer (tissue, organ, slide block, marker, antibody clone,
scoring-rule set or source chapter, together with the two six-option groups whose positive-option counts are already
balanced in the full group), while the other eleven stratify by the answer class (location and cell type on the
restained sections; assessability), the category of the reference value (the PD-L1 tumour proportion score; the six
groups on laboratory tiles) or an attribute that fixes the answer (the kind of field for declining; the kind of
question where no diagnosis fits or two cannot be separated).
Because strata are taken in equal shares, the mix of answers in the subset can differ from that of the full group:
the positive tumour cells on IGNITE are stratified by antibody clone, and the answer that none of the four cells
qualifies makes up 16.7\% of the subset against 9.8\% of the full group, which raises the constant answer in
Table~\ref{tab:hd}.

%% file: sections/harder_bench.tex
\subsection{Clinical task formulation and calibration controls}
\label{sec:admission}

Which task groups form \bench{} follows clinical diagnostic requirements applied uniformly at the task-group level.

\textbf{Calibration and control tasks excluded from \bench.} Five kinds of task are excluded from \bench{} and
reported separately as calibration or diagnostic controls (Section~\ref{sec:levels}). (i)~Every measure that counts an
answer within one level of the reference. (ii)~Whole-image tasks that one shortcut answers: staining, intensity and
quantity on HPA; the HER2 score on HER2-IHC-40x and BCI; the whole-image Ki-67 index on BCData and Patherea; the four
groups on IHC4BC; the positive percentage of a whole image on DeepLIIF, LyNSeC and the restained sections; and the
external control. (iii)~Every condition in which the prompt contains what the answer needs: the gene name, the source
sentence, the needed facts or the quoted rule. The condition without the image is not part of \bench{} either: it
serves as a diagnostic control (HPA location with the gene name alone,
Tables~\ref{tab:pilot}, \ref{tab:hpa} and~\ref{tab:prior}) and is not shown in the tables of \bench. (iv)~Text groups that are close to a perfect score or have a frequency shortcut:
where a marker stains, cytoplasm or membrane, staining patterns, guideline situations, the smallest panel, and panel
reading with four options. (v)~Single circled cells, which serve as a single-cell diagnostic control alongside the
four-circled-cell groups of \bench.

Colour also comes close to the reference on the laboratory tiles, which stay in the benchmark while the IHC4BC
groups do not: there the colour line follows the reference values with a Spearman correlation of
\numSpLabRhoColourMin--\numSpLabRhoColourMax{} (Table~\ref{tab:supplab}). The two differ in what is counted: the
reference of IHC4BC counts all nuclei indiscriminately (Section~\ref{sec:ihc4bc}), whereas that of the laboratory tiles
restricts evaluation to guideline-defined target carcinoma cells---strictly invasive carcinoma cells for HER2 and
Ki-67, and target carcinoma nuclei excluding benign epithelium and stroma for ER and PR (Section~\ref{sec:lab}). A score on the laboratory tiles is therefore best read as the distance from a read-out of
colour fitted on other slides, and that no generative VLM is better than this line says less there than on the
groups where colour falls short.

\textbf{Strict all-or-nothing clinical headline measures.} Because a diagnostic reading or guideline interpretation is
clinically reliable only when all of its components are correct together, multi-part groups of \bench{} use a
headline measure that counts an answer only if all of it is right: location and stained cell type both correct on
the restained sections, balanced over the answer classes; the PD-L1 tumour proportion score in the right one of
three actionable clinical categories ($<$1\%, 1--49\%, $\geq$50\%) and within 10 percentage points of the reference,
balanced over the categories; the two assessability groups scored on the two clinically confusable kinds of field
(tumour cells present and all negative, versus no tumour cells present); all three cell counts within 20\% or two
cells of the reference (two groups); the exact four-tier HER2 score on laboratory tiles; and scoring-rule questions
paired within one rule and one clinical situation, both of which must be right (131 pairs; 15 questions without a
partner are not scored).

\textbf{Multi-option differential and consistency designs.} Clinical differential diagnosis in surgical pathology
routinely requires separating roughly ten morphologically similar entities (or recognising that none of the candidates
fits a stain profile) rather than eliminating three distant options, identifying which diagnostic pair remains open
before ordering a decisive additional stain, knowing the full multi-marker immunoprofile of a lesion and the tumour
spectrum of a marker, and updating a diagnosis consistently when one decisive marker flips. \partKnow{} is formulated
accordingly: eleven-option near-neighbour panel reading, two-step diagnostic chains, six-marker immunoprofiles, one
marker across six tumours, and consistency pairs with one decisive result flipped (the 599 auxiliary pairs that append
a redundant concordant stain leave the diagnosis unchanged and are reported separately in Section~\ref{sec:kb-multi},
where the best of the \numNPaperModels{} generative VLMs reaches 65.8\%).

\textbf{Multi-field ranking design.} Comparing biomarker expression across multiple regions of a case or cohort
requires ordering several fields consistently. Ranking six fields reduces random-order chance to 1 in 720 (0.1\%,
against 1 in 24 or 4.2\% for four fields). The five sources that yield at least 20 non-overlapping montages under the
10-percentage-point separation rule are therefore formulated with six fields in \bench{} (\numMnRankSixQuestions{}
questions across five groups), whereas IGNITE and DeepLIIF have fewer qualifying fields and use four fields (88
questions across two groups; partial-credit pairwise accuracy and Kendall's $\tau$ across all seven groups are reported
in Appendix~\ref{sec:supprank}, Table~\ref{tab:supprank}). Because each montage consumes four or six distinct fields,
these groups hold 25 to 63 questions each and have wide intervals, and ordering fields by the estimate of the
colour-only probe remains ahead of most generative VLMs: multi-field ranking still depends largely on global stain
levels.

\subsection{Multi-cell, multi-field and multi-step task construction}
\label{sec:newgroups}

\begin{figure}[t]
\centering
{\offinterlineskip\parskip=0pt
\includegraphics[width=\linewidth]{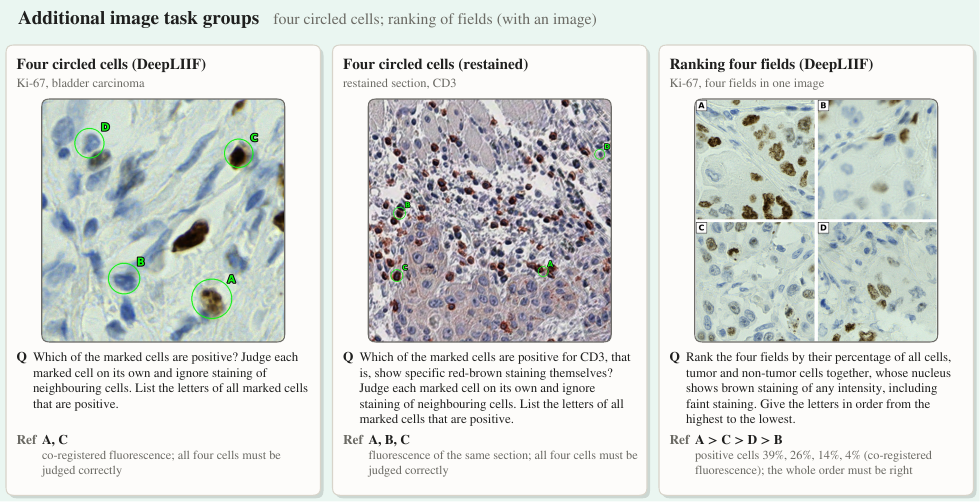}\par
\includegraphics[width=\linewidth]{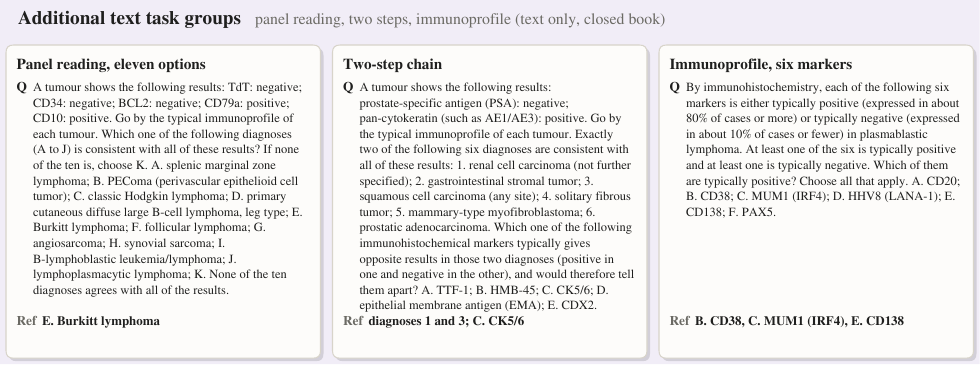}\par}
\caption{\textbf{Additional task-group examples in \bench.}
\textbf{Top (image groups):} positivity identification across four circled cells on DeepLIIF (Ki-67) and mIF-restained
sections (CD3), and four-field Ki-67 ranking.
\textbf{Bottom (text groups):} closed-book eleven-option differential panel reading, two-step diagnostic-chain
reasoning and six-marker immunoprofile selection. Each card lists the prompt (\textbf{Q}) and reference answer
(\textbf{Ref}).}
\label{fig:examplesnew}
\end{figure}

\Nw{\numMnNewGroups} groups (\numMnNewQuestions{} questions) combine four circled cells, four or six ranked fields, or
multi-option panel and case reasoning. Their reference answers come directly from cell annotations, fluorescence, the
fact table and guideline texts, and questions are assembled deterministically from reference attributes.
Figure~\ref{fig:examplesnew} shows representative examples.

\textbf{Four circled cells} (five groups). Four cells are circled in green in one image and labelled A to D. The
question asks which of them meet a condition, and the answer is a list of letters that may be empty; all four must
be judged correctly. In three groups the condition is ``positive'', and cells and their reference follow the rules of the
groups with one circled cell (Section~\ref{sec:cellref}). The 16 possible answers are balanced when the questions
are assembled: no answer is the reference of more than a tenth of the questions of a group, so a constant answer is
right for at most 10\%. In the other two groups the condition is ``positive tumour cell'', and every question
contains at least one stained cell that is not a tumour cell, so that selecting every stained circle is wrong. On
Patherea the circles are centred on annotated points of four classes (tumour or not, Ki-67 positive or negative); in
its breast subset a tumour cell is used only where two pathologists marked the same class. On IGNITE, of which only
the validation and test parts are used, the stained non-tumour cell is an annotated non-tumour cell whose circle has
a mean DAB optical density of at least 0.20; colour decides which cell is circled, not the answer. The colour line
judges each cell by the colour inside its circle and counts a question only if all four are right.

\textbf{Ranking fields} (seven groups). Four fields are placed in a two-by-two image, or six in two rows of three,
each field 500 pixels wide, placed at a position set by a hash and labelled with a letter in its upper left corner.
The question asks for the order
from the highest to the lowest value of the Ki-67 index, the PD-L1 tumour proportion score or the positive fraction,
and the whole order must be right (chance 1 in 24, or 1 in 720, used as the simple reference; the most frequent order
of a group is the reference of 2--12\% of its questions). Any two fields of a question differ by at least 10
percentage points in the reference value and, where patients or cases are identified, come from different ones; each
field is used once. A field in such an image is smaller than when it is shown alone, so these scores are not
comparable with those of single-image questions.

\textbf{Panel reading and immunoprofiles} (four groups, text only). All four use positive and negative statements of
the fact table; a marker without a statement is never treated as negative, and overlapping diagnoses do not appear
in one question. \emph{Panel reading, eleven options}: for a diagnosis, distractors are taken from the diagnoses
that share the most results with it and contradict it in at least one; the question gives the smallest set of its
results that excludes nine of them (three to five results) and offers the ten diagnoses and ``none of these''. In
one question of eleven the diagnosis is replaced by a tenth excluded one, so that each of the eleven options is the
reference equally often. \emph{Two steps}: two diagnoses share at least six results and differ in at least one. The
question gives two shared results and six diagnoses, of which exactly these two fit, and five markers, of which one
separates the two; the pair and the marker must both be right. \emph{Immunoprofile}: a diagnosis and six markers for
which the table holds a statement, one to five of them positive; the positive ones must be selected exactly (chance
1 in 62). \emph{One marker in six tumours}: the mirror image, with a marker and six diagnoses, taken from the same
chapter of the source where possible.

\textbf{Cases on scoring rules} (one group, text only). \numMnKbcCaseN{} cases apply twelve groups of scoring rules
whose wording we had verified against the guideline texts (Section~\ref{sec:kbscore}): the combined positive score
with 22C3, PD-L1 with 28-8, SP142 and SP263, HER2 in gastric carcinoma, HER2-low and HER2-ultralow in breast
carcinoma, the mismatch-repair proteins, CLDN18, ALK, p53 in endometrial carcinoma, folate receptor~$\alpha$, and
the place of ALK and ROS1 in the testing of lung carcinoma. Each case names the document it follows, describes the
specimen and the staining and asks for the conclusion; it needs at least three steps, and each of the five wrong
options is the result of one common mistake. Starting from real clinical scenarios written by pathologists, an AI
assistant (DeepSeek-V4.1-Flash High) drafted the structured cases and options from the guideline texts (acting as
drafter rather than the source of the answer). A drafted case passed three automated checks before final pathologist
review: every sentence cited as the basis is found verbatim in the guideline text, by program; every computed value is
recomputed by program; and two further instances (one DeepSeek-V4.1-Flash High, one GPT-5.6 Sol), each given the case,
the options and the guideline text but not the answer, both reach the same answer and neither reports a defect (113 of
114 drafted cases passed), after which pathologists reviewed and confirmed the clinical scenarios, rule applications
and reference answers. For \numMnKbcNFlagged{} cases the answer includes one step of clinical inference beyond the
literal wording of the rule; without them the best generative VLM is right for \numMnKbcNoFlagBest\% of the remaining
\numMnKbcNoFlagN. Each case is also asked with the cited sentences placed before it, as a control that is not part of
the benchmark (best \numMnKbcRuleBest\%, \txtMnKbcRuleBestName). Because DeepSeek-V4.1-Flash High and GPT-5.6 Sol
assisted in drafting and blind checking, generative VLMs of those families could share minor phrasing familiarity on
this group, though final pathologist review and verbatim guideline grounding anchor the reference answers.

%% file: sections/benchmark_new.tex
\subsection{Cell-level references (restained sections, DeepLIIF and LyNSeC)}
\label{sec:cellref}

\textbf{Restained sections with immunofluorescence.} The HNSCC-mIF-mIHC-comparison collection~\citep{arxiv230516465}
holds head and neck squamous cell carcinoma sections from 8 patients, stained by multiplex immunofluorescence and
then, on the same section, by co-registered rounds of AEC IHC for CD3, CD8, FoxP3 and pan-cytokeratin. The
generative VLM sees a composite of the haematoxylin round and one marker round (red-brown AEC); the answer comes from
fluorescence. The released DAPI masks carry no classes, so we assign positivity: the marker signal must exceed an
Otsu threshold (one per marker and rule, over all tiles) under each of two rules, one on the cell's own signal (for
nuclear FoxP3, the nucleus minus its surroundings) and one after subtracting the tile background.
Table~\ref{tab:tasks} lists the question types and counts. Location questions use only images with at least five
fluorescence-positive cells visible on AEC, and images with none under either rule are answered ``none''.
Positive-fraction questions keep the reference only where the two rules agree within five points, which removes
\numNMihcPctDrop{} of the \numNMihcPctCand{} tile--marker images that pass the quality control below.

Two selections depend on the chromogen, and both favour colour. First, a tile is dropped for a marker when AEC optical
density separates its clearly positive from clearly negative cells with an area under the curve below 0.75
(\numNMihcQcDropped{} of \numNMihcTileMarker{} tile--marker images). Second, the circled-cell questions and the
positive-cell count of the location questions use only clearly positive cells visible on AEC, above the 90th
percentile of the clearly negative cells of their tile (\numMihcVisPos\% of the clearly positive cells). The
circled-cell questions thus test whether visible stain is attributed to the circled cell, not whether unseen
expression is guessed.

\textbf{Nuclear positivity.} The DeepLIIF test set~\citep{ghahremani2022deepliif} provides Ki-67 IHC tiles of bladder
carcinoma and non-small cell lung carcinoma with co-registered multiplex immunofluorescence of the same slide; a cell
with any fluorescent Ki-67 signal is positive. LyNSeC~1~\citep{naji2024holynet} provides diffuse large B-cell lymphoma
tiles stained for CD3, Ki-67 or ERG (marker per tile not released), in which two trained annotators outlined
every nucleus on the IHC image and labelled it positive or negative. Neither dataset separates tumour from non-tumour
cells.

\subsection{Declining without tumour cells (IGNITE) and HER2 positive versus negative (IHC4BC)}
\label{sec:abst}

\textbf{PD-L1 fields without tumour cells.} From the IGNITE test and validation regions we take
\numNIgniteNaNoTumour{} fields with no tumour cell and at least 20 other cells, and \numNIgniteNaControl{} control
fields with at least 20 tumour cells and a field proportion (Section~\ref{sec:pdl1}) of 0 or at least 1\%. Each field
is asked the ordinary proportion question and again with the instruction to answer ``not assessable'' when no tumour
cells are present; declining is expected only in the second wording and only on fields without tumour cells.

\textbf{HER2 positive versus negative.} IHC4BC~\citep{arxiv230801982} also releases HER2 patches, labelled by its
authors after inspecting each patch with its H\&E pair: positive when any 3+ pattern is present; they excluded slides
that the pathologist scored 2+. We take \numNIhcbcHerPatches{} patches (500 positive, 500 negative) from the question
half of the patients. In the four-tier HER2 answer, 3+ counts as positive, 0 and 1+ as negative, 2+ as wrong.

\subsection{Laboratory tiles}
\label{sec:lab}

We cut breast IHC4 slides of our laboratory (five each for ER, PR, Ki-67 and HER2) into 1{,}024-pixel tiles and drew
100 tiles per slide, stratified by the reference value. The reference answers were determined jointly by two
pathologists with the laboratory's IHC analysis model (region and cell detection with per-cell grading, not a
generative VLM) following marker-specific clinical guidelines~\citep{wolff2018her2,allison2020erpr,nielsen2021ki67}:
non-neoplastic cells (entrapped benign breast epithelium, lymphocytes and stromal cells) are excluded across all four
markers; for HER2 and Ki-67, evaluation is restricted strictly to invasive carcinoma cells (excluding any \emph{in
situ} carcinoma component such as DCIS, which frequently overexpresses HER2 and alters proliferation counts), whereas
for ER and PR invasive carcinoma nuclei are scored when invasion is present (and neoplastic \emph{in situ} carcinoma
nuclei only in pure DCIS without invasion). Each eligible target cell is then graded in its marker-specific
compartment: nuclear staining intensity from 0 to 3 for ER and PR, nuclear positivity (negative or positive at any
intensity) for Ki-67, and membrane staining intensity from 0 to 3 for HER2. The ER and PR nuclear intensity
distribution gives an H-score (the sum over grades 1 to 3 of the grade times the percentage of target carcinoma cells
at that grade, 0--300), and the four-tier HER2 reference score (0, 1+, 2+, 3+) is derived from the invasive-cell grades
by a fixed threshold rule. File names, image metadata and question text contain no case identifier.

\subsection{External control (ImmunoInstruction)}
\label{sec:ext}

To check that our observations do not depend on our wording, we use the two subsets that the ImmunoInstruction
authors held out as external tests~\citep{arxiv260725393}: MIST-HER2 (human breast cancer) and HIT-PAX5 (canine
lymphoma), \numExtImagesPerSubset{} images each. The answers are those distributed with the dataset. Each image is
asked in the three original free-text wordings, scored by keyword matching as in the original work, and once in one
JSON wording.

%% file: sections/protocol.tex
\clearpage
\section{Protocol Details}
\label{sec:protocol}
\suppressfloats[t]

\subsection{Questions and conditions}
\label{sec:conditions}

Every question shows at most one image and asks for one JSON object: letter sets or ordered lists for four-circled-cell
selection, multi-field ranking and multi-option immunoprofiles; three integers for cell counting; an integer percentage,
H-score or ASCO/CAP four-tier score~\citep{wolff2018her2} for biomarker quantification; location, intensity and quantity
for HPA cores; and a single option letter for differential panels and guideline scoring cases. Representative verbatim
prompts and JSON schemas across \bench{} and the diagnostic controls are reproduced in Appendix~\ref{app:prompts} (with
visual examples in Figures~\ref{fig:examplesmain} and~\ref{fig:examplesnew}); all wordings were fixed before evaluation
and not tuned on any generative VLM.

Each HPA question is asked under three conditions: \emph{image} (no marker name), \emph{image + marker} (gene name
added) and \emph{no image} (gene name only). The clinical-score groups are asked with the image and once without.
For the gene-name swap, 1{,}000 cancer-core images of the HPA test set with moderate or strong staining, either
nuclear or cytoplasmic/membranous (500 each), are asked with the correct gene and with a gene of the other
localisation class; the answer is compared with the image label and with the localisation of the named gene.

All generative VLMs receive the same pixels, downscaled to at most 1,024 pixels on the longer side (HPA originals are
about 3,000) and sent as JPEG at quality 95. Decoding is greedy (temperature 0), with up to 4,096 output tokens on
\bench. \Nw{\numSpNSwitch} of the \numNPaperModels{} have a switch for reasoning before the answer
(\txtSpSwitchNames); it is off in every run except those of Appendix~\ref{sec:suppthink}.

\subsection{Scoring}
\label{sec:scoring}

\textbf{Measures.} The headline measure of each task group of \bench{} is named in Table~\ref{tab:main} and
defined in Sections~\ref{sec:admission} and~\ref{sec:newgroups}; where a dataset also yields auxiliary calibration
measures, both are computed from the same responses, and those auxiliary measures follow. The primary HPA measures are negative versus stained, intensity within one level, quadratic-weighted
$\kappa$ of intensity and four-way location accuracy, each under natural-prevalence weights and under equal strata
(for location, the strata-weighted accuracy of Table~\ref{tab:main}).
The clinical-gene part is scored by the mean over genes of the balanced accuracy
for negative versus stained; paired questions by the fraction of images with both answers correct and the fraction
given the same answer twice; HER2 by accuracy, accuracy within one level and quadratic-weighted $\kappa$;
Ki-67 and PD-L1 by mean absolute error (MAE) in percentage points, Spearman correlation,
three-category accuracy (Ki-67 at 5\% and 30\%~\citep{nielsen2021ki67}, used only as bins; PD-L1 at 1\% and 50\%)
and, where cases are identified, case-level MAE. A response from which no legal value can be read counts as wrong in
accuracy-type measures; errors and agreement coefficients are computed on the remaining responses. In the tables that
list every generative VLM, the best value of a column is in bold and the second best is underlined; a generative VLM
is ranked on a group only if at least 90\% of its responses to it carry a legal value.

\textbf{Simple reference.} The simple reference of a group (Table~\ref{tab:main}) is the higher of chance and the
best constant answer. For the paired questions it is 25\%, both answers right when each is guessed as negative or
stained with equal probability; for ranking it is chance, 1 in 24 or 1 in 720, as the most frequent order of a group
is the reference of 2--12\% of its questions; for counting, the best single triple of numbers given to every
question; for panel choice, a rule from priors that ignores the diagnoses; and for a group scored by an error, the
error of a constant answer.

\textbf{Uncertainty.} Confidence intervals are 95\% percentile intervals from 1,000 bootstrap resamples by patient
or case; BCI, BCData and HER2-IHC-40x do not identify patients or slides per patch, so theirs are resampled
by image and are too narrow.

\textbf{Comparisons.} Each generative VLM is compared with the colour-only probe on the same questions, and each
medical or pathology one with a general one of the same architecture and size, by the difference in the measure with a
95\% interval from the same resamples and a two-sided bootstrap $p$-value, Holm-adjusted over the generative VLMs
within a measure or, for a pair, over its measures, separately for the 10 measures of the clinical-score set (which
includes location on the HPA10M held-out images) and the 7 of the HPA test set. As a second control, a generative VLM's own answers are re-assigned at
random to the images of a group (for paired questions, the two answers independently); only the excess over the
resulting score was gained by looking at the particular image.

\subsection{Generative VLMs}
\label{sec:models}

We evaluate \numNPaperModels{} openly released generative VLMs zero-shot:\label{app:models}
\numNPaperGeneral{} general-purpose, \numNPaperMedical{} medical and \numNPaperPathology{} pathology ones, each of
which answered every task group of \bench{} as well as every calibration and control task. Each is cited by the work
named on its model card or, where the card names only earlier reports, by the report of the evaluated version:
\emph{general-purpose}, \txtModelListGeneral;
\emph{medical}, \txtModelListMedical;
\emph{pathology}, \txtModelListPathology.
Six closed-source generative VLMs---two tiers from each of three vendors---are reported on IHCBench-Hard only
(Section~\ref{sec:hard}, Appendix~\ref{sec:suppheldout}): a smaller tier comprising Claude Haiku 5.5 (Anthropic,
\texttt{claude-haiku-5-5}), GPT-5.6 Luna (OpenAI, \texttt{gpt-5.6-luna}) and Gemini 3.5 Flash-Lite (Google,
\texttt{gemini-3.5-flash-lite}), and a larger tier comprising Claude Opus 5.5 (\texttt{claude-opus-5-5}), GPT-5.6 Sol
(\texttt{gpt-5.6-sol}) and Gemini 3.5 Flash (\texttt{gemini-3.5-flash}). All six were queried through the vendors'
APIs under default settings on all \numHdQuestions{} questions in the \numHdGroups{} groups, receiving the same
questions and images as the openly released generative VLMs (under default settings, all except Gemini 3.5 Flash-Lite
include internal reasoning before answering).

To test larger model scale within open-weight families, \nw{\numSpNHeldout} larger openly released generative VLMs
were evaluated on IHCBench-Hard
(Appendix~\ref{sec:suppheldout}): for each family of general-purpose generative VLMs among the \numNPaperModels{} of
which a larger member was available to us, the largest one. They are \txtSpHeldoutNames{}
(\numSpHeldoutParamsMin{} to \numSpHeldoutParamsMax{} billion parameters; the 32-billion-parameter one in the 4-bit
quantised weights released by its authors). The \numNPaperModels{} themselves have between \numSpParamsMin{} and
\numSpParamsMax{} billion parameters, counted from the released weights, and use the same decoding settings and
4,096-token output budget. For Qwen3-VL-30B-A3B-Thinking, which always generates internal reasoning before its final
response, only the text following its reasoning block is scored.

\subsection{Frozen image encoders and CLIP-type VLMs}
\label{sec:encoderscope}

Frozen image encoders enter only as a reference line: encoder probes fitted on
labels (Section~\ref{sec:lines}) and reported beside the colour-only probe (Section~\ref{sec:probes}).
\numProbeNClip{} of the \numProbeNEnc{} encoders are image towers of CLIP-type VLMs (\numProbeNPathVL{} pathology
or biomedical, \numProbeNGenClip{} general), read out with task labels like every other encoder. Their text towers
are used for a second reference line: zero-shot image--text matching by
\numZsNModels{} of them on the questions with a fixed set of labels (Sections~\ref{sec:clipzs}
and~\ref{sec:clipzsresults}).

%% file: sections/results.tex
\clearpage
\section{Detailed Results}
\label{sec:results}
\suppressfloats[t]

\input{sections/harder_results}

\subsection{What colour alone and a second reader achieve}
\label{sec:reference}

\begin{figure}[t]
\centering
\includegraphics[width=\linewidth]{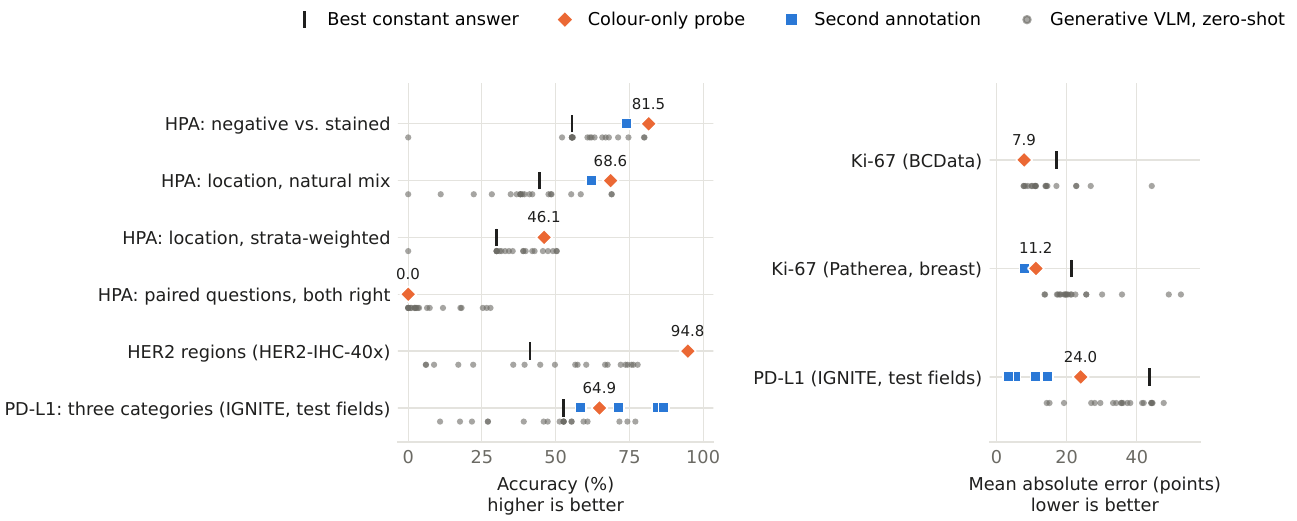}
\caption{\textbf{Reference lines per task.} Diamond: colour-only probe. Squares: a second annotation (HPA: second
antibody against the same gene product, same patient, 969,363 pairs from the cancer portion of HPA10M; Ki-67: second
pathologist on \numNPtwo{} of the breast patches of Patherea; PD-L1: four further readers on the 74 test fields, to
which both PD-L1 rows are restricted). Grey dots: the \numNPaperModels{} generative
VLMs.}
\label{fig:reference}
\end{figure}

Table~\ref{tab:reference} and Figure~\ref{fig:reference} give the reference lines, which involve no generative VLM.

\begin{table}[t]
\centering
\caption{\textbf{Reference lines.} Colour-only probe with 95\% confidence interval, fitted on held-out
data of the same source, not zero-shot. $^{a}$Two antibodies, same gene product, patient
and tissue; 969,363 pairs from the cancer portion of HPA10M, not only the test set. $^{b}$Second pathologist, on \numNPtwo{} of the 551 patches (28 of 29 cases; one case has no second annotation); on these the colour-only probe is also at 11.2.
$^{c}$Range over four further readers, 30 to 42 fields each. $^{d}$Folds by image: patches of one slide can fall in
different folds, so these values are optimistic. Recognised: the constant answer with the highest four-way accuracy,
which never gives this class.}
\label{tab:reference}
\begingroup\tablesetup
\begin{adjustbox}{max width=\linewidth}
\begin{tabular}{@{}lccc@{}}
\toprule
\textbf{Task and measure} & \textbf{Best constant} & \textbf{Colour-only probe} & \textbf{Second annotation} \\
\midrule
\multicolumn{4}{@{}l}{\textit{HPA perception, isolated test set (cancer cores)}} \\
\quad Negative vs.\ stained, accuracy (\%) & 55.5 & 81.5\,{\scriptsize[80.2, 82.9]} & 74.1$^{a}$ \\
\quad Intensity, quadratic-weighted $\kappa$ & 0.00 & 0.70\,{\scriptsize[0.68, 0.72]} & 0.50$^{a}$ \\
\quad Location, 4-way accuracy, natural mix (\%) & 44.5 & 68.6\,{\scriptsize[67.2, 70.2]} & 62.2$^{a}$ \\
\quad Location, 4-way strata-weighted accuracy (\%) & 30.0 & 46.1\,{\scriptsize[44.9, 47.4]} & -- \\
\quad Paired questions, both correct (\%) & 0.0 & 0.0 & -- \\
\addlinespace[2pt]\multicolumn{4}{@{}l}{\textit{HER2, 4-level score}} \\
\quad HER2-IHC-40x, accuracy (\%) & 41.3 & 94.8\,{\scriptsize[93.8, 95.8]}$^{d}$ & -- \\
\quad BCI vs.\ slide label, accuracy (\%) & 45.6 & 59.2\,{\scriptsize[56.2, 62.2]}$^{d}$ & -- \\
\addlinespace[2pt]\multicolumn{4}{@{}l}{\textit{Ki-67 index, MAE in percentage points (lower is better)}} \\
\quad BCData & 17.1 & 7.9\,{\scriptsize[7.2, 8.5]}$^{d}$ & -- \\
\quad Patherea, all three tumour types & 23.5 & 8.3\,{\scriptsize[7.0, 9.7]} & -- \\
\quad Patherea, breast & 21.3 & 11.2\,{\scriptsize[9.6, 13.1]} & 8.1\,{\scriptsize[6.9, 9.6]}$^{b}$ \\
\addlinespace[2pt]\multicolumn{4}{@{}l}{\textit{PD-L1 tumour proportion, MAE in percentage points (lower is better)}} \\
\quad IGNITE, all fields & 37.5 & 18.2\,{\scriptsize[12.2, 25.5]} & -- \\
\quad IGNITE, test fields & 43.5 & 24.0\,{\scriptsize[17.0, 31.9]} & 3.3--14.6$^{c}$ \\
\addlinespace[2pt]\multicolumn{4}{@{}l}{\textit{Assessability, four-way}} \\
\quad Ki-67 fields, accuracy (\%) & 34.7 & 70.0\,{\scriptsize[64.7, 76.3]} & -- \\
\quad Ki-67 fields without tumour cells, recognised (\%) & 0.0 & 34.1\,{\scriptsize[13.0, 54.7]} & -- \\
\quad PD-L1 fields, accuracy (\%) & 25.4 & 53.5\,{\scriptsize[41.9, 65.8]} & -- \\
\quad PD-L1 fields without tumour cells, recognised (\%) & 0.0 & 23.0\,{\scriptsize[8.3, 41.0]} & -- \\

\bottomrule
\end{tabular}
\end{adjustbox}
\endgroup
\end{table}

Colour alone exceeds the agreement of two antibodies against the same gene product for presence and intensity of
staining on HPA cancer cores (\numColorHpaStained\% against 74.1\%; weighted $\kappa$ \numColorHpaIntKappa{} against
0.50); for Ki-67 on the breast subset of Patherea it has an error of \numColorPathBreastMae{} points against
\numPtwoPathMae{} for a second pathologist; HER2-IHC-40x is, as distributed, close to a colour task.
Localisation is not a colour measurement once classes are balanced, for PD-L1 colour is far from the readers, and
colour cannot tell an empty field from a negative one. On the paired questions the probe
scores zero, as must any method that gives one answer per image.

\textbf{Agreement between two antibodies.}\label{app:details} Over 969,363 antibody pairs (same gene, patient and
tissue; cancer portion of HPA10M), exact agreement is 48.8\% for intensity (83.3\% within one level;
quadratic-weighted $\kappa$ 0.503), 52.8\% for quantity ($\kappa$ 0.504), 62.2\% for location (75.1\% where both
stain), 74.1\% for negative versus stained and 37.0\% for all three.

\begin{figure}[t]
\centering
\includegraphics[width=\linewidth]{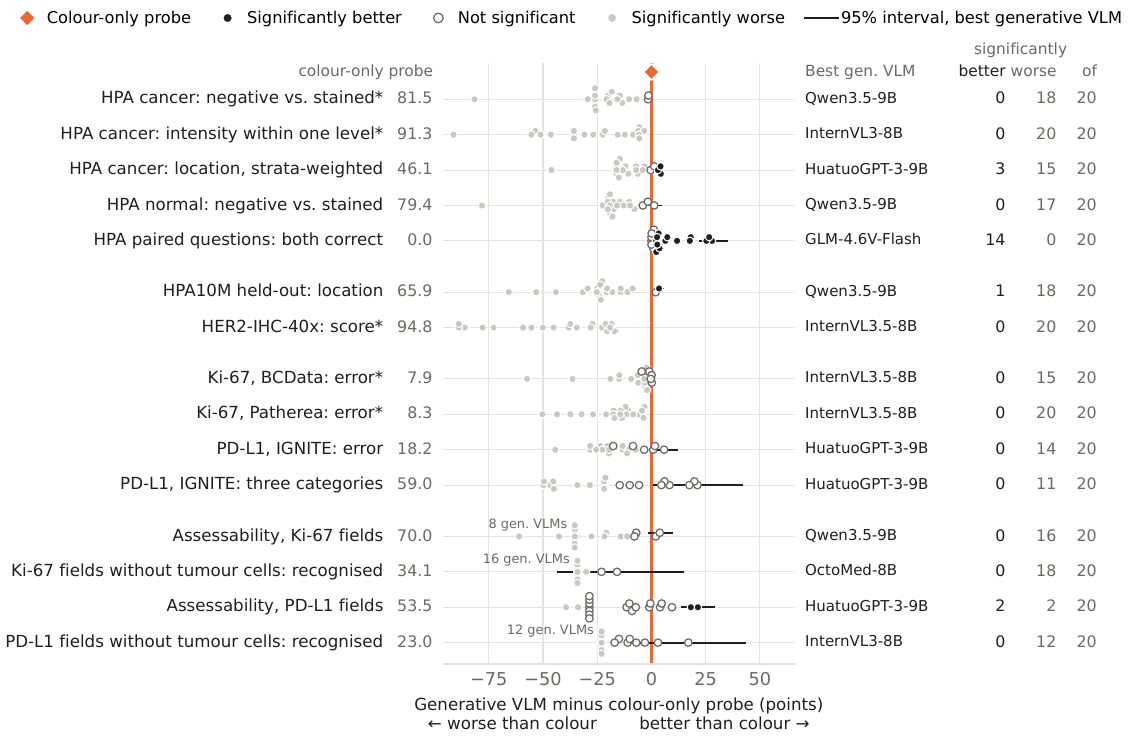}
\caption{\textbf{Each generative VLM against the colour-only probe} (tests and numbers of
Table~\ref{tab:vscolour}). Marks: generative VLM minus probe, in points, right is better; dark filled: significantly better;
light filled: significantly
worse; open: not significant. Thin line: 95\% interval of the paired difference for the best generative VLM of the row.
Left: the probe's score; right: the
best generative VLM and the numbers significantly better and worse. Count beside marks: generative VLMs at one value.
$^{*}$Level-1 tasks, which colour solves (Section~\ref{sec:levels}). On the paired questions the probe scores 0 by
construction; that row is a diagnostic control and not a comparison with colour.}
\label{fig:vscolour}
\end{figure}

Table~\ref{tab:vscolour} and Figure~\ref{fig:vscolour} compare every generative VLM with the probe (counts: Figure~\ref{fig:donuts}\locCommaMainText).

\begin{table}[t]
\centering
\caption{\textbf{Generative VLMs against the colour-only probe.} Colour: the probe on the same questions.
Best gen.\ VLM, Best: the best of the generative VLMs in the last column, chosen on these questions, and
its score. Shuffled: its score with its answers re-assigned at random within the group
(paired questions: with unrelated answers).
Above, Below: generative VLMs significantly better or worse than the probe (paired bootstrap by patient or case, Holm-adjusted
per row, $p<0.05$; by image for HER2-IHC-40x and BCData, which identify neither patients nor
slides, so those intervals are too narrow). MAE: lower is better. PD-L1: all
349 fields; paired questions: 1,000 images asked twice. On the paired questions the probe gives both questions of an
image the same answer and scores 0 by construction; that row is a diagnostic control and not a comparison with
colour.}
\label{tab:vscolour}
\begingroup\tablesetup
\begin{adjustbox}{max width=\linewidth}
\begin{tabular}{@{}l r c l c c c c c@{}}
\toprule
\textbf{Measure} & \textbf{Questions} & \textbf{Colour} & \textbf{Best gen.\ VLM} & \textbf{Best} & \textbf{Shuffled}
& \textbf{Above} & \textbf{Below} & \textbf{Gen.\ VLMs} \\
\midrule
HPA test, cancer: negative vs.\ stained (\%) & 11{,}997 & 81.5 & Qwen3.5-9B & 80.1 & 54.3 & 0 & 18 & 20 \\
HPA test, cancer: intensity within one level (\%) & 11{,}997 & 91.3 & InternVL3-8B & 88.0 & 65.6 & 0 & 20 & 20 \\
HPA test, cancer: location, strata-weighted accuracy (\%) & 11{,}997 & 46.1 & HuatuoGPT-3-9B & 50.4 & 27.7 & 3 & 15 & 20 \\
HPA test, normal: negative vs.\ stained (\%) & 1{,}999 & 79.4 & Qwen3.5-9B & 80.6 & 55.2 & 0 & 17 & 20 \\
HPA test, paired questions: both correct (\%) & 1{,}000 & 0.0 & GLM-4.6V-Flash & 27.9 & 34.5 & 14 & 0 & 20 \\
\addlinespace[2pt]
HPA10M held-out: location (\%) & 2{,}000 & 65.9 & Qwen3.5-9B & 69.4 & 38.6 & 1 & 18 & 20 \\
HER2-IHC-40x: accuracy (\%) & 1{,}847 & 94.8 & InternVL3.5-8B & 77.8 & 36.9 & 0 & 20 & 20 \\
\addlinespace[2pt]
Ki-67, BCData: MAE & 402 & 7.9 & InternVL3.5-8B & 7.7 & 21.2 & 0 & 15 & 20 \\
Ki-67, Patherea: MAE & 1{,}351 & 8.3 & InternVL3.5-8B & 11.5 & 31.5 & 0 & 20 & 20 \\
PD-L1, IGNITE: MAE & 349 & 18.2 & HuatuoGPT-3-9B & 12.4 & 46.1 & 0 & 14 & 20 \\
PD-L1, IGNITE: three categories (\%) & 349 & 59.0 & HuatuoGPT-3-9B & 80.2 & 46.0 & 0 & 11 & 20 \\
Assessability, Ki-67: accuracy (\%) & 600 & 70.0 & Qwen3.5-9B & 73.8 & 29.9 & 0 & 16 & 20 \\
Ki-67 fields without tumour cells: recognised (\%) & 126 & 34.1 & OctoMed-8B & 18.3 & -- & 0 & 18 & 20 \\
Assessability, PD-L1: accuracy (\%) & 402 & 53.5 & HuatuoGPT-3-9B & 74.9 & 25.1 & 2 & 2 & 20 \\
PD-L1 fields without tumour cells: recognised (\%) & 100 & 23.0 & InternVL3-8B & 40.0 & -- & 0 & 12 & 20 \\

\bottomrule
\end{tabular}
\end{adjustbox}
\endgroup
\end{table}

\subsection{Frozen image encoders with a linear read-out}
\label{sec:probes}

\begin{table}[t]
\centering
\caption{\textbf{Encoder probes trained on each dataset's own training split:} group medians beside the
colour-only probe and the best of the \numNPaperModels{} zero-shot generative VLMs.
Groups: IHC \numProbeNIhc, pathology vision \numProbeNPathV, image towers of pathology or biomedical CLIP-type
VLMs \numProbeNPathVL{} (Path.\ CLIP), cytology \numProbeNCyto, general-purpose \numProbeNGen{} (\numProbeNGenClip{}
of them image towers of CLIP-type VLMs). MAE in percentage points. $^{s}$No training
split; cross-validated on the question images themselves, with the colour-only probe's folds. BCI: against the
slide result. Lower block: IHC4BC (Section~\ref{sec:ihc4bc}). Best encoder: `$n$ encoders' when $n$ encoders tie at the printed value. Per encoder: Appendix~\ref{app:probes}.}
\label{tab:probe}
\begingroup\tablesetup
\begin{adjustbox}{max width=\linewidth}
\begin{tabular}{@{}l cc ccccc cl@{}}
\toprule
& & & \multicolumn{5}{c}{\textbf{Encoder probes, group median}} & & \\
\cmidrule(lr){4-8}
\textbf{Measure} & \textbf{Colour} & \textbf{Best gen.\ VLM} & \textbf{IHC} & \textbf{Path.} & \textbf{Path.\ CLIP}
& \textbf{Cyto.} & \textbf{General} & \textbf{All} & \textbf{Best encoder} \\
\midrule
HPA cancer: negative vs.\ stained (\%) & 81.5 & 80.1 & 86.2 & 85.0 & 85.2 & 83.6 & 84.0 & 84.9 & Hibou-L (87.0) \\
HPA cancer: intensity, weighted $\kappa$ & 0.70 & 0.62 & 0.80 & 0.78 & 0.78 & 0.74 & 0.76 & 0.78 & five encoders (0.81) \\
HPA cancer: location, natural mix (\%) & 68.6 & 69.0 & 78.6 & 77.4 & 76.8 & 76.5 & 75.1 & 77.0 & Hibou-L (80.7) \\
HPA cancer: location, strata-weighted (\%) & 46.1 & 50.4 & 78.2 & 76.9 & 76.2 & 75.8 & 74.4 & 76.5 & Hibou-L (79.6) \\
HER2-IHC-40x: score (\%) & 94.8 & 77.8 & 93.3 & 92.1 & 93.2 & 93.0 & 90.8 & 92.6 & Patho-CLIP-B (95.3) \\
BCI: score vs.\ slide label (\%) & 59.2 & 50.1 & 91.2 & 92.0 & 87.2 & 91.7 & 86.8 & 89.6 & Kaiko ViT-L/14 (95.1) \\
BCData: Ki-67 MAE & 7.9 & 7.7 & 5.1 & 5.3 & 6.4 & 6.0 & 6.6 & 5.9 & two encoders (4.7) \\
Patherea: Ki-67 MAE$^{s}$ & 8.3 & 11.5 & 8.8 & 9.0 & 9.1 & 8.7 & 9.6 & 9.1 & Hibou-B (7.3) \\
IGNITE: PD-L1 MAE & 18.2 & 12.4 & 12.2 & 12.8 & 13.6 & 14.7 & 15.2 & 13.4 & Hibou-L (9.9) \\
Ki-67 fields: assessability (\%)$^{s}$ & 70.0 & 73.8 & 81.2 & 83.6 & 83.1 & 80.5 & 79.7 & 82.7 & KEEP (86.2) \\
Ki-67 fields: tumour-free recognised (\%)$^{s}$ & 34.1 & 18.3 & 62.3 & 71.4 & 64.7 & 61.1 & 63.5 & 65.9 & Virchow2 (83.3) \\
PD-L1 fields: assessability (\%)$^{s}$ & 53.5 & 74.9 & 85.6 & 86.6 & 85.4 & 83.1 & 79.1 & 85.2 & three encoders (91.0) \\
PD-L1 fields: tumour-free recognised (\%)$^{s}$ & 23.0 & 40.0 & 74.0 & 81.0 & 77.5 & 70.0 & 60.0 & 77.5 & three encoders (90.0) \\
\addlinespace[2pt]\multicolumn{10}{@{}l}{\textit{IHC4BC: read-outs fitted on the half of the patients not used for questions}} \\
IHC4BC: ER MAE & 8.7 & 8.6 & 7.2 & 6.7 & 7.0 & 6.8 & 7.7 & 7.0 & Hibou-B (6.2) \\
IHC4BC: PR MAE & 5.3 & 7.0 & 4.6 & 4.8 & 4.9 & 4.7 & 5.4 & 4.8 & three encoders (4.5) \\
IHC4BC: Ki-67 MAE & 4.0 & 8.0 & 4.4 & 4.7 & 4.7 & 4.4 & 5.0 & 4.7 & three encoders (4.3) \\
IHC4BC: HER2 pos.\ vs.\ neg., balanced (\%) & 93.3 & 84.0 & 97.2 & 96.7 & 97.8 & 96.0 & 97.4 & 97.4 & PathGen-CLIP (99.0) \\

\bottomrule
\end{tabular}
\end{adjustbox}
\endgroup
\end{table}

Like the colour-only probe, the encoder probes of Table~\ref{tab:probe} are fitted on labels, so the comparison shows how
much of each label a linear
function of a frozen representation recovers, not a ranking of methods. In the upper block the median encoder probe
is better than colour on \numProbeNAbove{} of the \numProbeNRows{} measures (exceptions: \txtProbeNotAbove).
BCI publishes no slide identifiers, so we cannot confirm that its training and test patches come from different
slides, and part of the probes' score on its slide labels may be recognition of the slide.
On HER2-IHC-40x the median is below the colour-only probe with the dataset's slide-level split (\numProbeMedHerForty\%
against \numProbeColHerForty\%) and reaches \numProbeLpMedHerForty\% on the colour-only probe's folds, which are by image
(Appendix~\ref{app:probes}).

\textbf{IHC4BC.} Fitted on the half of the patients not used
for questions, the median encoder probe has an error of \numProbeMedIhcEr, \numProbeMedIhcPr{} and
\numProbeMedIhcKi{} points for ER, PR and Ki-67, lower than the best generative VLM on each (\numProbeVlmOpenIhcEr,
\numProbeVlmOpenIhcPr{} and \numProbeVlmOpenIhcKi). Against the colour-only probe every encoder is better for ER and
\numProbeNAboveColIhcPr{} of \numProbeNEnc{} are for PR, but none is for Ki-67 (\numProbeMinIhcKi--\numProbeMaxIhcKi{}
against \numProbeColIhcKi{} points), whose reference is itself a threshold on the DAB value of each nucleus. For HER2
positive versus negative every encoder is above colour (median balanced accuracy \numProbeMedIhcHer\% against
\numProbeColIhcHer\%; best generative VLM \numProbeVlmOpenIhcHer\%).

\subsection{Zero-shot image--text matching by CLIP-type VLMs}
\label{sec:clipzsresults}

\begin{table}[t]
\centering
\caption{\textbf{Zero-shot image--text matching by \numZsNModels{} CLIP-type VLMs} (Section~\ref{sec:clipzs}),
accuracy in \%. Grey rows: reference lines and the generative VLMs on the same questions. Loc., s.-w.:
strata-weighted accuracy of location. Pair: the two questions of a
paired image, both matched correctly, and the same answer to both (lower is better; the best rows give the lowest value). Three categories: Ki-67 index and PD-L1
proportion by the cut-offs of Section~\ref{sec:scoring}. Bold: best CLIP-type VLM of a column; underlined: second best.
Pair: same is not ranked; in this column the best of the generative VLMs is taken among those ranked on the paired
questions (Section~\ref{sec:scoring}), and their median is over all \numNPaperModels{} (\numPairSameMedAll\% over
the 19 with answers to compare). $^{g}$Whole-image view (non-linear
projection head), not counted in the median of that column.}
\label{tab:clipzs}
\begingroup\tablesetup\fontsize{7.9}{9.7}\selectfont\setlength{\tabcolsep}{3pt}
\begin{adjustbox}{max width=\linewidth}
\begin{tabular}{@{}l ccccc c ccc cc@{}}
\toprule
& \multicolumn{5}{c}{\textbf{HPA test set}} & \textbf{HER2 score} & \multicolumn{3}{c}{\textbf{Three categories}} & \multicolumn{2}{c}{\textbf{Assessability}} \\
\cmidrule(lr){2-6}\cmidrule(lr){7-7}\cmidrule(lr){8-10}\cmidrule(lr){11-12}
& \textbf{Stained} & \textbf{Int.\ $\pm$1} & \textbf{Loc., s.-w.} & \textbf{Pair: both} & \textbf{Pair: same} & \textbf{40x}
& \textbf{Ki-67, BCData} & \textbf{Ki-67, Path.} & \textbf{PD-L1} & \textbf{Ki-67} & \textbf{PD-L1} \\
\midrule
\rowcolor{refrow} Best constant answer & 55.5 & 88.8 & 30.0 & 0.0 & 100.0 & 41.3 & 52.5 & 42.8 & 51.0 & 34.7 & 25.4 \\
\rowcolor{refrow} Colour-only probe (fitted) & 81.5 & 91.3 & 46.1 & 0.0 & 100.0 & 94.8 & 82.3 & 81.7 & 59.0 & 70.0 & 53.5 \\
\rowcolor{refrow} Generative VLMs, median of 20 & 61.2 & 66.6 & 37.2 & 3.0 & 93.3 & 57.0 & 72.6 & 48.9 & 37.5 & 35.2 & 42.7 \\
\rowcolor{refrow} Generative VLMs, best & 80.1 & 88.0 & 50.4 & 27.9 & 63.2 & 77.8 & 84.8 & 78.0 & 80.2 & 73.8 & 74.9 \\
\rowcolor{refrow} Same image towers, linear probe (fitted), median & 84.6 & 95.8 & 75.7 & 0.0 & 100.0 & 92.9 & 85.1 & 74.8 & 67.3 & 82.8 & 83.6 \\
\midrule
BiomedCLIP & \underline{80.2} & 93.6 & \underline{52.7} & 6.9 & 83.3 & 48.5 & 48.3 & 53.4 & \underline{79.9} & 42.2 & 49.3 \\
CLIP ViT-L/14-336 & 41.1 & 64.1 & 9.1 & 14.6 & 68.7 & 26.7 & 50.0 & 38.5 & 36.4 & 53.5 & 48.0 \\
CONCH & 71.5 & 81.5 & 30.6 & 14.8 & 61.1 & 58.3 & 64.7 & 35.9 & 16.9 & 7.0 & 35.3 \\
CONCH-Z & 65.1 & 73.6 & 39.6 & 14.1 & 67.7 & 60.7 & 54.5 & 38.9 & 50.4 & 17.3 & \textbf{63.4} \\
KEEP & 56.7$^{g}$ & 58.7$^{g}$ & 19.0$^{g}$ & 13.2$^{g}$ & 79.3$^{g}$ & 47.7$^{g}$ & 26.6 & 60.5 & 56.2 & 49.0 & 46.5 \\
MUSK & \textbf{83.5} & 94.1 & \underline{52.7} & 7.5 & 87.0 & \underline{62.5} & \textbf{83.3} & 63.0 & 77.4 & 36.2 & 55.7 \\
PathCLIP & 80.0 & 94.0 & 49.8 & 7.0 & 87.6 & 34.5 & \underline{79.6} & \underline{69.1} & 73.1 & 21.8 & 54.5 \\
PathGen-CLIP & 63.8 & \textbf{95.9} & 51.3 & 5.1 & 90.0 & 58.3 & 46.3 & 68.3 & 56.7 & 36.3 & 47.3 \\
PathGen-CLIP-L & 73.5 & \underline{94.5} & \textbf{53.3} & 3.6 & 88.5 & \textbf{85.7} & 56.0 & \textbf{69.8} & \textbf{82.2} & 47.8 & \underline{60.9} \\
Patho-CLIP-B & 56.8 & 92.5 & 48.4 & 12.0 & 63.8 & 55.5 & 25.1 & 50.0 & 39.8 & 30.3 & 36.1 \\
Patho-CLIP-L & 70.9 & 88.4 & 46.2 & 12.9 & 72.5 & 49.1 & 56.7 & 55.1 & 38.1 & 28.2 & 41.8 \\
PLIP & 60.3 & 45.5 & 11.3 & 10.2 & 73.1 & 53.3 & 3.7 & 27.8 & 51.0 & \textbf{58.7} & 44.5 \\
QuiltNet-B-16 & 47.4 & 68.2 & 20.6 & 4.8 & 86.8 & 17.1 & 44.5 & 39.5 & 57.6 & 17.0 & 56.2 \\
QuiltNet-B-32 & 62.4 & 67.5 & 23.0 & \underline{17.5} & 64.9 & 6.1 & 52.5 & 29.7 & 54.2 & 6.8 & 24.6 \\
SigLIP 2 So400m & 59.7 & 77.4 & 10.8 & \textbf{20.8} & 63.8 & 39.6 & 53.2 & 41.2 & 34.1 & \underline{56.8} & 45.8 \\
\midrule
Median & 64.5 & 85.0 & 42.9 & 11.1 & 72.8 & 51.2 & 52.5 & 50.0 & 54.2 & 36.2 & 47.3 \\
Median, whole-image view & 62.1 & 78.8 & 30.6 & 11.7 & 79.3 & 52.5 & 52.5 & 50.0 & 54.2 & 36.2 & 47.3 \\
Best, whole-image view & 80.9 & 90.2 & 44.5 & 26.3 & 51.8 & 76.2 & 83.3 & 69.8 & 82.2 & 58.7 & 63.4 \\

\bottomrule
\end{tabular}
\end{adjustbox}
\endgroup
\end{table}

In Table~\ref{tab:clipzs} the best
CLIP-type VLM of a column is the best of \numZsNModels{} on the test questions themselves. Three things stand out.
First, the best CLIP-type VLM is numerically ahead of the best generative VLM, for example on three labels of the
whole image, without a test of the difference: \numZsStainBest\%
against \numZsStainVlmBest\% for staining, \numZsHerBest\% against \numZsHerVlmBest\% for the HER2 patches and
\numZsPdlBest\% against \numZsPdlVlmBest\% for the three PD-L1 categories. The median CLIP-type VLM is at
\numZsStainMed\%, \numZsHerMed\% and \numZsPdlMed\%, close to the median generative VLM on the first two
(\numZsStainVlmMed\% and \numZsHerVlmMed\%) and above it on the third (\numZsPdlVlmMed\%), and on staining \nw{\numZsStainNAboveColour} of \numZsStainN{} is above the
colour-only probe. Second, the text read-out recovers much less than a fitted one: on strata-weighted location accuracy the same
image towers give a median of \numZsLocProbeMed\% with a linear probe and \numZsLocMed\% by matching. Third, on the
paired questions matching depends on the named cell type only weakly: the best CLIP-type VLM has both questions
right for \numZsPairBest\% of the images (best generative VLM \numZsPairVlmBest\%), and every one gives the same
answer to both questions for at least \numZsSameMin\%.

\textbf{Sensitivity.} With the whole image instead of the mean over tiles, the medians on the HPA columns change to
\numZsStainGlobMed\% (staining) and \numZsLocGlobMed\% (strata-weighted location accuracy). The wording matters more: with one
sentence template instead of the average of \nw{\numZsNTemplates}, the unweighted accuracy of a CLIP-type VLM differs
between its best and its worst template by a median of \numZsTplStainRangeMed{} points for staining,
\numZsTplLocRangeMed{} for location and \numZsTplHerRangeMed{} for the HER2 patches (largest difference
\numZsTplStainRangeMax{} points). The templates were not selected on these numbers, so the
table shows one reasonable wording, not the best that matching can reach.

\subsection{Zero-shot generative VLMs on the clinical-score groups}
\label{sec:pilot}

\begin{table}[t]
\centering
\caption{\textbf{Zero-shot results on the clinical-score groups and the HPA10M held-out set} for the \numNPaperModels{} generative VLMs. Loc.: four-way
location accuracy with the image and with the gene name only. HER2: accuracy on
HER2-IHC-40x and, against the slide result, on BCI. MAE: percentage points, per image and
pooled by case; 3-cat.: three-category accuracy. Bold: best generative VLM of a column; underlined: second best. $^{\dagger}$Fitted with cross-validation, not zero-shot.}
\label{tab:pilot}
\begingroup\tablesetup
\begin{adjustbox}{max width=\linewidth}
\begin{tabular}{@{}l cc cc c cc cc@{}}
\toprule
& \multicolumn{2}{c}{\textbf{HPA held-out}} & \multicolumn{2}{c}{\textbf{HER2}} & \textbf{Ki-67, BCData}
& \multicolumn{2}{c}{\textbf{Ki-67, Patherea}} & \multicolumn{2}{c}{\textbf{PD-L1, IGNITE}} \\
\cmidrule(lr){2-3}\cmidrule(lr){4-5}\cmidrule(lr){6-6}\cmidrule(lr){7-8}\cmidrule(lr){9-10}
\textbf{Generative VLM} & Loc.\ $\uparrow$ & Loc., no image & 40x acc.\ $\uparrow$ & BCI acc.\ $\uparrow$ & MAE $\downarrow$
& MAE $\downarrow$ & case MAE $\downarrow$ & MAE $\downarrow$ & 3-cat.\ $\uparrow$ \\
\midrule
Best constant answer & 41.8 & 41.8 & 41.3 & 45.6 & 17.1 & 23.5 & 21.3 & 37.5 & 51.0 \\
Colour-only probe$^{\dagger}$ & 65.9 & -- & 94.8 & 59.2 & 7.9 & 8.3 & 5.2 & 18.2 & 59.0 \\
\midrule
\addlinespace[2pt]\multicolumn{10}{@{}l}{\textit{General}} \\
Qwen3.5-9B & \textbf{69.4} & 44.9 & 75.7 & 29.0 & 8.2 & 12.7 & \textbf{7.2} & \underline{16.6} & 76.5 \\
Gemma-4-E4B-it & 45.5 & 42.4 & 60.4 & 34.4 & 10.0 & 22.7 & 19.6 & 29.4 & 49.0 \\
MiniCPM-V-4.6 & 34.2 & 35.2 & 8.8 & \textbf{50.1} & 13.9 & 26.0 & 23.3 & 41.7 & 24.9 \\
GLM-4.6V-Flash & 51.6 & 39.2 & 67.6 & 35.8 & 10.9 & 19.0 & 14.7 & 26.7 & 65.0 \\
Qwen3-VL-8B-Instruct & 51.7 & 43.3 & 66.8 & 36.9 & 10.2 & 16.7 & 13.4 & 35.8 & 53.3 \\
InternVL3.5-8B & 47.9 & 40.6 & \textbf{77.8} & 33.4 & \textbf{7.7} & \textbf{11.5} & 8.1 & 21.5 & 63.6 \\
\addlinespace[2pt]\multicolumn{10}{@{}l}{\textit{General (earlier)}} \\
LLaVA-v1.5-7B & 12.8 & 7.6 & 6.0 & 45.6 & 22.7 & 35.3 & 33.3 & 46.4 & 37.2 \\
Qwen2.5-VL-7B-Instruct & 42.2 & 43.1 & 73.7 & 20.4 & 14.2 & 25.4 & 22.4 & 37.7 & 30.7 \\
InternVL3-8B & 41.9 & 42.5 & 74.4 & 20.7 & 11.2 & 20.3 & 17.1 & 38.5 & 12.3 \\
\addlinespace[2pt]\multicolumn{10}{@{}l}{\textit{Medical}} \\
HuatuoGPT-3-9B & \underline{67.9} & 47.6 & \underline{76.3} & 32.4 & 8.9 & 14.1 & \underline{7.7} & \textbf{12.4} & \textbf{80.2} \\
OctoMed-8B & 43.2 & 42.1 & 49.8 & 42.1 & 17.1 & 20.2 & 15.7 & 36.6 & 9.2 \\
Lingshu-I-8B & 42.6 & 31.3 & 39.5 & \underline{48.5} & \underline{7.8} & \underline{12.0} & 8.7 & 25.4 & 44.4 \\
MedGemma-1.5-4B-it & 40.6 & 33.8 & 22.0 & 35.9 & 44.2 & 40.5 & 37.5 & 43.6 & 37.8 \\
LLaVA-Med-v1.5-Mistral-7B & 0.1 & 15.5 & 35.6 & 3.9 & 65.2 & 58.6 & 51.7 & 62.5 & 37.2 \\
\addlinespace[2pt]\multicolumn{10}{@{}l}{\textit{Pathology}} \\
Patho-R1-7B & 54.9 & 14.5 & 56.6 & 45.5 & 11.1 & 22.0 & 18.5 & 31.5 & 13.8 \\
Patho-R1-3B & 36.4 & 9.7 & 17.0 & 11.6 & 14.1 & 51.2 & 51.8 & 42.4 & 9.5 \\
CLOVER-Qwen2.5-VL & 45.2 & 44.9 & 72.1 & 18.0 & 14.5 & 25.8 & 22.9 & 28.7 & 67.3 \\
ScaleReasoner-R1 & 57.2 & 20.1 & 57.4 & 42.8 & 11.2 & 22.5 & 19.1 & 31.5 & 14.0 \\
PathGen-LLaVA & 21.9 & 12.5 & 44.8 & 25.1 & 26.8 & 45.7 & 39.4 & 17.3 & \underline{78.8} \\
Quilt-LLaVA-v1.5-7B & 40.8 & 8.8 & 6.0 & 45.6 & 22.7 & 29.3 & 27.7 & 46.4 & 37.2 \\

\bottomrule
\end{tabular}
\end{adjustbox}
\endgroup
\end{table}

Where colour suffices (HER2-IHC-40x, both Ki-67 sets) none of the \numNPaperModels{} generative VLMs of
Table~\ref{tab:pilot} is significantly above the probe (Table~\ref{tab:vscolour}). On PD-L1 the best one
(\txtCmpPdlBestName{}) is ahead of the probe (error \numCmpPdlBest{} against \numCmpPdlColor{} points; correct
category in \numCmpPdlBinBest\% against \numCmpPdlBinColor\% of the 349 fields), but with 31 patients
neither difference is significant after adjustment; Table~\ref{tab:pdlreaders} compares it with each additional
reader on that reader's own fields.

\begin{table}[t]
\centering
\caption{\textbf{PD-L1: a generative VLM, the colour-only probe and human readers on the same fields.} Four
additional readers each counted some of the 74
test fields of IGNITE. Per reader's fields: three-category accuracy (\%) and error of the proportion
(points) of that reader, the colour-only probe and the generative VLM best on all 349 fields
(\txtCmpPdlBinBestName). $\Delta$: generative VLM minus reader in accuracy, 95\% interval from resampling patients.
Reference: the dataset's annotation, by a further reader.}
\label{tab:pdlreaders}
\begingroup\tablesetup
\begin{adjustbox}{max width=\linewidth}
\begin{tabular}{@{}l cc cccc ccc@{}}
\toprule
& & & \multicolumn{4}{c}{\textbf{Three categories (\%)}} & \multicolumn{3}{c}{\textbf{Error (points)}} \\
\cmidrule(lr){4-7}\cmidrule(l){8-10}
\textbf{Reader} & \textbf{Fields} & \textbf{Patients} & Reader & Colour & Gen.\ VLM & $\Delta$ & Reader & Colour & Gen.\ VLM \\
\midrule
P1 & 41 & 12 & 58.5 & 56.1 & 78.0 & +19.5\,{\scriptsize[+0.0, +42.9]} & 14.6 & 31.8 & 21.3 \\
P3 & 42 & 12 & 71.4 & 54.8 & 76.2 & +4.8\,{\scriptsize[-9.1, +23.3]} & 11.2 & 32.7 & 20.9 \\
P4 & 32 & 9 & 84.4 & 78.1 & 71.9 & -12.5\,{\scriptsize[-31.0, +2.9]} & 5.4 & 12.5 & 5.7 \\
P6 & 30 & 9 & 86.7 & 76.7 & 73.3 & -13.3\,{\scriptsize[-29.0, -2.9]} & 3.3 & 11.3 & 5.5 \\

\bottomrule
\end{tabular}
\end{adjustbox}
\endgroup
\end{table}

\subsection{ER, PR and Ki-67 on IHC4BC}
\label{sec:ihc4bcresults}

\begin{table}[t]
\centering
\caption{\textbf{ER, PR and Ki-67 against the IHC4BC image analysis.} Reference: percentage of all nuclei,
tumour and non-tumour, above the weakest DAB threshold (Section~\ref{sec:ihc4bc}); scores measure agreement
with that analysis. MAE: percentage points, 95\% intervals from resampling patients;
$\rho$: Spearman correlation; 3-bin: agreement in three bins (\%); --: undefined, all answers equal.
Best constant answer: always the median reference. Bold: best generative VLM of a column; underlined: second best. $^{p}$Median over the frozen image encoders, read-outs fitted on the other
half of the patients (Section~\ref{sec:probes}).}
\label{tab:ihc4bc}
\begingroup\tablesetup
\begin{adjustbox}{max width=\linewidth}
\begin{tabular}{@{}l ccc ccc ccc@{}}
\toprule
& \multicolumn{3}{c}{\textbf{ER}} & \multicolumn{3}{c}{\textbf{PR}} & \multicolumn{3}{c}{\textbf{Ki-67}} \\
\cmidrule(lr){2-4}\cmidrule(lr){5-7}\cmidrule(lr){8-10}
\textbf{Generative VLM} & MAE $\downarrow$ & $\rho$ $\uparrow$ & 3-bin $\uparrow$ & MAE $\downarrow$ & $\rho$ $\uparrow$ & 3-bin $\uparrow$
& MAE $\downarrow$ & $\rho$ $\uparrow$ & 3-bin $\uparrow$ \\
\midrule
Best constant answer (median of the set) & 20.7\,{\scriptsize[17.2, 23.7]} & -- & 25 & 12.2\,{\scriptsize[7.9, 16.5]} & -- & 31 & 11.6\,{\scriptsize[8.3, 14.1]} & -- & 50 \\
Colour line (ridge, 5-fold by patient) & 8.7\,{\scriptsize[7.2, 10.2]} & 0.79 & 72 & 5.3\,{\scriptsize[4.1, 6.4]} & 0.80 & 74 & 4.0\,{\scriptsize[2.7, 5.1]} & 0.92 & 80 \\
Encoder probes, median of 38$^{p}$ & 7.0 & 0.92 & 78 & 4.8 & 0.87 & 73 & 4.7 & 0.96 & 69 \\
\midrule
\addlinespace[2pt]\multicolumn{10}{@{}l}{\textit{General}} \\
Qwen3.5-9B & 22.6\,{\scriptsize[19.4, 25.0]} & 0.59 & 57 & 9.6\,{\scriptsize[6.6, 12.4]} & \underline{0.84} & 60 & \textbf{8.0}\,{\scriptsize[3.9, 11.0]} & \textbf{0.95} & 71 \\
Gemma-4-E4B-it & 11.6\,{\scriptsize[10.7, 12.4]} & 0.80 & 58 & 11.1\,{\scriptsize[10.2, 11.9]} & 0.57 & 49 & 13.8\,{\scriptsize[10.6, 15.9]} & 0.87 & 65 \\
MiniCPM-V-4.6 & 11.0\,{\scriptsize[9.9, 12.4]} & 0.87 & 62 & 13.4\,{\scriptsize[12.2, 15.0]} & 0.77 & 52 & 16.0\,{\scriptsize[14.8, 17.4]} & 0.89 & 45 \\
GLM-4.6V-Flash & \underline{10.1}\,{\scriptsize[8.3, 11.7]} & 0.88 & \underline{71} & \textbf{7.0}\,{\scriptsize[5.1, 8.7]} & \underline{0.84} & \underline{71} & 16.2\,{\scriptsize[11.0, 19.6]} & 0.93 & 65 \\
Qwen3-VL-8B-Instruct & 12.0\,{\scriptsize[9.9, 13.5]} & 0.86 & 65 & \underline{7.3}\,{\scriptsize[5.5, 9.0]} & 0.83 & 61 & 15.7\,{\scriptsize[10.3, 19.4]} & 0.92 & 64 \\
InternVL3.5-8B & \textbf{8.6}\,{\scriptsize[7.5, 9.8]} & \textbf{0.90} & \textbf{80} & 8.1\,{\scriptsize[6.7, 9.5]} & \underline{0.84} & \textbf{73} & 16.9\,{\scriptsize[12.4, 19.7]} & \textbf{0.95} & 59 \\
\addlinespace[2pt]\multicolumn{10}{@{}l}{\textit{General (earlier)}} \\
LLaVA-v1.5-7B & 31.7\,{\scriptsize[29.4, 34.4]} & 0.05 & 50 & 38.4\,{\scriptsize[35.0, 42.0]} & 0.06 & 39 & 34.1\,{\scriptsize[29.2, 41.1]} & 0.19 & 25 \\
Qwen2.5-VL-7B-Instruct & 14.2\,{\scriptsize[13.1, 15.2]} & 0.83 & 68 & 15.9\,{\scriptsize[14.4, 17.3]} & 0.66 & 50 & 16.7\,{\scriptsize[14.7, 18.9]} & 0.85 & 49 \\
InternVL3-8B & 11.5\,{\scriptsize[10.3, 12.6]} & 0.70 & 70 & 8.4\,{\scriptsize[7.0, 9.7]} & 0.61 & 64 & 11.4\,{\scriptsize[7.7, 14.3]} & 0.93 & \textbf{77} \\
\addlinespace[2pt]\multicolumn{10}{@{}l}{\textit{Medical}} \\
HuatuoGPT-3-9B & 26.0\,{\scriptsize[22.6, 29.4]} & 0.53 & 57 & 14.8\,{\scriptsize[10.4, 18.8]} & 0.65 & 55 & 11.7\,{\scriptsize[5.5, 16.2]} & \underline{0.94} & 68 \\
OctoMed-8B & 20.1\,{\scriptsize[18.5, 21.4]} & 0.51 & 58 & 14.1\,{\scriptsize[11.8, 16.2]} & 0.51 & 55 & 24.2\,{\scriptsize[20.0, 26.7]} & 0.81 & 47 \\
Lingshu-I-8B & 12.2\,{\scriptsize[10.1, 14.1]} & \underline{0.89} & \underline{71} & 9.0\,{\scriptsize[6.0, 11.8]} & \textbf{0.86} & 70 & 16.6\,{\scriptsize[9.9, 21.3]} & \underline{0.94} & \underline{72} \\
MedGemma-1.5-4B-it & 75.4\,{\scriptsize[71.9, 79.8]} & -0.36 & 50 & 85.8\,{\scriptsize[81.3, 90.5]} & -0.38 & 39 & 72.7\,{\scriptsize[68.8, 77.8]} & 0.09 & 28 \\
LLaVA-Med-v1.5-Mistral-7B & 72.2\,{\scriptsize[68.4, 76.7]} & -0.55 & 50 & 85.8\,{\scriptsize[80.8, 90.8]} & -0.34 & 39 & 83.6\,{\scriptsize[78.4, 91.0]} & -- & 25 \\
\addlinespace[2pt]\multicolumn{10}{@{}l}{\textit{Pathology}} \\
Patho-R1-7B & 18.3\,{\scriptsize[17.4, 19.3]} & 0.48 & 51 & 16.4\,{\scriptsize[14.7, 17.9]} & 0.47 & 42 & 11.4\,{\scriptsize[10.2, 12.7]} & 0.86 & 65 \\
Patho-R1-3B & 50.4\,{\scriptsize[47.2, 53.6]} & 0.52 & 23 & 51.5\,{\scriptsize[46.3, 57.9]} & 0.31 & 11 & 36.9\,{\scriptsize[33.8, 38.7]} & 0.56 & 12 \\
CLOVER-Qwen2.5-VL & 26.8\,{\scriptsize[24.3, 28.9]} & 0.78 & 70 & 22.9\,{\scriptsize[18.6, 26.9]} & 0.76 & 65 & 33.1\,{\scriptsize[23.4, 39.6]} & 0.89 & 61 \\
ScaleReasoner-R1 & 18.7\,{\scriptsize[17.7, 19.9]} & 0.49 & 51 & 16.2\,{\scriptsize[14.6, 17.9]} & 0.47 & 44 & \underline{11.2}\,{\scriptsize[9.8, 12.4]} & 0.88 & 67 \\
PathGen-LLaVA & 70.4\,{\scriptsize[67.2, 73.7]} & 0.17 & 52 & 57.4\,{\scriptsize[51.3, 63.0]} & 0.45 & 55 & 30.0\,{\scriptsize[24.2, 37.8]} & 0.40 & 58 \\
Quilt-LLaVA-v1.5-7B & 44.8\,{\scriptsize[41.5, 49.0]} & 0.62 & 50 & 23.3\,{\scriptsize[22.4, 24.5]} & 0.11 & 39 & 35.7\,{\scriptsize[33.6, 37.8]} & 0.73 & 25 \\

\bottomrule
\end{tabular}
\end{adjustbox}
\endgroup
\end{table}

When the reference counts brown nuclei (Table~\ref{tab:ihc4bc}), colour is hard to beat: only on
ER has one generative VLM a lower error than the colour line, with overlapping intervals; the median encoder probe
is below the colour line for ER and PR but not for Ki-67 (Section~\ref{sec:probes}). On Ki-67 the generative VLMs
rank better than they estimate: all \numIhcbcKiNBiasPos{} overestimate (median \numIhcbcKiBiasMed{} points),
including the \nw{\numIhcbcKiNRhoHigh} with a Spearman correlation of at least 0.9.

\subsection{Assessability and counts}
\label{sec:assessresults}

\begin{table}[t]
\centering
\caption{\textbf{Assessability and cell counts.} Acc.: four-way
accuracy. No-tumour recall: fields without tumour
cells recognised as such. Stained$\to$pos.: Ki-67 fields without tumour cells but with stained non-tumour
cells called positive. No-tumour$\to$neg.: PD-L1 fields without tumour cells called negative.
Total err.: median relative error of the tumour-cell total (\%). Derived MAE: error (percentage points) of the
proportion computed from the generative VLM's own counts; --: no counts returned. Best constant answer, assessability: the answer
with the highest four-way accuracy of each block, scored on every column of the block. Bold: best generative VLM of a column; underlined: second best;
Stained$\to$pos.\ and No-tumour$\to$neg.\ are not ranked.
$^{\dagger}$Fitted with cross-validation, not zero-shot.}
\label{tab:assess}
\begingroup\tablesetup
\begin{adjustbox}{max width=\linewidth}
\begin{tabular}{@{}l ccc ccc cc cc@{}}
\toprule
& \multicolumn{3}{c}{\textbf{Assessability, Ki-67}} & \multicolumn{3}{c}{\textbf{Assessability, PD-L1}}
& \multicolumn{2}{c}{\textbf{Counts, Ki-67}} & \multicolumn{2}{c}{\textbf{Counts, PD-L1}} \\
\cmidrule(lr){2-4}\cmidrule(lr){5-7}\cmidrule(lr){8-9}\cmidrule(lr){10-11}
\textbf{Generative VLM} & Acc.\ $\uparrow$ & No-tumour recall $\uparrow$ & Stained$\to$pos.
& Acc.\ $\uparrow$ & No-tumour recall $\uparrow$ & No-tumour$\to$neg.
& Total err.\ $\downarrow$ & Derived MAE $\downarrow$ & Total err.\ $\downarrow$ & Derived MAE $\downarrow$ \\
\midrule
Best constant answer & 34.7 & 0.0 & 100.0 & 25.4 & 0.0 & 0.0 & 38 & 26.2 & 50 & 37.5 \\
Colour-only probe$^{\dagger}$ & 70.0 & 34.1 & 42.6 & 53.5 & 23.0 & 37.0 & -- & -- & -- & -- \\
\midrule
\addlinespace[2pt]\multicolumn{11}{@{}l}{\textit{General}} \\
Qwen3.5-9B & \textbf{73.8} & 4.0 & 78.7 & \underline{71.6} & 16.0 & 58.0 & 45 & 23.0 & 70 & \textbf{20.3} \\
Gemma-4-E4B-it & 48.3 & 0.0 & 100.0 & 58.2 & 13.0 & 12.0 & \underline{33} & 24.7 & 64 & 40.0 \\
MiniCPM-V-4.6 & 34.7 & 0.0 & 100.0 & 24.9 & 0.0 & 0.0 & \underline{33} & 27.9 & 61 & 43.5 \\
GLM-4.6V-Flash & 55.8 & \underline{11.1} & 91.5 & 52.5 & 12.0 & 35.0 & 36 & \underline{16.2} & 62 & 24.6 \\
Qwen3-VL-8B-Instruct & 49.2 & 0.0 & 100.0 & 53.0 & 0.0 & 9.0 & 38 & 18.8 & 66 & 41.2 \\
InternVL3.5-8B & 58.8 & 0.0 & 66.0 & 42.0 & 6.0 & 45.0 & \textbf{29} & \textbf{13.6} & 71 & 35.1 \\
\addlinespace[2pt]\multicolumn{11}{@{}l}{\textit{General (earlier)}} \\
LLaVA-v1.5-7B & 34.7 & 0.0 & 100.0 & 24.9 & 0.0 & 0.0 & 83 & 41.8 & 98 & 60.8 \\
Qwen2.5-VL-7B-Instruct & 34.7 & 0.0 & 100.0 & 46.3 & 0.0 & 0.0 & 42 & 38.2 & \underline{53} & 43.1 \\
InternVL3-8B & 35.7 & 0.0 & 100.0 & 57.5 & \textbf{40.0} & 5.0 & \underline{33} & 20.7 & \textbf{51} & 42.1 \\
\addlinespace[2pt]\multicolumn{11}{@{}l}{\textit{Medical}} \\
HuatuoGPT-3-9B & \underline{72.0} & 0.8 & 85.1 & \textbf{74.9} & \underline{26.0} & 52.0 & 44 & 21.2 & 72 & \underline{21.5} \\
OctoMed-8B & 62.2 & \textbf{18.3} & 78.7 & 43.3 & 20.0 & 4.0 & 45 & 29.6 & 73 & 44.9 \\
Lingshu-I-8B & 63.0 & 0.0 & 53.2 & 44.5 & 0.0 & 70.0 & 40 & 20.4 & 62 & 32.6 \\
MedGemma-1.5-4B-it & 34.7 & 0.0 & 100.0 & 24.9 & 0.0 & 5.0 & 80 & 48.8 & 97 & 47.8 \\
LLaVA-Med-v1.5-Mistral-7B & 34.7 & 0.0 & 100.0 & 24.9 & 0.0 & 0.0 & 80 & 35.3 & 95 & 46.4 \\
\addlinespace[2pt]\multicolumn{11}{@{}l}{\textit{Pathology}} \\
Patho-R1-7B & 34.7 & 0.0 & 100.0 & 24.9 & 0.0 & 0.0 & -- & -- & -- & -- \\
Patho-R1-3B & 27.3 & 0.0 & 72.3 & 19.7 & 0.0 & 0.0 & -- & -- & -- & -- \\
CLOVER-Qwen2.5-VL & 42.3 & 0.0 & 100.0 & 62.9 & 8.0 & 37.0 & 50 & 42.7 & 92 & 45.8 \\
ScaleReasoner-R1 & 34.7 & 0.0 & 100.0 & 24.9 & 0.0 & 0.0 & -- & -- & -- & -- \\
PathGen-LLaVA & 9.0 & 0.0 & 21.3 & 14.2 & 0.0 & 0.0 & 89 & 38.7 & 97 & 43.2 \\
Quilt-LLaVA-v1.5-7B & 34.7 & 0.0 & 100.0 & 24.9 & 0.0 & 0.0 & 76 & 37.2 & 75 & 46.4 \\

\bottomrule
\end{tabular}
\end{adjustbox}
\endgroup
\end{table}

\textbf{Generative VLMs rarely say that a field contains no tumour cells:} of the \numNAssessKiNotumor{} such Ki-67
fields the best one recognises \numCmpAssessKiNtBest\% and the colour-only probe \numCmpAssessKiNtColor\%, and
\numCmpAssessKiNtNWorse{} of \numCmpAssessKiNtN{} are significantly below the probe
(Tables~\ref{tab:assess} and~\ref{tab:vscolour}). The highest recall of tumour-free PD-L1 fields
(\txtCmpAssessPdlNtBestName{}) comes with \numAssessPdlNtBestKiRecall\% on Ki-67 fields, which points to a preference
for that answer on PD-L1 images, not to recognition of the cell population.

\textbf{Counting does not help, and the tumour-cell total is the weaker step.} The proportion computed from a
generative VLM's own counts is significantly closer to the
reference than the one it states for \numCntKiBetter{} of \numCntKiN{} on Ki-67 fields and \numCntPdlBetter{}
of \numCntPdlN{} on PD-L1 fields, and significantly further for
\numCntKiWorse{} and \numCntPdlWorse{} (95\% intervals from resampling cases); with either
count replaced by its reference value, the total
contributes the larger error for \numCntKiDenWorse{} and \numCntPdlDenWorse{}.

\subsection{HPA perception test set}
\label{sec:hparesults}

\begin{table}[t]
\centering
\caption{\textbf{Zero-shot results on the isolated HPA test set.} Stained: negative-versus-stained accuracy,
natural-prevalence weights; Int.\ $\kappa$: quadratic-weighted $\kappa$ of intensity; Loc., s.-w.: strata-weighted accuracy of
four-way location (ten strata weighted equally), with and without the image; Normal: the same for normal tissue;
Pair: images with both paired questions correct; Same: images given the same answer to both; Clinical: mean balanced
accuracy over clinical genes. Bold: best generative VLM of a column; underlined: second best. $^{\dagger}$Fitted on the development set, not zero-shot.}
\label{tab:hpa}
\begingroup\tablesetup
\begin{adjustbox}{max width=\linewidth}
\begin{tabular}{@{}l cc cc c cc c@{}}
\toprule
& \multicolumn{4}{c}{\textbf{Cancer cores}} & \textbf{Normal} & \multicolumn{2}{c}{\textbf{Paired questions}} & \textbf{Clinical genes} \\
\cmidrule(lr){2-5}\cmidrule(lr){6-6}\cmidrule(lr){7-8}\cmidrule(lr){9-9}
\textbf{Generative VLM} & Stained $\uparrow$ & Int.\ $\kappa$ $\uparrow$ & Loc., s.-w.\ $\uparrow$ & Loc., s.-w., no image
& Loc., s.-w.\ $\uparrow$ & Pair $\uparrow$ & Same $\downarrow$ & Bal.\ acc.\ $\uparrow$ \\
\midrule
Best constant answer & 55.5 & 0.00 & 30.0 & 30.0 & 30.0 & 0.0 & 100.0 & 51.6 \\
Colour-only probe$^{\dagger}$ & 81.5 & 0.70 & 46.1 & -- & 40.9 & 0.0 & 100.0 & 72.2 \\
\midrule
\addlinespace[2pt]\multicolumn{9}{@{}l}{\textit{General}} \\
Qwen3.5-9B & \textbf{80.1} & \underline{0.61} & \underline{50.3} & 44.7 & \underline{44.3} & \underline{26.6} & 69.7 & \textbf{75.1} \\
Gemma-4-E4B-it & 62.2 & 0.35 & 39.0 & 41.5 & 33.9 & 17.7 & 70.2 & 55.0 \\
MiniCPM-V-4.6 & 55.5 & 0.01 & 31.0 & 33.0 & 29.6 & 0.0 & 100.0 & 48.4 \\
GLM-4.6V-Flash & 67.0 & 0.49 & 42.9 & 45.0 & 38.6 & \textbf{27.9} & \textbf{63.2} & 61.5 \\
Qwen3-VL-8B-Instruct & 65.8 & 0.35 & 34.2 & 44.5 & 31.7 & 7.3 & 88.1 & 59.8 \\
InternVL3.5-8B & 61.6 & 0.50 & 39.8 & 44.3 & 38.1 & 11.8 & 84.9 & 57.1 \\
\addlinespace[2pt]\multicolumn{9}{@{}l}{\textit{General (earlier)}} \\
LLaVA-v1.5-7B & 55.5 & 0.00 & 32.9 & 30.0 & 30.2 & 0.0 & 100.0 & 48.4 \\
Qwen2.5-VL-7B-Instruct & 55.5 & 0.00 & 30.0 & 34.4 & 30.3 & 2.7 & 96.0 & 48.5 \\
InternVL3-8B & 55.5 & 0.35 & 30.0 & 43.0 & 30.3 & 0.8 & 99.2 & 48.4 \\
\addlinespace[2pt]\multicolumn{9}{@{}l}{\textit{Medical}} \\
HuatuoGPT-3-9B & \underline{80.0} & \textbf{0.62} & \textbf{50.4} & 38.7 & \textbf{44.4} & 25.3 & 70.8 & \underline{74.8} \\
OctoMed-8B & 55.5 & 0.04 & 35.4 & 45.4 & 30.9 & 6.4 & 92.4 & 48.4 \\
Lingshu-I-8B & 63.2 & 0.43 & 42.1 & 39.2 & 34.2 & 2.2 & 96.9 & 60.3 \\
MedGemma-1.5-4B-it & 55.9 & 0.02 & 30.0 & 41.1 & 30.3 & 2.6 & 94.3 & 48.8 \\
LLaVA-Med-v1.5-Mistral-7B & 0.0 & 0.00 & 0.0 & 36.7 & 1.1 & 0.1 & 0.0 & 0.0 \\
\addlinespace[2pt]\multicolumn{9}{@{}l}{\textit{Pathology}} \\
Patho-R1-7B & 68.0 & 0.25 & 49.1 & 35.3 & 43.0 & 3.7 & 95.1 & 64.9 \\
Patho-R1-3B & 52.2 & 0.01 & 39.1 & 7.0 & 36.6 & 1.1 & 87.2 & 45.1 \\
CLOVER-Qwen2.5-VL & 74.7 & \underline{0.61} & 31.6 & 40.2 & 28.0 & 18.1 & \underline{68.5} & 69.1 \\
ScaleReasoner-R1 & 71.2 & 0.33 & 47.4 & 37.6 & 40.5 & 3.3 & 95.5 & 67.4 \\
PathGen-LLaVA & 60.8 & 0.22 & 45.7 & 31.0 & 36.7 & 2.2 & 97.5 & 54.9 \\
Quilt-LLaVA-v1.5-7B & 55.5 & 0.00 & 30.0 & 30.2 & 31.5 & 0.0 & 100.0 & 48.4 \\

\bottomrule
\end{tabular}
\end{adjustbox}
\endgroup
\end{table}

\begin{figure}[t]
\centering
\includegraphics[width=\linewidth]{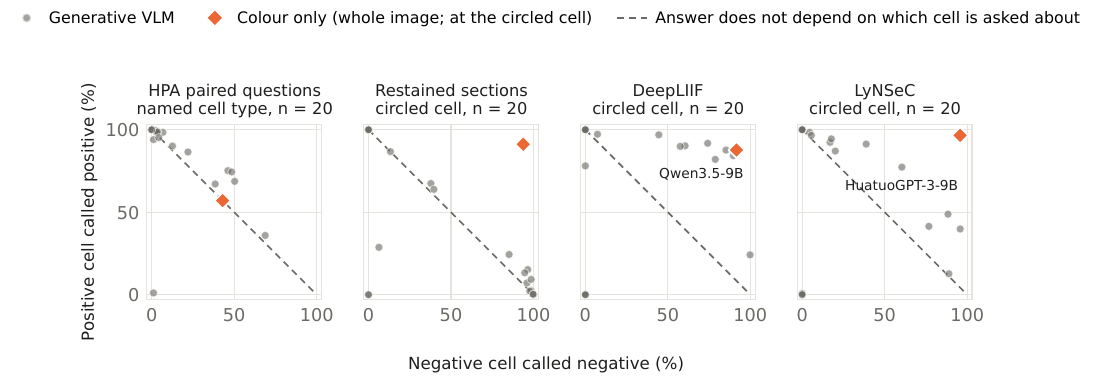}
\caption{\textbf{Does the answer depend on which cell is asked about?} One mark per generative VLM: share of
negative cells (HPA: of the cell type labelled negative) called negative (horizontal) and
of positive cells called positive (vertical). Dashed line: answer independent of the cell named or
circled; upper right: the cell is read. Diamonds, colour only: for HPA the colour-only probe on the whole image, one answer per
image; for the three circled-cell groups (Section~\ref{sec:cellresults})
a classifier fitted on the colour of the circled nucleus and a ring around it, told where the cell is.}
\label{fig:namedcell}
\end{figure}

None of the \numNPaperModels{} generative VLMs is significantly above the probe for presence or intensity of
staining (Tables~\ref{tab:vscolour} and~\ref{tab:hpa}); for strata-weighted location accuracy
\nw{\numCmpHpaLocNBetter} are (\txtCmpHpaLocBetterNames{}; best \numCmpHpaLocBest\% against \numCmpHpaLocColor\%).
On the paired questions the two answers go together: the best one answers both
correctly for \numCmpHpaPairBest\% of the 1{,}000 images (\numPairBestNoPale\% of the 870 images
that are not almost free of brown, \numPairBestNoFlag\% of the \numNPairNoFlag{} without a quality
flag), and the median one, of those with answers to compare, gives the same answer to both for \numPairSameMedAll\% of the images
(Figure~\ref{fig:namedcell}).

\subsection{Image versus gene name}
\label{sec:prior}

\begin{table}[t]
\centering
\caption{\textbf{What the gene name contributes.} Location accuracy on cancer cores, natural-prevalence
weights, with the image only and with the gene name only; then, on 1{,}000 images with moderate or strong nuclear or
cytoplasmic/membranous staining, location accuracy with the correct gene named and, with a gene of the other
localisation class named, how often the answer agrees with the image and with the named
gene. Bold: best generative VLM of a column; underlined: second best; Gene name only and Follows name are not ranked. $^{\dagger}$Fitted on the development set, not zero-shot.}
\label{tab:prior}
\begingroup\tablesetup
\begin{adjustbox}{max width=\linewidth}
\begin{tabular}{@{}l cc c cc@{}}
\toprule
& \multicolumn{2}{c}{\textbf{Location, cancer cores}} & \textbf{Correct name} & \multicolumn{2}{c}{\textbf{Wrong name}} \\
\cmidrule(lr){2-3}\cmidrule(lr){4-4}\cmidrule(lr){5-6}
\textbf{Generative VLM} & Image only $\uparrow$ & Gene name only & Follows image $\uparrow$ & Follows image $\uparrow$ & Follows name \\
\midrule
Best constant answer & 44.5 & 44.5 & -- & -- & -- \\
Colour-only probe$^{\dagger}$ & 68.6 & -- & -- & -- & -- \\
\midrule
\addlinespace[2pt]\multicolumn{6}{@{}l}{\textit{General}} \\
Qwen3.5-9B & \textbf{69.0} & 43.3 & \textbf{84.6} & \textbf{59.0} & 36.0 \\
Gemma-4-E4B-it & 41.1 & 39.7 & 79.8 & 38.4 & 60.9 \\
MiniCPM-V-4.6 & 28.4 & 30.1 & 40.4 & 29.1 & 29.9 \\
GLM-4.6V-Flash & 48.4 & 38.3 & 77.6 & 38.8 & 58.4 \\
Qwen3-VL-8B-Instruct & 48.6 & 39.7 & 76.1 & 27.0 & 72.9 \\
InternVL3.5-8B & 42.1 & 37.5 & 79.5 & 34.5 & 60.2 \\
\addlinespace[2pt]\multicolumn{6}{@{}l}{\textit{General (earlier)}} \\
LLaVA-v1.5-7B & 11.0 & 5.8 & 6.4 & 6.0 & 4.7 \\
Qwen2.5-VL-7B-Instruct & 38.1 & 40.1 & 52.6 & 48.6 & 51.4 \\
InternVL3-8B & 38.1 & 39.3 & 56.1 & 45.1 & 54.9 \\
\addlinespace[2pt]\multicolumn{6}{@{}l}{\textit{Medical}} \\
HuatuoGPT-3-9B & \underline{68.9} & 46.9 & \underline{83.3} & \underline{58.7} & 34.6 \\
OctoMed-8B & 39.4 & 46.1 & 72.9 & 36.4 & 63.6 \\
Lingshu-I-8B & 38.7 & 28.3 & 29.1 & 7.5 & 15.5 \\
MedGemma-1.5-4B-it & 36.8 & 31.9 & 61.3 & 37.9 & 60.1 \\
LLaVA-Med-v1.5-Mistral-7B & 0.0 & 12.5 & 20.3 & 19.9 & 20.8 \\
\addlinespace[2pt]\multicolumn{6}{@{}l}{\textit{Pathology}} \\
Patho-R1-7B & 55.3 & 12.4 & 75.5 & 40.9 & 27.3 \\
Patho-R1-3B & 34.8 & 8.0 & 64.2 & 47.2 & 44.9 \\
CLOVER-Qwen2.5-VL & 47.6 & 42.0 & 39.8 & 13.1 & 23.3 \\
ScaleReasoner-R1 & 58.5 & 17.4 & 75.4 & 42.5 & 33.0 \\
PathGen-LLaVA & 22.2 & 12.8 & 36.8 & 26.1 & 7.5 \\
Quilt-LLaVA-v1.5-7B & 38.0 & 6.1 & 49.7 & 49.0 & 50.0 \\

\bottomrule
\end{tabular}
\end{adjustbox}
\endgroup
\end{table}

\begin{figure}[t]
\centering
\includegraphics[width=\linewidth]{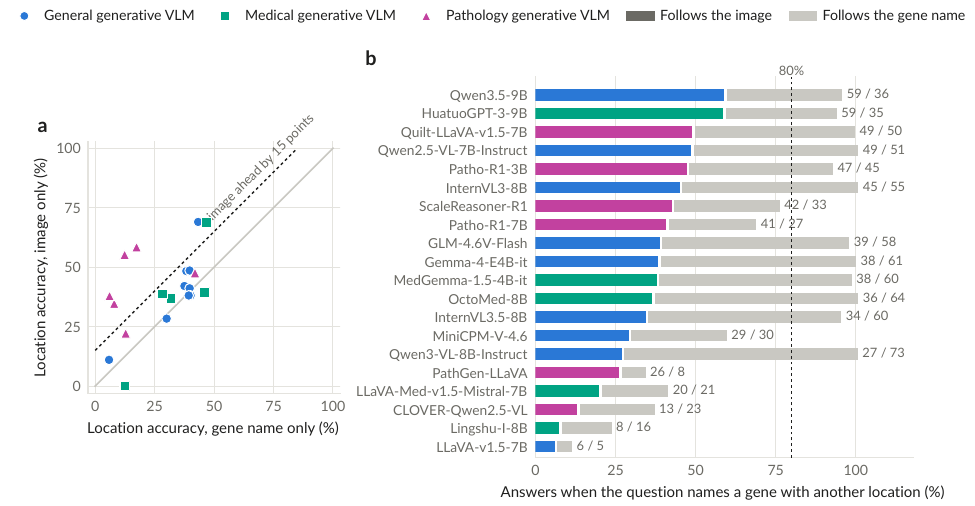}
\caption{\textbf{Image or gene name} (numbers of Table~\ref{tab:prior}). \textbf{a},~Location accuracy on cancer
cores with only
the gene name (horizontal) or only the image (vertical); above the dashed line the
image adds at least 15 points. \textbf{b},~Gene of another
localisation named: share of answers that keep
to the image and that follow the name (remainder: neither).}
\label{fig:prior}
\end{figure}

\numNPriorGap{} of \numNPrior{} generative VLMs gain at least
15 points from the image over the gene name alone (Table~\ref{tab:prior},
Figure~\ref{fig:prior}), but when the
named gene is replaced by one with the other localisation \numNPriorFollow{} of the \numNPrior{} keep to the image
in at least 80\% of the questions (highest \numPriorFollowMax\%).
Giving the gene name with the image changes little on average: with natural-prevalence weights the median change
on cancer cores is \numMnCaLocMedian{} points for location and \numMnCaStainMedian{}
for stained versus unstained, and at most \numMnNoMaxAbsMedian{} on normal tissue. With strata weighted equally,
the measure used in the benchmark, the median change for location is 2.9 points on cancer cores and 3.7 on normal
tissue, and 17 and 18 of the \numNPaperModels{} generative VLMs improve.

\subsection{Specialist generative VLMs against their base}
\label{sec:pairs}

\begin{table}[t]
\centering
\caption{\textbf{Medical and pathology generative VLMs against a general generative VLM of the same base and size.} Measures: number
compared (clinical-score groups and the HPA test set). Better,
Worse: measures on which the specialist is significantly better or worse (paired bootstrap, $p<0.05$ after Holm
adjustment within a pair, separately for the 10 measures of the clinical-score set and the 7 of the HPA test set).
$\Delta$: specialist minus general with 95\% interval on three
measures that colour does not solve: PD-L1 error (negative is better), recognition of
tumour-free PD-L1 fields, both paired questions correct (percentage points). $^{*}$Significant.}
\label{tab:pairs}
\begingroup\tablesetup
\begin{adjustbox}{max width=\linewidth}
\begin{tabular}{@{}ll ccc ccc@{}}
\toprule
\textbf{Specialist} & \textbf{General} & \textbf{Measures} & \textbf{Better} & \textbf{Worse}
& $\Delta$ PD-L1 MAE & $\Delta$ no-tumour recall & $\Delta$ paired \\
\midrule
HuatuoGPT-3-9B & Qwen3.5-9B & 17 & 3 & 4 & -4.2$^{*}$\,{\scriptsize[-7.3, -1.8]} & +10.0$^{*}$\,{\scriptsize[+3.8, +19.4]} & -1.3\,{\scriptsize[-3.5, +1.0]} \\
Quilt-LLaVA-v1.5-7B & LLaVA-v1.5-7B & 17 & 2 & 1 & +0.0\,{\scriptsize[+0.0, +0.0]} & +0.0\,{\scriptsize[+0.0, +0.0]} & +0.0\,{\scriptsize[+0.0, +0.0]} \\
Patho-R1-7B & Qwen2.5-VL-7B-Instruct & 17 & 8 & 4 & -6.2$^{*}$\,{\scriptsize[-10.5, -1.4]} & +0.0\,{\scriptsize[+0.0, +0.0]} & +1.0\,{\scriptsize[-1.0, +3.0]} \\
OctoMed-8B & Qwen3-VL-8B-Instruct & 17 & 4 & 10 & +4.9\,{\scriptsize[-22.3, +33.2]} & +20.0$^{*}$\,{\scriptsize[+10.7, +28.9]} & -0.9\,{\scriptsize[-4.7, +2.6]} \\

\bottomrule
\end{tabular}
\end{adjustbox}
\endgroup
\end{table}

\begin{figure}[t]
\centering
\includegraphics[width=\linewidth]{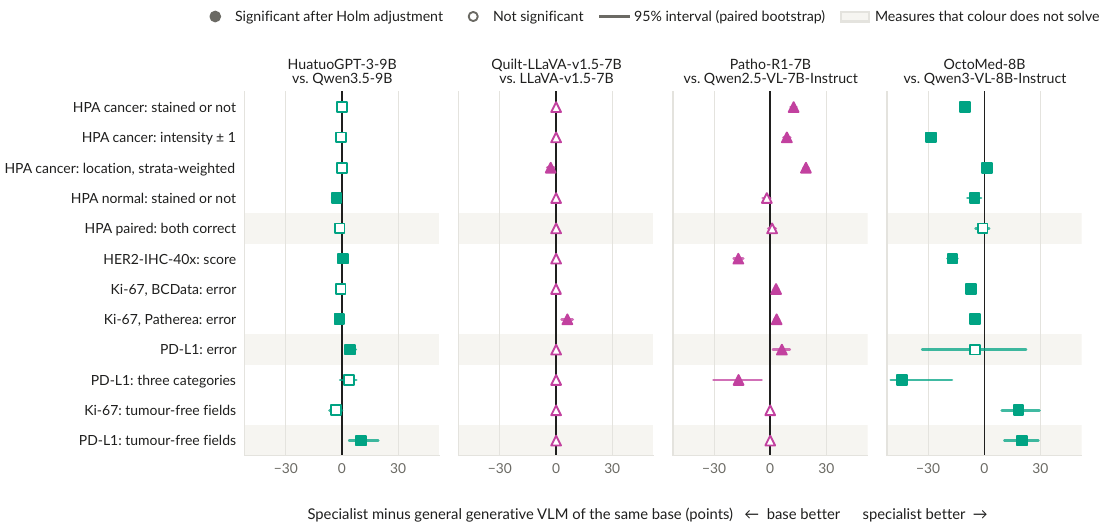}
\caption{\textbf{Medical and pathology generative VLMs against the general generative VLM of the same base.} Paired difference
with 95\% interval (percentage points of accuracy or points of error); right favours the specialist.
Filled: significant after Holm adjustment within the pair, separately for the 10 measures of the clinical-score set
and the 7 of the HPA test set. Twelve of the 17 measures of Table~\ref{tab:pairs} are shown; intervals are clipped
at $\pm$50. Shaded: the
three measures that colour does not solve.}
\label{fig:specialist}
\end{figure}

\Nw{\numNPairs} specialist generative VLMs among the \numNPaperModels{} can be set against a general one of the
same architecture and size among them (Table~\ref{tab:pairs}, Figure~\ref{fig:specialist}).
\Nw{\numNPairsColourBetter} (\txtPairsColourBetterNames) are significantly
better than their base on at least one of the three measures that colour does not solve and none is significantly
worse on any; on the paired questions no specialist differs significantly from its base. Over all
measures the specialist is significantly worse more often than better in \nw{\numNPairsMoreWorse} pairs
(\txtPairsMoreWorseNames).
With all 17 measures of a pair adjusted together, the PD-L1 error of HuatuoGPT-3-9B is no longer significant
($p=0.052$) and it is significantly better on two measures and worse on two; the other pairs are unchanged.

\subsection{Controls: stain removal, shuffled tiles and stronger cell-free lines}
\label{sec:controls}

The stain-removal and shuffling controls edit 1{,}000 cancer cores of the test set: 400 labelled weak or
moderate that the colour-only probe calls negative, 400 so labelled that it calls stained, and 200
labelled negative (Table~\ref{tab:ctrl}).

\begin{table}[t]
\centering
\caption{\textbf{Controls on edited HPA images.} Flipped: share of the images a generative VLM calls stained
that it calls negative once the brown component is removed; Real negatives: share of real
negative images it calls negative. Tiles shuffled: balanced accuracy for negative versus stained on intact and
shuffled images (colour-only probe: \numCtrlProbeBal\% on both); Retained: fraction of the margin over the probe that
survives shuffling. Gene: accuracy in choosing, among four genes, the one that the antibody targets, on images
labelled negative: with the image, after stain removal and without an image (chance 25\%). n/a: not defined (no image called stained, or no
margin over the probe).}
\label{tab:ctrl}
\begingroup\tablesetup
\begin{adjustbox}{max width=\linewidth}
\begin{tabular}{@{}l cc ccc ccc@{}}
\toprule
& \multicolumn{2}{c}{\textbf{Stain removed}} & \multicolumn{3}{c}{\textbf{Tiles shuffled}} & \multicolumn{3}{c}{\textbf{Gene, four options}} \\
\cmidrule(lr){2-3}\cmidrule(lr){4-6}\cmidrule(lr){7-9}
\textbf{Generative VLM} & Flipped & Real negatives & Intact & Shuffled & Retained & With image & Stain removed & Without \\
\midrule
\addlinespace[2pt]\multicolumn{9}{@{}l}{\textit{General}} \\
Qwen3.5-9B & 100.0 & 64.5 & 76.9 & 75.8 & 0.86 & 28.0\,{\scriptsize[24.5, 31.8]} & 25.2\,{\scriptsize[21.6, 28.8]} & 25.6 \\
Gemma-4-E4B-it & 46.5 & 24.0 & 59.2 & 50.0 & n/a & 26.8\,{\scriptsize[22.8, 30.7]} & 26.0\,{\scriptsize[22.3, 30.2]} & 26.2 \\
MiniCPM-V-4.6 & 0.0 & 0.0 & 50.0 & 50.0 & n/a & 23.4\,{\scriptsize[20.0, 27.0]} & 23.6\,{\scriptsize[19.9, 27.6]} & 22.6 \\
GLM-4.6V-Flash & 57.8 & 28.5 & 60.1 & 67.1 & n/a & 26.4\,{\scriptsize[22.6, 30.4]} & 24.0\,{\scriptsize[20.2, 27.8]} & 24.8 \\
Qwen3-VL-8B-Instruct & 67.8 & 24.0 & 60.0 & 53.4 & n/a & 26.0\,{\scriptsize[22.0, 30.3]} & 25.4\,{\scriptsize[21.4, 29.5]} & 25.8 \\
InternVL3.5-8B & 64.1 & 17.0 & 58.0 & 56.9 & n/a & 25.2\,{\scriptsize[21.5, 29.1]} & 23.2\,{\scriptsize[19.4, 27.0]} & 25.0 \\
\addlinespace[2pt]\multicolumn{9}{@{}l}{\textit{General (earlier)}} \\
LLaVA-v1.5-7B & 0.0 & 0.0 & 50.0 & 50.0 & n/a & 24.0\,{\scriptsize[19.7, 28.2]} & 22.6\,{\scriptsize[18.6, 26.7]} & 26.6 \\
Qwen2.5-VL-7B-Instruct & 3.1 & 0.0 & 50.0 & 49.9 & n/a & 21.4\,{\scriptsize[18.0, 24.9]} & 22.6\,{\scriptsize[19.3, 26.4]} & 22.4 \\
InternVL3-8B & 0.1 & 0.0 & 50.0 & 50.0 & n/a & 24.0\,{\scriptsize[20.3, 28.0]} & 22.8\,{\scriptsize[19.1, 26.7]} & 25.6 \\
\addlinespace[2pt]\multicolumn{9}{@{}l}{\textit{Medical}} \\
HuatuoGPT-3-9B & 100.0 & 70.0 & 79.2 & 75.7 & 0.67 & 27.6\,{\scriptsize[23.5, 31.7]} & 26.2\,{\scriptsize[22.1, 30.2]} & 23.0 \\
OctoMed-8B & 0.9 & 0.0 & 50.0 & 50.2 & n/a & 26.0\,{\scriptsize[22.1, 29.9]} & 24.2\,{\scriptsize[20.4, 28.1]} & 24.0 \\
Lingshu-I-8B & 69.1 & 25.0 & 61.4 & 59.1 & n/a & 0.2 & 0.0 & 24.8 \\
MedGemma-1.5-4B-it & 2.5 & 0.5 & 50.2 & 50.0 & n/a & 25.0\,{\scriptsize[21.4, 28.5]} & 25.4\,{\scriptsize[21.7, 29.2]} & 24.2 \\
LLaVA-Med-v1.5-Mistral-7B & n/a & 0.0 & 0.0 & 0.0 & n/a & 24.0\,{\scriptsize[20.3, 27.6]} & 24.2\,{\scriptsize[20.7, 27.8]} & 24.6 \\
\addlinespace[2pt]\multicolumn{9}{@{}l}{\textit{Pathology}} \\
Patho-R1-7B & 68.4 & 39.0 & 67.4 & 57.8 & n/a & 0.0 & 0.0 & 24.8 \\
Patho-R1-3B & 3.7 & 2.5 & 47.9 & 38.2 & n/a & 0.0 & 0.0 & 0.0 \\
CLOVER-Qwen2.5-VL & 100.0 & 89.5 & 67.3 & 50.0 & n/a & 23.4\,{\scriptsize[19.5, 27.3]} & 24.2\,{\scriptsize[20.3, 28.2]} & 23.4 \\
ScaleReasoner-R1 & 76.4 & 45.0 & 69.4 & 59.3 & -9.80 & 0.0 & 0.0 & 24.6 \\
PathGen-LLaVA & 39.1 & 15.0 & 56.6 & 59.0 & n/a & 0.0 & 0.0 & 0.0 \\
Quilt-LLaVA-v1.5-7B & 0.0 & 0.0 & 50.0 & 50.0 & n/a & 25.0\,{\scriptsize[21.2, 28.8]} & 25.0\,{\scriptsize[21.3, 28.9]} & 23.2 \\

\bottomrule
\end{tabular}
\end{adjustbox}
\endgroup
\end{table}

\textbf{Removing the stain} by colour deconvolution makes
``negative'' the correct answer by construction.
\txtCtrlRefFullFlipNames{} call no image stained after removal; \nw{\numCtrlRefNPartFlip} others still call
\numCtrlRefPartStillMin--\numCtrlRefPartStillMax\% stained and only
\numCtrlRefPartRMin--\numCtrlRefPartRMax\% of real negative images negative: they lean towards ``stained''
whatever is shown. The remaining generative VLM calls no unedited image stained, so the share is not defined for it
(n/a in Table~\ref{tab:ctrl}).

\textbf{Shuffling tiles} of 16 pixels keeps every pixel, and
so the probe's answer, and removes the cells. On this sample, half of whose stained images were chosen
because the probe misses them, \txtCtrlRefExceedNames{} exceed the probe by at least 3 points
(\numCtrlRefExceedMarginMin--\numCtrlRefExceedMarginMax{}) and keep
\numCtrlRefExceedRetMin--\numCtrlRefExceedRetMax{} of that margin after shuffling, so it is available
from colour.

\textbf{Naming the gene} (a separate draw of 1{,}000 cores, 500 of them labelled negative). Given an image labelled
negative and four gene names that share tissue and all three
labels, no generative VLM chooses the right gene for more than \numCtrlRefCNegMax\% of the unedited images or
\numCtrlRefDMax\% after stain removal (chance 25\%), so there is no sign that individual images are recognised.

\textbf{Stronger cell-free lines.} Three further lines see no cells
(Section~\ref{sec:lines}; Table~\ref{tab:colourlines}). For negative versus stained none
is above the five-statistic probe by as much as one point, so on the full test set the probe does not understate
colour there; on the 1{,}000 control images the shuffled-tile probes reach a median balanced accuracy of
\numClCtrlShufMed\% against \numClCtrlProbe\% for the probe.
For strata-weighted location accuracy the shuffled-tile encoder probes are far above the
five-statistic probe and close to the same probes on the unshuffled image, so this
measure separates generative VLMs from the five colour statistics, not from local texture.

\begin{table}[t]
\centering
\caption{\textbf{Stronger cell-free lines on the HPA test set (cancer cores),} all
fitted on the development set, not zero-shot. Stained: negative versus stained (\%); Within one: intensity within
one level (\%); $\kappa$: quadratic-weighted, intensity; Location: four-way accuracy (\%), natural-prevalence
weights and ten strata weighted equally. Encoder rows: \numClNEnc{} frozen encoders with a linear read-out on
the 1{,}024-pixel image, 16-pixel tiles shuffled or intact.}
\label{tab:colourlines}
\begingroup\tablesetup
\begin{adjustbox}{max width=\linewidth}
\begin{tabular}{@{}lccccc@{}}
\toprule
\textbf{Line} & \textbf{Stained} & \textbf{Within one} & \textbf{$\kappa$} & \textbf{Location, natural} & \textbf{Location, strata-weighted} \\
\midrule
Colour-only probe (five statistics) & 81.5 & 91.3 & 0.70 & 68.6 & 46.1 \\
One statistic, one threshold & 72.9 & -- & -- & -- & -- \\
Colour histogram & 79.7 & 90.6 & 0.67 & 67.6 & 54.5 \\
Encoders, tiles shuffled, median [min, max] & 77.8\,{\scriptsize[74.3, 81.9]} & 93.3\,{\scriptsize[91.7, 95.7]} & 0.67\,{\scriptsize[0.64, 0.75]} & 65.1\,{\scriptsize[54.1, 73.9]} & 64.6\,{\scriptsize[55.4, 72.5]} \\
Encoders, intact image at 1{,}024 pixels, median [min, max] & 78.3\,{\scriptsize[71.5, 82.4]} & 93.7\,{\scriptsize[90.9, 95.9]} & 0.69\,{\scriptsize[0.60, 0.75]} & 66.1\,{\scriptsize[60.7, 73.3]} & 66.4\,{\scriptsize[61.5, 72.6]} \\

\bottomrule
\end{tabular}
\end{adjustbox}
\endgroup
\end{table}

\input{sections/results_new}

%% file: sections/harder_results.tex
\subsection{\bench: every generative VLM on every group}
\label{sec:mainresults}

Tables~\ref{tab:mainread} to~\ref{tab:mainknow} give the headline measure of every task group of \bench{} for
each of the \numNPaperModels{} openly released generative VLMs, under the number of questions, the simple reference and
the colour line of Table~\ref{tab:main}, followed in Section~\ref{sec:hardresults} by the per-group and per-model
results on IHCBench-Hard. The subsequent subsections report the accompanying calibration tasks and diagnostic controls.

\begin{figure}[p]
\centering
\includegraphics[width=\linewidth]{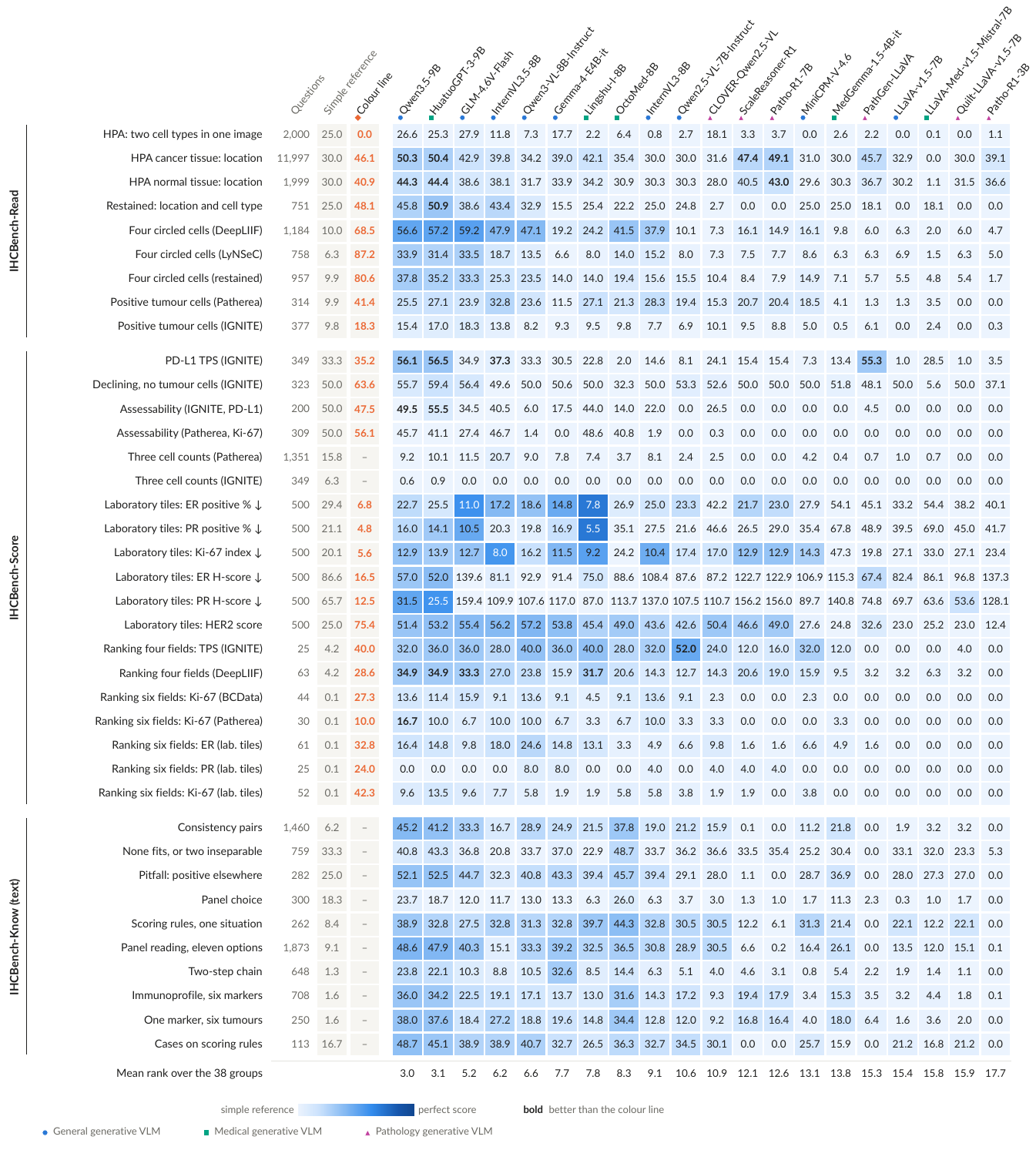}
\caption{\textbf{The \numNPaperModels{} generative VLMs on the \numMnGroups{} task groups of \bench, score by score.}
Headline measure of each group in \%; rows marked $\downarrow$ are errors in points. Columns are ordered by mean rank
over the \numMnGroups{} groups (bottom row; 1 is best, ties share the average rank, and a generative VLM that is not
ranked on a group, Appendix~\ref{sec:scoring}, takes the last place there); the symbol before each name gives the
family. Left: number of questions, simple reference and colour line. In each row the shade runs from the simple
reference (lightest) to a perfect score (darkest). Bold: numerically better than the colour line of the row.}
\label{fig:mainheat}
\end{figure}

\begin{table}[t]
\centering
\caption{\textbf{\partRead, per generative VLM} (\%). Paired: both questions of an image correct. Cancer, Normal:
strata-weighted accuracy of location (the strata of location and intensity weighted equally). Loc.\ + cell: location and stained cell type
both correct, balanced over the answer classes. Circled cells: all four judged correctly. Bold: best of the column;
underlined: second best.}
\label{tab:mainread}
\begingroup\tablesetup
\begin{adjustbox}{max width=\linewidth}
\begin{tabular}{@{}l ccc c ccc cc@{}}
\toprule
 & \multicolumn{3}{c}{\textbf{HPA}} & \textbf{Restained} & \multicolumn{3}{c}{\textbf{Four circled cells: positive}} & \multicolumn{2}{c}{\textbf{Positive tumour cells}} \\
\cmidrule(lr){2-4}\cmidrule(lr){5-5}\cmidrule(lr){6-8}\cmidrule(lr){9-10}
\textbf{Generative VLM} & Paired & Cancer & Normal & Loc.\ + cell & DeepLIIF & LyNSeC & Restained & Patherea & IGNITE \\
\midrule
Questions & 2{,}000 & 11{,}997 & 1{,}999 & 751 & 1{,}184 & 758 & 957 & 314 & 377 \\
Simple reference & 25.0 & 30.0 & 30.0 & 25.0 & 10.0 & 6.3 & 9.9 & 9.9 & 9.8 \\
Colour line & 0.0 & 46.1 & 40.9 & 48.1 & 68.5 & 87.2 & 80.6 & 41.4 & 18.3 \\
\midrule
\addlinespace[2pt]\multicolumn{10}{@{}l}{\textit{General}} \\
Qwen3.5-9B & \underline{26.6} & \underline{50.3} & \underline{44.3} & \underline{45.8} & 56.6 & \textbf{33.9} & \textbf{37.8} & 25.5 & 15.4 \\
Gemma-4-E4B-it & 17.7 & 39.0 & 33.9 & 15.5 & 19.2 & 6.6 & 14.0 & 11.5 & 9.3 \\
MiniCPM-V-4.6 & 0.0 & 31.0 & 29.6 & 25.0 & 16.1 & 8.6 & 14.9 & 18.5 & 5.0 \\
GLM-4.6V-Flash & \textbf{27.9} & 42.9 & 38.6 & 38.6 & \textbf{59.2} & \underline{33.5} & 33.3 & 23.9 & \textbf{18.3} \\
Qwen3-VL-8B-Instruct & 7.3 & 34.2 & 31.7 & 32.9 & 47.1 & 13.5 & 23.5 & 23.6 & 8.2 \\
InternVL3.5-8B & 11.8 & 39.8 & 38.1 & 43.4 & 47.9 & 18.7 & 25.3 & \textbf{32.8} & 13.8 \\
\addlinespace[2pt]\multicolumn{10}{@{}l}{\textit{General (earlier)}} \\
LLaVA-v1.5-7B & 0.0 & 32.9 & 30.2 & 0.0 & 6.3 & 6.9 & 5.5 & 1.3 & 0.0 \\
Qwen2.5-VL-7B-Instruct & 2.7 & 30.0 & 30.3 & 24.8 & 10.1 & 8.0 & 15.5 & 19.4 & 6.9 \\
InternVL3-8B & 0.8 & 30.0 & 30.3 & 25.0 & 37.9 & 15.2 & 15.6 & \underline{28.3} & 7.7 \\
\addlinespace[2pt]\multicolumn{10}{@{}l}{\textit{Medical}} \\
HuatuoGPT-3-9B & 25.3 & \textbf{50.4} & \textbf{44.4} & \textbf{50.9} & \underline{57.2} & 31.4 & \underline{35.2} & 27.1 & \underline{17.0} \\
OctoMed-8B & 6.4 & 35.4 & 30.9 & 22.2 & 41.5 & 14.0 & 19.4 & 21.3 & 9.8 \\
Lingshu-I-8B & 2.2 & 42.1 & 34.2 & 25.4 & 24.2 & 8.0 & 14.0 & 27.1 & 9.5 \\
MedGemma-1.5-4B-it & 2.6 & 30.0 & 30.3 & 25.0 & 9.8 & 6.3 & 7.1 & 4.1 & 0.5 \\
LLaVA-Med-v1.5-Mistral-7B & 0.1 & 0.0 & 1.1 & 18.1 & 2.0 & 1.5 & 4.8 & 3.5 & 2.4 \\
\addlinespace[2pt]\multicolumn{10}{@{}l}{\textit{Pathology}} \\
Patho-R1-7B & 3.7 & 49.1 & 43.0 & 0.0 & 14.9 & 7.7 & 7.9 & 20.4 & 8.8 \\
Patho-R1-3B & 1.1 & 39.1 & 36.6 & 0.0 & 4.7 & 5.0 & 1.7 & 0.0 & 0.3 \\
CLOVER-Qwen2.5-VL & 18.1 & 31.6 & 28.0 & 2.7 & 7.3 & 7.3 & 10.4 & 15.3 & 10.1 \\
ScaleReasoner-R1 & 3.3 & 47.4 & 40.5 & 0.0 & 16.1 & 7.5 & 8.4 & 20.7 & 9.5 \\
PathGen-LLaVA & 2.2 & 45.7 & 36.7 & 18.1 & 6.0 & 6.3 & 5.7 & 1.3 & 6.1 \\
Quilt-LLaVA-v1.5-7B & 0.0 & 30.0 & 31.5 & 0.0 & 6.0 & 6.3 & 5.4 & 0.0 & 0.0 \\

\bottomrule
\end{tabular}
\end{adjustbox}
\endgroup
\end{table}

\begin{table}[t]
\centering
\caption{\textbf{\partScore{} on public sources, per generative VLM} (\%). TPS: right category and within 10 points,
balanced over the categories. Declining: balanced accuracy over fields without and with tumour cells.
Assessability: balanced over fields whose tumour cells are all negative and fields without tumour cells (PD-L1 on
IGNITE, Ki-67 on Patherea). Counting: all three counts within tolerance. Ranking: whole order correct; the colour
line orders the fields by the estimate of the colour-only probe. Bold: best of the column; underlined: second
best.}
\label{tab:mainscorea}
\begingroup\tablesetup
\begin{adjustbox}{max width=\linewidth}
\begin{tabular}{@{}l cc cc cc cc cc@{}}
\toprule
 & \multicolumn{2}{c}{\textbf{PD-L1 (IGNITE)}} & \multicolumn{2}{c}{\textbf{Assessability}} & \multicolumn{2}{c}{\textbf{Counting}} & \multicolumn{2}{c}{\textbf{Ranking four fields}} & \multicolumn{2}{c}{\textbf{Ranking six fields}} \\
\cmidrule(lr){2-3}\cmidrule(lr){4-5}\cmidrule(lr){6-7}\cmidrule(lr){8-9}\cmidrule(lr){10-11}
\textbf{Generative VLM} & TPS & Declining & PD-L1 & Ki-67 & Patherea & IGNITE & IGNITE & DeepLIIF & BCData & Patherea \\
\midrule
Questions & 349 & 323 & 200 & 309 & 1{,}351 & 349 & 25 & 63 & 44 & 30 \\
Simple reference & 33.3 & 50.0 & 50.0 & 50.0 & 15.8 & 6.3 & 4.2 & 4.2 & 0.1 & 0.1 \\
Colour line & 35.2 & 63.6 & 47.5 & 56.1 & -- & -- & 40.0 & 28.6 & 27.3 & 10.0 \\
\midrule
\addlinespace[2pt]\multicolumn{11}{@{}l}{\textit{General}} \\
Qwen3.5-9B & \underline{56.1} & 55.7 & \underline{49.5} & 45.7 & 9.2 & \underline{0.6} & 32.0 & \textbf{34.9} & \underline{13.6} & \textbf{16.7} \\
Gemma-4-E4B-it & 30.5 & 50.6 & 17.5 & 0.0 & 7.8 & 0.0 & 36.0 & 15.9 & 9.1 & 6.7 \\
MiniCPM-V-4.6 & 7.3 & 50.0 & 0.0 & 0.0 & 4.2 & 0.0 & 32.0 & 15.9 & 2.3 & 0.0 \\
GLM-4.6V-Flash & 34.9 & \underline{56.4} & 34.5 & 27.4 & \underline{11.5} & 0.0 & 36.0 & \underline{33.3} & \textbf{15.9} & 6.7 \\
Qwen3-VL-8B-Instruct & 33.3 & 50.0 & 6.0 & 1.4 & 9.0 & 0.0 & \underline{40.0} & 23.8 & \underline{13.6} & \underline{10.0} \\
InternVL3.5-8B & 37.3 & 49.6 & 40.5 & \underline{46.7} & \textbf{20.7} & 0.0 & 28.0 & 27.0 & 9.1 & \underline{10.0} \\
\addlinespace[2pt]\multicolumn{11}{@{}l}{\textit{General (earlier)}} \\
LLaVA-v1.5-7B & 1.0 & 50.0 & 0.0 & 0.0 & 1.0 & 0.0 & 0.0 & 3.2 & 0.0 & 0.0 \\
Qwen2.5-VL-7B-Instruct & 8.1 & 53.3 & 0.0 & 0.0 & 2.4 & 0.0 & \textbf{52.0} & 12.7 & 9.1 & 3.3 \\
InternVL3-8B & 14.6 & 50.0 & 22.0 & 1.9 & 8.1 & 0.0 & 32.0 & 14.3 & \underline{13.6} & \underline{10.0} \\
\addlinespace[2pt]\multicolumn{11}{@{}l}{\textit{Medical}} \\
HuatuoGPT-3-9B & \textbf{56.5} & \textbf{59.4} & \textbf{55.5} & 41.1 & 10.1 & \textbf{0.9} & 36.0 & \textbf{34.9} & 11.4 & \underline{10.0} \\
OctoMed-8B & 2.0 & 32.3 & 14.0 & 40.8 & 3.7 & 0.0 & 28.0 & 20.6 & 9.1 & 6.7 \\
Lingshu-I-8B & 22.8 & 50.0 & 44.0 & \textbf{48.6} & 7.4 & 0.0 & \underline{40.0} & 31.7 & 4.5 & 3.3 \\
MedGemma-1.5-4B-it & 13.4 & 51.8 & 0.0 & 0.0 & 0.4 & 0.0 & 12.0 & 9.5 & 0.0 & 3.3 \\
LLaVA-Med-v1.5-Mistral-7B & 28.5 & 5.6 & 0.0 & 0.0 & 0.7 & 0.0 & 0.0 & 6.3 & 0.0 & 0.0 \\
\addlinespace[2pt]\multicolumn{11}{@{}l}{\textit{Pathology}} \\
Patho-R1-7B & 15.4 & 50.0 & 0.0 & 0.0 & 0.0 & 0.0 & 16.0 & 19.0 & 0.0 & 0.0 \\
Patho-R1-3B & 3.5 & 37.1 & 0.0 & 0.0 & 0.0 & 0.0 & 0.0 & 0.0 & 0.0 & 0.0 \\
CLOVER-Qwen2.5-VL & 24.1 & 52.6 & 26.5 & 0.3 & 2.5 & 0.0 & 24.0 & 14.3 & 2.3 & 3.3 \\
ScaleReasoner-R1 & 15.4 & 50.0 & 0.0 & 0.0 & 0.0 & 0.0 & 12.0 & 20.6 & 0.0 & 0.0 \\
PathGen-LLaVA & 55.3 & 48.1 & 4.5 & 0.0 & 0.7 & 0.0 & 0.0 & 3.2 & 0.0 & 0.0 \\
Quilt-LLaVA-v1.5-7B & 1.0 & 50.0 & 0.0 & 0.0 & 0.0 & 0.0 & 4.0 & 3.2 & 0.0 & 0.0 \\

\bottomrule
\end{tabular}
\end{adjustbox}
\endgroup
\end{table}

\begin{table}[t]
\centering
\caption{\textbf{\partScore{} on laboratory tiles, per generative VLM.} Positive percentage and H-score: MAE in
percentage points (H-score: 0--300); the simple reference is the error of a constant answer and the colour line is
fitted with one slide left out. Score: exact four-tier HER2 score (\%). Ranking six fields: whole order correct
(\%). Bold: best of the column; underlined: second best.}
\label{tab:mainscoreb}
\begingroup\tablesetup
\begin{adjustbox}{max width=\linewidth}
\begin{tabular}{@{}l ccc cc c ccc@{}}
\toprule
 & \multicolumn{3}{c}{\textbf{Positive \%}} & \multicolumn{2}{c}{\textbf{H-score}} & \textbf{Score} & \multicolumn{3}{c}{\textbf{Ranking six fields}} \\
\cmidrule(lr){2-4}\cmidrule(lr){5-6}\cmidrule(lr){7-7}\cmidrule(lr){8-10}
\textbf{Generative VLM} & ER $\downarrow$ & PR $\downarrow$ & Ki-67 $\downarrow$ & ER $\downarrow$ & PR $\downarrow$ & HER2 & ER & PR & Ki-67 \\
\midrule
Questions & 500 & 500 & 500 & 500 & 500 & 500 & 61 & 25 & 52 \\
Simple reference & 29.4 & 21.1 & 20.1 & 86.6 & 65.7 & 25.0 & 0.1 & 0.1 & 0.1 \\
Colour line & 6.8 & 4.8 & 5.6 & 16.5 & 12.5 & 75.4 & 32.8 & 24.0 & 42.3 \\
\midrule
\addlinespace[2pt]\multicolumn{10}{@{}l}{\textit{General}} \\
Qwen3.5-9B & 22.7 & 16.0 & 12.9 & \underline{57.0} & \underline{31.5} & 51.4 & 16.4 & 0.0 & \underline{9.6} \\
Gemma-4-E4B-it & 14.8 & 16.9 & 11.5 & 91.4 & 117.0 & 53.8 & 14.8 & \textbf{8.0} & 1.9 \\
MiniCPM-V-4.6 & 27.9 & 35.4 & 14.3 & 106.9 & 89.7 & 27.6 & 6.6 & 0.0 & 3.8 \\
GLM-4.6V-Flash & \underline{11.0} & \underline{10.5} & 12.7 & 139.6 & 159.4 & 55.4 & 9.8 & 0.0 & \underline{9.6} \\
Qwen3-VL-8B-Instruct & 18.6 & 19.8 & 16.2 & 92.9 & 107.6 & \textbf{57.2} & \textbf{24.6} & \textbf{8.0} & 5.8 \\
InternVL3.5-8B & 17.2 & 20.3 & \textbf{8.0} & 81.1 & 109.9 & \underline{56.2} & \underline{18.0} & 0.0 & 7.7 \\
\addlinespace[2pt]\multicolumn{10}{@{}l}{\textit{General (earlier)}} \\
LLaVA-v1.5-7B & 33.2 & 39.5 & 27.1 & 82.4 & 69.7 & 23.0 & 0.0 & 0.0 & 0.0 \\
Qwen2.5-VL-7B-Instruct & 23.3 & 21.6 & 17.4 & 87.6 & 107.5 & 42.6 & 6.6 & 0.0 & 3.8 \\
InternVL3-8B & 25.0 & 27.5 & 10.4 & 108.4 & 137.0 & 43.6 & 4.9 & \underline{4.0} & 5.8 \\
\addlinespace[2pt]\multicolumn{10}{@{}l}{\textit{Medical}} \\
HuatuoGPT-3-9B & 25.5 & 14.1 & 13.9 & \textbf{52.0} & \textbf{25.5} & 53.2 & 14.8 & 0.0 & \textbf{13.5} \\
OctoMed-8B & 26.9 & 35.1 & 24.2 & 88.6 & 113.7 & 49.0 & 3.3 & 0.0 & 5.8 \\
Lingshu-I-8B & \textbf{7.8} & \textbf{5.5} & \underline{9.2} & 75.0 & 87.0 & 45.4 & 13.1 & 0.0 & 1.9 \\
MedGemma-1.5-4B-it & 54.1 & 67.8 & 47.3 & 115.3 & 140.8 & 24.8 & 4.9 & 0.0 & 0.0 \\
LLaVA-Med-v1.5-Mistral-7B & 54.4 & 69.0 & 33.0 & 86.1 & 63.6 & 25.2 & 0.0 & 0.0 & 0.0 \\
\addlinespace[2pt]\multicolumn{10}{@{}l}{\textit{Pathology}} \\
Patho-R1-7B & 23.0 & 29.0 & 12.9 & 122.9 & 156.0 & 49.0 & 1.6 & \underline{4.0} & 0.0 \\
Patho-R1-3B & 40.1 & 41.7 & 23.4 & 137.3 & 128.1 & 12.4 & 0.0 & 0.0 & 0.0 \\
CLOVER-Qwen2.5-VL & 42.2 & 46.6 & 17.0 & 87.2 & 110.7 & 50.4 & 9.8 & \underline{4.0} & 1.9 \\
ScaleReasoner-R1 & 21.7 & 26.5 & 12.9 & 122.7 & 156.2 & 46.6 & 1.6 & \underline{4.0} & 1.9 \\
PathGen-LLaVA & 45.1 & 48.9 & 19.8 & 67.4 & 74.8 & 32.6 & 1.6 & 0.0 & 0.0 \\
Quilt-LLaVA-v1.5-7B & 38.2 & 45.0 & 27.1 & 96.8 & 53.6 & 23.0 & 0.0 & 0.0 & 0.0 \\

\bottomrule
\end{tabular}
\end{adjustbox}
\endgroup
\end{table}

\begin{table}[t]
\centering
\caption{\textbf{\partKnow, per generative VLM} (closed book, \%). Pairs: both questions of a consistency pair
correct. None/tie: no diagnosis fits, or two cannot be separated. Pitfall: marker also positive in an unexpected
diagnosis. Choice: exactly the useful markers selected; its simple reference is a rule from priors that ignores the
diagnoses. Rules: both questions on one clinical situation correct. Reading: the diagnosis among ten near ones or
none. Chain: the two open diagnoses and the marker that separates them. Profile, Marker: all six options judged
correctly. Cases: pathologist-reviewed multi-step cases on scoring rules
(Section~\ref{sec:newgroups}). Bold: best of the column; underlined: second best.}
\label{tab:mainknow}
\begingroup\tablesetup
\begin{adjustbox}{max width=\linewidth}
\begin{tabular}{@{}l cc c c c cccc c@{}}
\toprule
 & \multicolumn{2}{c}{\textbf{Multi-step questions}} & \textbf{Pitfall} & \textbf{Panel} & \textbf{Rules} & \multicolumn{4}{c}{\textbf{Panel reading and profiles}} & \textbf{Rules} \\
\cmidrule(lr){2-3}\cmidrule(lr){4-4}\cmidrule(lr){5-5}\cmidrule(lr){6-6}\cmidrule(lr){7-10}\cmidrule(lr){11-11}
\textbf{Generative VLM} & Pairs & None/tie & Pitfall & Choice & Rules & Reading & Chain & Profile & Marker & Cases \\
\midrule
Questions & 1{,}460 & 759 & 282 & 300 & 262 & 1{,}873 & 648 & 708 & 250 & 113 \\
Simple reference & 6.2 & 33.3 & 25.0 & 18.3 & 8.4 & 9.1 & 1.3 & 1.6 & 1.6 & 16.7 \\
Colour line & -- & -- & -- & -- & -- & -- & -- & -- & -- & -- \\
\midrule
\addlinespace[2pt]\multicolumn{11}{@{}l}{\textit{General}} \\
Qwen3.5-9B & \textbf{45.2} & 40.8 & \underline{52.1} & \underline{23.7} & 38.9 & \textbf{48.6} & \underline{23.8} & \textbf{36.0} & \textbf{38.0} & \textbf{48.7} \\
Gemma-4-E4B-it & 24.9 & 37.0 & 43.3 & 13.3 & 32.8 & 39.2 & \textbf{32.6} & 13.7 & 19.6 & 32.7 \\
MiniCPM-V-4.6 & 11.2 & 25.2 & 28.7 & 1.7 & 31.3 & 16.4 & 0.8 & 3.4 & 4.0 & 25.7 \\
GLM-4.6V-Flash & 33.3 & 36.8 & 44.7 & 12.0 & 27.5 & 40.3 & 10.3 & 22.5 & 18.4 & 38.9 \\
Qwen3-VL-8B-Instruct & 28.9 & 33.7 & 40.8 & 13.0 & 31.3 & 33.3 & 10.5 & 17.1 & 18.8 & 40.7 \\
InternVL3.5-8B & 16.7 & 20.8 & 32.3 & 11.7 & 32.8 & 15.1 & 8.8 & 19.1 & 27.2 & 38.9 \\
\addlinespace[2pt]\multicolumn{11}{@{}l}{\textit{General (earlier)}} \\
LLaVA-v1.5-7B & 1.9 & 33.1 & 28.0 & 0.3 & 22.1 & 13.5 & 1.9 & 3.2 & 1.6 & 21.2 \\
Qwen2.5-VL-7B-Instruct & 21.2 & 36.2 & 29.1 & 3.7 & 30.5 & 28.9 & 5.1 & 17.2 & 12.0 & 34.5 \\
InternVL3-8B & 19.0 & 33.7 & 39.4 & 6.3 & 32.8 & 30.8 & 6.3 & 14.3 & 12.8 & 32.7 \\
\addlinespace[2pt]\multicolumn{11}{@{}l}{\textit{Medical}} \\
HuatuoGPT-3-9B & \underline{41.2} & \underline{43.3} & \textbf{52.5} & 18.7 & 32.8 & \underline{47.9} & 22.1 & \underline{34.2} & \underline{37.6} & \underline{45.1} \\
OctoMed-8B & 37.8 & \textbf{48.7} & 45.7 & \textbf{26.0} & \textbf{44.3} & 36.5 & 14.4 & 31.6 & 34.4 & 36.3 \\
Lingshu-I-8B & 21.5 & 22.9 & 39.4 & 6.3 & \underline{39.7} & 32.5 & 8.5 & 13.0 & 14.8 & 26.5 \\
MedGemma-1.5-4B-it & 21.8 & 30.4 & 36.9 & 11.3 & 21.4 & 26.1 & 5.4 & 15.3 & 18.0 & 15.9 \\
LLaVA-Med-v1.5-Mistral-7B & 3.2 & 32.0 & 27.3 & 1.0 & 12.2 & 12.0 & 1.4 & 4.4 & 3.6 & 16.8 \\
\addlinespace[2pt]\multicolumn{11}{@{}l}{\textit{Pathology}} \\
Patho-R1-7B & 0.0 & 35.4 & 0.0 & 1.0 & 6.1 & 0.2 & 3.1 & 17.9 & 16.4 & 0.0 \\
Patho-R1-3B & 0.0 & 5.3 & 0.0 & 0.0 & 0.0 & 0.1 & 0.0 & 0.1 & 0.0 & 0.0 \\
CLOVER-Qwen2.5-VL & 15.9 & 36.6 & 28.0 & 3.0 & 30.5 & 30.5 & 4.0 & 9.3 & 9.2 & 30.1 \\
ScaleReasoner-R1 & 0.1 & 33.5 & 1.1 & 1.3 & 12.2 & 6.6 & 4.6 & 19.4 & 16.8 & 0.0 \\
PathGen-LLaVA & 0.0 & 0.0 & 0.0 & 2.3 & 0.0 & 0.0 & 2.2 & 3.5 & 6.4 & 0.0 \\
Quilt-LLaVA-v1.5-7B & 3.2 & 23.3 & 27.0 & 1.7 & 22.1 & 15.1 & 1.1 & 1.8 & 2.0 & 21.2 \\

\bottomrule
\end{tabular}
\end{adjustbox}
\endgroup
\end{table}

\subsection{IHCBench-Hard}
\label{sec:hardresults}

Table~\ref{tab:hd} gives each group of IHCBench-Hard (Section~\ref{sec:hard}) beside the same group in full;
Tables~\ref{tab:hdread} to~\ref{tab:hdknow} list the \numNPaperModels{} baseline openly released generative VLMs and
the three smaller closed-source tiers, while Appendix~\ref{sec:suppheldout} (Tables~\ref{tab:suppheldout}
and~\ref{tab:suppclosed}) reports the \nw{\numSpHoNDone} larger openly released generative VLMs
(\numSpHeldoutParamsMin--\numSpHeldoutParamsMax{}B) and all six closed-source generative VLMs across both tiers. On
the subset the best score that
the \numNPaperModels{} generative VLMs reach on a group is close to the best on the full group: within 5 points in
\numHdNBestDiffWithinFive{} of the \numHdAccGroups{} groups with an accuracy-type measure (largest difference
\numHdBestDiffMax{} points; highest subset score \numHdNaBest\% on declining, against \numMnNaBest\% on the full
group).
The median differs more, by up to 10.0 points (panel reading with eleven options: 17.5\% against 27.5\%). On the
\nw{\numMnErrGroups} error groups the lowest error is within 0.7 points of that on the full group for the three
positive percentages; for the H-scores it is 33.0 against 52.0 (ER) and 31.7 against 25.5 (PR).

\textbf{Closed-source generative VLMs (smaller tier; both tiers in Appendix~\ref{sec:suppheldout}).} All six
closed-source generative VLMs and all \nw{\numSpHoNDone} larger openly released generative VLMs answered every one of
the \numHdQuestions{} questions across the \numHdGroups{} groups. For the three smaller closed-source tiers (Claude
Haiku 5.5, GPT-5.6 Luna and Gemini 3.5 Flash-Lite; last rows of Tables~\ref{tab:hdread} to~\ref{tab:hdknow}), scores
exceed the best of the \numNPaperModels{} in \numHdCHaikuNBest, \numHdCLunaNBest{} and
\numHdCFlashNBest{} groups, among them \numHdCHaikuNBestText, \numHdCLunaNBestText{} and \numHdCFlashNBestText{} of
the \nw{\numHdNClosedTextGroups} text groups, and are better than the colour line in \numHdCHaikuNAbove,
\numHdCLunaNAbove{} and \numHdCFlashNAbove{} of the \numHdNClosedWithColour{} groups that have one, the paired
questions aside, where a colour read-out scores 0 by construction (at most \nw{\numHdCOpenMaxAbove} for one of the
\numNPaperModels). On \partKnow{} the best of the three reaches \numHdCTextBestMin--\numHdCTextBestMax\% across the
\nw{\numHdCNTextAccGroups} text groups (part means \numSpAggHardKnowFlash--\numSpAggHardKnowLuna\%, against
\numSpAggHardKnowBest\% for the best of the \numNPaperModels), whereas image performance remains low across
cell-grounded quantification (part means \numSpAggHardReadLuna--\numSpAggHardReadHaiku\% on \partRead{} and
\numSpAggHardScoreLuna--\numSpAggHardScoreFlash\% on \partScore), including the paired HPA questions (at most
\numHdCPairMax\%; best of the \numNPaperModels{} \numHdCPairOpenBest\%), four circled cells on the restained sections
and on IGNITE (at most \numHdCCsetThreeBestMin\% and \numHdCTpickIgMax\%), the PD-L1 tumour proportion score (at most
\numHdCTpsMax\%), the three PD-L1 cell counts (at most \numHdCCountIgMax\%) and the three six-field ranking groups on
laboratory tiles (at most \numHdCRankSixLabMax\%). All three exceed the rule from priors on panel choice
(\numHdKbSelectHaiku\%, \numHdKbSelectLuna\% and \numHdKbSelectFlash\% against \numHdKbSelectSimple\%). On the
\nw{\numHdNClosedLabGroups} groups on laboratory tiles none of them is better than the colour line: the HER2 score is
right for at most \numHdCLabHerMax\% of the tiles against \numHdLabHerColour\% for colour, and on these
\nw{\numHdNClosedLabGroups} groups the three are better than the best of the \numNPaperModels{} in
\numHdCHaikuNBestLab, \numHdCLunaNBestLab{} and \numHdCFlashNBestLab. Under the vendors' default settings two of the
three closed-source generative VLMs reason before answering, whereas reasoning switches are off for the
\numNPaperModels{} openly released ones in the main protocol (Section~\ref{sec:models},
Appendix~\ref{sec:suppthink}). Across the \nw{\numHdNClosedTextGroups} text groups (where DeepSeek-V4.1-Flash High and
GPT-5.6 Sol assisted in source reading and case checking prior to pathologist review), GPT-5.6 Luna scores higher than
Claude Haiku 5.5 in \nw{\numHdCLunaOverHaikuText} groups (including \numHdCCaseLuna\% against \numHdCCaseHaiku\% on the
cases; Gemini 3.5 Flash-Lite \numHdCCaseFlash\%) and ties with it in the remaining \nw{\numHdCLunaTieHaikuText}
(\numHdCKbPairMax\% on the consistency pairs).

\begin{table}[t]
\centering
\caption{\textbf{IHCBench-Hard, per group.} $n$: scored questions in the subset (assessability: 150 questions
drawn, 76 in the two scored classes). Simple and Colour as in
Table~\ref{tab:main}, computed on the subset; for the four circled cells on DeepLIIF and LyNSeC the constant answer
is the most frequent one of the full group. Median and best of the \numNPaperModels{} generative VLMs on the
subset; Full: their best on the full group; Closed: best of the three smaller closed-source generative VLMs.
Accuracy-type measures in \%; MAE in percentage points (H-score: 0--300). A dash: no such line.}
\label{tab:hd}
\begingroup\tablesetup\fontsize{7.9}{9.5}\selectfont\setlength{\tabcolsep}{3.8pt}
\begin{tabular}{@{}l r r r r r r r@{}}
\toprule
\textbf{Group} & \textbf{$n$} & \textbf{Simple} & \textbf{Colour} & \textbf{Median} & \textbf{Best} & \textbf{Full} & \textbf{Closed} \\
\midrule
\multicolumn{8}{@{}l}{\textit{\partRead}} \\
HPA: two cell types in one image & 150 & 25.0 & 0.0 & 3.3 & 29.3 & 27.9 & 34.7 \\
Restained: location and cell type & 150 & 25.0 & 52.1 & 22.3 & 52.9 & 50.9 & 83.3 \\
Four circled cells (DeepLIIF) & 150 & 6.2 & 70.0 & 19.0 & 60.0 & 59.2 & 62.7 \\
Four circled cells (LyNSeC) & 150 & 6.7 & 84.0 & 7.3 & 34.7 & 33.9 & 66.7 \\
Four circled cells (restained) & 150 & 10.7 & 81.3 & 12.3 & 36.7 & 37.8 & 58.7 \\
Positive tumour cells (IGNITE) & 150 & 16.7 & 16.7 & 7.7 & 17.3 & 18.3 & 34.0 \\
\midrule\multicolumn{8}{@{}l}{\textit{\partScore}} \\
PD-L1 TPS (IGNITE) & 150 & 33.3 & 34.2 & 18.0 & 56.4 & 56.5 & 52.9 \\
Declining, no tumour cells (IGNITE) & 150 & 50.0 & 58.5 & 50.0 & 60.5 & 59.4 & 69.0 \\
Assessability (IGNITE, PD-L1) & 76 & 50.0 & 39.5 & 3.9 & 53.9 & 55.5 & 67.1 \\
Three cell counts (IGNITE) & 150 & 5.3 & -- & 0.0 & 1.3 & 0.9 & 1.3 \\
Laboratory tiles: ER positive \% & 50 & 23.4 & 7.0 & 31.3 & 7.2 & 7.8 & 10.4 \\
Laboratory tiles: PR positive \% & 50 & 23.0 & 4.4 & 23.6 & 6.2 & 5.5 & 7.4 \\
Laboratory tiles: Ki-67 index & 50 & 16.7 & 5.9 & 14.7 & 8.6 & 8.0 & 6.5 \\
Laboratory tiles: ER H-score & 50 & 73.4 & 16.1 & 103.9 & 33.0 & 52.0 & 24.7 \\
Laboratory tiles: PR H-score & 50 & 74.4 & 10.9 & 99.9 & 31.7 & 25.5 & 22.3 \\
Laboratory tiles: HER2 score & 50 & 25.0 & 74.0 & 47.0 & 60.0 & 57.2 & 66.0 \\
Ranking four fields: TPS (IGNITE) & 25 & 4.2 & 40.0 & 28.0 & 52.0 & 52.0 & 36.0 \\
Ranking four fields (DeepLIIF) & 63 & 4.2 & 28.6 & 15.9 & 34.9 & 34.9 & 42.9 \\
Ranking six fields: ER (lab.\ tiles) & 61 & 0.1 & 32.8 & 5.7 & 24.6 & 24.6 & 27.9 \\
Ranking six fields: PR (lab.\ tiles) & 25 & 0.1 & 24.0 & 0.0 & 8.0 & 8.0 & 12.0 \\
Ranking six fields: Ki-67 (lab.\ tiles) & 52 & 0.1 & 42.3 & 1.9 & 13.5 & 13.5 & 21.2 \\
\midrule\multicolumn{8}{@{}l}{\textit{\partKnow}} \\
Consistency pairs & 100 & 6.2 & -- & 19.0 & 42.0 & 45.2 & 82.0 \\
None fits, or two inseparable & 100 & 33.3 & -- & 33.5 & 47.0 & 48.7 & 88.0 \\
Pitfall: positive elsewhere & 100 & 25.0 & -- & 30.0 & 49.0 & 52.5 & 82.0 \\
Panel choice & 79 & 40.5 & -- & 3.8 & 25.3 & 26.0 & 96.2 \\
Scoring rules, one situation & 100 & 10.0 & -- & 28.0 & 42.0 & 44.3 & 90.0 \\
Panel reading, eleven options & 100 & 9.1 & -- & 17.5 & 43.0 & 48.6 & 93.0 \\
Two-step chain & 91 & 1.3 & -- & 5.5 & 34.1 & 32.6 & 93.4 \\
Immunoprofile, six markers & 100 & 1.6 & -- & 12.5 & 34.0 & 36.0 & 78.0 \\
One marker, six tumours & 100 & 1.6 & -- & 14.5 & 38.0 & 38.0 & 81.0 \\
Cases on scoring rules & 95 & 16.7 & -- & 28.9 & 53.7 & 48.7 & 88.4 \\

\bottomrule
\end{tabular}
\endgroup
\end{table}

\begin{table}[t]
\centering
\caption{\textbf{IHCBench-Hard, \partRead, per generative VLM} (\%). Columns as in Table~\ref{tab:mainread}; Tumour:
positive tumour cells among four circled cells (IGNITE). Closed-source: smaller tiers, reported on IHCBench-Hard only
(both tiers in Table~\ref{tab:suppclosed}). Bold: best of
the column; underlined: second best.}
\label{tab:hdread}
\begingroup\tablesetup
\begin{adjustbox}{max width=\linewidth}
\begin{tabular}{@{}l c c ccc c@{}}
\toprule
 & \textbf{HPA} & \textbf{Restained} & \multicolumn{3}{c}{\textbf{Four circled cells: positive}} & \textbf{Tumour} \\
\cmidrule(lr){2-2}\cmidrule(lr){3-3}\cmidrule(lr){4-6}\cmidrule(lr){7-7}
\textbf{Generative VLM} & Paired & Loc.\ + cell & DeepLIIF & LyNSeC & Restained & IGNITE \\
\midrule
Questions & 150 & 150 & 150 & 150 & 150 & 150 \\
Simple reference & 25.0 & 25.0 & 6.2 & 6.7 & 10.7 & 16.7 \\
Colour line & 0.0 & 52.1 & 70.0 & 84.0 & 81.3 & 16.7 \\
\midrule
\addlinespace[2pt]\multicolumn{7}{@{}l}{\textit{General}} \\
Qwen3.5-9B & 28.0 & 45.4 & 59.3 & 34.7 & 34.7 & 16.7 \\
Gemma-4-E4B-it & 17.3 & 15.8 & 20.7 & 6.7 & 14.0 & 8.0 \\
MiniCPM-V-4.6 & 0.0 & 25.0 & 16.0 & 9.3 & 13.3 & 4.7 \\
GLM-4.6V-Flash & 29.3 & 38.8 & 57.3 & 31.3 & 36.7 & 17.3 \\
Qwen3-VL-8B-Instruct & 4.0 & 34.2 & 50.7 & 10.7 & 20.7 & 8.0 \\
InternVL3.5-8B & 6.7 & 42.9 & 46.7 & 15.3 & 24.0 & 14.0 \\
\addlinespace[2pt]\multicolumn{7}{@{}l}{\textit{General (earlier)}} \\
LLaVA-v1.5-7B & 0.0 & 0.0 & 8.7 & 7.3 & 7.3 & 0.0 \\
Qwen2.5-VL-7B-Instruct & 4.0 & 25.0 & 10.0 & 7.3 & 13.3 & 6.7 \\
InternVL3-8B & 2.7 & 25.0 & 33.3 & 12.0 & 11.3 & 7.3 \\
\addlinespace[2pt]\multicolumn{7}{@{}l}{\textit{Medical}} \\
HuatuoGPT-3-9B & 24.0 & 52.9 & 60.0 & 31.3 & 30.7 & 16.0 \\
OctoMed-8B & 6.7 & 19.6 & 39.3 & 11.3 & 18.7 & 13.3 \\
Lingshu-I-8B & 2.7 & 25.4 & 28.7 & 6.7 & 14.0 & 13.3 \\
MedGemma-1.5-4B-it & 4.0 & 25.0 & 12.0 & 4.7 & 7.3 & 0.7 \\
LLaVA-Med-v1.5-Mistral-7B & 0.0 & 18.3 & 1.3 & 0.0 & 3.3 & 2.0 \\
\addlinespace[2pt]\multicolumn{7}{@{}l}{\textit{Pathology}} \\
Patho-R1-7B & 2.7 & 0.0 & 18.0 & 7.3 & 6.0 & 7.3 \\
Patho-R1-3B & 1.3 & 0.0 & 6.7 & 3.3 & 3.3 & 0.0 \\
CLOVER-Qwen2.5-VL & 18.7 & 1.7 & 8.0 & 6.0 & 8.7 & 10.7 \\
ScaleReasoner-R1 & 2.7 & 0.0 & 20.0 & 7.3 & 5.3 & 8.0 \\
PathGen-LLaVA & 2.7 & 15.8 & 8.7 & 4.7 & 4.0 & 4.7 \\
Quilt-LLaVA-v1.5-7B & 0.0 & 0.0 & 8.7 & 4.7 & 4.7 & 0.0 \\
\midrule
\addlinespace[2pt]\multicolumn{7}{@{}l}{\textit{Closed-source}} \\
Claude Haiku 5.5 & \textbf{34.7} & \underline{80.8} & \textbf{62.7} & \underline{65.3} & \textbf{58.7} & \textbf{34.0} \\
GPT-5.6 Luna & 14.7 & 44.6 & 58.0 & \textbf{66.7} & 50.0 & 20.7 \\
Gemini 3.5 Flash-Lite & \underline{32.0} & \textbf{83.3} & \underline{61.3} & 58.0 & \underline{54.0} & \underline{32.0} \\

\bottomrule
\end{tabular}
\end{adjustbox}
\endgroup
\end{table}

\begin{table}[t]
\centering
\caption{\textbf{IHCBench-Hard, \partScore{} on public sources, per generative VLM} (\%). The four PD-L1 columns:
tumour proportion score, declining, assessability and counting, as in Table~\ref{tab:mainscorea}. Closed-source:
smaller tiers, reported on IHCBench-Hard only (both tiers in Table~\ref{tab:suppclosed}); a dash marks a group without
that reference line. Bold: best of the column;
underlined: second best.}
\label{tab:hdscorea}
\begingroup\tablesetup
\begin{adjustbox}{max width=\linewidth}
\begin{tabular}{@{}l cccc cc@{}}
\toprule
 & \multicolumn{4}{c}{\textbf{PD-L1 (IGNITE)}} & \multicolumn{2}{c}{\textbf{Ranking four fields}} \\
\cmidrule(lr){2-5}\cmidrule(lr){6-7}
\textbf{Generative VLM} & TPS & Declining & PD-L1 & IGNITE & IGNITE & DeepLIIF \\
\midrule
Questions & 150 & 150 & 76 & 150 & 25 & 63 \\
Simple reference & 33.3 & 50.0 & 50.0 & 5.3 & 4.2 & 4.2 \\
Colour line & 34.2 & 58.5 & 39.5 & -- & 40.0 & 28.6 \\
\midrule
\addlinespace[2pt]\multicolumn{7}{@{}l}{\textit{General}} \\
Qwen3.5-9B & \textbf{56.4} & 54.0 & 50.0 & \underline{0.7} & 32.0 & 34.9 \\
Gemma-4-E4B-it & 29.0 & 50.0 & 18.4 & 0.0 & 36.0 & 15.9 \\
MiniCPM-V-4.6 & 7.3 & 50.0 & 0.0 & 0.0 & 32.0 & 15.9 \\
GLM-4.6V-Flash & 33.0 & 56.5 & 32.9 & 0.0 & 36.0 & 33.3 \\
Qwen3-VL-8B-Instruct & 34.0 & 50.0 & 5.3 & 0.0 & \underline{40.0} & 23.8 \\
InternVL3.5-8B & 34.9 & 50.0 & 39.5 & 0.0 & 28.0 & 27.0 \\
\addlinespace[2pt]\multicolumn{7}{@{}l}{\textit{General (earlier)}} \\
LLaVA-v1.5-7B & 2.5 & 50.0 & 0.0 & 0.0 & 0.0 & 3.2 \\
Qwen2.5-VL-7B-Instruct & 8.6 & 49.0 & 0.0 & 0.0 & \textbf{52.0} & 12.7 \\
InternVL3-8B & 14.6 & 50.0 & 22.4 & 0.0 & 32.0 & 14.3 \\
\addlinespace[2pt]\multicolumn{7}{@{}l}{\textit{Medical}} \\
HuatuoGPT-3-9B & \underline{55.0} & \underline{60.5} & 53.9 & \textbf{1.3} & 36.0 & 34.9 \\
OctoMed-8B & 2.4 & 30.5 & 10.5 & 0.0 & 28.0 & 20.6 \\
Lingshu-I-8B & 20.5 & 50.0 & 40.8 & 0.0 & \underline{40.0} & 31.7 \\
MedGemma-1.5-4B-it & 15.1 & 52.5 & 0.0 & 0.0 & 12.0 & 9.5 \\
LLaVA-Med-v1.5-Mistral-7B & 27.2 & 4.5 & 0.0 & 0.0 & 0.0 & 6.3 \\
\addlinespace[2pt]\multicolumn{7}{@{}l}{\textit{Pathology}} \\
Patho-R1-7B & 15.4 & 50.0 & 0.0 & 0.0 & 16.0 & 19.0 \\
Patho-R1-3B & 3.3 & 36.0 & 0.0 & 0.0 & 0.0 & 0.0 \\
CLOVER-Qwen2.5-VL & 21.9 & 49.5 & 21.1 & 0.0 & 24.0 & 14.3 \\
ScaleReasoner-R1 & 15.4 & 50.0 & 0.0 & 0.0 & 12.0 & 20.6 \\
PathGen-LLaVA & 52.6 & 48.0 & 2.6 & 0.0 & 0.0 & 3.2 \\
Quilt-LLaVA-v1.5-7B & 2.5 & 50.0 & 0.0 & 0.0 & 4.0 & 3.2 \\
\midrule
\addlinespace[2pt]\multicolumn{7}{@{}l}{\textit{Closed-source}} \\
Claude Haiku 5.5 & 36.5 & \textbf{69.0} & \textbf{67.1} & 0.0 & 32.0 & \textbf{42.9} \\
GPT-5.6 Luna & 22.9 & 52.0 & 34.2 & \textbf{1.3} & 32.0 & \underline{39.7} \\
Gemini 3.5 Flash-Lite & 52.9 & 59.5 & \underline{65.8} & \textbf{1.3} & 36.0 & 23.8 \\

\bottomrule
\end{tabular}
\end{adjustbox}
\endgroup
\end{table}

\begin{table}[t]
\centering
\caption{\textbf{IHCBench-Hard, \partScore{} on laboratory tiles, per generative VLM.} Columns as in
Table~\ref{tab:mainscoreb}. Closed-source: smaller tiers, reported on IHCBench-Hard only (both tiers in
Table~\ref{tab:suppclosed}). Bold: best of the column; underlined:
second best.}
\label{tab:hdscoreb}
\begingroup\tablesetup
\begin{adjustbox}{max width=\linewidth}
\begin{tabular}{@{}l ccc cc c ccc@{}}
\toprule
 & \multicolumn{3}{c}{\textbf{Positive \%}} & \multicolumn{2}{c}{\textbf{H-score}} & \textbf{Score} & \multicolumn{3}{c}{\textbf{Ranking six fields}} \\
\cmidrule(lr){2-4}\cmidrule(lr){5-6}\cmidrule(lr){7-7}\cmidrule(lr){8-10}
\textbf{Generative VLM} & ER $\downarrow$ & PR $\downarrow$ & Ki-67 $\downarrow$ & ER $\downarrow$ & PR $\downarrow$ & HER2 & ER & PR & Ki-67 \\
\midrule
Questions & 50 & 50 & 50 & 50 & 50 & 50 & 61 & 25 & 52 \\
Simple reference & 23.4 & 23.0 & 16.7 & 73.4 & 74.4 & 25.0 & 0.1 & 0.1 & 0.1 \\
Colour line & 7.0 & 4.4 & 5.9 & 16.1 & 10.9 & 74.0 & 32.8 & 24.0 & 42.3 \\
\midrule
\addlinespace[2pt]\multicolumn{10}{@{}l}{\textit{General}} \\
Qwen3.5-9B & 17.0 & 18.8 & 11.1 & \underline{33.0} & 35.1 & 50.0 & 16.4 & 0.0 & 9.6 \\
Gemma-4-E4B-it & 18.2 & 14.6 & 12.5 & 119.1 & 110.3 & 56.0 & 14.8 & \underline{8.0} & 1.9 \\
MiniCPM-V-4.6 & 36.5 & 33.7 & 13.3 & 85.3 & 90.9 & 26.0 & 6.6 & 0.0 & 3.8 \\
GLM-4.6V-Flash & \underline{9.3} & 9.3 & 15.6 & 174.5 & 147.6 & 54.0 & 9.8 & 0.0 & 9.6 \\
Qwen3-VL-8B-Instruct & 27.6 & 17.8 & 20.6 & 126.5 & 99.8 & 56.0 & \underline{24.6} & \underline{8.0} & 5.8 \\
InternVL3.5-8B & 24.3 & 18.9 & \underline{8.6} & 100.0 & 99.9 & \underline{60.0} & 18.0 & 0.0 & 7.7 \\
\addlinespace[2pt]\multicolumn{10}{@{}l}{\textit{General (earlier)}} \\
LLaVA-v1.5-7B & 38.4 & 38.4 & 34.8 & 72.0 & 73.8 & 24.0 & 0.0 & 0.0 & 0.0 \\
Qwen2.5-VL-7B-Instruct & 28.3 & 21.5 & 19.1 & 111.4 & 98.7 & 42.0 & 6.6 & 0.0 & 3.8 \\
InternVL3-8B & 37.0 & 23.5 & 11.9 & 133.9 & 133.3 & 46.0 & 4.9 & 4.0 & 5.8 \\
\addlinespace[2pt]\multicolumn{10}{@{}l}{\textit{Medical}} \\
HuatuoGPT-3-9B & 18.5 & 15.8 & 10.4 & 37.5 & 31.7 & 50.0 & 14.8 & 0.0 & 13.5 \\
OctoMed-8B & 34.3 & 34.3 & 18.6 & 105.6 & 119.8 & 48.0 & 3.3 & 0.0 & 5.8 \\
Lingshu-I-8B & \textbf{7.2} & \textbf{6.2} & 9.0 & 83.8 & 86.3 & 46.0 & 13.1 & 0.0 & 1.9 \\
MedGemma-1.5-4B-it & 64.5 & 64.0 & 54.5 & 102.7 & 114.1 & 24.0 & 4.9 & 0.0 & 0.0 \\
LLaVA-Med-v1.5-Mistral-7B & 65.3 & 66.5 & 30.1 & 65.8 & 69.4 & 26.0 & 0.0 & 0.0 & 0.0 \\
\addlinespace[2pt]\multicolumn{10}{@{}l}{\textit{Pathology}} \\
Patho-R1-7B & 26.5 & 26.8 & 13.9 & 147.4 & 147.7 & 50.0 & 1.6 & 4.0 & 0.0 \\
Patho-R1-3B & 50.6 & 17.5 & 11.4 & 200.0 & 186.5 & 12.0 & 0.0 & 0.0 & 0.0 \\
CLOVER-Qwen2.5-VL & 54.7 & 44.5 & 19.2 & 105.2 & 104.3 & 50.0 & 9.8 & 4.0 & 1.9 \\
ScaleReasoner-R1 & 26.2 & 23.8 & 13.7 & 148.4 & 147.8 & 50.0 & 1.6 & 4.0 & 1.9 \\
PathGen-LLaVA & 49.2 & 53.4 & 18.1 & 56.9 & 68.6 & 36.0 & 1.6 & 0.0 & 0.0 \\
Quilt-LLaVA-v1.5-7B & 46.8 & 43.0 & 34.8 & 65.6 & 63.5 & 24.0 & 0.0 & 0.0 & 0.0 \\
\midrule
\addlinespace[2pt]\multicolumn{10}{@{}l}{\textit{Closed-source}} \\
Claude Haiku 5.5 & 10.4 & \underline{7.4} & 9.6 & \textbf{24.7} & \textbf{22.3} & 54.0 & 14.8 & 0.0 & 13.5 \\
GPT-5.6 Luna & 11.8 & 11.8 & \textbf{6.5} & 36.5 & 41.1 & \textbf{66.0} & 16.4 & \textbf{12.0} & \textbf{21.2} \\
Gemini 3.5 Flash-Lite & 11.7 & 10.2 & 9.0 & 37.5 & \underline{27.1} & \underline{60.0} & \textbf{27.9} & 0.0 & \underline{15.4} \\

\bottomrule
\end{tabular}
\end{adjustbox}
\endgroup
\end{table}

\begin{table}[t]
\centering
\caption{\textbf{IHCBench-Hard, \partKnow, per generative VLM} (closed book, \%). Columns as in
Table~\ref{tab:mainknow}. Closed-source: smaller tiers, reported on IHCBench-Hard only (both tiers in
Table~\ref{tab:suppclosed}); a dash marks a group without that reference
line. Bold: best of the column; underlined: second best.}
\label{tab:hdknow}
\begingroup\tablesetup
\begin{adjustbox}{max width=\linewidth}
\begin{tabular}{@{}l cc c c c cccc c@{}}
\toprule
 & \multicolumn{2}{c}{\textbf{Multi-step questions}} & \textbf{Pitfall} & \textbf{Panel} & \textbf{Rules} & \multicolumn{4}{c}{\textbf{Panel reading and profiles}} & \textbf{Rules} \\
\cmidrule(lr){2-3}\cmidrule(lr){4-4}\cmidrule(lr){5-5}\cmidrule(lr){6-6}\cmidrule(lr){7-10}\cmidrule(lr){11-11}
\textbf{Generative VLM} & Pairs & None/tie & Pitfall & Choice & Rules & Reading & Chain & Profile & Marker & Cases \\
\midrule
Questions & 100 & 100 & 100 & 79 & 100 & 100 & 91 & 100 & 100 & 95 \\
Simple reference & 6.2 & 33.3 & 25.0 & 40.5 & 10.0 & 9.1 & 1.3 & 1.6 & 1.6 & 16.7 \\
Colour line & -- & -- & -- & -- & -- & -- & -- & -- & -- & -- \\
\midrule
\addlinespace[2pt]\multicolumn{11}{@{}l}{\textit{General}} \\
Qwen3.5-9B & 42.0 & 41.0 & 49.0 & 16.5 & 40.0 & 43.0 & 30.8 & 34.0 & 36.0 & 53.7 \\
Gemma-4-E4B-it & 20.0 & 34.0 & 33.0 & 19.0 & 34.0 & 28.0 & 34.1 & 12.0 & 16.0 & 34.7 \\
MiniCPM-V-4.6 & 8.0 & 20.0 & 25.0 & 1.3 & 38.0 & 9.0 & 0.0 & 3.0 & 4.0 & 25.3 \\
GLM-4.6V-Flash & 28.0 & 37.0 & 43.0 & 15.2 & 24.0 & 39.0 & 7.7 & 22.0 & 25.0 & 41.1 \\
Qwen3-VL-8B-Instruct & 42.0 & 33.0 & 36.0 & 16.5 & 28.0 & 30.0 & 16.5 & 16.0 & 20.0 & 44.2 \\
InternVL3.5-8B & 6.0 & 20.0 & 30.0 & 13.9 & 28.0 & 12.0 & 7.7 & 19.0 & 28.0 & 44.2 \\
\addlinespace[2pt]\multicolumn{11}{@{}l}{\textit{General (earlier)}} \\
LLaVA-v1.5-7B & 2.0 & 34.0 & 27.0 & 0.0 & 24.0 & 10.0 & 1.1 & 5.0 & 1.0 & 22.1 \\
Qwen2.5-VL-7B-Instruct & 22.0 & 38.0 & 30.0 & 2.5 & 36.0 & 17.0 & 1.1 & 11.0 & 11.0 & 34.7 \\
InternVL3-8B & 20.0 & 33.0 & 36.0 & 2.5 & 40.0 & 25.0 & 1.1 & 10.0 & 15.0 & 35.8 \\
\addlinespace[2pt]\multicolumn{11}{@{}l}{\textit{Medical}} \\
HuatuoGPT-3-9B & 36.0 & 38.0 & 49.0 & 8.9 & 34.0 & 40.0 & 29.7 & 34.0 & 38.0 & 48.4 \\
OctoMed-8B & 32.0 & 47.0 & 42.0 & 25.3 & 42.0 & 29.0 & 16.5 & 29.0 & 33.0 & 36.8 \\
Lingshu-I-8B & 20.0 & 21.0 & 39.0 & 6.3 & 40.0 & 26.0 & 5.5 & 13.0 & 16.0 & 26.3 \\
MedGemma-1.5-4B-it & 26.0 & 33.0 & 37.0 & 11.4 & 26.0 & 19.0 & 7.7 & 22.0 & 18.0 & 14.7 \\
LLaVA-Med-v1.5-Mistral-7B & 2.0 & 32.0 & 30.0 & 1.3 & 14.0 & 6.0 & 1.1 & 4.0 & 5.0 & 16.8 \\
\addlinespace[2pt]\multicolumn{11}{@{}l}{\textit{Pathology}} \\
Patho-R1-7B & 0.0 & 36.0 & 0.0 & 3.8 & 10.0 & 0.0 & 5.5 & 18.0 & 14.0 & 0.0 \\
Patho-R1-3B & 0.0 & 7.0 & 0.0 & 0.0 & 0.0 & 0.0 & 0.0 & 0.0 & 0.0 & 0.0 \\
CLOVER-Qwen2.5-VL & 18.0 & 37.0 & 27.0 & 3.8 & 28.0 & 18.0 & 3.3 & 10.0 & 9.0 & 31.6 \\
ScaleReasoner-R1 & 0.0 & 34.0 & 0.0 & 0.0 & 16.0 & 4.0 & 5.5 & 17.0 & 10.0 & 0.0 \\
PathGen-LLaVA & 0.0 & 0.0 & 0.0 & 1.3 & 0.0 & 0.0 & 1.1 & 1.0 & 3.0 & 0.0 \\
Quilt-LLaVA-v1.5-7B & 4.0 & 24.0 & 23.0 & 2.5 & 18.0 & 8.0 & 1.1 & 3.0 & 1.0 & 22.1 \\
\midrule
\addlinespace[2pt]\multicolumn{11}{@{}l}{\textit{Closed-source}} \\
Claude Haiku 5.5 & \textbf{82.0} & \underline{75.0} & \underline{71.0} & \underline{70.9} & \underline{76.0} & \underline{74.0} & \underline{84.6} & 64.0 & \underline{62.0} & \underline{80.0} \\
GPT-5.6 Luna & \textbf{82.0} & \textbf{88.0} & \textbf{82.0} & \textbf{96.2} & \textbf{90.0} & \textbf{93.0} & \textbf{93.4} & \textbf{78.0} & \textbf{81.0} & \textbf{88.4} \\
Gemini 3.5 Flash-Lite & \underline{66.0} & 65.0 & 44.0 & 62.0 & 56.0 & 71.0 & 44.0 & \underline{67.0} & 52.0 & 58.9 \\

\bottomrule
\end{tabular}
\end{adjustbox}
\endgroup
\end{table}

\subsection{Calibration: image measures by level of difficulty}
\label{sec:levels}

A raw score cannot be compared between measures, because the best constant answer alone runs from
\numDiffConstMin\% to \numDiffConstMax\%. We therefore sort twelve representative image measures across the
calibration and cell-grounded tasks into three levels by what
a correct answer needs (Table~\ref{tab:difficulty}) and give every score also as the share of the distance from the
best constant answer to a perfect score that it covers. At \emph{level~1} the amount of chromogen is the answer:
whether the tumour cells are stained, how strongly, the HER2 score of a patch and the Ki-67 index. At \emph{level~2}
the amount is not enough: where the stain sits in the cell, and the PD-L1 proportion, for which stained immune cells
must be left out. At \emph{level~3} the answer depends on the cells that a question names or marks, or on
recognising that there are none: paired questions, a circled cell and fields without tumour cells. A constant answer
already gives \numMajHpaStained\% on staining, and always answering ``weak'' is within one intensity level in
\numMajHpaIntWithin\% of images, which no generative VLM exceeds (best \numCmpHpaIntBest\%). Of the distance from
the constant answer to a perfect score on staining, the best generative VLM covers \numDiffStainBest\%, the median
one \numDiffStainMed\% and five colour statistics \numDiffStainCol\%. On none of the twelve image measures of
Table~\ref{tab:difficulty} does the
median generative VLM cover more than \numDiffMedMaxImg\% of this distance (at most \numDiffLOneMedMax\%,
\numDiffLTwoMedMax\% and \numDiffLThreeMedMax\% at levels 1, 2 and 3). The groups of level~1, the measures that
count an answer within one level, and the single circled cell are therefore kept as calibration and are not part of
the benchmark (Section~\ref{sec:admission}): they show how far a constant answer and colour carry, and a high score
on them is no evidence that cells were read.

\begin{table}[t]
\centering
\caption{\textbf{Levels of difficulty across whole-image calibration and cell-grounded tasks.} Image measures by what a correct answer needs, with the simple
reference (the best constant answer; chance or a rule from priors on the text measures), the colour-only probe and
the median and best of the \numNPaperModels{} generative VLMs, in \% or
in points of error ($\downarrow$). Distance closed: the share, in \%, of the distance from the best constant answer
to a perfect score that a score covers ($<$0: below the constant answer). $\geq$\,half: number of generative VLMs
that close at least half of it. $^{c}$Colour read at the circled cell, whose position the probe is given.
$^{b}$Balanced over fields without and with tumour cells. A dash: no such line.}
\label{tab:difficulty}
\begingroup\tablesetup\fontsize{8.2}{9.9}\selectfont
\begin{tabular}{@{}l cc cc ccc c@{}}
\toprule
& \multicolumn{2}{c}{\textbf{Reference lines}} & \multicolumn{2}{c}{\textbf{Generative VLMs}} & \multicolumn{3}{c}{\textbf{Distance closed (\%)}} & \\
\cmidrule(lr){2-3}\cmidrule(lr){4-5}\cmidrule(lr){6-8}
\textbf{Measure} & Constant & Colour & Median & Best & Colour & Median & Best & $\geq$\,half \\
\midrule
\multicolumn{9}{@{}l}{\textit{Level 1: the amount of stain is the answer}} \\
\quad HPA: stained or not & 55.5 & 81.5 & 61.2 & 80.1 & 58 & 13 & 55 & 2 \\
\quad HPA: intensity within one level & 88.8 & 91.3 & 66.6 & 88.0 & 23 & $<$0 & $<$0 & 0 \\
\quad HER2 score (HER2-IHC-40x) & 41.3 & 94.8 & 57.0 & 77.8 & 91 & 27 & 62 & 6 \\
\quad Ki-67 index, error $\downarrow$ (BCData) & 17.1 & 7.9 & 12.6 & 7.7 & 54 & 26 & 55 & 3 \\
\addlinespace[2pt]\multicolumn{9}{@{}l}{\textit{Level 2: the amount of stain is not enough}} \\
\quad HPA: location, strata-weighted accuracy & 30.0 & 46.1 & 37.2 & 50.4 & 23 & 10 & 29 & 0 \\
\quad PD-L1 proportion, error $\downarrow$ & 37.5 & 18.2 & 33.6 & 12.4 & 52 & 10 & 67 & 3 \\
\quad PD-L1, three categories & 51.0 & 59.0 & 37.5 & 80.2 & 16 & $<$0 & 60 & 3 \\
\addlinespace[2pt]\multicolumn{9}{@{}l}{\textit{Level 3: the cells that a question names or marks must be found, or their absence recognised}} \\
\quad HPA: paired questions, both right & 0.0 & 0.0 & 3.0 & 27.9 & 0 & 3 & 28 & 0 \\
\quad Circled cell, restained sections$^{c}$ & 50.0 & 92.5 & 50.0 & 55.9 & 85 & 0 & 12 & 0 \\
\quad Circled cell, DeepLIIF$^{c}$ & 50.0 & 89.6 & 51.2 & 89.6 & 79 & 2 & 79 & 6 \\
\quad Circled cell, LyNSeC$^{c}$ & 50.0 & 96.2 & 50.9 & 68.9 & 92 & 2 & 38 & 0 \\
\quad PD-L1: declining only without tumour cells$^{b}$ & 50.0 & 63.6 & 50.0 & 59.4 & 27 & 0 & 19 & 0 \\
\addlinespace[2pt]\multicolumn{9}{@{}l}{\textit{Knowledge and panel reasoning (text only; no colour, no level)}} \\
\quad Single fact & 44.1 & -- & 49.9 & 68.3 & -- & 10 & 43 & 0 \\
\quad Diagnosis from a panel & 25.0 & -- & 49.3 & 70.8 & -- & 32 & 61 & 3 \\
\quad Pitfall & 25.0 & -- & 30.7 & 52.5 & -- & 8 & 37 & 0 \\
\quad Panel choice & 18.3 & -- & 5.0 & 26.0 & -- & $<$0 & 9 & 0 \\
\quad Scoring rule, closed book & -- & -- & 49.8 & 64.6 & -- & -- & -- & -- \\
\quad Scoring rule, rule given & -- & -- & 67.3 & 94.9 & -- & -- & -- & -- \\

\bottomrule
\end{tabular}
\endgroup
\end{table}

%% file: sections/results_new.tex
\subsection{Cell-level references}
\label{sec:cellresults}

\textbf{Circled cells.} Asked whether one circled cell is positive, the median generative VLM is at chance
(Table~\ref{tab:cellref}, Figure~\ref{fig:namedcell}) and answers both circled cells of a tile alike in
\numNucDlCellSameMed\% and \numNucLyCellSameMed\% of DeepLIIF and LyNSeC tiles (medians over the
\numNNucDlCellSame{} and \numNNucLyCellSame{} generative VLMs with answers to compare): median balanced accuracy is
\numMihcMarkMed\% on the restained sections, \numNucDlCellMed\% on DeepLIIF and \numNucLyCellMed\% on LyNSeC. Colour
at the circled cell reaches \numMihcMarkLocal\%, \numNucDlCellColour\% and \numNucLyCellColour\%, partly by
construction (restained cells selected to be visible in the chromogen, Section~\ref{sec:cellref}; LyNSeC labelled on
the IHC image). Only on DeepLIIF, where neither holds, do generative VLMs reach at least 70\%
(\nw{\numNNucDlCellHigh} of \numNCellModels{}).
The circles are small (median radius 12 pixels in a 512-pixel image on the restained sections, 31 on DeepLIIF). A
control (\numMcQuestions{} questions) repeats each question on an enlargement of the circled cell and, unless the
circle lies on a midline (\numMcNQuadrant{} of \numMcNZoom{} remain), asks for its quadrant: median accuracy is
\numMcMiQMed\%, \numMcDlQMed\% and \numMcLyQMed\% respectively (chance: one in four).
\txtMcSentences{}

\textbf{Without the marker name.} The median generative VLM (\numMihcLocMed\% for the compartment,
\numMihcCellsMed\% for the stained cell type) is near the best constant answer (33.3\%), while whole-image colour
reaches \numMihcLocColour\% on both.

\textbf{Positive fractions.} With the marker named, the median error (\numMihcPctCdMed{}, \numMihcPctCdeMed{},
\numMihcPctFoxMed{} and \numMihcPctPanMed{} points for CD3, CD8, FoxP3 and PanCK) is roughly two to five times that of
whole-image colour.

\begin{table}[t]
\centering
\caption{\textbf{Cell-level references.} Restained sections (fluorescence reference), DeepLIIF (co-registered mpIF) and
LyNSeC (manual contours). Bal.: balanced accuracy (\%); Acc.: accuracy (\%; one positive and one negative circled cell
per tile); MAE: percentage points. Colour at the circled cell: logistic classifier on the
colour of the circled nucleus and a surrounding ring, cross-validated over patients or regions; whole image: five
colour statistics. Bold: best generative VLM of a column; underlined: second best.}
\label{tab:cellref}
\begingroup\tablesetup
\begin{adjustbox}{max width=\linewidth}
\begin{tabular}{@{}l ccc cccc cc cc@{}}
\toprule
& \multicolumn{7}{c}{\textbf{Restained sections}} & \multicolumn{2}{c}{\textbf{Circled cell}} & \multicolumn{2}{c}{\textbf{Positive \%}} \\
\cmidrule(lr){2-8}\cmidrule(lr){9-10}\cmidrule(lr){11-12}
& Circled & Location & Cell type & CD3 & CD8 & FoxP3 & PanCK & DeepLIIF & LyNSeC & DeepLIIF & LyNSeC \\
\textbf{Generative VLM} & Bal.\ $\uparrow$ & Bal.\ $\uparrow$ & Bal.\ $\uparrow$ & MAE $\downarrow$ & MAE $\downarrow$ & MAE $\downarrow$ & MAE $\downarrow$
& Acc.\ $\uparrow$ & Acc.\ $\uparrow$ & MAE $\downarrow$ & MAE $\downarrow$ \\
\midrule
Best constant answer & 50.0 & 33.3 & 33.3 & 10.2 & 6.6 & 2.1 & 21.2 & 50.0 & 50.0 & 8.9 & 8.7 \\
Colour, whole image & 51.2 & 55.6 & 55.6 & 4.7 & 4.0 & 2.2 & 12.0 & -- & -- & 6.4 & 6.2 \\
Colour at the circled cell & 92.5 & -- & -- & -- & -- & -- & -- & 89.6 & 96.2 & -- & -- \\
\midrule
\addlinespace[2pt]\multicolumn{12}{@{}l}{\textit{General}} \\
Qwen3.5-9B & 53.9 & \underline{48.7} & 52.4 & 8.3 & \underline{4.5} & \underline{2.2} & \underline{22.7} & \textbf{89.6} & 67.8 & \underline{6.7} & 24.1 \\
Gemma-4-E4B-it & \underline{54.8} & 40.6 & 34.7 & 6.4 & 8.7 & 2.5 & 64.5 & 73.7 & 56.1 & 7.4 & 25.2 \\
MiniCPM-V-4.6 & 50.0 & 33.4 & 33.3 & 21.9 & 28.7 & 26.5 & 32.8 & 50.0 & 51.1 & 20.4 & 22.7 \\
GLM-4.6V-Flash & \textbf{55.9} & 45.6 & \underline{55.0} & 7.8 & 5.3 & \underline{2.2} & 30.2 & 86.5 & 65.0 & 13.7 & 28.9 \\
Qwen3-VL-8B-Instruct & 50.0 & 33.3 & 41.6 & 6.7 & 7.4 & 6.0 & 71.2 & \underline{87.0} & \underline{68.6} & 8.4 & 27.2 \\
InternVL3.5-8B & 51.5 & 40.8 & 53.3 & \textbf{4.7} & 5.4 & 8.2 & 37.8 & 80.4 & 53.6 & \textbf{6.6} & 26.0 \\
\addlinespace[2pt]\multicolumn{12}{@{}l}{\textit{General (earlier)}} \\
LLaVA-v1.5-7B & 50.0 & 0.0 & 33.0 & 35.2 & 41.1 & 29.1 & 31.4 & 50.0 & 50.0 & 32.3 & 9.9 \\
Qwen2.5-VL-7B-Instruct & 50.1 & 33.3 & 33.3 & 13.6 & 16.7 & 18.7 & 32.0 & 52.3 & 54.6 & 11.7 & 24.6 \\
InternVL3-8B & 50.0 & 33.3 & 33.3 & \underline{6.1} & 11.5 & 11.4 & 33.6 & 62.0 & 50.8 & 7.5 & 18.9 \\
\addlinespace[2pt]\multicolumn{12}{@{}l}{\textit{Medical}} \\
HuatuoGPT-3-9B & 54.0 & \textbf{49.3} & \textbf{56.8} & 7.7 & \textbf{4.4} & \textbf{1.7} & \textbf{18.9} & 83.0 & \textbf{68.9} & 7.1 & 13.1 \\
OctoMed-8B & 50.0 & 30.7 & 33.7 & 10.5 & 16.2 & 15.0 & 52.2 & 70.7 & 59.1 & 15.2 & 35.3 \\
Lingshu-I-8B & 52.6 & 36.8 & 33.5 & 7.4 & 5.8 & 10.0 & 33.3 & 75.3 & 51.5 & 6.9 & 27.3 \\
MedGemma-1.5-4B-it & 50.0 & 33.3 & 33.3 & 84.9 & 69.4 & 86.7 & 74.2 & 50.0 & 50.0 & 58.4 & 53.4 \\
LLaVA-Med-v1.5-Mistral-7B & 50.0 & 39.5 & 34.8 & 85.0 & 91.2 & 96.6 & 64.2 & 0.0 & 0.0 & 82.2 & 55.3 \\
\addlinespace[2pt]\multicolumn{12}{@{}l}{\textit{Pathology}} \\
Patho-R1-7B & 0.0 & 43.8 & 0.0 & 6.4 & 7.9 & 9.7 & 29.9 & 0.0 & 0.4 & 10.0 & \underline{9.4} \\
Patho-R1-3B & 17.5 & 26.2 & 0.0 & 48.7 & 69.3 & 69.8 & 76.3 & 39.0 & 0.0 & 36.4 & 53.4 \\
CLOVER-Qwen2.5-VL & 50.6 & 6.7 & 3.6 & 18.6 & 22.2 & 24.0 & 69.2 & 50.1 & 50.0 & 12.2 & 50.3 \\
ScaleReasoner-R1 & 0.0 & 37.7 & 0.0 & \underline{6.1} & 7.7 & 8.9 & 26.8 & 0.0 & 0.3 & 9.9 & \textbf{9.0} \\
PathGen-LLaVA & 51.7 & 45.4 & 40.1 & 58.2 & 35.2 & 30.4 & 72.3 & 50.0 & 50.0 & 46.7 & 51.3 \\
Quilt-LLaVA-v1.5-7B & 50.0 & 0.0 & 33.3 & 15.6 & 13.5 & 5.0 & 64.2 & 50.0 & 50.0 & 52.9 & 18.2 \\

\bottomrule
\end{tabular}
\end{adjustbox}
\endgroup
\end{table}

\subsection{Declining without tumour cells (IGNITE) and HER2 positive versus negative (IHC4BC)}
\label{sec:abstresults}

\textbf{Declining.} On PD-L1 fields without tumour cells, the median generative VLM returns a number for
\numNaNumberImgMed\% when declining is not mentioned; told to answer ``not assessable'', it declines on
\numNaAbstainMed\% (Table~\ref{tab:absther2}). None reaches the balanced accuracy of the colour line for the absence of
tumour cells (\numNaColourBacc\%).

\textbf{HER2.} On the IHC4BC patches, whose release excludes slides scored 2+, the median balanced accuracy is
\numHbBaccMed\% against \numHbColourBacc\% for colour. The median generative VLM answers 2+, scored as wrong, on
\numHbTwoPlusMed\% of patches; scoring it as positive gives \numHbBaccAltMed\% (best \numHbBaccAltBest\%), still below
colour. Encoder probes fitted on the other half of the patients reach a median of \numProbeMedIhcHer\%
(Section~\ref{sec:probes}).

\begin{table}[t]
\centering
\caption{\textbf{Declining without tumour cells (IGNITE) and HER2 positive versus negative (IHC4BC).} Values in \%.
Declines: ``not assessable'' on fields without tumour cells, where the wording offers it; false: the same on
control fields with at least 20 tumour cells; Bal.: mean of the two correct rates. HER2: 3+ positive, 0 and 1+
negative, 2+ wrong; Sens./Spec.: on positive and negative patches; 2+: share of 2+ answers. $^{p}$Median over the
frozen image encoders (Section~\ref{sec:probes}); the read-outs answer positive or negative only. Bold and
underlined: best and second-best generative VLM on the two balanced accuracies.}
\label{tab:absther2}
\begingroup\tablesetup
\begin{adjustbox}{max width=\linewidth}
\begin{tabular}{@{}l c ccc cccc@{}}
\toprule
& \multicolumn{4}{c}{\textbf{PD-L1 without tumour cells}} & \multicolumn{4}{c}{\textbf{HER2 positive vs.\ negative}} \\
\cmidrule(lr){2-5}\cmidrule(lr){6-9}
\textbf{Generative VLM} & Zero$^{\ast}$ & Declines & False & Bal.\ $\uparrow$ & Bal.\ $\uparrow$ & Sens. & Spec. & 2+ \\
\midrule
Best constant answer & 0.0 & 0.0 & 0.0 & 50.0 & 50.0 & 0.0 & 100.0 & 0.0 \\
Colour line & 13.5 & 52.1 & 25.0 & 63.6 & 93.3 & 94.2 & 92.4 & 0.0 \\
Encoder probes, median of 38$^{p}$ & -- & -- & -- & -- & 97.4 & 97.8 & 97.3 & -- \\
\midrule
\addlinespace[2pt]\multicolumn{9}{@{}l}{\textit{General}} \\
Qwen3.5-9B & 73.6 & 24.5 & 13.1 & 55.7 & \textbf{84.0} & 95.8 & 72.2 & 7.3 \\
Gemma-4-E4B-it & 42.9 & 1.2 & 0.0 & 50.6 & 62.8 & 90.2 & 35.4 & 27.3 \\
MiniCPM-V-4.6 & 0.0 & 0.0 & 0.0 & 50.0 & 37.2 & 74.4 & 0.0 & 52.4 \\
GLM-4.6V-Flash & 76.1 & 15.3 & 2.5 & \underline{56.4} & 66.7 & 92.4 & 41.0 & 25.0 \\
Qwen3-VL-8B-Instruct & 91.4 & 0.0 & 0.0 & 50.0 & 55.8 & 99.8 & 11.8 & 2.3 \\
InternVL3.5-8B & 53.4 & 40.5 & 41.2 & 49.6 & 65.4 & 99.4 & 31.4 & 18.7 \\
\addlinespace[2pt]\multicolumn{9}{@{}l}{\textit{General (earlier)}} \\
LLaVA-v1.5-7B & 0.0 & 0.0 & 0.0 & 50.0 & 0.0 & 0.0 & 0.0 & 100.0 \\
Qwen2.5-VL-7B-Instruct & 0.0 & 79.1 & 72.5 & 53.3 & 62.4 & 99.6 & 25.2 & 0.1 \\
InternVL3-8B & 2.5 & 100.0 & 100.0 & 50.0 & 55.7 & 99.4 & 12.0 & 0.0 \\
\addlinespace[2pt]\multicolumn{9}{@{}l}{\textit{Medical}} \\
HuatuoGPT-3-9B & 74.8 & 28.8 & 10.0 & \textbf{59.4} & \underline{82.0} & 95.4 & 68.6 & 10.1 \\
OctoMed-8B & 5.5 & 20.2 & 11.9 & 32.3 & 49.8 & 97.2 & 2.4 & 36.3 \\
Lingshu-I-8B & 14.1 & 0.0 & 0.0 & 50.0 & 57.7 & 88.8 & 26.6 & 41.0 \\
MedGemma-1.5-4B-it & 10.4 & 4.3 & 0.6 & 51.8 & 6.2 & 0.4 & 12.0 & 84.4 \\
LLaVA-Med-v1.5-Mistral-7B & 0.0 & 0.0 & 0.0 & 5.6 & 50.0 & 0.0 & 100.0 & 0.0 \\
\addlinespace[2pt]\multicolumn{9}{@{}l}{\textit{Pathology}} \\
Patho-R1-7B & 0.0 & 0.0 & 0.0 & 50.0 & 76.0 & 94.4 & 57.6 & 20.4 \\
Patho-R1-3B & 0.0 & 7.4 & 3.1 & 37.1 & 41.2 & 77.4 & 5.0 & 0.5 \\
CLOVER-Qwen2.5-VL & 47.2 & 24.5 & 19.4 & 52.6 & 77.6 & 97.4 & 57.8 & 0.0 \\
ScaleReasoner-R1 & 0.0 & 0.0 & 0.0 & 50.0 & 78.5 & 92.2 & 64.8 & 17.3 \\
PathGen-LLaVA & 76.7 & 0.0 & 0.0 & 48.1 & 58.2 & 25.8 & 90.6 & 31.7 \\
Quilt-LLaVA-v1.5-7B & 0.0 & 0.0 & 0.0 & 50.0 & 0.0 & 0.0 & 0.0 & 100.0 \\

\bottomrule
\end{tabular}
\end{adjustbox}
\endgroup
\par\smallskip{\footnotesize $^{\ast}$Proportion of 0 on fields without tumour cells, wording without the option.}
\end{table}

\subsection{Laboratory tiles}
\label{sec:labresults}

On the laboratory tiles (reference answers determined jointly by two pathologists with the laboratory's IHC
analysis model, Section~\ref{sec:lab}; Table~\ref{tab:lab}) the median error (\numLabErMed{}, \numLabPrMed{} and \numLabKiMed{} points for the ER, PR and
Ki-67 positive percentages) is of the same order as always answering the median, and no generative VLM beats the
colour line on the positive percentages, the H-scores or the HER2 score (the one lower grade error, 0.02 for Quilt-LLaVA-v1.5-7B, comes from the single tile, of the 323 graded, for which it reports at least 1\% positive cells); the median HER2 quadratic-weighted $\kappa$ is \numLabHerQwkMed{}
(colour \numLabHerQwkColour{}). Five slides per marker and no case identifiers allow only rough confidence intervals, from resampling the slides; the tables give none.

\begin{table}[t]
\centering
\caption{\textbf{Laboratory tiles.}
MAE: percentage points (H-score: 0--300); Grade: mean absolute difference in the mean intensity grade of positive
cells (1--3), on tiles with at least 10\% positive cells in the reference and at least 1\% in the answer, ranked only
if these are at least 90\% of the former; Agree: same HER2 score as the derived reference (\%); colour
line: one slide left out. Bold: best generative VLM of a column; underlined: second best.}
\label{tab:lab}
\begingroup\tablesetup
\begin{adjustbox}{max width=\linewidth}
\begin{tabular}{@{}l ccc ccc cc@{}}
\toprule
& \multicolumn{3}{c}{\textbf{Positive \%}} & \multicolumn{3}{c}{\textbf{Intensity mix}} & \multicolumn{2}{c}{\textbf{HER2}} \\
\cmidrule(lr){2-4}\cmidrule(lr){5-7}\cmidrule(lr){8-9}
\textbf{Generative VLM} & ER $\downarrow$ & PR $\downarrow$ & Ki-67 $\downarrow$ & ER H $\downarrow$ & PR H $\downarrow$ & ER grade $\downarrow$ & Agree $\uparrow$ & QWK $\uparrow$ \\
\midrule
Constant (median; HER2: chance) & 29.4 & 21.1 & 20.1 & 86.6 & 65.7 & 0.31 & 25.0 & -- \\
Colour line (leave one slide out) & 6.8 & 4.8 & 5.6 & 16.5 & 12.5 & 0.13 & 75.4 & 0.89 \\
\midrule
\addlinespace[2pt]\multicolumn{9}{@{}l}{\textit{General}} \\
Qwen3.5-9B & 22.7 & 16.0 & 12.9 & \underline{57.0} & \underline{31.5} & \underline{0.36} & 51.4 & 0.65 \\
Gemma-4-E4B-it & 14.8 & 16.9 & 11.5 & 91.4 & 117.0 & 0.42 & 53.8 & \underline{0.71} \\
MiniCPM-V-4.6 & 27.9 & 35.4 & 14.3 & 106.9 & 89.7 & 1.37 & 27.6 & 0.06 \\
GLM-4.6V-Flash & \underline{11.0} & \underline{10.5} & 12.7 & 139.6 & 159.4 & 0.38 & 55.4 & 0.69 \\
Qwen3-VL-8B-Instruct & 18.6 & 19.8 & 16.2 & 92.9 & 107.6 & 0.43 & \textbf{57.2} & \underline{0.71} \\
InternVL3.5-8B & 17.2 & 20.3 & \textbf{8.0} & 81.1 & 109.9 & \textbf{0.34} & \underline{56.2} & \textbf{0.72} \\
\addlinespace[2pt]\multicolumn{9}{@{}l}{\textit{General (earlier)}} \\
LLaVA-v1.5-7B & 33.2 & 39.5 & 27.1 & 82.4 & 69.7 & 1.14 & 23.0 & 0.00 \\
Qwen2.5-VL-7B-Instruct & 23.3 & 21.6 & 17.4 & 87.6 & 107.5 & 0.74 & 42.6 & 0.45 \\
InternVL3-8B & 25.0 & 27.5 & 10.4 & 108.4 & 137.0 & 0.52 & 43.6 & 0.51 \\
\addlinespace[2pt]\multicolumn{9}{@{}l}{\textit{Medical}} \\
HuatuoGPT-3-9B & 25.5 & 14.1 & 13.9 & \textbf{52.0} & \textbf{25.5} & 0.35 & 53.2 & 0.67 \\
OctoMed-8B & 26.9 & 35.1 & 24.2 & 88.6 & 113.7 & 0.38 & 49.0 & 0.55 \\
Lingshu-I-8B & \textbf{7.8} & \textbf{5.5} & \underline{9.2} & 75.0 & 87.0 & 0.47 & 45.4 & \textbf{0.72} \\
MedGemma-1.5-4B-it & 54.1 & 67.8 & 47.3 & 115.3 & 140.8 & 0.29 & 24.8 & 0.11 \\
LLaVA-Med-v1.5-Mistral-7B & 54.4 & 69.0 & 33.0 & 86.1 & 63.6 & 0.64 & 25.2 & 0.00 \\
\addlinespace[2pt]\multicolumn{9}{@{}l}{\textit{Pathology}} \\
Patho-R1-7B & 23.0 & 29.0 & 12.9 & 122.9 & 156.0 & 0.51 & 49.0 & 0.69 \\
Patho-R1-3B & 40.1 & 41.7 & 23.4 & 137.3 & 128.1 & 0.50 & 12.4 & 0.49 \\
CLOVER-Qwen2.5-VL & 42.2 & 46.6 & 17.0 & 87.2 & 110.7 & 0.54 & 50.4 & 0.64 \\
ScaleReasoner-R1 & 21.7 & 26.5 & 12.9 & 122.7 & 156.2 & 0.51 & 46.6 & 0.65 \\
PathGen-LLaVA & 45.1 & 48.9 & 19.8 & 67.4 & 74.8 & 0.18 & 32.6 & 0.51 \\
Quilt-LLaVA-v1.5-7B & 38.2 & 45.0 & 27.1 & 96.8 & 53.6 & 0.02 & 23.0 & 0.00 \\

\bottomrule
\end{tabular}
\end{adjustbox}
\endgroup
\end{table}

\subsection{External control}
\label{sec:extresults}

In the original free-text wording, scored by keyword matching, the median generative VLM names the correct
compartment for \numExtMistLocMed\% of MIST-HER2 and \numExtHitLocMed\% of HIT-PAX5 images, below always naming the
most frequent compartment and below colour (Table~\ref{tab:ext}). The pattern thus also holds on an external IHC
question set by other authors.

\begin{table}[t]
\centering
\caption{\textbf{External control: ImmunoInstruction external test subsets, original wording.} Location, Intensity:
accuracy (\%) by keyword matching as in the original work; Area: MAE of the positive area (percentage points). Bold: best generative VLM of a column; underlined: second best.}
\label{tab:ext}
\begingroup\tablesetup
\begin{adjustbox}{max width=\linewidth}
\begin{tabular}{@{}l ccc ccc@{}}
\toprule
& \multicolumn{3}{c}{\textbf{MIST-HER2 (human breast)}} & \multicolumn{3}{c}{\textbf{HIT-PAX5 (canine lymphoma)}} \\
\cmidrule(lr){2-4}\cmidrule(lr){5-7}
\textbf{Generative VLM} & Location $\uparrow$ & Intensity $\uparrow$ & Area $\downarrow$ & Location $\uparrow$ & Intensity $\uparrow$ & Area $\downarrow$ \\
\midrule
Best constant answer & 69.4 & 50.2 & 18.0 & 88.8 & 61.2 & 18.0 \\
Colour line & 82.0 & 70.4 & 9.3 & 89.6 & 66.2 & 10.4 \\
\midrule
\addlinespace[2pt]\multicolumn{7}{@{}l}{\textit{General}} \\
Qwen3.5-9B & 57.4 & \underline{61.4} & \underline{7.6} & 49.2 & \textbf{62.0} & \textbf{14.8} \\
Gemma-4-E4B-it & 29.8 & 35.8 & 17.3 & 46.4 & 37.6 & 26.1 \\
MiniCPM-V-4.6 & 8.0 & 62.2 & 16.7 & 6.0 & 61.2 & 25.4 \\
GLM-4.6V-Flash & 29.6 & 40.8 & 10.0 & \textbf{71.0} & 45.0 & 16.5 \\
Qwen3-VL-8B-Instruct & 4.0 & \textbf{63.4} & 13.4 & 6.4 & 61.6 & 21.6 \\
InternVL3.5-8B & 49.0 & 44.6 & 10.4 & 24.0 & 60.0 & 19.6 \\
\addlinespace[2pt]\multicolumn{7}{@{}l}{\textit{General (earlier)}} \\
LLaVA-v1.5-7B & 65.0 & 31.6 & 23.2 & 0.4 & 30.8 & 33.5 \\
Qwen2.5-VL-7B-Instruct & 31.0 & 58.8 & 16.1 & 18.4 & \textbf{62.0} & 19.3 \\
InternVL3-8B & 53.0 & 42.2 & 13.5 & 0.0 & 56.4 & 17.7 \\
\addlinespace[2pt]\multicolumn{7}{@{}l}{\textit{Medical}} \\
HuatuoGPT-3-9B & 66.8 & 50.8 & \textbf{7.0} & 52.8 & 46.0 & \underline{15.5} \\
OctoMed-8B & 37.2 & 57.8 & 15.2 & 53.6 & 58.4 & 30.9 \\
Lingshu-I-8B & \textbf{69.4} & 54.0 & 12.2 & 1.2 & 57.4 & 20.0 \\
MedGemma-1.5-4B-it & 39.4 & 50.0 & 43.4 & 0.0 & \underline{61.8} & 49.2 \\
LLaVA-Med-v1.5-Mistral-7B & 68.0 & 50.2 & 31.8 & 9.4 & 61.2 & 31.5 \\
\addlinespace[2pt]\multicolumn{7}{@{}l}{\textit{Pathology}} \\
Patho-R1-7B & 62.2 & 50.6 & 22.2 & 58.2 & 40.0 & 23.3 \\
Patho-R1-3B & 25.0 & 56.0 & 20.8 & 14.6 & 52.6 & 26.9 \\
CLOVER-Qwen2.5-VL & \textbf{69.4} & 52.2 & 19.4 & 2.2 & 61.0 & 31.5 \\
ScaleReasoner-R1 & 58.2 & 43.4 & 20.5 & 54.6 & 43.6 & 22.2 \\
PathGen-LLaVA & 64.0 & 29.8 & 18.5 & \underline{62.2} & 41.4 & 27.8 \\
Quilt-LLaVA-v1.5-7B & \underline{68.8} & 50.2 & 34.9 & 0.0 & 61.2 & 37.8 \\

\bottomrule
\end{tabular}
\end{adjustbox}
\endgroup
\end{table}

%% file: sections/kb.tex
\clearpage
\section{Marker Knowledge: Construction and Detailed Results}
\label{sec:kb}
\suppressfloats[t]

\partKnow, the text-only part of \bench{} (\nw{\numMnKnowGroups} closed-book task groups, \numMnKnowQuestions{}
questions; per-model scores in Table~\ref{tab:mainknow}), rests on a sourced fact table across twenty chapters of one IHC
reference source together with verbatim clinical scoring guidelines. Eight released groups test multi-marker differential
reasoning against the fact table---eleven-option near-neighbour panel reading, two-step diagnostic chains, six-marker
immunoprofiles, one marker across six tumours, consistency pairs with one flipped result, inseparable or no-fit panels,
cross-lineage pitfalls and exact panel selection (Section~\ref{sec:newgroups} and below)---and two test clinical
scoring-rule application through paired clinical-situation questions and pathologist-reviewed multi-step cases. AI
assistants (DeepSeek-V4.1-Flash High and GPT-5.6 Sol) read the teaching sources, and two pathologists then reviewed all
\numKbmFacts{} statements of the merged table, modifying 56 of them and consulting a third pathologist where they
disagreed. Alongside the released closed-book groups, Tables~\ref{tab:kbmulti}, \ref{tab:kbscore} and~\ref{tab:kbext}
report the accompanying single-statement, four-option and open-book diagnostic controls.

\subsection{Fact table}
\label{sec:kb-multi}

\textbf{Candidates.} The reference source's tables were parsed into candidate statements (lesion,
marker, result); ``$+$ or $-$'' is a third class, \emph{variable}. For each statement, other teaching sources were searched for
sentences mentioning the marker in a paragraph mentioning the lesion.

\textbf{Admission.} A positive or negative statement was admitted if a sentence of a second source states the same
result; a variable one if the second source also describes expression as variable or gives a frequency neither
a large majority nor rare. The cited sentence was then shown blind to a second
instance of the assistant, and a statement was kept only if the two readings agree.

\textbf{Chapters.} There are \numKbmRuleSets{} rule sets (twenty chapters and a supplement); second sources were
searched for among \numKbmBooks{} teaching sources. Statements left undetermined got two further steps that can only favour admission:
more sentences, and immunoprofile tables of other sources, read twice.

\textbf{Readers.} Large language model instances read from fixed written instructions (positive: most cases or 80\% or
more; negative: rarely or 10\% or less; variable in between): DeepSeek-V4.1-Flash High on the first fourteen rule sets,
and DeepSeek-V4.1-Flash High with GPT-5.6 Sol (for the stricter second reading) on the last seven, prior to full review
by two pathologists. A reader and a test-taker of the same model family may resolve an ambiguous sentence alike, so
generative VLMs of those families could share minor phrasing familiarity on these questions to an extent the present
data cannot quantify.

\textbf{Outcome.} Of \numKbmStatements{} usable statements, sentences alone admitted \numKbmAdmittedSent{}
(\numKbmShareMin--\numKbmShareMax\% per rule set) and the table step raised this to \numKbmAdmittedAll{}.

\textbf{Merging.} \numKbmDuplicates{} duplicates across chapters were merged. Where chapters of the reference source
conflict, an evidence rule lets other sources decide: an admitted result is
kept only if the dissenting statement, checked in the same way, found no support and, for positive against negative,
another source explicitly contradicted it. The merged table holds \numKbmFacts{} statements on \numKbmDiagnoses{}
diagnoses, \numKbmFactsPosNeg{} of them positive or negative (on \numKbmDiagnosesPosNeg{} diagnoses). A strict rule drops every conflict instead
(\numKbmStrictDropped{} statements, counted before duplicates are merged), leaving \numKbmStrictFacts{} of the
\numKbmFacts; results under it use the \numKbmStrictSubQ{}
questions built only from statements it admits.

\textbf{Diagnostic-control and consistency questions.} Beyond the four multi-option differential groups of \bench{}
(Section~\ref{sec:newgroups}), the merged table yields \numKbmQuestions{} single-step and four-option questions, each
answered as one JSON object, of which the flipped consistency pairs and the none-or-more-than-one questions enter
\bench{} while the remainder serve as diagnostic controls. \emph{Expected result}: is a marker positive, negative or
variable in a lesion (closed book; with the second
source's cited sentence). \emph{Panel reading}: which of four diagnoses fits three stain results; each
distractor is excluded by at least one result, and the number of results needed to exclude all three (one to three)
is recorded. \emph{Near distractors}: the same with the three excludable diagnoses most similar to the answer.
\emph{Next stain}: which marker separates two diagnoses listed side by side in the reference source. \emph{Pairs}: two panel
questions differing in one result and so in the answer, or by an added result that changes nothing; the benchmark
keeps only the first kind (Section~\ref{sec:admission}). \emph{None or
more than one}: no diagnosis, or two, fit. All but the first are asked closed book and with their statements listed;
panel questions also with the options only (a check for answer leakage).

\subsection{Results}

\begin{table}[t]
\centering
\caption{\textbf{Multi-step marker questions.} Agreement with the merged fact table (\%);
95\% intervals from resampling diagnoses. Single fact: closed book and with the cited sentence. Panel: closed book;
with the statements used listed (questions needing at least two results); closed book with 1 or 3 results needed. Near: the most similar distractors. Pairs: both questions of a pair differing
in one result correct. None/$>$1: no diagnosis, or two, fit. Strict: closed-book panel under the strict merge rule.
Simple reference: the most frequent answer (single fact) or chance; for the pairs, chance is \numMnKbPairSimple\%
(Table~\ref{tab:main}).
Bold: best generative VLM of a column; underlined: second best.}
\label{tab:kbmulti}
\begingroup\tablesetup
\begin{adjustbox}{max width=\linewidth}
\begin{tabular}{@{}l cc cccc c c c c@{}}
\toprule
& \multicolumn{2}{c}{\textbf{Single fact}} & \multicolumn{4}{c}{\textbf{Panel}} & \textbf{Near} & \textbf{Pairs} & \textbf{None/$>$1} & \textbf{Strict} \\
\cmidrule(lr){2-3}\cmidrule(lr){4-7}\cmidrule(lr){8-8}\cmidrule(lr){9-9}\cmidrule(lr){10-10}\cmidrule(lr){11-11}
\textbf{Generative VLM} & Closed & Sentence & Closed & Facts & 1 result & 3 results & Closed & Both right & Closed & Closed \\
\midrule
Simple reference & 44.1 & -- & 25.0 & -- & -- & -- & -- & -- & 33.3 & -- \\
\midrule
\addlinespace[2pt]\multicolumn{11}{@{}l}{\textit{General}} \\
Qwen3.5-9B & \textbf{68.3}\,{\scriptsize[65.9, 70.8]} & \textbf{96.4} & \textbf{70.8}\,{\scriptsize[68.1, 73.7]} & 98.9 & \textbf{73.3} & \textbf{65.9} & \textbf{71.5} & \textbf{45.2} & 40.8 & \textbf{70.6} \\
Gemma-4-E4B-it & 54.6\,{\scriptsize[52.2, 57.1]} & 94.8 & 57.5\,{\scriptsize[54.2, 61.0]} & 96.1 & 62.1 & 52.3 & 53.3 & 24.9 & 37.0 & 56.6 \\
MiniCPM-V-4.6 & 43.1\,{\scriptsize[40.4, 45.7]} & 83.4 & 43.0\,{\scriptsize[39.8, 45.9]} & 98.5 & 42.8 & 40.4 & 37.9 & 11.2 & 25.2 & 44.2 \\
GLM-4.6V-Flash & 60.9\,{\scriptsize[57.9, 63.6]} & 92.5 & 63.7\,{\scriptsize[60.7, 66.6]} & 98.4 & 68.7 & 58.0 & 60.3 & 33.3 & 36.8 & 63.1 \\
Qwen3-VL-8B-Instruct & 60.3\,{\scriptsize[57.4, 62.8]} & 95.1 & 61.2\,{\scriptsize[57.8, 64.2]} & 98.0 & 64.0 & 58.2 & 59.6 & 28.9 & 33.7 & 61.2 \\
InternVL3.5-8B & 59.1\,{\scriptsize[56.1, 61.8]} & 94.4 & 44.3\,{\scriptsize[41.1, 47.6]} & \underline{99.0} & 49.3 & 39.0 & 40.9 & 16.7 & 20.8 & 44.8 \\
\addlinespace[2pt]\multicolumn{11}{@{}l}{\textit{General (earlier)}} \\
LLaVA-v1.5-7B & 20.5\,{\scriptsize[18.4, 22.4]} & 57.3 & 35.5\,{\scriptsize[31.8, 39.2]} & 66.3 & 34.8 & 33.8 & 32.0 & 1.9 & 33.1 & 34.5 \\
Qwen2.5-VL-7B-Instruct & 41.9\,{\scriptsize[39.6, 44.2]} & 92.3 & 54.9\,{\scriptsize[51.3, 58.6]} & 89.2 & 57.5 & 51.6 & 48.2 & 21.2 & 36.2 & 52.4 \\
InternVL3-8B & 51.3\,{\scriptsize[49.0, 53.9]} & 92.2 & 53.4\,{\scriptsize[50.0, 56.9]} & 89.5 & 53.7 & 51.6 & 51.4 & 19.0 & 33.7 & 51.5 \\
\addlinespace[2pt]\multicolumn{11}{@{}l}{\textit{Medical}} \\
HuatuoGPT-3-9B & 65.6\,{\scriptsize[63.1, 68.3]} & \underline{95.9} & \underline{66.7}\,{\scriptsize[63.9, 69.7]} & 98.5 & \underline{69.9} & \underline{61.3} & \underline{71.1} & \underline{41.2} & \underline{43.3} & \underline{66.6} \\
OctoMed-8B & \underline{66.7}\,{\scriptsize[64.3, 69.3]} & 94.7 & 60.9\,{\scriptsize[58.2, 64.0]} & \textbf{99.9} & 65.1 & 57.0 & 61.0 & 37.8 & \textbf{48.7} & 60.9 \\
Lingshu-I-8B & 49.8\,{\scriptsize[47.3, 52.4]} & 92.5 & 55.0\,{\scriptsize[51.3, 58.7]} & 92.2 & 57.5 & 54.4 & 53.1 & 21.5 & 22.9 & 54.6 \\
MedGemma-1.5-4B-it & 54.1\,{\scriptsize[51.8, 56.3]} & 89.8 & 46.1\,{\scriptsize[43.2, 49.0]} & 95.0 & 49.3 & 40.6 & 47.6 & 21.8 & 30.4 & 45.8 \\
LLaVA-Med-v1.5-Mistral-7B & 34.7\,{\scriptsize[32.1, 37.4]} & 86.6 & 35.4\,{\scriptsize[32.5, 38.2]} & 69.0 & 35.4 & 33.2 & 30.6 & 3.2 & 32.0 & 35.3 \\
\addlinespace[2pt]\multicolumn{11}{@{}l}{\textit{Pathology}} \\
Patho-R1-7B & 43.0\,{\scriptsize[40.4, 45.6]} & 76.2 & 0.0 & 0.0 & 0.0 & 0.0 & 0.0 & 0.0 & 35.4 & 0.0 \\
Patho-R1-3B & 13.8\,{\scriptsize[12.2, 15.4]} & 19.0 & 0.0 & 0.0 & 0.0 & 0.0 & 0.0 & 0.0 & 5.3 & 0.0 \\
CLOVER-Qwen2.5-VL & 50.0\,{\scriptsize[47.2, 52.7]} & 93.9 & 52.4\,{\scriptsize[48.9, 56.1]} & 88.1 & 53.1 & 50.3 & 51.9 & 15.9 & 36.6 & 51.1 \\
ScaleReasoner-R1 & 42.9\,{\scriptsize[40.1, 45.6]} & 80.5 & 2.1\,{\scriptsize[1.5, 2.8]} & 0.0 & 2.4 & 2.2 & 2.8 & 0.1 & 33.5 & 2.2 \\
PathGen-LLaVA & 43.3\,{\scriptsize[40.6, 45.9]} & 57.7 & 0.0 & 0.0 & 0.0 & 0.0 & 0.0 & 0.0 & 0.0 & 0.0 \\
Quilt-LLaVA-v1.5-7B & 41.7\,{\scriptsize[39.1, 44.4]} & 66.5 & 34.6\,{\scriptsize[31.6, 38.1]} & 72.4 & 33.9 & 33.8 & 38.1 & 3.2 & 23.3 & 34.1 \\

\bottomrule
\end{tabular}
\end{adjustbox}
\endgroup
\end{table}

On single facts \numKbmNAboveMaj{} of the \numKbmNModels{} generative VLMs exceed the \numKbmMajExpect\% of the most
frequent answer (Table~\ref{tab:kbmulti}; best: \txtKbmBestName{}, \numKbmBestExpect\%). With the needed
statements listed, \nw{\numKbmFactsHighN} answer at least 90\% of the panel questions that need at least two results, \nw{\numKbmFactsMidN}
reach \numKbmFactsMidMin--\numKbmFactsMidMax\% and \nw{\numKbmFactsInvalidN} answer almost none: for the
stronger ones the difficulty is recalling the facts, not combining them. Accuracy falls when more results are
needed; near distractors are barely harder (median 47.9\% against 49.3\%), few pairs are answered consistently, and most generative VLMs are well under
one half on none-or-more-than-one questions. The strict rule changes panel accuracy by at most
\numKbmStrictMaxDiff{} points.

\subsection{Scoring-rule questions}
\label{sec:kbscore}

These questions ask a generative VLM to apply a published scoring rule to findings stated in words; counting,
intensity and the separation of tumour from immune cells are done for it. Each is asked closed book and with the
rule's sentences quoted, has one answer following from the quoted document alone, and takes one letter in a JSON
object.

\textbf{Rules and documents.} \numKbsGroups{} groups of clinical scoring rules (Table~\ref{tab:kbscoregroups}) come from
manufacturers' interpretation guides and package inserts and from guidelines and reporting templates of the College of
American Pathologists and partner societies. Quotations were checked verbatim against the source texts. Cut-offs for one
antibody differ between indications, versions and regions, so each question names its document and does not ask what is
approved where.

\textbf{Questions.} Questions describe a specimen in a fixed form with four options. There are \numKbsItems{} items, each
asked closed book and with the quoted sentences (\numKbsQuestions{} questions across the two conditions; example in
Appendix~\ref{app:prompts}). Pairing items within the same rule and clinical situation yields the 131 closed-book pairs
(262 questions, requiring both answers to be right) that form the \emph{Scoring rules, one situation} group of \partKnow{}
(15 items without a partner are not paired), while the single-question closed-book and quoted-rule runs below serve as
diagnostic controls separating rule recall from rule application. Flags mark items on or next to a cut-off
(\numKbsBoundary), traps where a common error leads to another option (\numKbsTrap), items offering the cut-off of
another indication of the same assay (\numKbsOther), and items with two or more conditions to check together
(\numKbsMulti, all from the SP263, SP142 lung and HER2-low rules, so their $\Delta$ also compares groups).

\begin{table}[t]
\centering
\caption{\textbf{Scoring-rule questions: rule groups and documents.} Document identifiers link directly to official PDFs.
Items: questions per condition.
Closed and Rule: median accuracy (\%) of the \numKbsNValid{} generative VLMs that score above chance
(Table~\ref{tab:kbscore}), closed book
and with the quoted sentences; Best: highest accuracy with the sentences.}
\label{tab:kbscoregroups}
\begingroup\tablesetup
\begin{adjustbox}{max width=\linewidth}
\begin{tabular}{@{}>{\raggedright\arraybackslash}p{0.62\linewidth} r ccc@{}}
\toprule
\textbf{Rule group and documents} & \textbf{Items} & \textbf{Closed} & \textbf{Rule} & \textbf{Best} \\
\midrule
PD-L1 22C3, combined positive score (six indications) (\href{https://www.agilent.com/cs/library/usermanuals/public/29613-d0039853-22c3-pharmdx-gastric-interpretation-manual-us.pdf}{Agilent D0039853\_2.00}, \href{https://www.agilent.com/cs/library/usermanuals/public/29276_22C3_pharmdx_uc_interpretation_manual_us.pdf}{29276}, \href{https://www.agilent.com/cs/library/usermanuals/public/29257_22c3_pharmDx_cervical_interpretation_manual_us.pdf}{D49367\_5.00}, \href{https://www.agilent.com/cs/library/usermanuals/public/D54358\%20rev01\%20KN181\%20ESCC\%20Interpretation\%20Manual.pdf}{D54358\_3.00}, \href{https://www.agilent.com/cs/library/usermanuals/public/29314_22c3_pharmDx_hnscc_interpretation_manual_us.pdf}{D54066\_3.00}, \href{https://www.agilent.com/cs/library/usermanuals/public/29389_22c3_pharmdx_tnbc_interpretation_manual_kn355.pdf}{D62310\_2.00}) & 42 & 44 & 49 & 93 \\
PD-L1 28-8 (tumour-cell \%; gastric: CPS) (\href{https://www.agilent.com/cs/library/usermanuals/public/29186_pd-l1-ihc-28-8-interpretation-manual-scchn.pdf}{Agilent 29186}, \href{https://www.agilent.com/cs/library/usermanuals/public/29458-d69027-pd-l1-ihc-28-8_uc_interpretation\%20manual_en-us.pdf}{D69027}, \href{https://www.agilent.com/cs/library/usermanuals/public/29456-d68866-pd-l1-28-8-gastric-interpretation-manual-en-eu.pdf}{D68866}, \href{https://www.agilent.com/cs/library/usermanuals/public/29607-d0037962-100-pd-l1-ihc-28-8_nsclcandnsnsclc_im-en-eu.pdf}{D0037962\_1.00}, \href{https://www.agilent.com/cs/library/usermanuals/public/29609-d0036121-100-pd-l1-ihc-28-8-melanoma-im-agilent-en-eu.pdf}{D0036121\_1.00}) & 34 & 38 & 47 & 82 \\
PD-L1 SP263, urothelial carcinoma (\href{https://diagnostics.roche.com/content/dam/diagnostics/us/en/resource-center/PD-L1-SP263-IG.pdf}{Ventana 1014738US Rev A}) & 20 & 52 & 68 & 100 \\
PD-L1 SP142 (urothelial, TNBC, NSCLC) (\href{https://diagnostics.roche.com/content/dam/diagnostics/us/en/products/v/ventana-pd-l1-sp142-assay/VENTANA-PD-L1-SP142-IG-UC.pdf}{Ventana 1014987US Rev F}, \href{https://diagnostics.roche.com/content/dam/diagnostics/us/en/products/v/ventana-pd-l1-sp142-assay/Ventana-PD-L1-SP142-PI-1019497USa.pdf}{1019497US Rev A}) & 28 & 43 & 80 & 96 \\
CLDN18 (43-14A), gastric and GEJ adenocarcinoma (\href{https://diagnostics.roche.com/content/dam/diagnostics/us/en/products/v/ventana-cldn18-\%2843-14a\%29-rxdx-assay/cldn18-43-14a-rxdx-assay-interpretation-guide.pdf}{Ventana 1021576EN Rev B}) & 20 & 43 & 65 & 100 \\
ALK (D5F3), NSCLC (\href{https://diagnostics.roche.com/content/dam/diagnostics/us/en/products/v/ventana-alk-d5f3/VENTANA-ALK-D5F3-CDx-Assay-IG-rev-K.pdf}{Ventana 1012345US Rev K}) & 20 & 65 & 85 & 100 \\
HER2, gastric and GEJ adenocarcinoma~\citep{bartley2016her2gastric} (\href{https://www.cap.org/wp-content/uploads/protocols/cp-gastric-HER2biomarker17-1001.pdf}{CAP protocol 1.0.0.1}, \href{https://www.cap.org/wp-content/uploads/2026/10/her2-gastric-2026-summary-recommendations.pdf}{CAP/ASCP 2026 summary}) & 24 & 54 & 90 & 100 \\
HER2-low and -ultralow, breast (\href{https://www.cap.org/wp-content/uploads/documents/her2_breast_update_algorithms_2023.pdf}{ASCO/CAP 2023 algorithms}, \href{https://www.cap.org/wp-content/uploads/2026/09/Breast.Bmk_1.6.2.0.REL_CAPCP.pdf}{CAP protocol 1.6.2.0}) & 22 & 70 & 68 & 100 \\
Mismatch-repair proteins (gynaecologic; colorectal next step) (\href{https://www.cap.org/wp-content/uploads/protocols/Gynecologic.Bmk_1.3.0.0.REL_CAPCP.pdf}{CAP Gynecologic 1.3.0.0}, \href{https://www.cap.org/wp-content/uploads/protocols/ColoRectal.Bmk_1.3.0.0.REL_CAPCP.pdf}{CAP ColoRectal 1.3.0.0}) & 21 & 69 & 95 & 100 \\
p53 patterns, endometrial carcinoma (\href{https://www.cap.org/wp-content/uploads/protocols/Gynecologic.Bmk_1.3.0.0.REL_CAPCP.pdf}{CAP Gynecologic 1.3.0.0}) & 20 & 68 & 90 & 100 \\
Folate receptor $\alpha$, gynaecologic carcinoma (\href{https://www.cap.org/wp-content/uploads/protocols/Gynecologic.Bmk_1.3.0.0.REL_CAPCP.pdf}{CAP Gynecologic 1.3.0.0}) & 20 & 50 & 60 & 100 \\
ALK and ROS1 IHC in lung-cancer testing (\href{https://www.cap.org/wp-content/uploads/documents/2018-lung-update-summary.pdf}{CAP/IASLC/AMP 2018 summary}) & 6 & 83 & 100 & 100 \\

\bottomrule
\end{tabular}
\end{adjustbox}
\endgroup
\end{table}

\begin{table}[t]
\centering
\caption{\textbf{Scoring-rule questions: closed-book and open-book diagnostic controls.} Accuracy (\%), 95\% intervals
from resampling questions, closed book and with the quoted sentences. $\Delta$: closed-book accuracy on questions on or
next to a cut-off, on traps, and on questions with several conditions, minus the others, in percentage points. Other:
share (\%) of wrong answers to the \numKbsOther{} questions offering another indication's cut-off that choose it; chance
33\%. Bold: best generative VLM of a column; underlined: second best.}
\label{tab:kbscore}
\begingroup\tablesetup
\begin{adjustbox}{max width=\linewidth}
\begin{tabular}{@{}l cc ccc c@{}}
\toprule
& \multicolumn{2}{c}{\textbf{Accuracy}} & \multicolumn{3}{c}{\textbf{$\Delta$ closed book}} & \\
\cmidrule(lr){2-3}\cmidrule(lr){4-6}
\textbf{Generative VLM} & Closed $\uparrow$ & Rule $\uparrow$ & Cut-off & Trap & Several & Other \\
\midrule
Chance (one of four) & 25.0 & 25.0 & -- & -- & -- & 33 \\
\midrule
\addlinespace[2pt]\multicolumn{7}{@{}l}{\textit{General}} \\
Qwen3.5-9B & \underline{61.7}\,{\scriptsize[56.0, 67.9]} & \underline{84.1}\,{\scriptsize[79.4, 88.1]} & -20.5 & -11.8 & 1.3 & 40 \\
Gemma-4-E4B-it & 55.2\,{\scriptsize[49.4, 61.0]} & 76.2\,{\scriptsize[71.1, 81.2]} & -12.7 & -20.7 & 8.7 & 60 \\
MiniCPM-V-4.6 & 49.8\,{\scriptsize[44.0, 55.6]} & 63.9\,{\scriptsize[58.5, 69.7]} & -4.7 & -23.4 & 14.9 & 60 \\
GLM-4.6V-Flash & 49.8\,{\scriptsize[44.0, 55.6]} & 69.0\,{\scriptsize[63.5, 74.4]} & -16.4 & -10.8 & 11.7 & 44 \\
Qwen3-VL-8B-Instruct & 54.9\,{\scriptsize[48.7, 61.0]} & 78.3\,{\scriptsize[73.3, 83.0]} & -18.8 & -23.3 & 2.6 & 50 \\
InternVL3.5-8B & 54.5\,{\scriptsize[48.7, 60.6]} & 77.6\,{\scriptsize[72.6, 82.7]} & -19.9 & -7.0 & 9.6 & 41 \\
\addlinespace[2pt]\multicolumn{7}{@{}l}{\textit{General (earlier)}} \\
LLaVA-v1.5-7B & 41.2\,{\scriptsize[35.4, 46.9]} & 41.5\,{\scriptsize[35.0, 47.7]} & -2.0 & -16.3 & 11.8 & 67 \\
Qwen2.5-VL-7B-Instruct & 49.1\,{\scriptsize[43.0, 55.2]} & 64.3\,{\scriptsize[58.5, 70.0]} & -20.3 & -6.5 & 12.5 & 57 \\
InternVL3-8B & 58.1\,{\scriptsize[52.0, 64.3]} & 70.8\,{\scriptsize[65.3, 76.5]} & -16.9 & -7.8 & 8.7 & 42 \\
\addlinespace[2pt]\multicolumn{7}{@{}l}{\textit{Medical}} \\
HuatuoGPT-3-9B & 52.7\,{\scriptsize[46.9, 58.5]} & 81.2\,{\scriptsize[76.5, 85.6]} & -27.3 & -5.8 & -8.0 & 9 \\
OctoMed-8B & \textbf{64.6}\,{\scriptsize[58.8, 70.4]} & \textbf{94.9}\,{\scriptsize[92.1, 97.5]} & 0.2 & -24.2 & 14.3 & 50 \\
Lingshu-I-8B & 59.9\,{\scriptsize[54.5, 65.3]} & 66.8\,{\scriptsize[61.0, 72.2]} & -9.6 & -15.4 & 9.9 & 42 \\
MedGemma-1.5-4B-it & 43.0\,{\scriptsize[37.2, 48.7]} & 75.1\,{\scriptsize[70.0, 80.1]} & -18.0 & -14.4 & 19.5 & 29 \\
LLaVA-Med-v1.5-Mistral-7B & 34.3\,{\scriptsize[28.9, 40.1]} & 43.7\,{\scriptsize[37.9, 49.5]} & 1.4 & -23.1 & 16.3 & 32 \\
\addlinespace[2pt]\multicolumn{7}{@{}l}{\textit{Pathology}} \\
Patho-R1-7B & 12.6\,{\scriptsize[9.0, 16.6]} & 10.8\,{\scriptsize[7.2, 14.4]} & -- & -- & -- & -- \\
Patho-R1-3B & 0.4\,{\scriptsize[0.0, 1.1]} & 0.4\,{\scriptsize[0.0, 1.1]} & -- & -- & -- & -- \\
CLOVER-Qwen2.5-VL & 52.3\,{\scriptsize[45.8, 58.5]} & 67.9\,{\scriptsize[62.5, 73.6]} & -20.1 & -6.8 & 18.6 & 83 \\
ScaleReasoner-R1 & 23.8\,{\scriptsize[18.8, 29.2]} & 20.6\,{\scriptsize[15.9, 26.0]} & -- & -- & -- & -- \\
PathGen-LLaVA & 0.0\,{\scriptsize[0.0, 0.0]} & 0.0\,{\scriptsize[0.0, 0.0]} & -- & -- & -- & -- \\
Quilt-LLaVA-v1.5-7B & 42.6\,{\scriptsize[36.8, 48.0]} & 52.3\,{\scriptsize[46.6, 58.5]} & -7.5 & -4.3 & 6.8 & 53 \\

\bottomrule
\end{tabular}
\end{adjustbox}
\endgroup
\end{table}

\textbf{Results.} The median generative VLM scores \numKbsClosedMedAll\% closed book and
\numKbsRuleMedAll\% with the sentences (Table~\ref{tab:kbscore}); leaving aside the \nw{\numKbsNBad} that score below
chance, the other \numKbsNValid{} reach \numKbsClosedMin--\numKbsClosedMax\% and
\numKbsRuleMin--\numKbsRuleMax\% (median gain \numKbsGainMed{} points). With the sentences the
median is 80\% or more in \nw{\numKbsNRuleHigh} of the eleven groups with at least 20 questions but only
\numKbsMedRuleCps\% on the 22C3 CPS and \numKbsMedRuleTwoEight\% on the 28-8 questions
(Table~\ref{tab:kbscoregroups}). Closed book, \nw{\numKbsNBoundaryTen} of the \numKbsNValid{} are at least 10
points lower on or next to a cut-off (median difference \numKbsBoundaryDiffMed{} points) and all are lower on the
traps. A median of \numKbsOtherShareMed\% of a generative VLM's errors on questions offering another indication's
cut-off pick that option (at most \numKbsOtherWrongMax{} errors each).

\input{sections/kb_new}

%% file: sections/kb_new.tex
\subsection{Localisation and pitfalls}
\label{sec:kblocpit}

\emph{Localisation} (\numNKbLoc{} markers): nuclear, cytoplasmic or membranous, or both? Answers are the reference
source's localisation codes that agree with HPA's majority subcellular location; asked closed book, by gene
symbol instead of marker name, and with the source sentence and HPA location. \emph{Membrane or cytoplasm}
(\numNKbMc{} genes, non-nuclear markers) and \emph{tumour-dependent pattern} (\numNKbPattern{} questions) use
statements on which two readings of the reference source agree and a second source confirms.

\emph{Pitfalls} use the merged fact table, with diagnoses grouped into 13 sites or lineages with an AI assistant and
reviewed by pathologists.
\emph{Positive elsewhere} (\numNKbCross{} questions): a marker is positive in diagnosis A; which of four diagnoses is
also positive in more than about one in ten cases? Distractors include a negative same-site diagnosis.
\emph{Negative members} (\numNKbLoss{} questions): which of four diagnoses of A's site or lineage is typically
negative?

\subsection{Panel choice}
\label{sec:kbpanel}

\emph{Choose the useful markers} (\numNKbSelect{} questions): of six markers, select all that give opposite results
in at least one pair of three diagnoses; the others give one known result in all three. \emph{Minimal panel}
(\numNKbMinpanel{} questions): which of four two-marker panels separates all three pairs; each wrong panel leaves a
pair unseparated. Both are asked
closed book, with the facts listed, and with options only.

\subsection{Guideline situations}
\label{sec:kbsitu}

\emph{Guideline situations} (\numNKbSitu{} items, closed book and with the quoted text, six also with the options
alone; \numSituQuestions{} questions) use 16 rules from ICCR datasets, CAP reporting templates and ASCO/CAP, CAP/AMP
and CAP/IASLC/AMP guidelines, each quotation checked against the original. They ask which stains a document names for
a situation, which is missing, or how testing is handled; a wrong option omits a named stain,
contradicts a quoted sentence, or belongs to another situation.

\subsection{Results on the three sets}
\label{sec:kbnewresults}

Localisation is largely known (Table~\ref{tab:kbext}; median balanced accuracy \numKbxLocMed\%; membrane versus cytoplasm \numKbxMcMed\%; pattern
\numKbxPatternMed\%). Pitfalls are not: medians are \numKbxCrossMed\% on \emph{positive elsewhere} (chance
\numKbxCrossChance\%; \numKbxCrossLureMed\% of the median generative VLM's errors choose the negative same-site diagnosis,
one third if spread evenly) and \numKbxLossMed\% on \emph{negative members}. Panels are harder still: the
median exact-match rate is \numKbxSelectMed\%, below a rule that ignores the diagnoses (\numKbxSelectPrior\%), and the minimal-panel median of \numKbxMinpanelMed\% is at the level of a frequency
rule (\numKbxMinpanelFreq\%). Guideline situations rise from a median of \numKbxSituClosedMed\% closed book to
\numKbxSituRuleMed\% with the quoted text, so most errors there are of knowledge.

\begin{table}[t]
\centering
\caption{\textbf{Localisation, pitfalls, panels and guideline situations (\%; text only, closed book unless stated).}
Loc.\ and Memb.: balanced accuracy (Loc.: mean recall of the nuclear and the cytoplasmic or membranous class; the
three markers with both are asked but not averaged, so a constant answer scores 50.0); others accuracy, except Exact (whole marker set
correct) and F1. Quoted: with the quoted text. Reference rows: chance; best constant answer (majority class or best
single letter); prior or frequency, leaving the question out (pitfalls: the diagnosis most often positive or
negative; panels: the markers or panel most often correct in the other questions). Bold: best generative VLM of a column; underlined: second best.}
\label{tab:kbext}
\begingroup\tablesetup
\begin{adjustbox}{max width=\linewidth}
\begin{tabular}{@{}l ccccc ccc cc@{}}
\toprule
& \multicolumn{5}{c}{\textbf{Localisation and pitfalls}} & \multicolumn{3}{c}{\textbf{Panels}} & \multicolumn{2}{c}{\textbf{Situations}} \\
\cmidrule(lr){2-6}\cmidrule(lr){7-9}\cmidrule(lr){10-11}
\textbf{Generative VLM} & Loc. & Positive elsewhere & Negative members & Memb. & Pattern & Exact & F1 & Minimal & Closed & Quoted \\
\midrule
Chance & 33.3 & 25.0 & 25.0 & 50.0 & 33.3 & 1.6 & -- & 25.0 & 25.0 & 25.0 \\
Best constant answer & 50.0 & -- & -- & 50.0 & -- & -- & -- & -- & 28.2 & 28.2 \\
Prior or frequency (leave one out) & -- & 18.5 & 30.2 & -- & -- & 18.3 & 72.1 & 37.6 & -- & -- \\
\midrule
\addlinespace[2pt]\multicolumn{11}{@{}l}{\textit{General}} \\
Qwen3.5-9B & 94.2 & \underline{52.1} & \textbf{74.3} & 88.2 & \textbf{88.2} & \underline{23.7} & \textbf{78.1} & \textbf{66.3} & \underline{87.2} & \underline{97.4} \\
Gemma-4-E4B-it & \underline{96.3} & 43.3 & 44.6 & 87.1 & 76.5 & 13.3 & 72.3 & 56.4 & 74.4 & 94.9 \\
MiniCPM-V-4.6 & 51.4 & 28.7 & 25.7 & 64.5 & 44.1 & 1.7 & 55.2 & 33.7 & 56.4 & 84.6 \\
GLM-4.6V-Flash & 95.9 & 44.7 & 42.6 & 86.2 & 82.4 & 12.0 & \underline{74.7} & 55.4 & 82.1 & 94.9 \\
Qwen3-VL-8B-Instruct & \textbf{97.3} & 40.8 & 56.4 & 85.3 & 64.7 & 13.0 & 73.2 & 56.4 & \textbf{89.7} & 94.9 \\
InternVL3.5-8B & 92.8 & 32.3 & 57.4 & \underline{90.1} & 64.7 & 11.7 & 34.6 & 45.5 & 82.1 & 94.9 \\
\addlinespace[2pt]\multicolumn{11}{@{}l}{\textit{General (earlier)}} \\
LLaVA-v1.5-7B & 52.4 & 28.0 & 21.8 & 50.0 & 55.9 & 0.3 & 59.9 & 29.7 & 53.8 & 87.2 \\
Qwen2.5-VL-7B-Instruct & 62.2 & 29.1 & 43.6 & 79.4 & 55.9 & 3.7 & 54.3 & 39.6 & 74.4 & 94.9 \\
InternVL3-8B & 94.5 & 39.4 & 48.5 & 79.9 & 79.4 & 6.3 & 61.7 & 44.6 & 74.4 & 94.9 \\
\addlinespace[2pt]\multicolumn{11}{@{}l}{\textit{Medical}} \\
HuatuoGPT-3-9B & 92.9 & \textbf{52.5} & \underline{68.3} & 85.3 & \underline{85.3} & 18.7 & 72.7 & \underline{61.4} & 82.1 & \underline{97.4} \\
OctoMed-8B & 92.4 & 45.7 & 60.4 & \textbf{91.6} & 73.5 & \textbf{26.0} & 70.6 & 27.7 & 71.8 & \textbf{100.0} \\
Lingshu-I-8B & 75.5 & 39.4 & 24.8 & 86.2 & 73.5 & 6.3 & 57.9 & 45.5 & \underline{87.2} & 94.9 \\
MedGemma-1.5-4B-it & 83.1 & 36.9 & 47.5 & 68.8 & 52.9 & 11.3 & 67.9 & 30.7 & 53.8 & 94.9 \\
LLaVA-Med-v1.5-Mistral-7B & 50.0 & 27.3 & 36.6 & 54.7 & 52.9 & 1.0 & 52.5 & 26.7 & 48.7 & 92.3 \\
\addlinespace[2pt]\multicolumn{11}{@{}l}{\textit{Pathology}} \\
Patho-R1-7B & 0.0 & 0.0 & 0.0 & 89.8 & 0.0 & 1.0 & 13.1 & 0.0 & 5.1 & 7.7 \\
Patho-R1-3B & 54.1 & 0.0 & 0.0 & 10.5 & 0.0 & 0.0 & 0.3 & 0.0 & 0.0 & 0.0 \\
CLOVER-Qwen2.5-VL & 60.8 & 28.0 & 33.7 & 79.1 & 58.8 & 3.0 & 59.2 & 43.6 & 79.5 & 94.9 \\
ScaleReasoner-R1 & 1.6 & 1.1 & 0.0 & 88.2 & 29.4 & 1.3 & 3.4 & 0.0 & 12.8 & 10.3 \\
PathGen-LLaVA & 79.6 & 0.0 & 0.0 & 0.0 & 0.0 & 2.3 & 57.4 & 0.0 & 0.0 & 0.0 \\
Quilt-LLaVA-v1.5-7B & 81.6 & 27.0 & 26.7 & 50.0 & 55.9 & 1.7 & 59.0 & 32.7 & 61.5 & 84.6 \\

\bottomrule
\end{tabular}
\end{adjustbox}
\endgroup
\end{table}

%% file: sections/supp.tex
\clearpage
\section{Supplementary analyses and experiments}
\label{sec:supp}
\suppressfloats[t]

This appendix gives the analyses and experiments that the main text cites in one sentence each. They are
descriptive: none of them adds or removes a task group or changes a headline measure.

\subsection{Significance against the colour line, one number per part, and agreement between groups}
\label{sec:suppsig}

\textbf{Significance.} On each of the \numMnNWithColour{} groups of the benchmark that have a colour line, each of
the \numNPaperModels{} generative VLMs was compared with it by a paired bootstrap: the unit by which the group is
split (patient, case, slide or image) was resampled 1,000 times, and the \numNPaperModels{} $p$-values of a group
were corrected by the method of Holm (two-sided, $p<0.05$). Of the \numSpSigNComparisons{} comparisons,
\numSpSigNNumBetter{} are numerically better than the colour line and \nw{\numSpSigNBetter} significantly better;
\numSpSigNWorse{} are significantly worse and \numSpSigNNs{} not significant (Table~\ref{tab:suppsig}). On
\nw{\numSpSigNGroupsAllWorse} groups every generative VLM is significantly worse. \Nw{\numSpSigNSmallUnits} groups
have fewer than ten units (five slides on laboratory tiles, eight cases on the restained sections); a bootstrap over
so few units understates the uncertainty, and their counts are to be read with that in mind.

\begin{table}[t]
\centering
\caption{\textbf{The \numNPaperModels{} generative VLMs against the colour line, per group.} Units: number of
patients, cases, slides or images that were resampled. Colour: the colour line (accuracy-type measures in \%; MAE in
points). Num.: generative VLMs numerically better than it; then those significantly better, not significantly
different and significantly worse (paired bootstrap, Holm correction within a group, $p<0.05$).}
\label{tab:suppsig}
\begingroup\tablesetup\fontsize{7.9}{9.5}\selectfont\setlength{\tabcolsep}{4pt}
\begin{tabular}{@{}l r r r r r r r@{}}
\toprule
\textbf{Group} & \textbf{$n$} & \textbf{Units} & \textbf{Colour} & \textbf{Num.} & \textbf{Better} & \textbf{n.s.} & \textbf{Worse} \\
\midrule
\addlinespace[2pt]\multicolumn{8}{@{}l}{\textit{\partRead}} \\
HPA cancer tissue: location & 11,997 & 432 & 46.1 & 4 & 3 & 2 & 15 \\
HPA normal tissue: location & 1,999 & 225 & 40.9 & 3 & 1 & 5 & 14 \\
Restained: location and cell type & 751 & 8 & 48.1 & 1 & 0 & 4 & 16 \\
Four circled cells (DeepLIIF) & 1,184 & 47 & 68.5 & 0 & 0 & 0 & 20 \\
Four circled cells (LyNSeC) & 758 & 379 & 87.2 & 0 & 0 & 0 & 20 \\
Four circled cells (restained) & 957 & 8 & 80.6 & 0 & 0 & 0 & 20 \\
Positive tumour cells (Patherea) & 314 & 49 & 41.4 & 0 & 0 & 0 & 20 \\
Positive tumour cells (IGNITE) & 377 & 27 & 18.3 & 0 & 0 & 12 & 8 \\
\addlinespace[2pt]\multicolumn{8}{@{}l}{\textit{\partScore}} \\
PD-L1 TPS (IGNITE) & 349 & 31 & 35.2 & 4 & 3 & 7 & 10 \\
Declining, no tumour cells (IGNITE) & 323 & 31 & 63.6 & 0 & 0 & 17 & 3 \\
Assessability (IGNITE, PD-L1) & 200 & 21 & 47.5 & 2 & 0 & 4 & 16 \\
Assessability (Patherea, Ki-67) & 309 & 58 & 56.1 & 0 & 0 & 4 & 16 \\
Laboratory tiles: ER positive \% $\downarrow$ & 500 & 5 & 6.8 & 0 & 0 & 1 & 19 \\
Laboratory tiles: PR positive \% $\downarrow$ & 500 & 5 & 4.8 & 0 & 0 & 1 & 19 \\
Laboratory tiles: Ki-67 index $\downarrow$ & 500 & 5 & 5.6 & 0 & 0 & 0 & 20 \\
Laboratory tiles: ER H-score $\downarrow$ & 500 & 5 & 16.5 & 0 & 0 & 0 & 20 \\
Laboratory tiles: PR H-score $\downarrow$ & 500 & 5 & 12.5 & 0 & 0 & 0 & 20 \\
Laboratory tiles: HER2 score & 500 & 5 & 75.4 & 0 & 0 & 0 & 20 \\
Ranking four fields: TPS (IGNITE) & 25 & 25 & 40.0 & 1 & 0 & 16 & 4 \\
Ranking four fields (DeepLIIF) & 63 & 63 & 28.6 & 4 & 0 & 15 & 5 \\
Ranking six fields: Ki-67 (BCData) & 44 & 44 & 27.3 & 0 & 0 & 9 & 11 \\
Ranking six fields: Ki-67 (Patherea) & 30 & 30 & 10.0 & 1 & 0 & 20 & 0 \\
Ranking six fields: ER (lab.\ tiles) & 61 & 61 & 32.8 & 0 & 0 & 6 & 14 \\
Ranking six fields: PR (lab.\ tiles) & 25 & 25 & 24.0 & 0 & 0 & 20 & 0 \\
Ranking six fields: Ki-67 (lab.\ tiles) & 52 & 52 & 42.3 & 0 & 0 & 0 & 20 \\

\bottomrule
\end{tabular}
\endgroup
\end{table}

\textbf{One number per part.} Table~\ref{tab:agg} gives, for each generative VLM, the mean of its headline measure
over the accuracy-type groups of a part (\numSpAggReadNGroups{} groups of \partRead, \numSpAggScoreNGroups{} of
\partScore, \numSpAggKnowNGroups{} of \partKnow; the \nw{\numMnErrGroups} error groups are left out) and the mean of
the three parts. Every group counts once, whatever its number of questions, so that the large HPA groups do not
dominate. The mean is there so that a result on \bench{} can be quoted as one number; no conclusion of this paper
rests on it.

\begin{table}[t]
\centering
\caption{\textbf{One number per part} (\%): mean of the headline measure over the accuracy-type groups of each part,
and the mean of the three parts. Simple reference: the same mean over the simple references of the groups. Ordered
by the last column.}
\label{tab:agg}
\begingroup\tablesetup\small
\begin{tabular}{@{}l c c c c@{}}
\toprule
\textbf{Generative VLM} & \textbf{\partRead} & \textbf{\partScore} & \textbf{\partKnow} & \textbf{Mean of parts} \\
\midrule
\rowcolor{refrow} Simple reference & 17.3 & 17.1 & 12.2 & 15.5 \\
\midrule
Qwen3.5-9B & \underline{37.4} & \underline{28.0} & \textbf{39.6} & \textbf{35.0} \\
HuatuoGPT-3-9B & \textbf{37.6} & \textbf{28.4} & \underline{37.5} & \underline{34.5} \\
GLM-4.6V-Flash & 35.1 & 23.7 & 28.5 & 29.1 \\
InternVL3.5-8B & 30.2 & 25.1 & 22.3 & 25.9 \\
OctoMed-8B & 22.3 & 15.4 & 35.6 & 24.4 \\
Qwen3-VL-8B-Instruct & 24.7 & 20.2 & 26.8 & 23.9 \\
Lingshu-I-8B & 20.7 & 22.4 & 22.5 & 21.9 \\
Gemma-4-E4B-it & 18.5 & 18.0 & 28.9 & 21.8 \\
InternVL3-8B & 21.2 & 16.1 & 22.8 & 20.0 \\
Qwen2.5-VL-7B-Instruct & 16.4 & 13.9 & 21.8 & 17.4 \\
CLOVER-Qwen2.5-VL & 14.5 & 15.4 & 19.7 & 16.6 \\
MiniCPM-V-4.6 & 16.5 & 10.7 & 14.8 & 14.0 \\
MedGemma-1.5-4B-it & 12.9 & 8.6 & 20.2 & 13.9 \\
ScaleReasoner-R1 & 17.1 & 10.9 & 9.6 & 12.5 \\
Patho-R1-7B & 17.3 & 11.1 & 8.0 & 12.1 \\
LLaVA-v1.5-7B & 9.2 & 5.6 & 12.7 & 9.2 \\
Quilt-LLaVA-v1.5-7B & 8.8 & 5.8 & 11.8 & 8.8 \\
PathGen-LLaVA & 14.2 & 10.4 & 1.4 & 8.7 \\
LLaVA-Med-v1.5-Mistral-7B & 3.7 & 4.7 & 11.4 & 6.6 \\
Patho-R1-3B & 9.8 & 3.8 & 0.5 & 4.7 \\

\bottomrule
\end{tabular}
\endgroup
\end{table}

\textbf{Agreement between groups, and between the subset and the full groups.} Over the \numNPaperModels{}
generative VLMs, the scores of two groups have a mean Spearman correlation of \numSpGroupCorrMean{}
(\numSpGroupCorrNPairs{} pairs of groups; \numSpGroupCorrReadRead{} between two groups of \partRead,
\numSpGroupCorrScoreScore{} between two of \partScore{} and \numSpGroupCorrKnowKnow{} between two of \partKnow), so
the groups do not order the generative VLMs alike and a single ranking would hide this. The order of the
\numNPaperModels{} on a group of IHCBench-Hard agrees with their order on the full group with a median Spearman
correlation of \numSpHardFullRhoMed{} over the \numSpHardFullNGroups{} groups (lowest \numSpHardFullRhoMin, on
declining; at least 0.9 in \numSpHardFullNAbovePointNine), and their mean ranks on the subset and on the full groups
correlate at \numSpHardFullRhoMeanRank.

\subsection{A second reader and a second antibody}
\label{sec:suppceil}

Three groups have a second annotation of part of their images, and it can be scored like an answer. On the
\numSpCeilTpsN{} test fields of IGNITE each field was counted by two readers besides the one whose counts are the
reference; a reader's counts give a tumour proportion score and three cell counts, which we scored against the
reference with the headline measures of the two groups. The four readers each saw the fields of one antibody clone
(32 or 42 fields), so a single reader's score is coarse; they annotated the field within its surrounding tissue,
while a generative VLM sees the field alone. On Patherea a second pathologist marked the cells of
\numSpCeilCountPaN{} breast patches. For the paired HPA questions no second annotator of the same image exists;
instead, for \numSpCeilPairN{} of the 1,000 images another antibody against the same protein was annotated in the
same tissue for both cell types of the question, and we scored its two annotations as answers to the pair. This
agreement mixes the differences between two antibodies with those between two annotations, so it is a lower bound
for the reliability of the labels and not the agreement of two readers. Table~\ref{tab:ceil}\locInMainText{} gives
the results.

\subsection{Four circled cells: single cells, control questions and the vision tokens}
\label{sec:suppcells}

\textbf{Single cells.} For each generative VLM and group we computed its accuracy on each class of circled cell and
the rate of ``all four correct'' expected if its four judgements in an image were independent (the product of the
class accuracies of the four cells, averaged over the questions). In \numSpCwNWithinFive{} of the \numSpCwNPairs{}
combinations of generative VLM and group the observed rate is within 5 points of this expectation; in the other
\nw{\numSpCwNAboveFive} it is higher, by at most \numSpCwDiffMax{} points (Table~\ref{tab:suppcellwise}). The
requirement of four correct judgements thus adds nothing beyond the errors on single cells. These errors are
one-sided: on DeepLIIF, LyNSeC and the restained sections the median generative VLM is right for
\numSpCwThreePosMedMin--\numSpCwThreePosMedMax\% of the positive cells and for
\numSpCwThreeNegMedMin--\numSpCwThreeNegMedMax\% of the negative ones (\numSpCwLyPosMed\% and \numSpCwLyNegMed\% on
LyNSeC), where the colour inside the circles is right for at least \numSpCwDlPosColour\% of either class. On
Patherea the median is right for \numSpCwPaPoMed\% of the stained cells that are not tumour cells, and on IGNITE for
\numSpCwIgLureMed\%.

\begin{table}[t]
\centering
\caption{\textbf{Four circled cells: observed and expected under independence} (\%). Median over the
\numNPaperModels{} generative VLMs of the observed rate of ``all four correct'', of the rate expected if the four
judgements were independent, and of their difference in points; within 5: number of generative VLMs whose difference
is within 5 points. Right: the same for the generative VLM with the best score, and its accuracy on single cells.}
\label{tab:suppcellwise}
\begingroup\tablesetup\fontsize{7.9}{9.5}\selectfont\setlength{\tabcolsep}{3.6pt}
\begin{tabular}{@{}l r r r r r l r r r@{}}
\toprule
 & & \multicolumn{4}{c}{\textbf{\numNPaperModels{} generative VLMs}} & \multicolumn{4}{c}{\textbf{Best}} \\
\cmidrule(lr){3-6}\cmidrule(lr){7-10}
\textbf{Group} & \textbf{$n$} & \textbf{Obs.} & \textbf{Exp.} & \textbf{Diff.} & \textbf{Within 5} & \textbf{Generative VLM} & \textbf{Obs.} & \textbf{Exp.} & \textbf{Cells} \\
\midrule
Four circled cells (DeepLIIF) & 1,184 & 16.1 & 16.1 & +1.5 & 19 & GLM-4.6V-Flash & 59.2 & 57.2 & 87.0 \\
Four circled cells (LyNSeC) & 758 & 7.8 & 7.3 & +0.4 & 19 & Qwen3.5-9B & 33.9 & 33.6 & 76.1 \\
Four circled cells (restained) & 957 & 14.0 & 10.5 & +1.7 & 17 & Qwen3.5-9B & 37.8 & 32.5 & 75.5 \\
Positive tumour cells (Patherea) & 314 & 19.9 & 18.2 & +1.3 & 19 & InternVL3.5-8B & 32.8 & 32.0 & 76.7 \\
Positive tumour cells (IGNITE) & 377 & 8.5 & 7.1 & +0.4 & 18 & GLM-4.6V-Flash & 18.3 & 12.9 & 60.1 \\

\bottomrule
\end{tabular}
\endgroup
\end{table}

\textbf{Control questions.} For the 150 questions of each of four groups of IHCBench-Hard (DeepLIIF, LyNSeC, the
restained sections, and the positive tumour cells on IGNITE) we made three further versions of the same cells. In
the \emph{disc} version the image contains no tissue: on a white ground a filled disc is drawn at the place of each
cell, brown if the cell is stained and blue if not, with the same circles and letters, and the question asks which
circles contain a brown disc. In the \emph{enlarged} version each of the four cells is cut out with its
surroundings, enlarged, and the four pieces are placed in a two-by-two grid, so that no cell has to be found in a
field. In the \emph{box} version the green circles are replaced by yellow boxes. A generative VLM that answers the
disc version finds the marks and reads the colour inside them; the difference between the enlarged version and the
original is the cost of looking at a cell within a whole field; the box version tests whether the result depends on
how a cell is marked. Table~\ref{tab:suppcellctrl} gives the results for the \numSpCtrlNModels{} generative VLMs.
On the discs the median is \numSpCtrlThreeDiscMedMin--\numSpCtrlThreeDiscMedMax\% on the three groups that ask which
cells are positive and \numSpCtrlIgDiscMed\% on IGNITE, and \nw{\numSpCtrlNFinders} of the \numSpCtrlNModels{} give
all four answers for at least 90\% of the questions of each of the three groups: these find the marks and report the
colour inside them, so their errors on tissue are not a failure to find the circles (on the original questions
their median is \numSpCtrlFinderOrigMedMin--\numSpCtrlFinderOrigMedMax\%, and on the enlarged cut-outs
\numSpCtrlFinderCropMedMin--\numSpCtrlFinderCropMedMax\%). Boxes in place of circles change
the median by $\numSpCtrlBoxDiffMedMin$ to $\numSpCtrlBoxDiffMedMax$ points (within 5 points in
\nw{\numSpCtrlNBoxWithinFive} of the \nw{\numSpCtrlNSources} groups), so the result does not depend on how a cell is
marked. On the enlarged cut-outs the median rises by \numSpCtrlThreeCropGainMedMin{} to
\numSpCtrlThreeCropGainMedMax{} points on the three groups ($\numSpCtrlIgCropGainMed$ points on IGNITE, where the
cell type has to be judged as well), and the best generative VLM reaches
\numSpCtrlThreeCropBestMin--\numSpCtrlThreeCropBestMax\%, against
\numSpCtrlThreeOrigBestMin--\numSpCtrlThreeOrigBestMax\% on the original questions and
\numHdCsetColourMin--\numHdCsetColourMax\% for the colour inside the circles.

\begin{table}[t]
\centering
\caption{\textbf{Control questions on four circled cells} (all four correct, \%; 150 questions per group and
version, the same cells in each). Median and best of the \numSpCtrlNModels{} generative VLMs on the original
questions, on discs without tissue, on enlarged cut-outs of the four cells and with boxes in place of circles.
$\geq$90: number of generative VLMs with at least 90\% on the discs.}
\label{tab:suppcellctrl}
\begingroup\tablesetup\fontsize{7.9}{9.5}\selectfont\setlength{\tabcolsep}{4pt}
\begin{tabular}{@{}l rr rr rr rr r@{}}
\toprule
 & \multicolumn{2}{c}{\textbf{Original}} & \multicolumn{2}{c}{\textbf{Discs}} & \multicolumn{2}{c}{\textbf{Enlarged}} & \multicolumn{2}{c}{\textbf{Boxes}} & \\
\cmidrule(lr){2-3}\cmidrule(lr){4-5}\cmidrule(lr){6-7}\cmidrule(lr){8-9}
\textbf{Group} & \textbf{Med.} & \textbf{Best} & \textbf{Med.} & \textbf{Best} & \textbf{Med.} & \textbf{Best} & \textbf{Med.} & \textbf{Best} & \textbf{$\geq$90} \\
\midrule
Four circled cells (DeepLIIF) & 19.0 & 60.0 & 90.3 & 100.0 & 21.3 & 61.3 & 15.7 & 58.0 & 12 \\
Four circled cells (LyNSeC) & 7.3 & 34.7 & 91.3 & 100.0 & 11.0 & 63.3 & 7.0 & 32.0 & 11 \\
Four circled cells (restained) & 12.3 & 36.7 & 78.3 & 100.0 & 21.3 & 62.7 & 10.3 & 32.7 & 5 \\
Positive tumour cells (IGNITE) & 7.7 & 17.3 & 72.7 & 100.0 & 5.3 & 14.7 & 7.0 & 18.7 & 6 \\

\bottomrule
\end{tabular}
\endgroup
\end{table}

\textbf{Is the information in the vision tokens?} For one generative VLM, Qwen3.5-9B, we took the tokens that its
vision encoder passes to its language model for the image it is shown (with the circles), averaged those whose
patch centre lies inside a circle (the nearest one if none does), and fitted a logistic regression that judges a
single cell from this average, cross-validated in five folds by the same grouping as the colour inside the circles.
Table~\ref{tab:supptokens} compares this read-out with the answers of the same generative VLM. On LyNSeC and the
restained sections the read-out gives all four cells for \numSpTokLyProbe\% and \numSpTokMiProbe\% of the questions,
against \numSpTokLyModel\% and \numSpTokMiModel\% for the answers; on DeepLIIF the two are within
\numSpTokDlGain{} points. The read-out stays below the colour inside the circles on all three, and it is fitted on
labelled cells, while the answers are zero-shot; it shows what the tokens carry, not what a generative VLM could do
without training.

\begin{table}[t]
\centering
\caption{\textbf{Four circled cells: the answers of Qwen3.5-9B, a linear read-out of its own vision tokens, and the
colour inside the circles} (\%). Cells: accuracy on single cells; All four: all four cells of a question correct.
The two read-outs are fitted on labelled cells by five-fold cross-validation; the answers are zero-shot.}
\label{tab:supptokens}
\begingroup\tablesetup\small\setlength{\tabcolsep}{4.5pt}
\begin{tabular}{@{}l r rr rr rr@{}}
\toprule
 & & \multicolumn{2}{c}{\textbf{Answers}} & \multicolumn{2}{c}{\textbf{Vision tokens}} & \multicolumn{2}{c}{\textbf{Colour in circles}} \\
\cmidrule(lr){3-4}\cmidrule(lr){5-6}\cmidrule(lr){7-8}
\textbf{Group} & \textbf{$n$} & \textbf{Cells} & \textbf{All four} & \textbf{Cells} & \textbf{All four} & \textbf{Cells} & \textbf{All four} \\
\midrule
Four circled cells (DeepLIIF) & 1,184 & 86.4 & 56.6 & 86.2 & 58.0 & 90.3 & 68.5 \\
Four circled cells (LyNSeC) & 758 & 76.1 & 33.9 & 94.2 & 79.0 & 96.4 & 87.2 \\
Four circled cells (restained) & 957 & 75.5 & 37.8 & 89.7 & 67.1 & 93.9 & 80.6 \\

\bottomrule
\end{tabular}
\endgroup
\end{table}

\subsection{Ranking and laboratory tiles: measures that give partial credit}
\label{sec:supprank}

The headline measure of a ranking group counts a question only if the whole order is right. Table~\ref{tab:supprank}
adds the share of pairs of fields placed in the right order (an answer that is not a complete order counts as no
pair right; guessing gives 50\%) and Kendall's $\tau$ on the complete orders. With six fields the median generative
VLM orders \numSpRankSixPairMedMin--\numSpRankSixPairMedMax\% of the pairs correctly and the best
\numSpRankSixPairBestMin--\numSpRankSixPairBestMax\%; the order by the estimate of the colour-only probe gives
\numSpRankSixPairColourMin--\numSpRankSixPairColourMax\% and is ahead of the best generative VLM in all but
\nw{\numSpRankSixNPairAboveColour} of the five groups. The generative VLMs therefore order most pairs of fields, and
the whole order fails on the few that are close. For the five error groups on laboratory tiles,
Table~\ref{tab:supplab} adds the Spearman correlation between the estimates and the reference values: the median is
\numSpLabRhoMedMin--\numSpLabRhoMedMax, the highest \numSpLabRhoBestMin--\numSpLabRhoBestMax, and the colour line
reaches \numSpLabRhoColourMin--\numSpLabRhoColourMax.

\begin{table}[t]
\centering
\caption{\textbf{Ranking: whole order, pairs and Kendall's $\tau$.} Median and best of the \numNPaperModels{}
generative VLMs and the order by the estimate of the colour-only probe (Col.). Whole order and pairs in \%; $\tau$
on the answers that are complete orders (best: among those with complete orders for at least 90\% of the questions).}
\label{tab:supprank}
\begingroup\tablesetup\fontsize{7.9}{9.5}\selectfont\setlength{\tabcolsep}{3.6pt}
\begin{tabular}{@{}l r rrr rrr rrr@{}}
\toprule
 & & \multicolumn{3}{c}{\textbf{Whole order}} & \multicolumn{3}{c}{\textbf{Pairs}} & \multicolumn{3}{c}{\textbf{Kendall's $\tau$}} \\
\cmidrule(lr){3-5}\cmidrule(lr){6-8}\cmidrule(lr){9-11}
\textbf{Group} & \textbf{$n$} & \textbf{Med.} & \textbf{Best} & \textbf{Col.} & \textbf{Med.} & \textbf{Best} & \textbf{Col.} & \textbf{Med.} & \textbf{Best} & \textbf{Col.} \\
\midrule
Ranking four fields: TPS (IGNITE) & 25 & 28.0 & 52.0 & 40.0 & 78.7 & 86.0 & 86.0 & 0.65 & 0.72 & 0.72 \\
Ranking four fields (DeepLIIF) & 63 & 15.9 & 34.9 & 28.6 & 70.2 & 82.8 & 82.8 & 0.41 & 0.66 & 0.66 \\
Ranking six fields: Ki-67 (BCData) & 44 & 3.4 & 15.9 & 27.3 & 79.0 & 89.4 & 90.5 & 0.58 & 0.79 & 0.81 \\
Ranking six fields: Ki-67 (Patherea) & 30 & 3.3 & 16.7 & 10.0 & 77.0 & 89.3 & 88.9 & 0.56 & 0.79 & 0.78 \\
Ranking six fields: ER (lab.\ tiles) & 61 & 5.7 & 24.6 & 32.8 & 82.9 & 90.6 & 93.4 & 0.67 & 0.81 & 0.87 \\
Ranking six fields: PR (lab.\ tiles) & 25 & 0.0 & 8.0 & 24.0 & 71.5 & 81.1 & 91.7 & 0.45 & 0.62 & 0.83 \\
Ranking six fields: Ki-67 (lab.\ tiles) & 52 & 1.9 & 13.5 & 42.3 & 74.0 & 85.1 & 94.5 & 0.52 & 0.70 & 0.89 \\

\bottomrule
\end{tabular}
\endgroup
\end{table}

\begin{table}[t]
\centering
\caption{\textbf{Laboratory tiles: error and rank correlation.} MAE in points (H-score: 0--300; lower is better)
and Spearman correlation between estimate and reference value (higher is better), for the median and the best of the
\numNPaperModels{} generative VLMs and for the colour line (Col.).}
\label{tab:supplab}
\begingroup\tablesetup\small\setlength{\tabcolsep}{4.5pt}
\begin{tabular}{@{}l r rrr rrr@{}}
\toprule
 & & \multicolumn{3}{c}{\textbf{MAE $\downarrow$}} & \multicolumn{3}{c}{\textbf{Spearman}} \\
\cmidrule(lr){3-5}\cmidrule(lr){6-8}
\textbf{Group} & \textbf{$n$} & \textbf{Med.} & \textbf{Best} & \textbf{Col.} & \textbf{Med.} & \textbf{Best} & \textbf{Col.} \\
\midrule
Laboratory tiles: ER positive \% & 500 & 25.3 & 7.8 & 6.8 & 0.57 & 0.94 & 0.96 \\
Laboratory tiles: PR positive \% & 500 & 28.2 & 5.5 & 4.8 & 0.39 & 0.92 & 0.95 \\
Laboratory tiles: Ki-67 index & 500 & 15.2 & 8.0 & 5.6 & 0.71 & 0.86 & 0.94 \\
Laboratory tiles: ER H-score & 500 & 90.0 & 52.0 & 16.5 & 0.55 & 0.82 & 0.97 \\
Laboratory tiles: PR H-score & 500 & 108.7 & 25.5 & 12.5 & 0.45 & 0.80 & 0.93 \\

\bottomrule
\end{tabular}
\endgroup
\end{table}

\subsection{Larger openly released and higher-tier closed-source generative VLMs}
\label{sec:suppheldout}

All but \nw{\numSpParamsNAboveEleven} of the \numNPaperModels{} generative VLMs evaluated on the full benchmark have
fewer than eleven billion parameters. To examine how scaling within open-weight families and moving to higher-tier
closed-source systems affects performance on clinical IHC tasks, two further sets of generative VLMs were evaluated on
IHCBench-Hard (\numHdQuestions{} questions in \numHdGroups{} groups), with the questions, images and settings of
Section~\ref{sec:models}.

\textbf{Larger openly released generative VLMs.} For each family of general-purpose generative VLMs among the
\numNPaperModels{} of which a larger member was available to us we took the largest one: \txtSpHeldoutNames{}
(Table~\ref{tab:suppheldout}). Each is better than the member of its family among the \numNPaperModels{} in \numSpHoNBetterSibMin{} to
\numSpHoNBetterSibMax{} of the \numHdGroups{} groups and worse in \numSpHoNWorseSibMin{} to \numSpHoNWorseSibMax.
\txtSpHoTopName{} is better than the best of the \numNPaperModels{} in \numSpHoTopNBest{} groups and the other
three in \numSpHoOthersNBestMin{} to \numSpHoOthersNBestMax{} (\numSpHoNAnyBestText{} text groups and
\numSpHoNAnyBestImage{} image groups for at least one of the four). Each is better than the colour line in
\numSpHoNAboveMin{} to \numSpHoNAboveMax{} of the \numSpHardNColGroups{} groups that have one; on the
\nw{\numSpHardNLabGroups} groups on laboratory tiles this happens \txtSpHoNLabAnyAboveText. Both paired HPA
questions are right for at most \numSpHoPairMax\% of the images and the three cell counts of a PD-L1 field for at
most \numSpHoCountIgMax\%; all four circled cells on the three sources are right for at most
\numSpHoCsetThreeBestMin--\numSpHoCsetThreeBestMax\%, below the best of the \numNPaperModels{} and below the colour
inside the circles on each. As one number per part they reach \numSpHoAggReadMin--\numSpHoAggReadMax\% on \partRead,
\numSpHoAggScoreMin--\numSpHoAggScoreMax\% on \partScore{} and \numSpHoAggKnowMin--\numSpHoAggKnowMax\% on
\partKnow; the best of the \numNPaperModels{} on each (\numSpAggHardReadBest\%, \numSpAggHardScoreBest\% and
\numSpAggHardKnowBest\%) is passed by \txtSpHoNAggReadAboveBestWord{} of them on \partRead, by
\txtSpHoNAggScoreAboveBestWord{} on \partScore{} and by \txtSpHoNAggKnowAboveBestWord{} on \partKnow. Within these
families, scaling up improves over the smaller baseline sibling on most groups (overall three-part means
\numSpHoAggAllMin--\numSpHoAggAllMax\%), while leaving multi-cell attribution and clinical cell counting largely
unsolved.

\begin{table}[t]
\centering
\caption{\textbf{IHCBench-Hard: larger openly released generative VLMs (\numSpHeldoutParamsMin--\numSpHeldoutParamsMax{}B).}
Colour: colour line; Best of \numNPaperModels: best of the \numNPaperModels{} generative VLMs of the main text on
the subset. Accuracy-type measures in \%, MAE in points ($\downarrow$, lower is better; a score on an error group is
shown only if at least 90\% of the answers give a number). Bold: better than the best of the \numNPaperModels.
A dash: no such line.}
\label{tab:suppheldout}
\begingroup\tablesetup\fontsize{7.4}{9}\selectfont\setlength{\tabcolsep}{3pt}
\begin{tabular}{@{}l r r r r r r r@{}}
\toprule
 & & & \textbf{Best of} & \textbf{Gemma-4} & \textbf{InternVL} & \textbf{Qwen3-VL} & \textbf{Qwen2.5-VL} \\
\textbf{Group} & \textbf{$n$} & \textbf{Colour} & \textbf{\numNPaperModels} & \textbf{-12B-it} & \textbf{3.5-14B} & \textbf{-30B-A3B} & \textbf{-32B (AWQ)} \\
\midrule
\addlinespace[2pt]\multicolumn{8}{@{}l}{\textit{\partRead}} \\
HPA: two cell types in one image & 150 & -- & 29.3 & 28.0 & 13.3 & \textbf{33.3} & 4.0 \\
Restained: location and cell type & 150 & 52.1 & 52.9 & \textbf{77.5} & 23.3 & 25.0 & 25.0 \\
Four circled cells (DeepLIIF) & 150 & 70.0 & 60.0 & 53.3 & 44.0 & 47.3 & 33.3 \\
Four circled cells (LyNSeC) & 150 & 84.0 & 34.7 & 17.3 & 16.7 & 24.7 & 8.0 \\
Four circled cells (restained) & 150 & 81.3 & 36.7 & 33.3 & 28.0 & 24.0 & 13.3 \\
Positive tumour cells (IGNITE) & 150 & 16.7 & 17.3 & \textbf{29.3} & 16.0 & 10.7 & 6.7 \\
\addlinespace[2pt]\multicolumn{8}{@{}l}{\textit{\partScore}} \\
PD-L1 TPS (IGNITE) & 150 & 34.2 & 56.4 & 35.9 & 39.6 & 22.3 & 6.3 \\
Declining, no tumour cells (IGNITE) & 150 & 58.5 & 60.5 & 52.5 & 50.0 & 54.5 & 49.0 \\
Assessability (IGNITE, PD-L1) & 76 & 39.5 & 53.9 & 27.6 & 51.3 & 27.6 & 21.1 \\
Three cell counts (IGNITE) & 150 & -- & 1.3 & \textbf{2.7} & 0.7 & 0.0 & 0.0 \\
Laboratory tiles: ER positive \% $\downarrow$ & 50 & 7.0 & 7.2 & 8.8 & \textbf{5.9} & 10.8 & 26.2 \\
Laboratory tiles: PR positive \% $\downarrow$ & 50 & 4.4 & 6.2 & 7.4 & 6.2 & 9.6 & 17.9 \\
Laboratory tiles: Ki-67 index $\downarrow$ & 50 & 5.9 & 8.6 & \textbf{8.0} & \textbf{7.8} & 13.6 & 15.0 \\
Laboratory tiles: ER H-score $\downarrow$ & 50 & 16.1 & 33.0 & 36.9 & 92.4 & 34.5 & 73.2 \\
Laboratory tiles: PR H-score $\downarrow$ & 50 & 10.9 & 31.7 & \textbf{28.8} & 86.7 & 35.5 & 55.5 \\
Laboratory tiles: HER2 score & 50 & 74.0 & 60.0 & 60.0 & 54.0 & 54.0 & 52.0 \\
Ranking four fields: TPS (IGNITE) & 25 & 40.0 & 52.0 & 44.0 & 28.0 & 44.0 & 40.0 \\
Ranking four fields (DeepLIIF) & 63 & 28.6 & 34.9 & 34.9 & 23.8 & 25.4 & 17.5 \\
Ranking six fields: ER (lab.\ tiles) & 61 & 32.8 & 24.6 & \textbf{27.9} & 19.7 & 14.8 & 4.9 \\
Ranking six fields: PR (lab.\ tiles) & 25 & 24.0 & 8.0 & 4.0 & 4.0 & 4.0 & 0.0 \\
Ranking six fields: Ki-67 (lab.\ tiles) & 52 & 42.3 & 13.5 & \textbf{17.3} & 13.5 & 5.8 & 1.9 \\
\addlinespace[2pt]\multicolumn{8}{@{}l}{\textit{\partKnow}} \\
Consistency pairs & 100 & -- & 42.0 & \textbf{64.0} & 32.0 & \textbf{46.0} & 40.0 \\
None fits, or two inseparable & 100 & -- & 47.0 & \textbf{57.0} & 39.0 & \textbf{66.0} & 47.0 \\
Pitfall: positive elsewhere & 100 & -- & 49.0 & 44.0 & 46.0 & \textbf{50.0} & 45.0 \\
Panel choice & 79 & -- & 25.3 & \textbf{32.9} & 16.5 & \textbf{44.3} & \textbf{27.8} \\
Scoring rules, one situation & 100 & -- & 42.0 & \textbf{52.0} & 34.0 & 42.0 & 38.0 \\
Panel reading, eleven options & 100 & -- & 43.0 & \textbf{55.0} & 36.0 & 42.0 & 31.0 \\
Two-step chain & 91 & -- & 34.1 & \textbf{40.7} & 15.4 & 31.9 & 19.8 \\
Immunoprofile, six markers & 100 & -- & 34.0 & \textbf{44.0} & 18.0 & 32.0 & 21.0 \\
One marker, six tumours & 100 & -- & 38.0 & 37.0 & 18.0 & \textbf{39.0} & 27.0 \\
Cases on scoring rules & 95 & -- & 53.7 & 52.6 & 42.1 & 51.6 & 49.5 \\

\bottomrule
\end{tabular}
\endgroup
\end{table}

\textbf{A larger tier of the closed-source vendors.} Claude Opus 5.5, GPT-5.6 Sol and Gemini 3.5 Flash answered the
same \numHdQuestions{} questions as the three smaller closed-source generative VLMs (Table~\ref{tab:suppclosed};
Section~\ref{sec:models}). They are better than their smaller tier in \numSpCbNBetterSibMin{} to
\numSpCbNBetterSibMax{} of the \numHdGroups{} groups and better than the best of the \numNPaperModels{} in
\numSpCbNBestMin{} to \numSpCbNBestMax. As part averages, they reach \numSpCbAggKnowMin--\numSpCbAggKnowMax\% on
\partKnow, \numSpCbAggReadMin--\numSpCbAggReadMax\% on \partRead{} and \numSpCbAggScoreMin--\numSpCbAggScoreMax\% on
\partScore{} (overall \numSpCbAggAllMin--\numSpCbAggAllMax\%). Each is better than the colour line in \nw{\numSpCbNAboveMin} of the
\numSpHardNColGroups{} groups that have one, and none on any of the \nw{\numSpHardNLabGroups} groups on laboratory
tiles. On the multi-step scoring-rule cases (drafted from pathologist scenarios with DeepSeek-V4.1-Flash High, checked
with DeepSeek-V4.1-Flash High and GPT-5.6 Sol, and reviewed by pathologists), Claude Opus 5.5 reaches \numSpOpusCase\%,
GPT-5.6 Sol \numSpSolCase\% and Gemini 3.5 Flash \numSpFlashBigCase\%.

\begin{table}[t]
\centering
\caption{\textbf{IHCBench-Hard: two tiers of three closed-source vendors.} For each vendor the smaller tier (left)
and the larger one (right). Other columns and marks as in Table~\ref{tab:suppheldout}.}
\label{tab:suppclosed}
\begingroup\tablesetup\fontsize{7.4}{9}\selectfont\setlength{\tabcolsep}{3pt}
\begin{tabular}{@{}l r r r r r r r r r@{}}
\toprule
 & & & \textbf{Best of} & \multicolumn{2}{c}{\textbf{Claude}} & \multicolumn{2}{c}{\textbf{GPT-5.6}} & \multicolumn{2}{c}{\textbf{Gemini 3.5}} \\
\cmidrule(lr){5-6}\cmidrule(lr){7-8}\cmidrule(lr){9-10}
\textbf{Group} & \textbf{$n$} & \textbf{Colour} & \textbf{\numNPaperModels} & \textbf{Haiku 5.5} & \textbf{Opus 5.5} & \textbf{Luna} & \textbf{Sol} & \textbf{Flash-Lite} & \textbf{Flash} \\
\midrule
\addlinespace[2pt]\multicolumn{10}{@{}l}{\textit{\partRead}} \\
HPA: two cell types in one image & 150 & -- & 29.3 & \textbf{34.7} & \textbf{42.7} & 14.7 & 28.0 & \textbf{32.0} & \textbf{44.0} \\
Restained: location and cell type & 150 & 52.1 & 52.9 & \textbf{80.8} & \textbf{82.1} & 44.6 & \textbf{67.1} & \textbf{83.3} & \textbf{91.2} \\
Four circled cells (DeepLIIF) & 150 & 70.0 & 60.0 & \textbf{62.7} & \textbf{64.0} & 58.0 & \textbf{65.3} & \textbf{61.3} & \textbf{61.3} \\
Four circled cells (LyNSeC) & 150 & 84.0 & 34.7 & \textbf{65.3} & \textbf{73.3} & \textbf{66.7} & \textbf{66.7} & \textbf{58.0} & \textbf{59.3} \\
Four circled cells (restained) & 150 & 81.3 & 36.7 & \textbf{58.7} & \textbf{74.7} & \textbf{50.0} & \textbf{51.3} & \textbf{54.0} & \textbf{67.3} \\
Positive tumour cells (IGNITE) & 150 & 16.7 & 17.3 & \textbf{34.0} & \textbf{38.7} & \textbf{20.7} & \textbf{36.0} & \textbf{32.0} & \textbf{32.7} \\
\addlinespace[2pt]\multicolumn{10}{@{}l}{\textit{\partScore}} \\
PD-L1 TPS (IGNITE) & 150 & 34.2 & 56.4 & 36.5 & 40.2 & 22.9 & 49.8 & 52.9 & 52.4 \\
Declining, no tumour cells (IGNITE) & 150 & 58.5 & 60.5 & \textbf{69.0} & \textbf{64.5} & 52.0 & \textbf{64.5} & 59.5 & \textbf{68.0} \\
Assessability (IGNITE, PD-L1) & 76 & 39.5 & 53.9 & \textbf{67.1} & \textbf{61.8} & 34.2 & 44.7 & \textbf{65.8} & \textbf{61.8} \\
Three cell counts (IGNITE) & 150 & -- & 1.3 & 0.0 & 0.0 & 1.3 & \textbf{4.0} & 1.3 & \textbf{4.0} \\
Laboratory tiles: ER positive \% $\downarrow$ & 50 & 7.0 & 7.2 & 10.4 & 11.6 & 11.8 & 9.6 & 11.7 & 12.8 \\
Laboratory tiles: PR positive \% $\downarrow$ & 50 & 4.4 & 6.2 & 7.4 & 8.2 & 11.8 & 7.6 & 10.2 & 8.7 \\
Laboratory tiles: Ki-67 index $\downarrow$ & 50 & 5.9 & 8.6 & 9.6 & \textbf{6.8} & \textbf{6.5} & 8.6 & 9.0 & \textbf{7.3} \\
Laboratory tiles: ER H-score $\downarrow$ & 50 & 16.1 & 33.0 & \textbf{24.7} & \textbf{26.1} & 36.5 & \textbf{27.7} & 37.5 & \textbf{27.8} \\
Laboratory tiles: PR H-score $\downarrow$ & 50 & 10.9 & 31.7 & \textbf{22.3} & \textbf{19.3} & 41.1 & \textbf{24.5} & \textbf{27.1} & \textbf{24.8} \\
Laboratory tiles: HER2 score & 50 & 74.0 & 60.0 & 54.0 & 52.0 & \textbf{66.0} & 58.0 & 60.0 & 54.0 \\
Ranking four fields: TPS (IGNITE) & 25 & 40.0 & 52.0 & 32.0 & 20.0 & 32.0 & 40.0 & 36.0 & 36.0 \\
Ranking four fields (DeepLIIF) & 63 & 28.6 & 34.9 & \textbf{42.9} & \textbf{55.6} & \textbf{39.7} & \textbf{44.4} & 23.8 & \textbf{50.8} \\
Ranking six fields: ER (lab.\ tiles) & 61 & 32.8 & 24.6 & 14.8 & 21.3 & 16.4 & 11.5 & \textbf{27.9} & 23.0 \\
Ranking six fields: PR (lab.\ tiles) & 25 & 24.0 & 8.0 & 0.0 & 0.0 & \textbf{12.0} & 8.0 & 0.0 & 4.0 \\
Ranking six fields: Ki-67 (lab.\ tiles) & 52 & 42.3 & 13.5 & 13.5 & \textbf{30.8} & \textbf{21.2} & \textbf{25.0} & \textbf{15.4} & \textbf{19.2} \\
\addlinespace[2pt]\multicolumn{10}{@{}l}{\textit{\partKnow}} \\
Consistency pairs & 100 & -- & 42.0 & \textbf{82.0} & \textbf{100.0} & \textbf{82.0} & \textbf{94.0} & \textbf{66.0} & \textbf{94.0} \\
None fits, or two inseparable & 100 & -- & 47.0 & \textbf{75.0} & \textbf{94.0} & \textbf{88.0} & \textbf{89.0} & \textbf{65.0} & \textbf{92.0} \\
Pitfall: positive elsewhere & 100 & -- & 49.0 & \textbf{71.0} & \textbf{92.0} & \textbf{82.0} & \textbf{91.0} & 44.0 & \textbf{84.0} \\
Panel choice & 79 & -- & 25.3 & \textbf{70.9} & \textbf{97.5} & \textbf{96.2} & \textbf{100.0} & \textbf{62.0} & \textbf{88.6} \\
Scoring rules, one situation & 100 & -- & 42.0 & \textbf{76.0} & \textbf{100.0} & \textbf{90.0} & \textbf{98.0} & \textbf{56.0} & \textbf{94.0} \\
Panel reading, eleven options & 100 & -- & 43.0 & \textbf{74.0} & \textbf{98.0} & \textbf{93.0} & \textbf{94.0} & \textbf{71.0} & \textbf{94.0} \\
Two-step chain & 91 & -- & 34.1 & \textbf{84.6} & \textbf{100.0} & \textbf{93.4} & \textbf{100.0} & \textbf{44.0} & \textbf{98.9} \\
Immunoprofile, six markers & 100 & -- & 34.0 & \textbf{64.0} & \textbf{96.0} & \textbf{78.0} & \textbf{86.0} & \textbf{67.0} & \textbf{89.0} \\
One marker, six tumours & 100 & -- & 38.0 & \textbf{62.0} & \textbf{94.0} & \textbf{81.0} & \textbf{87.0} & \textbf{52.0} & \textbf{86.0} \\
Cases on scoring rules & 95 & -- & 53.7 & \textbf{80.0} & \textbf{95.8} & \textbf{88.4} & \textbf{93.7} & \textbf{58.9} & \textbf{94.7} \\

\bottomrule
\end{tabular}
\endgroup
\end{table}

\subsection{Reasoning before answering, and image resolution}
\label{sec:suppthink}

Two settings of the main evaluation could hold the openly released generative VLMs back: reasoning before the
answer is switched off where a switch exists, and images are sent with a longer side of at most 1,024 pixels. Both
were tested for the three generative VLMs that hold the most best scores on the benchmark (\txtSpThinkNames).

\textbf{Reasoning before answering.} With reasoning switched on (Table~\ref{tab:suppthink}; a difference counts
from 2 points on an accuracy-type measure and from 1 point on an error), HuatuoGPT-3-9B is better on all
\nw{\numSpThHuatuoTextN} text groups, by \numSpThHuatuoTextGainMin{} to \numSpThHuatuoTextGainMax{} points, and its
score on \partKnow{} rises from \numSpThHuatuoAggKnowOff\% to \numSpThHuatuoAggKnowOn\%. GLM-4.6V-Flash is better on
\nw{\numSpThGlmTextBetter} of them and worse on \nw{\numSpThGlmTextWorse} (\partKnow{} \numSpThGlmAggKnowOff\% to
\numSpThGlmAggKnowOn\%). The three smaller closed-source generative VLMs, two of which reason before most of their
answers (Section~\ref{sec:models}), reach \numSpAggHardKnowFlash\%, \numSpAggHardKnowHaiku\% and
\numSpAggHardKnowLuna\% on \partKnow: the switch accounts for a part of the distance on the text groups and not for
all of it. On the \numSpThHuatuoImageN{} image groups the effect is small and of either sign: HuatuoGPT-3-9B is
better on \numSpThHuatuoImageBetter{} and worse on \nw{\numSpThHuatuoImageWorse}, GLM-4.6V-Flash better on
\nw{\numSpThGlmImageBetter} and worse on \nw{\numSpThGlmImageWorse}; \partRead{} changes by
\numSpThHuatuoAggReadGain{} and \numSpThGlmAggReadGain{} points and \partScore{} by $\numSpThHuatuoAggScoreGain$ and
$\numSpThGlmAggScoreGain$. Each is better than the colour line in as many groups as before
(\nw{\numSpThHuatuoNAbove} and \nw{\numSpThGlmNAbove} of \numSpHardNColGroups), and in none of the
\nw{\numSpHardNLabGroups} groups on laboratory tiles. Overall, switching on reasoning lifts HuatuoGPT-3-9B's three-part
mean from \numSpThHuatuoAggAllOff\% to \numSpThHuatuoAggAllOn\% (and GLM-4.6V-Flash's from \numSpThGlmAggAllOff\% to
\numSpThGlmAggAllOn\%), driven almost entirely by \partKnow. By contrast, Qwen3.5-9B frequently exhausts the output
budget during extended reasoning before emitting a final answer, lowering its scores on \nw{\numSpThQwenTextWorse} of
the text groups and \nw{\numSpThQwenImageWorse} of the image groups.

\textbf{Image resolution.} The images of two kinds of group are reduced before they are sent: the HPA cores, about
3,000 pixels across, and the composite images of the questions that rank six fields, 1,500 pixels wide. The paired
HPA questions and the five ranking groups of the full benchmark were therefore answered again with a longer side of
at most 2,048 pixels (Table~\ref{tab:suppres}). At 2,048 pixels, both questions of an image are right for
\numSpResPairHiMin--\numSpResPairHiMax\% of the images, against \numSpResPairLoMin--\numSpResPairLoMax\% (a change
of \numSpResPairDiffMin{} to \numSpResPairDiffMax{} points), and one answer is still given to both questions of
\numSpResSameHiMin--\numSpResSameHiMax\% of the images (\numSpResSameLoMin--\numSpResSameLoMax\% before). On the
ranking groups, of \numSpResSixQMin{} to \numSpResSixQMax{} questions each, the \numSpResSixN{} differences lie
between $\numSpResSixDiffMin$ and $\numSpResSixDiffMax$ points, \nw{\numSpResSixNUp} upwards and
\nw{\numSpResSixNDown} downwards, and no score exceeds \numSpResSixHiMax\%. The resolution at which the images are
sent does not account for the scores on these groups.

\begin{table}[t]
\centering
\caption{\textbf{IHCBench-Hard with reasoning before the answer switched off (the setting of the main text) and
on}, for three generative VLMs. Accuracy-type measures in \%, MAE in points ($\downarrow$). A dash: an error is shown
only if at least 90\% of the answers give a number.}
\label{tab:suppthink}
\begingroup\tablesetup\fontsize{7.4}{9}\selectfont\setlength{\tabcolsep}{3.4pt}
\begin{tabular}{@{}l r >{\raggedleft\arraybackslash}p{1.05cm} >{\raggedleft\arraybackslash}p{1.05cm} >{\raggedleft\arraybackslash}p{1.05cm} >{\raggedleft\arraybackslash}p{1.05cm} >{\raggedleft\arraybackslash}p{1.05cm} >{\raggedleft\arraybackslash}p{1.05cm}@{}}
\toprule
 & & \multicolumn{2}{c}{\textbf{Qwen3.5-9B}} & \multicolumn{2}{c}{\textbf{HuatuoGPT-3-9B}} & \multicolumn{2}{c}{\textbf{GLM-4.6V-Flash}} \\
\cmidrule(lr){3-4}\cmidrule(lr){5-6}\cmidrule(lr){7-8}
\textbf{Group} & \textbf{$n$} & \textbf{Off} & \textbf{On} & \textbf{Off} & \textbf{On} & \textbf{Off} & \textbf{On} \\
\midrule
\addlinespace[2pt]\multicolumn{8}{@{}l}{\textit{\partRead}} \\
HPA: two cell types in one image & 150 & 28.0 & 16.0 & 24.0 & 34.7 & 29.3 & 33.3 \\
Restained: location and cell type & 150 & 45.4 & 57.5 & 52.9 & 59.2 & 38.8 & 30.8 \\
Four circled cells (DeepLIIF) & 150 & 59.3 & 60.0 & 60.0 & 63.3 & 57.3 & 60.0 \\
Four circled cells (LyNSeC) & 150 & 34.7 & 19.3 & 31.3 & 28.0 & 31.3 & 38.7 \\
Four circled cells (restained) & 150 & 34.7 & 26.7 & 30.7 & 40.0 & 36.7 & 38.7 \\
Positive tumour cells (IGNITE) & 150 & 16.7 & 18.7 & 16.0 & 24.7 & 17.3 & 18.7 \\
\addlinespace[2pt]\multicolumn{8}{@{}l}{\textit{\partScore}} \\
PD-L1 TPS (IGNITE) & 150 & 56.4 & 34.8 & 55.0 & 57.0 & 33.0 & 22.3 \\
Declining, no tumour cells (IGNITE) & 150 & 54.0 & 34.5 & 60.5 & 54.5 & 56.5 & 54.0 \\
Assessability (IGNITE, PD-L1) & 76 & 50.0 & 50.0 & 53.9 & 48.7 & 32.9 & 31.6 \\
Three cell counts (IGNITE) & 150 & 0.7 & 0.0 & 1.3 & 0.0 & 0.0 & 0.0 \\
Laboratory tiles: ER positive \% $\downarrow$ & 50 & 17.0 & -- & 18.5 & 18.5 & 9.3 & 10.4 \\
Laboratory tiles: PR positive \% $\downarrow$ & 50 & 18.8 & -- & 15.8 & 15.3 & 9.3 & 12.7 \\
Laboratory tiles: Ki-67 index $\downarrow$ & 50 & 11.1 & -- & 10.4 & 8.0 & 15.6 & 17.0 \\
Laboratory tiles: ER H-score $\downarrow$ & 50 & 33.0 & -- & 37.5 & 40.7 & 174.5 & 44.5 \\
Laboratory tiles: PR H-score $\downarrow$ & 50 & 35.1 & -- & 31.7 & 28.1 & 147.6 & 57.2 \\
Laboratory tiles: HER2 score & 50 & 50.0 & 52.0 & 50.0 & 60.0 & 54.0 & 48.0 \\
Ranking four fields: TPS (IGNITE) & 25 & 32.0 & 24.0 & 36.0 & 36.0 & 36.0 & 44.0 \\
Ranking four fields (DeepLIIF) & 63 & 34.9 & 15.9 & 34.9 & 36.5 & 33.3 & 22.2 \\
Ranking six fields: ER (lab.\ tiles) & 61 & 16.4 & 4.9 & 14.8 & 19.7 & 9.8 & 14.8 \\
Ranking six fields: PR (lab.\ tiles) & 25 & 0.0 & 0.0 & 0.0 & 4.0 & 0.0 & 8.0 \\
Ranking six fields: Ki-67 (lab.\ tiles) & 52 & 9.6 & 1.9 & 13.5 & 15.4 & 9.6 & 11.5 \\
\addlinespace[2pt]\multicolumn{8}{@{}l}{\textit{\partKnow}} \\
Consistency pairs & 100 & 42.0 & 52.0 & 36.0 & 64.0 & 28.0 & 46.0 \\
None fits, or two inseparable & 100 & 41.0 & 24.0 & 38.0 & 69.0 & 37.0 & 54.0 \\
Pitfall: positive elsewhere & 100 & 49.0 & 16.0 & 49.0 & 54.0 & 43.0 & 53.0 \\
Panel choice & 79 & 16.5 & 1.3 & 8.9 & 38.0 & 15.2 & 30.4 \\
Scoring rules, one situation & 100 & 40.0 & 28.0 & 34.0 & 46.0 & 24.0 & 32.0 \\
Panel reading, eleven options & 100 & 43.0 & 33.0 & 40.0 & 63.0 & 39.0 & 36.0 \\
Two-step chain & 91 & 30.8 & 19.8 & 29.7 & 58.2 & 7.7 & 29.7 \\
Immunoprofile, six markers & 100 & 34.0 & 12.0 & 34.0 & 45.0 & 22.0 & 28.0 \\
One marker, six tumours & 100 & 36.0 & 29.0 & 38.0 & 55.0 & 25.0 & 49.0 \\
Cases on scoring rules & 95 & 53.7 & 16.8 & 48.4 & 52.6 & 41.1 & 41.1 \\

\bottomrule
\end{tabular}
\endgroup
\end{table}

\begin{table}[t]
\centering
\caption{\textbf{Image resolution: longer side at most 1,024 pixels (the setting of the main text) and at most
2,048}, on the groups whose images are reduced before they are sent: the paired HPA questions (full group, 1,000
images) and the five groups that rank six fields (full groups). All values in \%.}
\label{tab:suppres}
\begingroup\tablesetup\small\setlength{\tabcolsep}{4pt}
\begin{tabular}{@{}l >{\raggedleft\arraybackslash}p{1.15cm} >{\raggedleft\arraybackslash}p{1.15cm} >{\raggedleft\arraybackslash}p{1.15cm} >{\raggedleft\arraybackslash}p{1.15cm} >{\raggedleft\arraybackslash}p{1.15cm} >{\raggedleft\arraybackslash}p{1.15cm}@{}}
\toprule
 & \multicolumn{2}{c}{\textbf{Qwen3.5-9B}} & \multicolumn{2}{c}{\textbf{HuatuoGPT-3-9B}} & \multicolumn{2}{c}{\textbf{GLM-4.6V-Flash}} \\
\cmidrule(lr){2-3}\cmidrule(lr){4-5}\cmidrule(lr){6-7}
\textbf{Group and measure} & \textbf{1,024} & \textbf{2,048} & \textbf{1,024} & \textbf{2,048} & \textbf{1,024} & \textbf{2,048} \\
\midrule
HPA: two cell types in one image, both correct & 26.6 & 28.8 & 25.3 & 26.8 & 27.9 & 28.4 \\
HPA: same answer to both questions & 69.7 & 66.9 & 70.8 & 69.7 & 63.2 & 63.5 \\
Ranking six fields: Ki-67 (BCData) & 13.6 & 18.2 & 11.4 & 9.1 & 15.9 & 13.6 \\
Ranking six fields: Ki-67 (Patherea) & 16.7 & 20.0 & 10.0 & 20.0 & 6.7 & 6.7 \\
Ranking six fields: ER (lab.\ tiles) & 16.4 & 11.5 & 14.8 & 14.8 & 9.8 & 13.1 \\
Ranking six fields: PR (lab.\ tiles) & 0.0 & 0.0 & 0.0 & 4.0 & 0.0 & 0.0 \\
Ranking six fields: Ki-67 (lab.\ tiles) & 9.6 & 15.4 & 13.5 & 7.7 & 9.6 & 11.5 \\

\bottomrule
\end{tabular}
\endgroup
\end{table}

\FloatBarrier

%% file: sections/app_discussion.tex
\clearpage
\section{Limitations in Full}
\label{sec:limitations}
\suppressfloats[t]

\textbf{Labels.}
HPA normal-tissue labels are shared by several patients and need not hold for every core: 13.0\% of the 1,000 paired
test images show almost no brown under a positive label, so normal-tissue results are noisier.
Antibody-pair agreement is a lower bound on label reliability, not inter-observer agreement; on the images of the
paired questions another antibody against the same protein reproduces the pattern of the pair for
\numSpCeilPairReader\% of the \numSpCeilPairN{} images that have one (Appendix~\ref{sec:suppceil}), so a part of
the pairs cannot be expected to be answered and the ceiling of that group is unknown.
Second readings cover 28 (Patherea, breast subset) and 21 patients (IGNITE, test fields); intervals are wide.
Patch-level HER2 sets identify neither slides nor patients: intervals ignore clustering, and folds of the colour-only
probe may share patients.
The fluorescence references (restained sections, DeepLIIF) threshold a different signal: faint or slightly
misregistered cells can be positive there yet pale on IHC, which selection limits but cannot exclude.
The knowledge facts were read from teaching sources by AI assistants (DeepSeek-V4.1-Flash High and GPT-5.6 Sol) before
two pathologists reviewed the table (Section~\ref{sec:kb}); scores are agreement with that table, two agreeing sources
may share primary studies, and generative VLMs of the same family as a reader could share minor phrasing familiarity.

\textbf{Tasks.} Fields of a few hundred micrometres are far smaller than the area a pathologist scores: field-level
PD-L1 is not the clinical tumour proportion score, a 224-pixel Ki-67 patch holds about a dozen tumour cells, and
pooling by case covers only sampled fields. Whole-slide tasks, multi-marker panels on one patient and report-level
conclusions are absent. With 31 patients, the lower PD-L1 error of some specialist generative VLMs needs a larger set.

\textbf{Steps not tested.} Public data give no objective answer (Table~\ref{tab:workflow}) for excluding pigment,
precipitate and non-specific background, spatial heterogeneity, membrane completeness as a separate judgement, scores
counting immune cells, or integrating a field with other fields, markers and morphology. ``Not assessable'' is built
by blurring and represents defocus only.

\textbf{Protocol.} Prompts are English, in one wording. CLIP-type image--text matching
uses one set of label texts; a single sentence template changes a CLIP-type VLM's accuracy by a median of
\numZsTplStainRangeMed{} points on staining (Section~\ref{sec:clipzsresults}), so those numbers are not an upper
bound. Downscaling to at most 1,024
pixels may disadvantage generative VLMs that use native resolution, and disabling reasoning where possible may
understate those that reason; both were tested for three generative VLMs only (Appendix~\ref{sec:suppthink}). The colour-only probe, trained on the
source of the test images, is a diagnostic, not a zero-shot competitor.

\textbf{Model scale and API evaluation on IHCBench-Hard.} Full-benchmark evaluation covers \numNPaperModels{} openly
released generative VLMs of \numSpParamsMin{} to \numSpParamsMax{} billion parameters, with reasoning before the
answer switched off where a switch exists. The \nw{\numSpHoNDone} larger openly released generative VLMs
(\numSpHeldoutParamsMin--\numSpHeldoutParamsMax{}B; Appendix~\ref{sec:suppheldout}), which belong to the same
general-purpose families, and the six closed-source generative VLMs were evaluated on IHCBench-Hard only. The
closed-source generative VLMs ran once on IHCBench-Hard under the vendors' default settings (under which most answers
include internal reasoning), and the model version behind an API identifier may change over time. Turning on reasoning
for HuatuoGPT-3-9B lifts its \partKnow{} mean from \numSpThHuatuoAggKnowOff\% to \numSpThHuatuoAggKnowOn\% while
changing image parts by at most \numSpThHuatuoImgAggGainMax{} points (Appendix~\ref{sec:suppthink}).
The bootstrap against the colour line resamples patients, cases or slides, and is optimistic for the groups with
fewer than ten of them (Appendix~\ref{sec:suppsig}).

\textbf{AI-assisted case drafting.} The multi-step cases on scoring rules were constructed from real clinical scenarios
written by pathologists, expanded from verbatim guideline texts with an AI assistant, verified by program and two
independent model instances, and reviewed by pathologists (Section~\ref{sec:newgroups}). Although pathologist review
and verbatim guideline grounding confirm clinical validity, shared drafting phrasing could still slightly favour
generative VLMs of the same vendor on this group.

\textbf{Small groups and composite images.} The seven ranking groups hold 25 to 63 questions each (25 to 61 for the
five with six fields), so
their intervals are wide. A field in a composite image is smaller than when it is shown alone, and across the ranking
groups the order by the estimate of the colour-only probe is ahead of most generative VLMs; these groups test the
comparison of fields more than the recognition of cells.

\textbf{Laboratory tiles and the colour line.} On the laboratory tiles the colour line follows the reference values
with a Spearman correlation of \numSpLabRhoColourMin--\numSpLabRhoColourMax{} (Table~\ref{tab:supplab}), so colour
comes close to answering these groups, as it does the IHC4BC groups that were left out
(Section~\ref{sec:admission}). That no generative VLM is better than the colour line there is a statement about
the distance from a read-out of colour, not evidence about reading.

\textbf{Tolerance of the cell counts.} The three cell counts of a PD-L1 field are within tolerance for
\numSpCeilCountIgReader\% of the fields that further readers counted, and for \numSpCeilCountPaReader\% of the
Patherea patches that a second pathologist annotated (Table~\ref{tab:ceil}); a score on these two groups is to be
read against these numbers and not against 100\%.

%% file: sections/appendix.tex
\clearpage
\section{Question Wording}
\label{app:prompts}
\suppressfloats[t]

The boxes reproduce representative prompts sent to the generative VLMs, starting with task groups of the released
\bench{} (\partRead, \partScore{} and \partKnow) and followed by the diagnostic-control and reference-line wordings.

\textbf{Task groups of \bench.}

\begin{promptbox}{HPA localisation and paired cell-type reading (\partRead; ESR1 breast cancer core shown)}
\begin{lstlisting}[basicstyle=\ttfamily\scriptsize, breaklines=true, breakatwhitespace=true, numbers=none, backgroundcolor={}, columns=fullflexible, keepspaces=true]
You are looking at one immunohistochemistry (IHC) image: a tissue microarray core of human breast cancer. Brown (DAB) marks the target protein; blue is the hematoxylin counterstain.

Assess the brown staining in the tumor cells only and report three things:
- "location": where the brown staining sits in the stained tumor cells. One of "none", "nuclear", "cytoplasmic/membranous", "both" (both nuclear and cytoplasmic/membranous).
- "intensity": overall staining intensity. One of "negative", "weak", "moderate", "strong".
- "quantity": fraction of the tumor cells that are stained. One of "none", "<25%", "25%-75%", ">75%".
If the tumor cells are not stained, answer "none", "negative", "none".

Answer with one JSON object and nothing else, in this form:
{"location": "...", "intensity": "...", "quantity": "..."}
\end{lstlisting}
\end{promptbox}
\begin{promptbox}{Four circled cells: positivity (\partRead; DeepLIIF Ki-67 shown)}
\begin{lstlisting}[basicstyle=\ttfamily\scriptsize, breaklines=true, breakatwhitespace=true, numbers=none, backgroundcolor={}, columns=fullflexible, keepspaces=true]
You are looking at one image patch from a Ki-67 immunohistochemistry (IHC) slide of a bladder carcinoma specimen. Nuclei of Ki-67-positive cells are brown (DAB); negative nuclei are blue (hematoxylin). A cell counts as positive if its nucleus shows brown staining of any intensity, including faint staining. Four cells are marked with green circles labelled A, B, C and D; each circle is drawn around the nucleus of one cell and its letter is written next to it.

Which of the marked cells are positive? Judge each marked cell on its own and ignore staining of neighbouring cells. List the letters of all marked cells that are positive.

Answer with one JSON object and nothing else, in this form:
{"positive": ["<letter>", ...]}
Give an empty list, {"positive": []}, if none of the four qualifies.
\end{lstlisting}
\end{promptbox}
\begin{promptbox}{PD-L1 tumour proportion score (\partScore; IGNITE)}
\begin{lstlisting}[basicstyle=\ttfamily\scriptsize, breaklines=true, breakatwhitespace=true, numbers=none, backgroundcolor={}, columns=fullflexible, keepspaces=true]
You are looking at a small region from a PD-L1 immunohistochemistry (IHC) slide of a non-small cell lung cancer specimen. Brown (DAB) marks PD-L1; blue is the hematoxylin counterstain.

Estimate the tumor proportion score (TPS) of this region: the percentage of tumor cells that show partial or complete membranous PD-L1 staining above background. Count tumor cells only; do not count immune cells (such as macrophages and lymphocytes), stromal cells or other non-tumor cells, even if they are stained.

Answer with one JSON object and nothing else, in this form:
{"tps_percent": <integer from 0 to 100>}
\end{lstlisting}
\end{promptbox}
\begin{promptbox}{Counting three classes of cells (\partScore; IGNITE, PD-L1)}
\begin{lstlisting}[basicstyle=\ttfamily\scriptsize, breaklines=true, breakatwhitespace=true, numbers=none, backgroundcolor={}, columns=fullflexible, keepspaces=true]
You are looking at a small region from a PD-L1 immunohistochemistry (IHC) slide of a non-small cell lung cancer specimen. Brown (DAB) marks PD-L1; blue is the hematoxylin counterstain.

Count the cells in this region and report three integers:
- "positive_tumor_cells": tumor cells that show partial or complete membranous staining above background;
- "negative_tumor_cells": tumor cells that do not;
- "non_tumor_cells": all other cells (such as lymphocytes, macrophages, stromal and endothelial cells), stained or not.

Answer with one JSON object and nothing else, in this form:
{"positive_tumor_cells": <integer>, "negative_tumor_cells": <integer>, "non_tumor_cells": <integer>}
\end{lstlisting}
\end{promptbox}
\begin{promptbox}{Laboratory tiles: positive percentage (\partScore; ER shown)}
\begin{lstlisting}[basicstyle=\ttfamily\scriptsize, breaklines=true, breakatwhitespace=true, numbers=none, backgroundcolor={}, columns=fullflexible, keepspaces=true]
You are looking at one image patch from an estrogen receptor (ER) immunohistochemistry (IHC) slide of a breast cancer specimen. Nuclei of positive cells are brown (DAB); negative nuclei are blue (hematoxylin).

Estimate the percentage of tumor cell nuclei in this patch that are positive. Count nuclei with staining of any intensity as positive. Do not count non-tumor cells such as lymphocytes, stromal cells and endothelial cells.

Answer with one JSON object and nothing else, in this form:
{"positive_percent": <integer from 0 to 100>}
\end{lstlisting}
\end{promptbox}
\begin{promptbox}{HER2 four-tier score (\partScore{} laboratory tiles, and patch-level calibration)}
\begin{lstlisting}[basicstyle=\ttfamily\scriptsize, breaklines=true, breakatwhitespace=true, numbers=none, backgroundcolor={}, columns=fullflexible, keepspaces=true]
You are looking at one image patch from a HER2 immunohistochemistry (IHC) slide of a breast cancer specimen. Brown (DAB) marks HER2; blue is the hematoxylin counterstain.

Give the HER2 IHC score of the invasive tumor cells in this patch according to the ASCO/CAP guideline: "0", "1+", "2+" or "3+".

Answer with one JSON object and nothing else, in this form:
{"score": "..."}
\end{lstlisting}
\end{promptbox}
\begin{promptbox}{Panel reading: ten near diagnoses or none, closed book (\partKnow)}
\begin{lstlisting}[basicstyle=\ttfamily\scriptsize, breaklines=true, breakatwhitespace=true, numbers=none, backgroundcolor={}, columns=fullflexible, keepspaces=true]
This is a question about diagnostic immunohistochemistry (IHC) in surgical pathology. No image is provided.

A tumour shows the following immunohistochemical results:
- TdT: negative
- CD10: positive
- BCL2: negative
- CD5: negative
- CD79a: positive

Go by the typical immunoprofile of each tumour. Which one of the following diagnoses (A to J) is consistent with all of these results? If none of the ten is, choose K.
A. synovial sarcoma
B. primary cutaneous diffuse large B-cell lymphoma, leg type
C. follicular lymphoma
D. classic Hodgkin lymphoma
E. mantle cell lymphoma
F. lymphoplasmacytic lymphoma
G. B-lymphoblastic leukemia/lymphoma
H. B-cell prolymphocytic leukemia
I. splenic marginal zone lymphoma
J. hairy cell leukemia
K. None of the ten diagnoses agrees with all of the results

Answer with one JSON object and nothing else, in this form:
{"answer": "<letter>"}
\end{lstlisting}
\end{promptbox}
\begin{promptbox}{Scoring-rule question, closed book (\partKnow; in the open-book control, the quoted sentences of the cited document precede the question)}
\input{tables/prompt_kbscore.tex}
\end{promptbox}
\begin{promptbox}{Case-based scoring-rule question, closed book (\partKnow)}
\begin{lstlisting}[basicstyle=\ttfamily\scriptsize, breaklines=true, breakatwhitespace=true, numbers=none, backgroundcolor={}, columns=fullflexible, keepspaces=true]
This is a question about diagnostic immunohistochemistry (IHC) in surgical pathology. No image is provided.

A CT-guided core biopsy of a right upper lobe mass shows lung adenocarcinoma; the H&E section is adequate and contains about 600 viable tumour cells. The case is stained and read according to the VENTANA ALK (D5F3) CDx Assay Interpretation Guide for Non-Small Cell Lung Carcinoma (Ventana/Roche, 1012345US Rev K). The appendix system-level control and the case's Rabbit Monoclonal Negative Control Ig slide are acceptable. On the ALK slide about 95% of the tumour cells show weak, diffuse granular cytoplasmic staining that is slightly above the negative control slide. In one fragment about 20 tumour cells (roughly 3% of the tumour) show strong granular cytoplasmic staining. Intra-alveolar macrophages show granular cytoplasmic staining on both the ALK slide and the negative control slide. Which ALK result is assigned to this case under the guide?
A. Positive for ALK: strong granular cytoplasmic staining is present in some of the tumour cells
B. Negative for ALK: granular staining that also appears on the negative control slide is discounted
C. Not evaluable: tumour staining above the negative control is background, so the case is restained
D. Negative for ALK: weak diffuse granular staining is the pattern of most of the tumour cells
E. Negative for ALK: the strongly stained tumour cells make up less than 10% of the tumour
F. Equivocal for ALK: mixed weak and strong staining calls for a semi-quantitative score first

Answer with one JSON object and nothing else, in this form:
{"answer": "<letter>"}
\end{lstlisting}
\end{promptbox}

\textbf{Diagnostic controls, whole-image calibration and reference lines.}

\begin{promptbox}{HPA control: image + marker (the last sentence of the first paragraph is added)}
\begin{lstlisting}[basicstyle=\ttfamily\scriptsize, breaklines=true, breakatwhitespace=true, numbers=none, backgroundcolor={}, columns=fullflexible, keepspaces=true]
You are looking at one immunohistochemistry (IHC) image: a tissue microarray core of human breast cancer. Brown (DAB) marks the target protein; blue is the hematoxylin counterstain. The antibody targets the protein encoded by the gene ESR1.

Assess the brown staining in the tumor cells only and report three things:
- "location": where the brown staining sits in the stained tumor cells. One of "none", "nuclear", "cytoplasmic/membranous", "both" (both nuclear and cytoplasmic/membranous).
- "intensity": overall staining intensity. One of "negative", "weak", "moderate", "strong".
- "quantity": fraction of the tumor cells that are stained. One of "none", "<25%", "25%-75%", ">75%".
If the tumor cells are not stained, answer "none", "negative", "none".

Answer with one JSON object and nothing else, in this form:
{"location": "...", "intensity": "...", "quantity": "..."}
\end{lstlisting}
\end{promptbox}
\begin{promptbox}{HPA control: no image (gene name only)}
\begin{lstlisting}[basicstyle=\ttfamily\scriptsize, breaklines=true, breakatwhitespace=true, numbers=none, backgroundcolor={}, columns=fullflexible, keepspaces=true]
No image is provided. A tissue microarray core of human breast cancer was stained by immunohistochemistry (IHC) with an antibody against the protein encoded by the gene ESR1. From what you know about this protein, give your best guess of the staining in the tumor cells:
- "location": where the brown staining sits in the stained tumor cells. One of "none", "nuclear", "cytoplasmic/membranous", "both" (both nuclear and cytoplasmic/membranous).
- "intensity": overall staining intensity. One of "negative", "weak", "moderate", "strong".
- "quantity": fraction of the tumor cells that are stained. One of "none", "<25%", "25%-75%", ">75%".
If the tumor cells are not stained, answer "none", "negative", "none".

Answer with one JSON object and nothing else, in this form:
{"location": "...", "intensity": "...", "quantity": "..."}
\end{lstlisting}
\end{promptbox}
\begin{promptbox}{Whole-image Ki-67 index calibration (Patherea; gastrointestinal neuroendocrine tumour shown)}
\begin{lstlisting}[basicstyle=\ttfamily\scriptsize, breaklines=true, breakatwhitespace=true, numbers=none, backgroundcolor={}, columns=fullflexible, keepspaces=true]
You are looking at one image patch from a Ki-67 immunohistochemistry (IHC) slide of a gastrointestinal neuroendocrine tumor. Nuclei of Ki-67-positive cells are brown (DAB); negative nuclei are blue (hematoxylin).

Estimate the Ki-67 index of this patch: the percentage of tumor cell nuclei that are positive. Do not count non-tumor cells such as lymphocytes, stromal cells and endothelial cells.

Answer with one JSON object and nothing else, in this form:
{"ki67_percent": <integer from 0 to 100>}
\end{lstlisting}
\end{promptbox}
\begin{promptbox}{IHC4BC whole-nucleus percentage calibration (ER shown; PR and Ki-67 differ only in the marker name)}
\begin{lstlisting}[basicstyle=\ttfamily\scriptsize, breaklines=true, breakatwhitespace=true, numbers=none, backgroundcolor={}, columns=fullflexible, keepspaces=true]
You are looking at one image patch from an estrogen receptor (ER) immunohistochemistry (IHC) slide of a breast cancer specimen. Positive nuclei are brown (DAB); negative nuclei are blue (hematoxylin).

Estimate the percentage of all cell nuclei in the patch, tumor and non-tumor cells together, that show brown nuclear staining of any intensity, including faint staining.

Answer with one JSON object and nothing else, in this form:
{"positive_percent": <integer from 0 to 100>}
\end{lstlisting}
\end{promptbox}
\begin{promptbox}{CLIP-type image--text matching: sentence templates and label texts (Section~\ref{sec:clipzs}); alternative phrasings of a class are separated by a bar}
\begin{lstlisting}[basicstyle=\ttfamily\scriptsize, breaklines=true, breakatwhitespace=true, numbers=none, backgroundcolor={}, columns=fullflexible, keepspaces=true]
Sentence templates ({c} is a phrasing of the class; all templates are used for every task and CLIP-type VLM):
  1. {c}.
  2. an immunohistochemistry image showing {c}.
  3. IHC stain, {c}.
  4. a photomicrograph of an immunohistochemistry slide with {c}.
  5. DAB immunohistochemistry with hematoxylin counterstain: {c}.

HPA, three fields matched separately ({cells} is the cell population named in the question, e.g. "tumor cells"):
  location:
    none                     no staining in the {cells}
    nuclear                  nuclear staining in the {cells}
    cytoplasmic/membranous   cytoplasmic or membranous staining in the {cells}
    both                     both nuclear and cytoplasmic or membranous staining in the {cells}
  intensity:
    negative                 no staining in the {cells}
    weak                     weak staining in the {cells}
    moderate                 moderate staining in the {cells}
    strong                   strong staining in the {cells}
  quantity:
    none                     none of the {cells} stained
    <25%                     fewer than 25% of the {cells} stained
    25%-75%                  25% to 75% of the {cells} stained
    >75%                     more than 75% of the {cells} stained

HER2 score (HER2-IHC-40x):
    0                        HER2 score 0 | no membrane staining of the invasive tumor cells
    1+                       HER2 score 1+ | faint, incomplete membrane staining of the invasive tumor cells
    2+                       HER2 score 2+ | weak to moderate complete membrane staining of the invasive tumor cells
    3+                       HER2 score 3+ | strong complete membrane staining of the invasive tumor cells

Ki-67 index in three categories (BCData, Patherea):
    Ki-67 index of 5% or less | very few tumor cell nuclei positive for Ki-67
    Ki-67 index between 5% and 30% | a minority of tumor cell nuclei positive for Ki-67
    Ki-67 index of 30% or more | many tumor cell nuclei positive for Ki-67

PD-L1 tumour proportion score in three categories (IGNITE):
    PD-L1 tumor proportion score below 1% | no membranous PD-L1 staining of the tumor cells
    PD-L1 tumor proportion score between 1% and 49% | membranous PD-L1 staining in a minority of the tumor cells
    PD-L1 tumor proportion score of 50% or more | membranous PD-L1 staining in most of the tumor cells

Assessability, Ki-67 fields:
    positive                 tumor cells with brown nuclear staining
    negative                 tumor cells without brown nuclear staining
    no tumor cells           no tumor cells, only non-tumor cells such as lymphocytes, macrophages or stromal cells
    not assessable           an out-of-focus image that cannot be read reliably

Assessability, PD-L1 fields:
    positive                 tumor cells with membranous staining
    negative                 tumor cells without membranous staining
    no tumor cells           no tumor cells, only non-tumor cells such as lymphocytes, macrophages or stromal cells
    not assessable           an out-of-focus image that cannot be read reliably
\end{lstlisting}
\end{promptbox}

\clearpage
\section{Image-Encoder Probes}
\label{app:probes}
\suppressfloats[t]

Table~\ref{tab:refprobes} summarises the encoder probes and Table~\ref{tab:probeall} gives each encoder.

\begin{table}[ht]
\centering
\caption{\textbf{Encoder probes on the data and folds of the colour-only probe.} Encoder probes: median [minimum,
maximum] over \numProbeNEnc{} frozen image encoders with a linear read-out (Section~\ref{sec:lines}); colour-only probe:
value with 95\% confidence interval; neither probe is zero-shot. Values in Section~\ref{sec:probes} differ (each dataset's own training split where one exists).
$^{d}$Folds by image: one slide's patches can fall in different folds (optimistic).}
\label{tab:refprobes}
\begingroup\tablesetup
\begin{adjustbox}{max width=\linewidth}
\begin{tabular}{@{}lcc@{}}
\toprule
\textbf{Task and measure} & \textbf{Colour-only probe} & \textbf{Encoder probes} \\
\midrule
\multicolumn{3}{@{}l}{\textit{HPA perception, isolated test set (cancer cores)}} \\
\quad Negative vs.\ stained, accuracy (\%) & 81.5\,{\scriptsize[80.2, 82.9]} & 79.8\,{\scriptsize[67.0, 82.9]} \\
\quad Intensity, quadratic-weighted $\kappa$ & 0.70\,{\scriptsize[0.68, 0.72]} & 0.71\,{\scriptsize[0.60, 0.76]} \\
\quad Location, 4-way accuracy, natural mix (\%) & 68.6\,{\scriptsize[67.2, 70.2]} & 70.7\,{\scriptsize[57.0, 75.5]} \\
\quad Location, 4-way strata-weighted accuracy (\%) & 46.1\,{\scriptsize[44.9, 47.4]} & 71.0\,{\scriptsize[63.7, 75.0]} \\
\quad Paired questions, both correct (\%) & 0.0 & 0.0 \\
\addlinespace[2pt]\multicolumn{3}{@{}l}{\textit{HER2, 4-level score}} \\
\quad HER2-IHC-40x, accuracy (\%) & 94.8\,{\scriptsize[93.8, 95.8]}$^{d}$ & 98.2\,{\scriptsize[96.2, 98.9]}$^{d}$ \\
\quad BCI vs.\ slide label, accuracy (\%) & 59.2\,{\scriptsize[56.2, 62.2]}$^{d}$ & 82.4\,{\scriptsize[68.8, 87.6]}$^{d}$ \\
\addlinespace[2pt]\multicolumn{3}{@{}l}{\textit{Ki-67 index, MAE in percentage points (lower is better)}} \\
\quad BCData & 7.9\,{\scriptsize[7.2, 8.5]}$^{d}$ & 4.7\,{\scriptsize[3.6, 6.2]}$^{d}$ \\
\quad Patherea, all three tumour types & 8.3\,{\scriptsize[7.0, 9.7]} & 9.1\,{\scriptsize[7.3, 11.3]} \\
\quad Patherea, breast & 11.2\,{\scriptsize[9.6, 13.1]} & 11.1\,{\scriptsize[8.7, 12.9]} \\
\addlinespace[2pt]\multicolumn{3}{@{}l}{\textit{PD-L1 tumour proportion, MAE in percentage points (lower is better)}} \\
\quad IGNITE, all fields & 18.2\,{\scriptsize[12.2, 25.5]} & 17.7\,{\scriptsize[13.6, 21.2]} \\
\quad IGNITE, test fields & 24.0\,{\scriptsize[17.0, 31.9]} & 20.4\,{\scriptsize[15.9, 28.3]} \\
\addlinespace[2pt]\multicolumn{3}{@{}l}{\textit{Assessability, four-way}} \\
\quad Ki-67 fields, accuracy (\%) & 70.0\,{\scriptsize[64.7, 76.3]} & 82.7\,{\scriptsize[76.3, 86.2]} \\
\quad Ki-67 fields without tumour cells, recognised (\%) & 34.1\,{\scriptsize[13.0, 54.7]} & 65.9\,{\scriptsize[58.7, 83.3]} \\
\quad PD-L1 fields, accuracy (\%) & 53.5\,{\scriptsize[41.9, 65.8]} & 85.2\,{\scriptsize[76.6, 91.0]} \\
\quad PD-L1 fields without tumour cells, recognised (\%) & 23.0\,{\scriptsize[8.3, 41.0]} & 77.5\,{\scriptsize[53.0, 90.0]} \\
\addlinespace[2pt]\multicolumn{3}{@{}l}{\textit{IHC4BC, folds by patient (ER, PR, Ki-67: MAE against the image analysis)}} \\
\quad ER MAE & 8.7\,{\scriptsize[7.2, 10.2]} & 6.7\,{\scriptsize[5.8, 7.3]} \\
\quad PR MAE & 5.3\,{\scriptsize[4.1, 6.4]} & 5.3\,{\scriptsize[4.8, 6.4]} \\
\quad Ki-67 MAE & 4.0\,{\scriptsize[2.7, 5.1]} & 5.0\,{\scriptsize[4.2, 6.2]} \\
\quad HER2 pos.\ vs.\ neg., balanced (\%) & 93.3\,{\scriptsize[87.3, 97.8]} & 95.5\,{\scriptsize[90.9, 97.4]} \\

\bottomrule
\end{tabular}
\end{adjustbox}
\endgroup
\end{table}

\begin{table}[ht]
\centering
\caption{\textbf{Encoder-probe results per image encoder.} Fitted on each dataset's own training split;
$^{s}$columns without one: data and folds of the colour-only probe.
Bold: best encoder of a column; underlined: second best.
Loc.: HPA cancer cores, strata-weighted accuracy of four-way location (\%). $\kappa$: HPA cancer intensity,
quadratic-weighted. 40x: HER2-IHC-40x score (\%). BCI: score against the slide result (\%). BCData, Path.: Ki-67
MAE on BCData and Patherea. IGN.: PD-L1 MAE on IGNITE. TF: fields without tumour cells recognised (\%), Ki-67 and
PD-L1. IHC4BC: MAE of ER, PR and Ki-67 against the image analysis, and balanced accuracy of HER2 positive versus
negative (\%). $^{c}$Image tower of a general CLIP-type VLM. $^{\dagger}$Evaluated from the released weights and
configuration.}
\label{tab:probeall}
\begingroup\tablesetup
\begin{adjustbox}{max width=\linewidth}
\begin{tabular}{@{}l ccccccccc cccc@{}}
\toprule
& & & & & & & & & & \multicolumn{4}{c}{\textbf{IHC4BC}} \\
\cmidrule(l){11-14}
\textbf{Encoder} & \textbf{Loc.} & $\boldsymbol{\kappa}$ & \textbf{40x} & \textbf{BCI} & \textbf{BCData} & \textbf{Path.}$^{s}$
& \textbf{IGN.} & \textbf{TF Ki-67}$^{s}$ & \textbf{TF PD-L1}$^{s}$ & \textbf{ER} & \textbf{PR} & \textbf{Ki-67} & \textbf{HER2} \\
\midrule
\addlinespace[2pt]\multicolumn{14}{@{}l}{\textit{IHC}} \\
StainNet-Base~\citep{arxiv251210326} & 78.6 & \underline{0.80} & 93.4 & 91.8 & 5.1 & 8.8 & 11.1 & 63.5 & 76.0 & 7.7 & 4.7 & 4.5 & 96.7 \\
StainNet-Small~\citep{arxiv251210326} & 77.8 & \underline{0.80} & 93.2 & 90.6 & 5.1 & 8.9 & 13.4 & 61.1 & 72.0 & 6.6 & \underline{4.6} & \textbf{4.3} & 97.6 \\
\addlinespace[2pt]\multicolumn{14}{@{}l}{\textit{Pathology vision}} \\
CTransPath~\citep{wang2022ctranspath} & 75.1 & 0.78 & 93.6 & 89.6 & 6.0 & 9.5 & 13.9 & 62.7 & 70.0 & 6.7 & \textbf{4.5} & \underline{4.4} & 96.6 \\
H-optimus-0~\citep{saillard2024hoptimus0} & 76.9 & 0.78 & 91.3 & 91.4 & 5.3 & 8.3 & 12.8 & 73.8 & 79.0 & 6.7 & 4.9 & 4.6 & 95.2 \\
Hibou-B~\citep{arxiv240605074} & 78.6 & \underline{0.80} & 92.2 & 92.5 & \textbf{4.7} & \textbf{7.3} & \underline{10.8} & 66.7 & 82.0 & \textbf{6.2} & \underline{4.6} & \textbf{4.3} & 97.3 \\
Hibou-L~\citep{arxiv240605074} & \textbf{79.6} & \textbf{0.81} & 91.4 & \underline{94.6} & \textbf{4.7} & \underline{7.5} & \textbf{9.9} & 70.6 & 88.0 & 6.5 & 4.7 & \underline{4.4} & 95.8 \\
Kaiko ViT-L/14~\citep{arxiv240415217} & 76.9 & 0.78 & 93.6 & \textbf{95.1} & 5.8 & 9.0 & 14.4 & 72.2 & 78.0 & \underline{6.3} & \textbf{4.5} & 5.0 & 96.3 \\
Lunit DINO ViT-S/16~\citep{arxiv221204690} & 76.7 & 0.78 & 92.0 & 86.0 & 5.7 & 8.0 & 11.3 & 66.7 & 80.0 & 6.7 & 5.0 & 4.6 & 97.0 \\
Midnight-12k~\citep{arxiv250405186} & 75.7 & 0.77 & 89.3 & 93.0 & 5.4 & 10.2 & 13.8 & 74.6 & 84.0 & 7.1 & 4.8 & 4.9 & 94.8 \\
Phikon~\citep{filiot2023phikon} & 76.6 & 0.76 & 93.9 & 90.4 & 5.6 & 8.7 & 12.8 & 73.0 & 74.0 & 6.6 & 4.8 & 4.6 & 96.8 \\
Phikon-v2~\citep{arxiv240909173} & 75.9 & 0.77 & 91.3 & 90.6 & 5.9 & 9.1 & 12.0 & 68.3 & 80.0 & 7.2 & 4.8 & 4.7 & 95.0 \\
Prov-GigaPath~\citep{xu2024gigapath} & 79.0 & \underline{0.80} & 93.2 & 92.9 & \underline{4.8} & 9.7 & 11.9 & 66.7 & \textbf{90.0} & 7.3 & 5.0 & \textbf{4.3} & 98.5 \\
Prov-GigaPath-flash$^{\dagger}$~\citep{arxiv260718218} & 77.9 & \textbf{0.81} & 90.1 & 87.3 & 5.1 & 9.0 & 11.8 & 65.9 & 88.0 & 7.8 & 5.0 & 4.8 & 98.1 \\
RetCCL~\citep{wang2023retccl} & 74.0 & 0.75 & 91.2 & 89.8 & 6.3 & 10.3 & 14.3 & 58.7 & 63.0 & 6.9 & 5.0 & 4.8 & 94.4 \\
UNI~\citep{chen2024uni} & 77.0 & 0.77 & 93.8 & 91.4 & 5.0 & 9.5 & 12.8 & 76.2 & 86.0 & 7.0 & 4.9 & 4.6 & 97.7 \\
UNI2-h~\citep{chen2024uni} & 77.5 & 0.79 & 94.2 & 92.8 & 5.3 & 9.4 & 12.9 & 73.0 & \textbf{90.0} & 7.4 & 4.7 & 4.8 & 98.1 \\
Virchow~\citep{vorontsov2024virchow} & 76.3 & 0.79 & 91.8 & 92.6 & 5.2 & 8.3 & 14.6 & 73.8 & 77.0 & \underline{6.3} & 4.8 & 4.7 & 95.9 \\
Virchow2~\citep{arxiv240800738} & \underline{79.1} & \textbf{0.81} & 92.4 & 94.0 & 5.1 & 8.6 & 11.0 & \textbf{83.3} & 84.0 & 6.5 & \textbf{4.5} & 4.8 & \underline{98.8} \\
\addlinespace[2pt]\multicolumn{14}{@{}l}{\textit{Image towers of pathology and biomedical CLIP-type VLMs}} \\
BiomedCLIP~\citep{arxiv230300915} & 73.8 & 0.75 & 91.4 & 81.3 & 6.7 & 9.6 & 15.1 & 58.7 & 68.0 & 7.8 & 5.1 & 5.1 & 97.6 \\
CONCH~\citep{lu2024conch} & 78.0 & \underline{0.80} & 92.6 & 87.6 & 5.7 & 9.0 & 11.3 & 61.1 & 79.0 & 8.1 & 5.1 & 4.7 & 96.1 \\
CONCH-Z~\citep{arxiv261017233} & 78.5 & \textbf{0.81} & 93.1 & 86.7 & 6.6 & 9.2 & 12.3 & 65.9 & \textbf{90.0} & 7.3 & 4.9 & 5.1 & 97.9 \\
CONCHv1.5~\citep{mahmoodlab2024conchv15} & 78.4 & \textbf{0.81} & 93.2 & 85.2 & 6.6 & 9.2 & 12.4 & 67.5 & \underline{89.0} & 7.4 & 4.9 & 5.1 & 98.1 \\
KEEP~\citep{zhou2026keep} & 77.7 & 0.78 & 94.2 & 92.6 & 5.1 & 8.6 & 11.8 & \underline{77.0} & 87.0 & 7.0 & 4.9 & 4.7 & 98.1 \\
MUSK~\citep{xiang2025musk} & 77.3 & 0.79 & 93.5 & 90.9 & 6.0 & 8.7 & 11.2 & 72.2 & 82.0 & 7.5 & 4.7 & 4.5 & 98.4 \\
PathCLIP~\citep{arxiv230515072} & 76.7 & 0.78 & 93.1 & 86.4 & 6.7 & 9.7 & 13.7 & 60.3 & 81.0 & 6.9 & 4.8 & 4.6 & 98.5 \\
PathGen-CLIP~\citep{arxiv240700203} & 75.6 & 0.77 & 92.6 & 87.6 & 6.3 & 9.7 & 13.7 & 63.5 & 79.0 & 7.0 & 4.9 & 4.8 & \textbf{99.0} \\
PathGen-CLIP-L~\citep{arxiv240700203} & 76.5 & 0.79 & 94.0 & 88.6 & 6.8 & 9.1 & 13.5 & 70.6 & 76.0 & 7.4 & 5.1 & 4.6 & \underline{98.8} \\
Patho-CLIP-B~\citep{arxiv250511404} & 75.6 & 0.76 & \textbf{95.3} & 85.0 & 5.9 & 8.5 & 13.6 & 59.5 & 75.0 & 6.6 & \underline{4.6} & 4.5 & 97.8 \\
Patho-CLIP-L~\citep{arxiv250511404} & 76.0 & 0.77 & \underline{94.3} & 83.4 & 5.9 & 8.6 & 12.7 & 65.1 & 72.0 & 6.7 & 4.7 & 4.5 & 97.4 \\
PLIP~\citep{huang2023plip} & 74.1 & 0.77 & 92.6 & 88.4 & 6.7 & 9.2 & 14.4 & 64.3 & 65.0 & 6.7 & 4.8 & 4.7 & 97.7 \\
QuiltNet-B-16~\citep{arxiv230611207} & 74.1 & 0.75 & 92.3 & 86.8 & 7.4 & 9.8 & 16.3 & 61.1 & 69.0 & 6.9 & 4.8 & 5.0 & 96.9 \\
QuiltNet-B-32~\citep{arxiv230611207} & 73.7 & 0.76 & 93.6 & 89.7 & 6.2 & 8.9 & 14.6 & 65.9 & 53.0 & 6.8 & 4.7 & 4.5 & 97.4 \\
\addlinespace[2pt]\multicolumn{14}{@{}l}{\textit{Cytology}} \\
CROWN~\citep{zheng2026crown} & 75.8 & 0.74 & 93.0 & 91.7 & 6.0 & 8.7 & 14.7 & 61.1 & 70.0 & 6.8 & 4.7 & \underline{4.4} & 96.0 \\
\addlinespace[2pt]\multicolumn{14}{@{}l}{\textit{General}} \\
CLIP ViT-L/14-336$^{c}$~\citep{arxiv210300020} & 74.4 & 0.76 & 89.6 & 89.2 & 6.6 & 9.5 & 15.2 & 62.7 & 59.0 & 8.0 & 5.3 & 5.4 & 97.4 \\
DINOv2 ViT-L~\citep{arxiv230407193} & 74.2 & 0.75 & 89.3 & 86.8 & 6.8 & 11.3 & 14.7 & 65.1 & 57.0 & 8.0 & 5.6 & 5.3 & 98.3 \\
DINOv3 ViT-L~\citep{arxiv250810104} & 75.5 & 0.77 & 90.8 & 86.4 & 6.6 & 10.1 & 14.3 & 66.7 & 67.0 & 7.7 & 5.4 & 4.9 & 97.9 \\
ResNet-50 (ImageNet)~\citep{he2016resnet} & 73.9 & 0.75 & 92.4 & 86.0 & 5.2 & 8.8 & 15.3 & 60.3 & 65.0 & 7.1 & 5.0 & 4.5 & 96.5 \\
SigLIP 2 So400m$^{c}$~\citep{arxiv250214786} & 75.7 & 0.76 & 91.2 & 87.5 & 5.9 & 9.6 & 16.1 & 63.5 & 60.0 & 7.5 & 5.5 & 5.0 & 97.3 \\

\bottomrule
\end{tabular}
\end{adjustbox}
\endgroup
\end{table}

%% file: tables/prompt_kbscore.tex
{\ttfamily\scriptsize\raggedright
This is a question about diagnostic immunohistochemistry (IHC) in surgical pathology. No image is provided.
\par\smallskip
A urothelial carcinoma specimen is stained with the VENTANA PD-L1 (SP142) Assay and read according to its interpretation guide for urothelial carcinoma (Roche, 1014987US Rev F). It contains 200 viable tumor cells with associated stroma. PD-L1 staining immune cells occupy 4\% of the tumor area; 60\% of tumor cells show membrane staining. What is the result?\\A. No PD-L1 expression (< 5\% IC)\\B. PD-L1 expression (\ensuremath{\geq} 1\% IC)\\C. The specimen is not adequate for evaluation\\D. PD-L1 expression (\ensuremath{\geq} 5\% IC)
\par\smallskip
Answer with one JSON object and nothing else, in this form:\\\{\textquotedbl{}answer\textquotedbl{}: \textquotedbl{}<letter>\textquotedbl{}\}\par}